\documentclass{article}

\usepackage{arxiv}
\usepackage{amsmath,amssymb,amsthm}
\usepackage{graphicx}
\usepackage{booktabs}
\usepackage{natbib}
\usepackage{makecell}
\usepackage[ruled,linesnumbered,noend]{algorithm2e}
\usepackage{enumitem}
\usepackage[skip=0pt]{caption}
\usepackage{hyperref}
\usepackage{cleveref}

\newtheorem{theorem}{Theorem}[section]
\newtheorem{lemma}[theorem]{Lemma}

\theoremstyle{definition}

\newtheorem{definition}[theorem]{Definition}

\setlist[itemize]{topsep=0pt,itemsep=0pt,parsep=0pt,partopsep=0pt,leftmargin=3mm }
\setlist[enumerate]{topsep=0pt,itemsep=0pt,parsep=0pt,partopsep=0pt,leftmargin=0.8\labelwidth}
\newcommand{\LC}{\mathord{\mathrm{C^{1,1}_{L}}}}

\title{Adaptive Hyper-parameter Transfer for Adaptive Step Sizes}

\author{%
    Davide Pucci\\
    University of Florence, Italy\\
    \texttt{davide.pucci@unifi.it}
    \And
    Leonardo Galli\\
    LMU Munich, Germany\\
    Munich Center for Machine Learning\\
    \texttt{galli@math.lmu.de}
    \AND
    Matteo Lapucci\\
    University of Florence, Italy\\
    \texttt{matteo.lapucci@unifi.it}
    \And
    Holger Rauhut\\
    LMU Munich, Germany\\
    Munich Center for Machine Learning\\
    \texttt{rauhut@math.lmu.de}
}

\begin{document}

\maketitle

\begin{abstract}

\noindent To cope with the costs of tuning hyper-parameters to train increasingly large neural networks, \textit{hyper-parameter transfer} suggests to perform the exhaustive search on a smaller, surrogate network and applying the best-performing hyper-parameters to train the large, target model. While the existing literature has been focusing on achieving zero-shot hyper-parameter transfer for a learning rate that is constant throughout training, in this paper we focus on the ambitious goal of transferring a whole sequence of adaptive step sizes from the training of the small network to that of the target one. We tackle this challenge by first studying the behavior of the step sizes yielded by monotone and nonmonotone line searches when training neural networks with different widths/depths. In general, we find out that there does not exist a fixed transfer parameter that allows to re-align their dynamics, least of all the value 1 (i.e., the zero-shot transfer parameter). We thus develop an adaptive transfer method that performs a line search on the small network, scales the resulting step size by an adaptive transfer parameter, and employs this value directly as an adaptive learning rate on the target network. By introducing an adaptive transfer parameter defined as the ratio of the gradient norms of the two loss functions, we establish the same convergence guarantees as classical gradient descent on smooth nonconvex functions without performing a line search on the target model. We test the proposed adaptive transfer algorithm against state-of-the-art stochastic line searches applied directly on the target model and show that the former is very competitive with the latter, especially in terms of per-epoch runtime.


\end{abstract}


\section{Introduction}

In recent advances on optimization for training deep neural networks, stochastic line search methods arise as a competitive alternative to the use of a fixed step size, learning rate scheduler and other adaptive methods \citep{vaswani2019painless, galli2023dont}. In the case of nonmonotone line searches, the core of their effectiveness lies in the ability of employing aggressive step sizes while maintaining a loose control on the training process \citep{galli2026flatlandadventuresgradientdescent}. This however comes at the price of one or two additional function evaluations (forward passes through the network) to ensure that at each iteration a sufficient decrease condition on the stochastic loss is satisfied. This is the main drawback of this class of methods and very often one of the motivations to employ a different step size selection scheme \cite{malitsky20a,loizou21a,ivgi23a,roulet24a}.

In truth, when considering the training of models with hundreds of billions of parameters \cite{zhao26a}, each forward pass has a non-negligible cost in compute and their total number should be kept as small as possible. This is also the reason why even more established hyper-parameter optimization procedures like grid search or random search are considered too expensive in these settings. A recent alternative to these techniques is called \textit{hyper-parameter transfer} \cite{yang2021transfer} and it involves the application of the hyper-parameter optimization on a smaller network and the transfer of the best performing learning rate to the large, target network. This technique is a byproduct of the \textit{tensor-program} series of papers \cite{yang2021tp4,yang2024tp6}, which primarily prescribes how network weights, activations, and learning rates should scale as the model width and/or depth grow to infinity in order to ensure feature learning. The resulting re-parameterization of the network is called maximal update ($\mu$P) and since \cite{yang2021tp4} many studies have addressed the fundamental question of understanding the shape of the loss landscape of neural networks across different widths and/or depths \citep{kalra2023phase,everett2024scaling,noci24a,bordelon2024depthwise,xu26a,dey26a}. 
In fact, zero-shot hyper-parameter transfer is a challenging task, especially because the target network does not have infinite width/depth as the original theory requires. For this reason, different parameterization \cite{dey26a}, per-layer learning rates \citep{everett2024scaling}, and improved hyper-parameter transfer techniques \cite{milsom25a} beyond the sole $\mu$P have been developed. However, while until now these studies focus on the transfer of a fixed learning rate, our goal is to transfer the whole sequence of line-searched step sizes, from the small to the target network. Our contributions can be summarized as follows:

\begin{itemize}
    \item We first analyze how width and depth of the model affect the step sizes that are accepted when using both GD and SGD 
    with a monotone or a nonmonotone line search. We find out that, while the dynamics vary massively from task to task, recurring patterns can be observed when networks with different sizes are employed to address the same task. Despite that, we could not find a single problem-independent constant that would allow zero-shot step size transfer.
    \item We propose an adaptive framework to transfer the sequence of accepted step sizes from the small (surrogate) model to the large (target) model. At each iteration, the algorithm estimates an adaptive \textit{transfer parameter}, multiplies it by the step size obtained on the small model and directly employs it (i.e., without using a second line search) as the resulting step size on the target network. This expedient allows us to cope with the usual cost of performing additional forward passes to ensure the Armijo-type condition is met on the large model. We will indeed demonstrate in our experimental analysis that the line search on the small model is considerably quicker and does not constitute a substantial overhead for the overall computing process. 
    \item  We provide the convergence analysis of the proposed method in the deterministic setting, recovering the same asymptotic stationarity guarantee and worst-case iteration complexity as classical gradient descent on smooth nonconvex functions, while allowing for potentially larger step sizes.
\end{itemize}

\section{The Effect of Width and Depth on Line-Searched Step sizes} 
\label{sec:scaling}

To study the effect of changing the width and the depth of a model on the step sizes selected by monotone and nonmonotone line searches, we focus on 4 problems for GD and 2 problems for SGD. For the former, we first consider the sandbox tasks of training a multilayer perceptron (MLP) with a single hidden layer and ReLU activations on both a synthetic regression and classification problem (see Appendix \ref{app:exp_details} for the details).
Next, we consider training the same MLP architecture on the MNIST dataset \citep{lecun98}, using a balanced subset containing one-tenth of the original examples. Finally, we consider a convolutional neural network (CNN) 
trained on a one-tenth balanced subset of the Fashion-MNIST dataset \citep{xiao2017fashionmnistnovelimagedataset}. 
In the case of SGD, we consider MNIST and Fashion-MNIST in their totality with a batch size of 128, respectively addressed with the MLP and the CNN earlier considered. Concerning the various sizes of the networks, the number of neurons of the hidden layer of the MLP is doubled from 64 to 1024 and the channels in the CNN from 8 to 64. 

Concerning the methods, we consider the line search from \cite{zhang2004nonmonotone,galli2023dont} with various choices of the parameter controlling the amount of nonmonotonicity, i.e., $\xi \in \{0, 0.5, 0.9\}$. With $\xi=0$, one recovers the monotone Armijo \cite{armijo1966minimization} condition. Each backtracking procedure is initialized with the Polyak \cite{polyak69a} step size with $c_p=0.2$, and by rescaling its value through the use of the memory-based heuristic proposed in \cite{galli2023dont}. 

\begin{figure}[t!]
    \centering
    \includegraphics[width=0.28\linewidth]{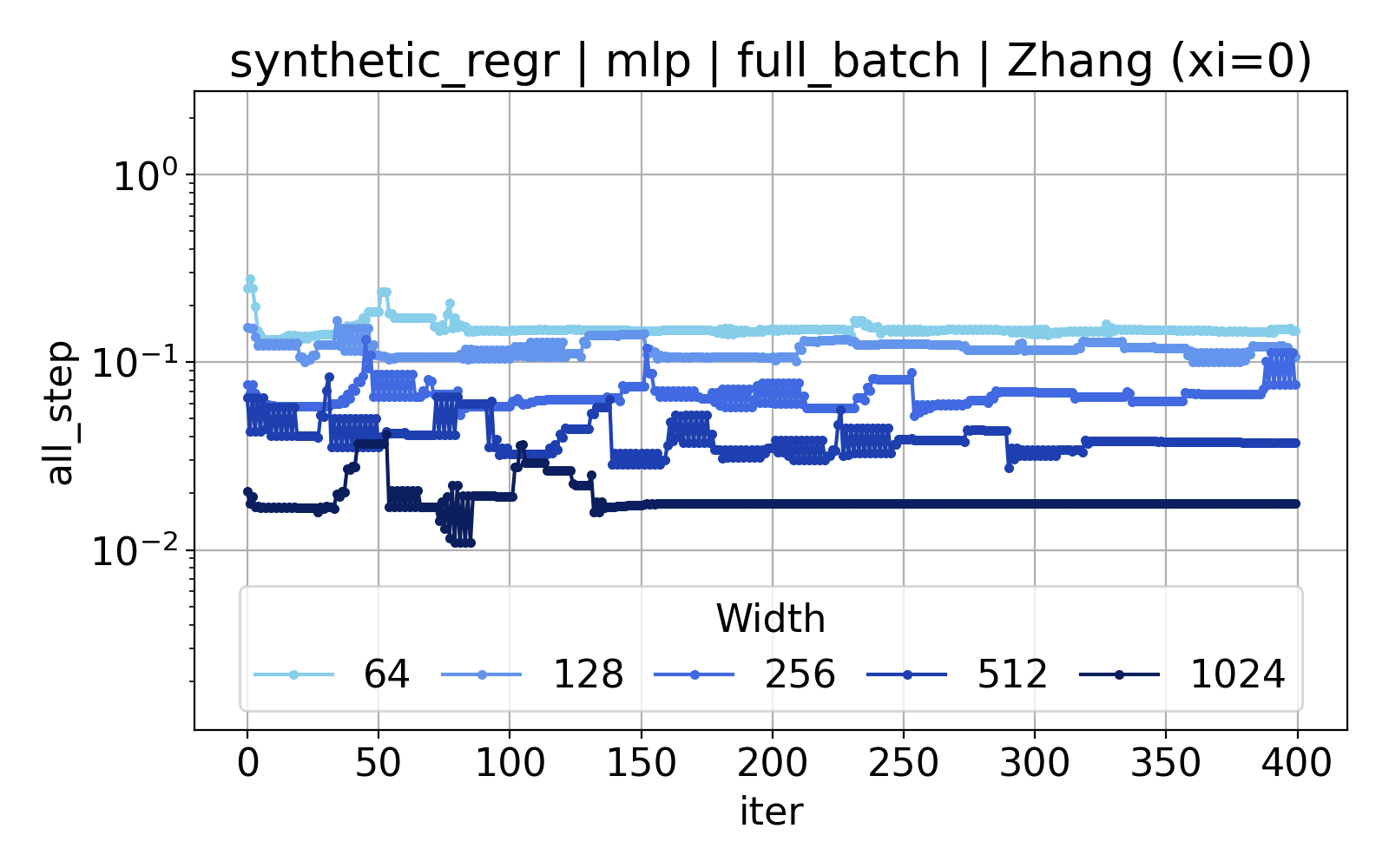}
    \includegraphics[width=0.28\linewidth]{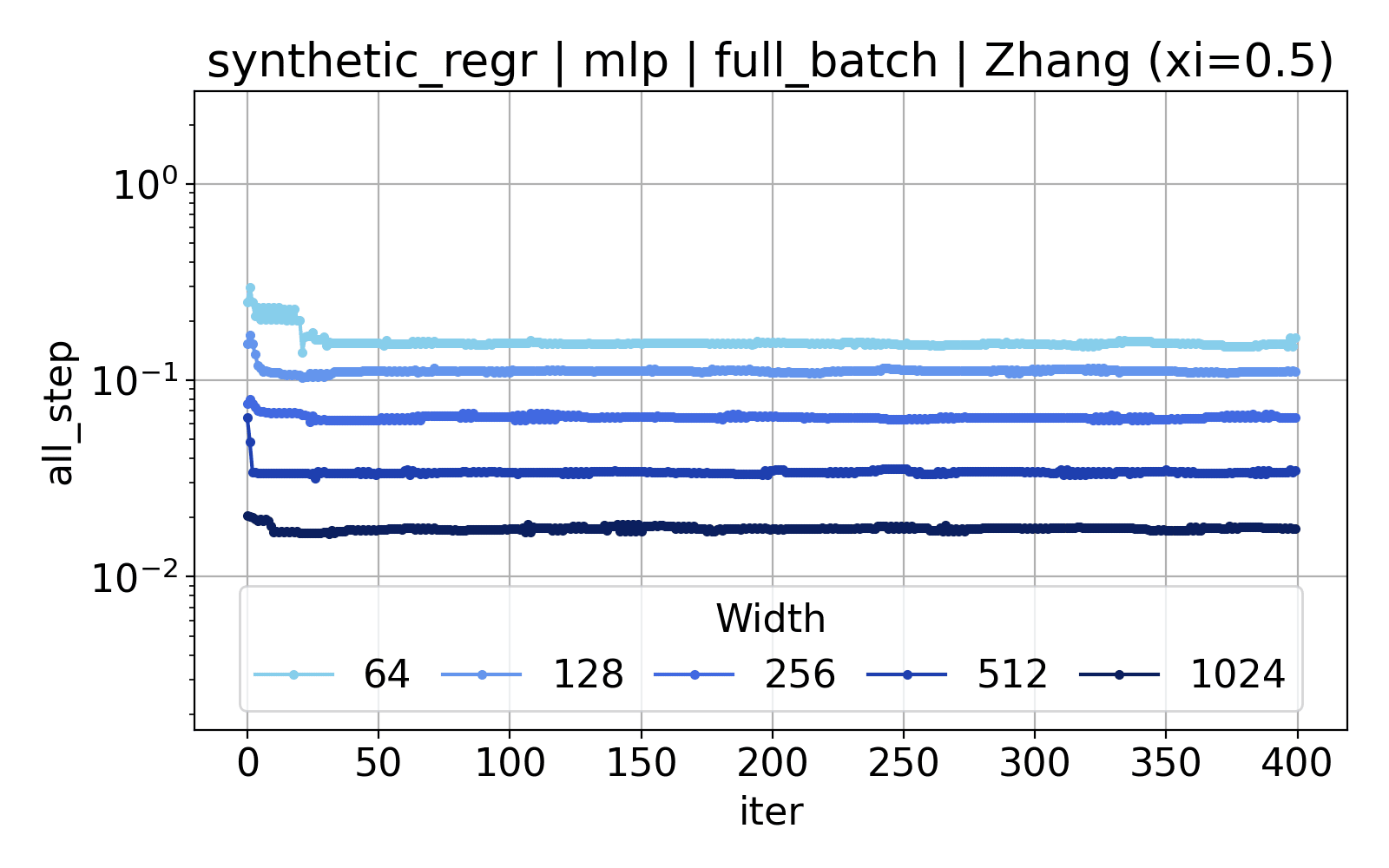}
    \includegraphics[width=0.28\linewidth]{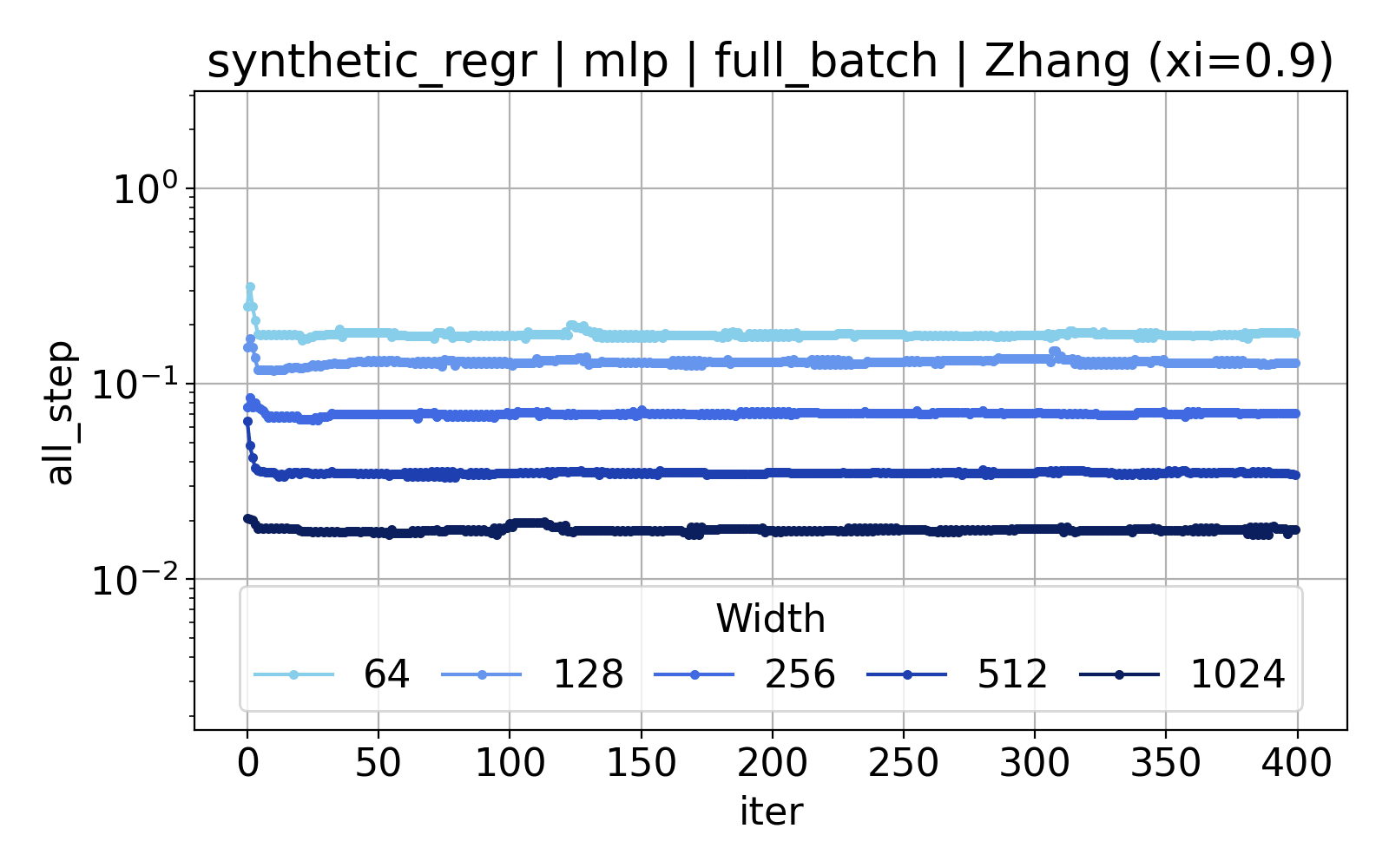}
    
    \includegraphics[width=0.28\linewidth]{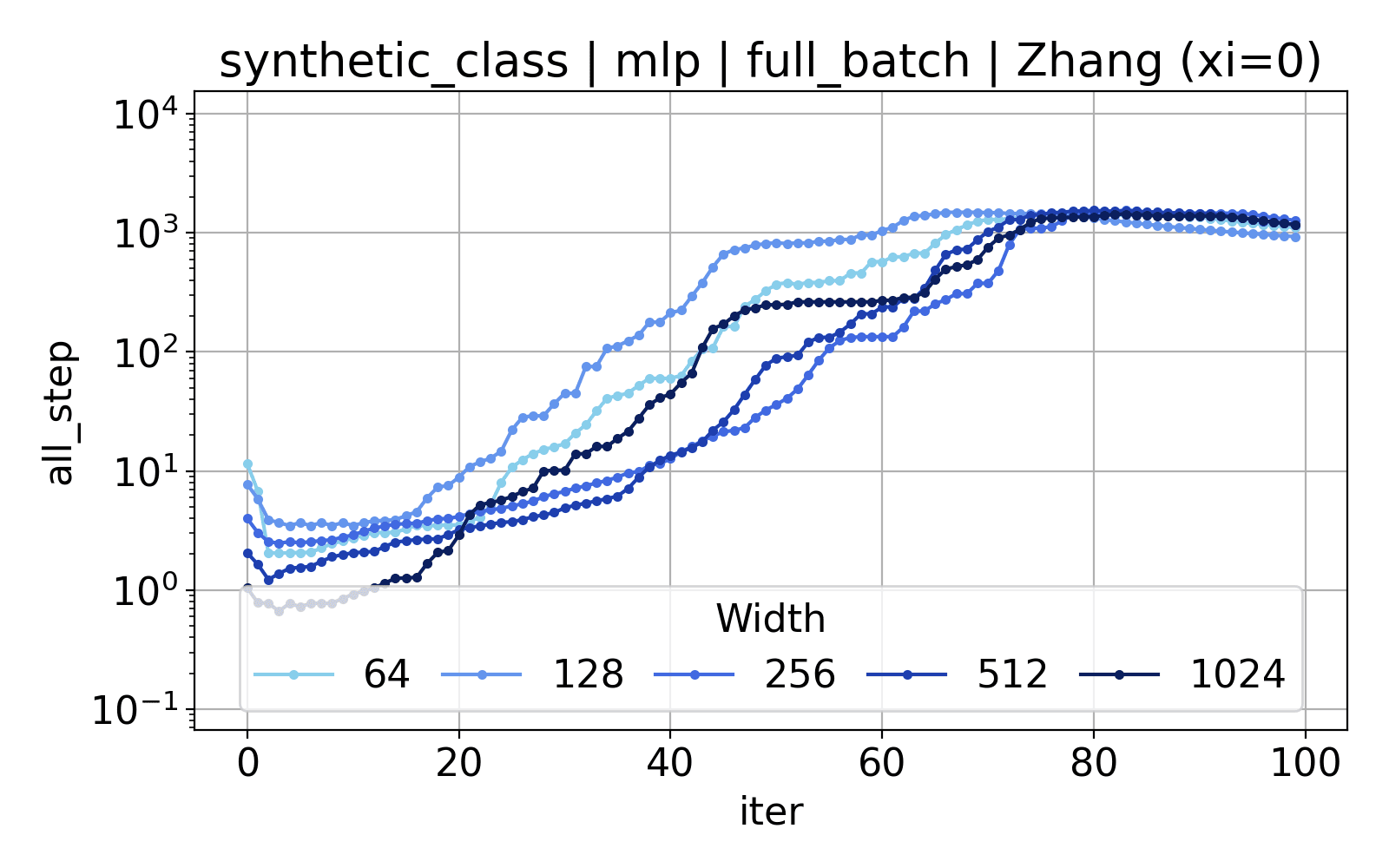}
    \includegraphics[width=0.28\linewidth]{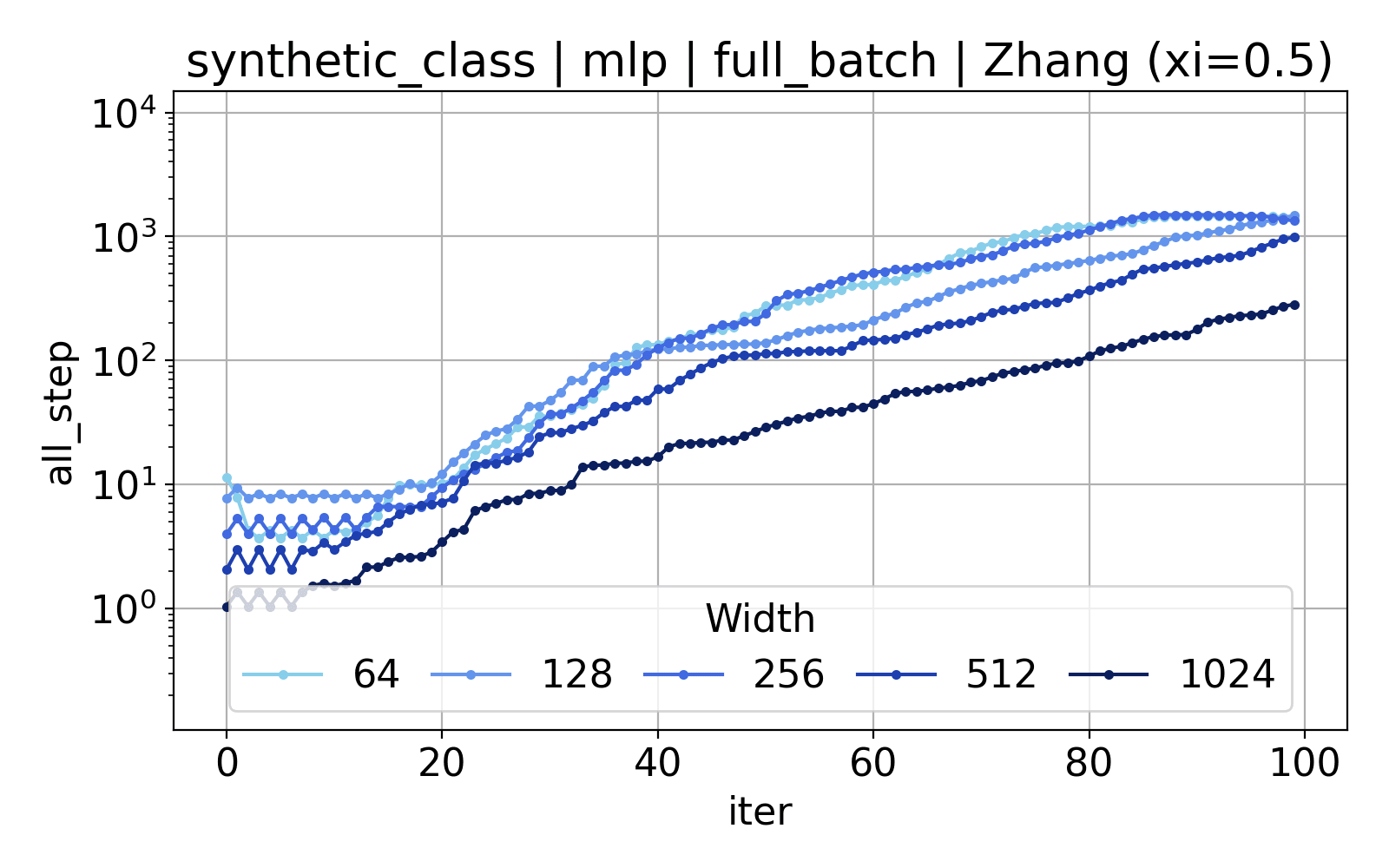}
    \includegraphics[width=0.28\linewidth]{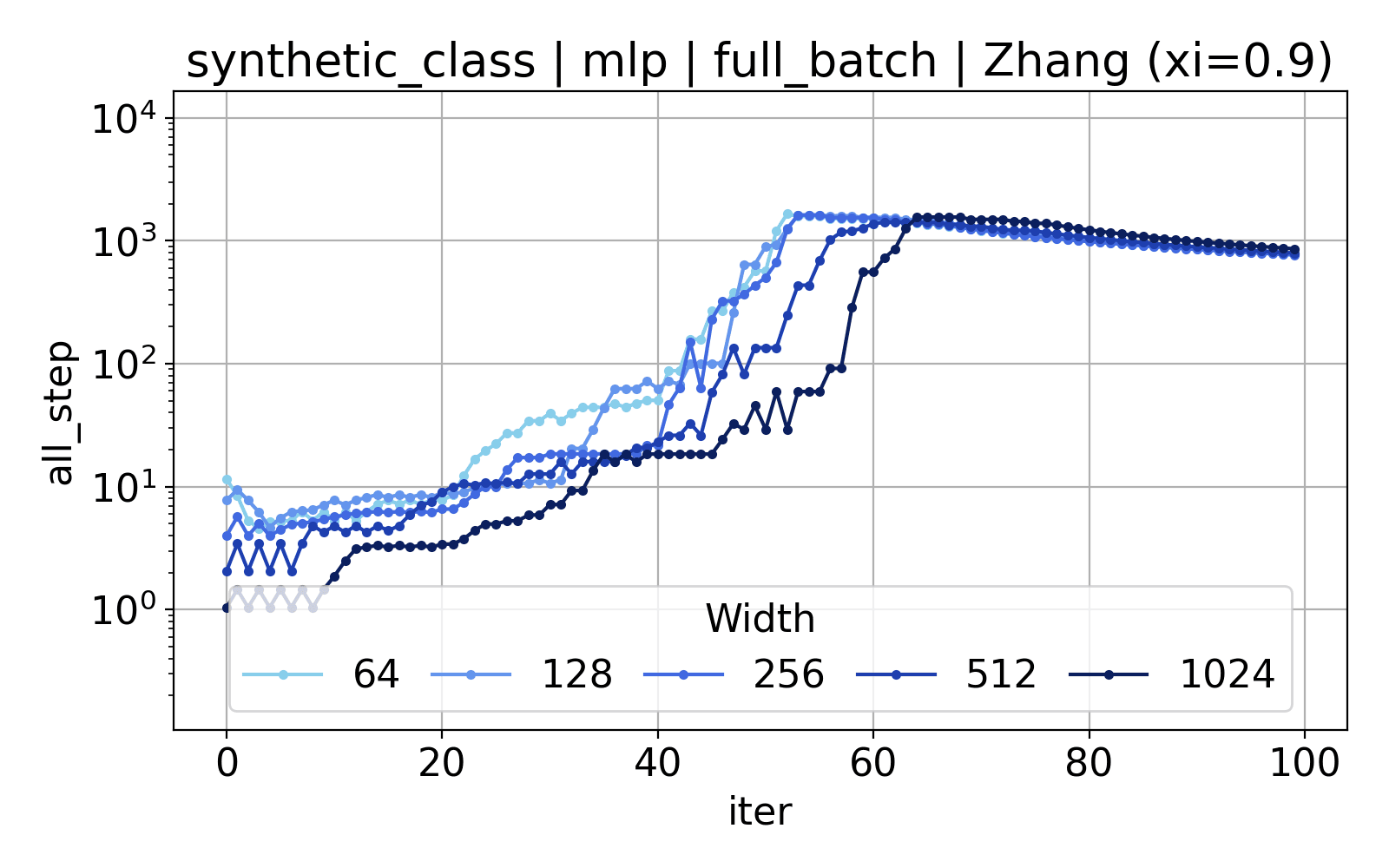}

    \includegraphics[width=0.28\linewidth]{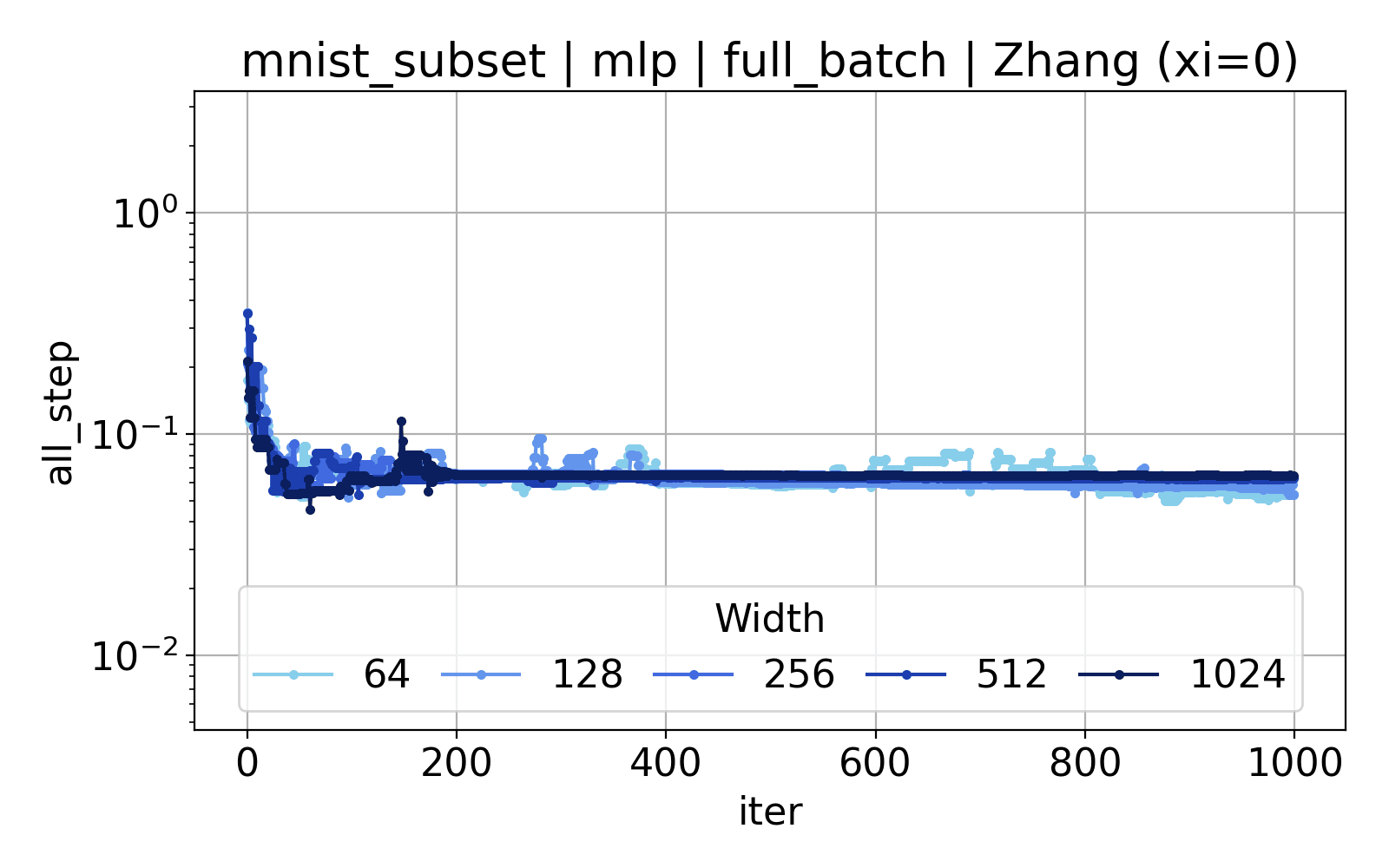}
    \includegraphics[width=0.28\linewidth]{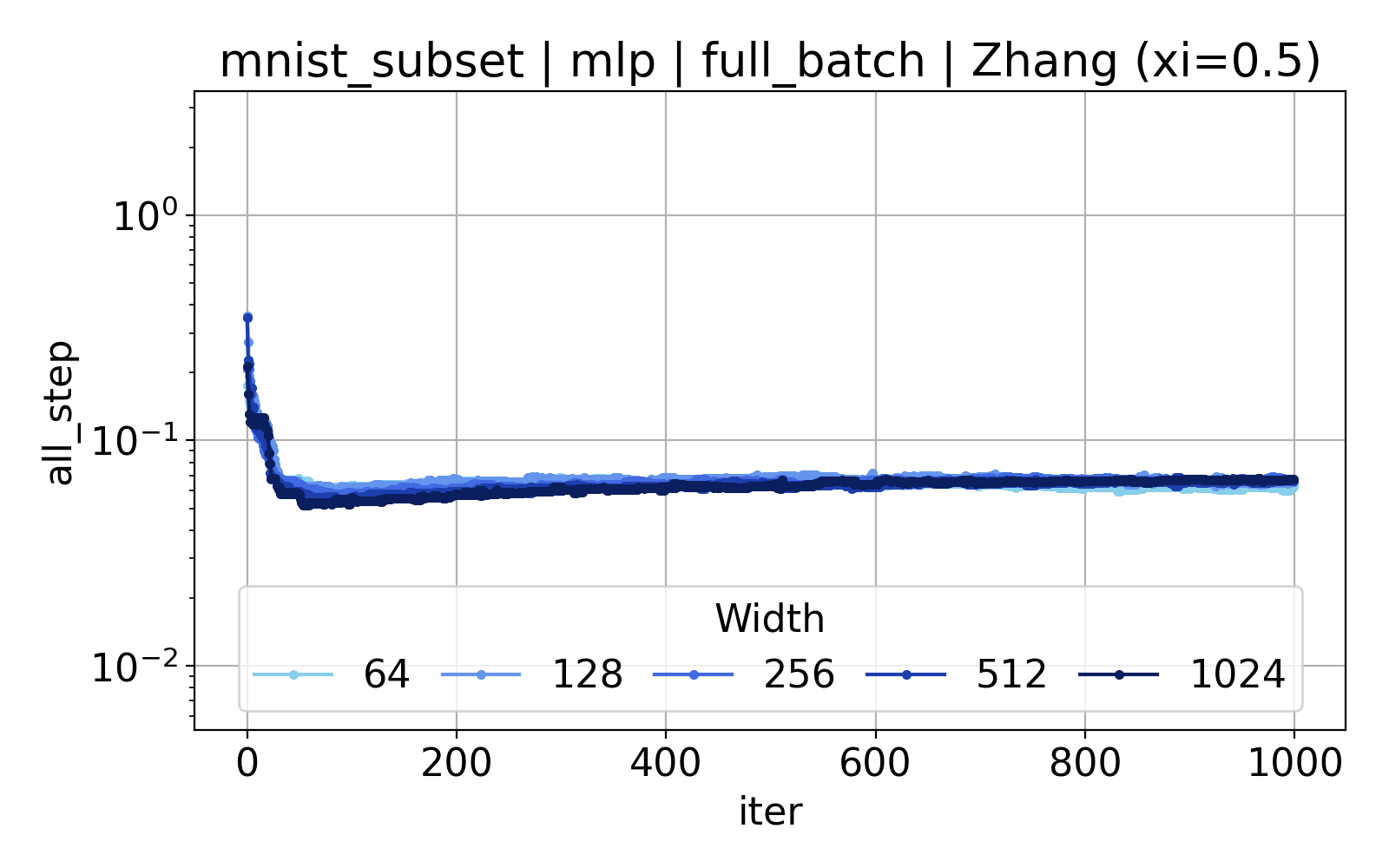}
    \includegraphics[width=0.28\linewidth]{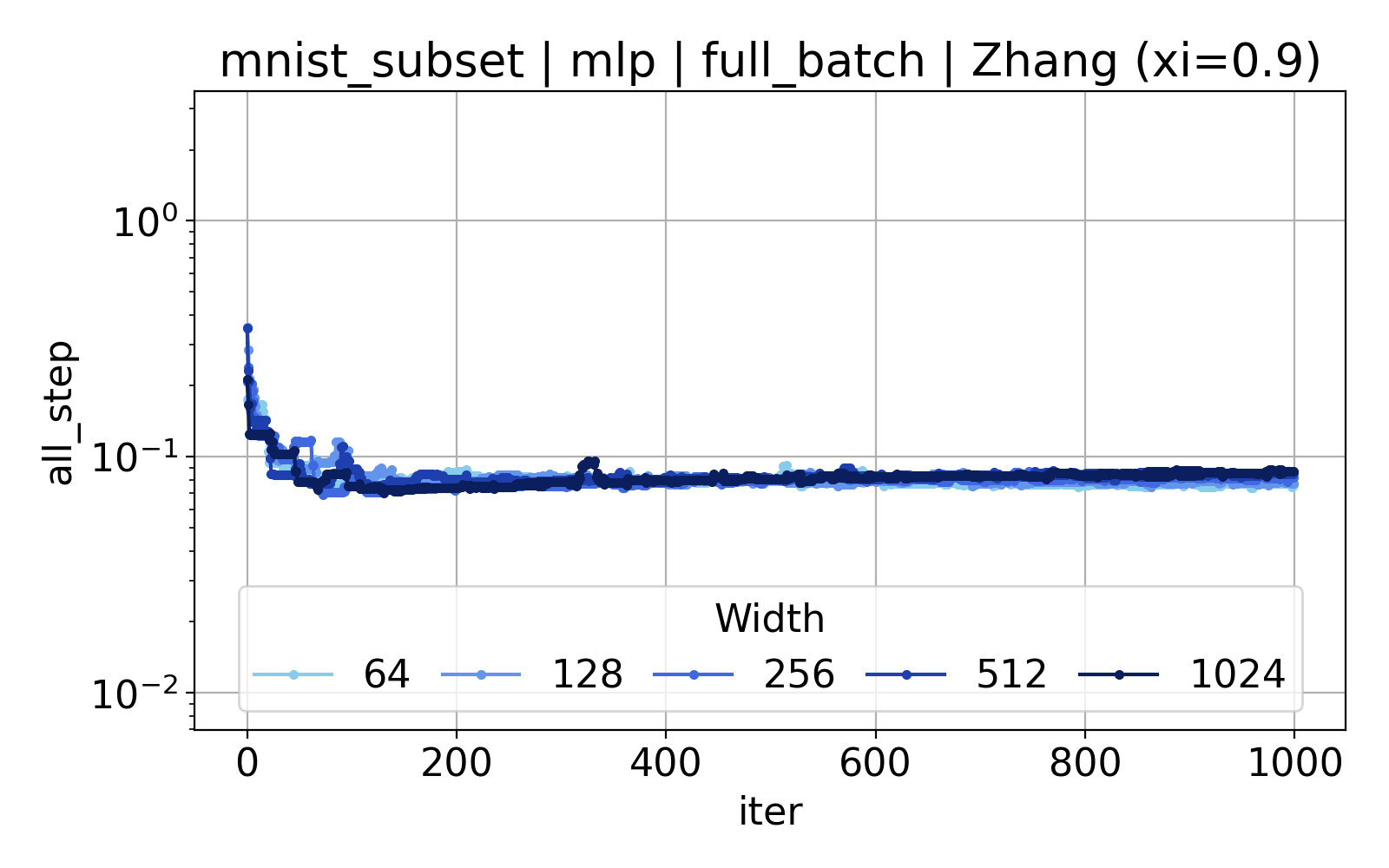}

    \includegraphics[width=0.28\linewidth]{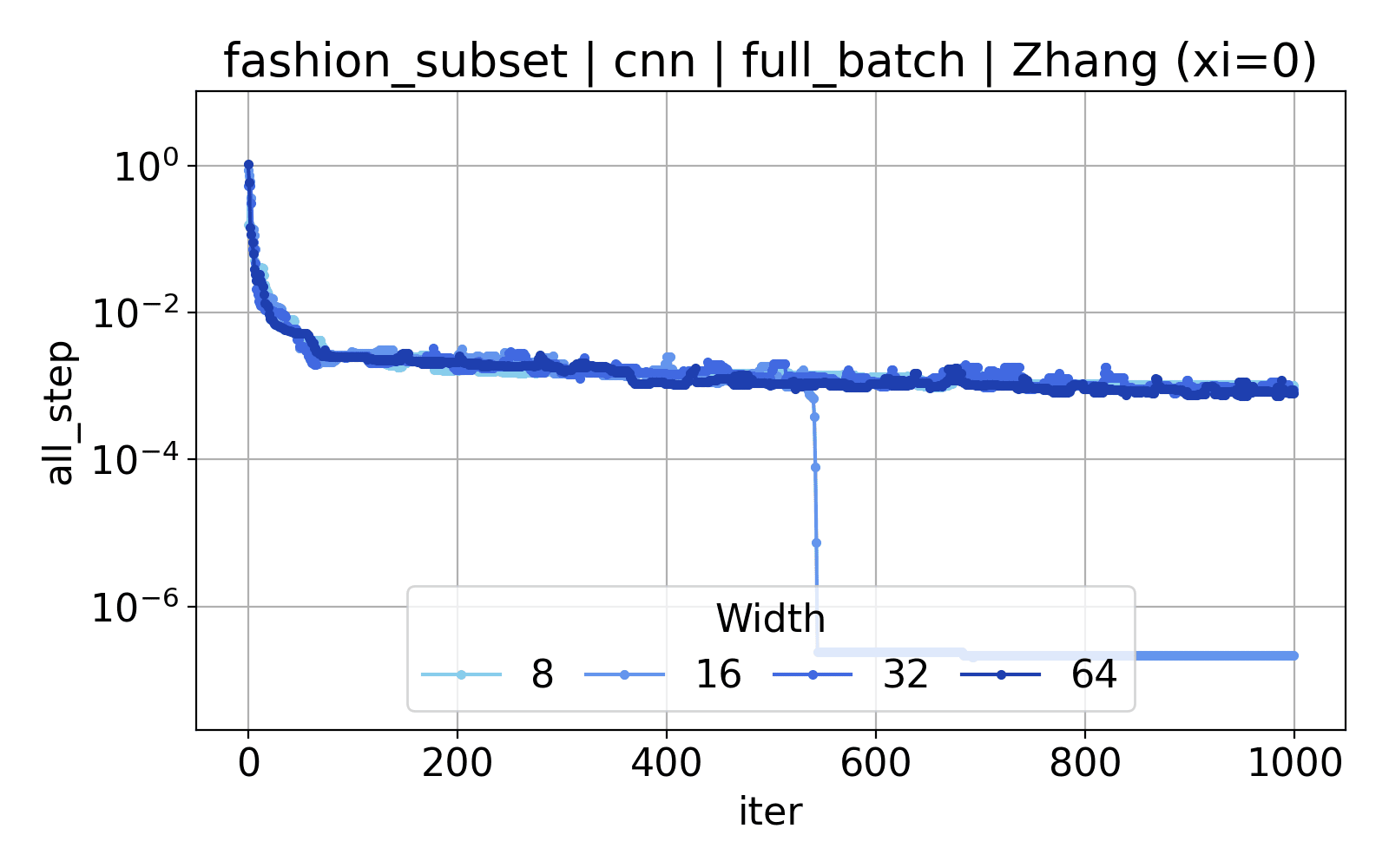}
    \includegraphics[width=0.28\linewidth]{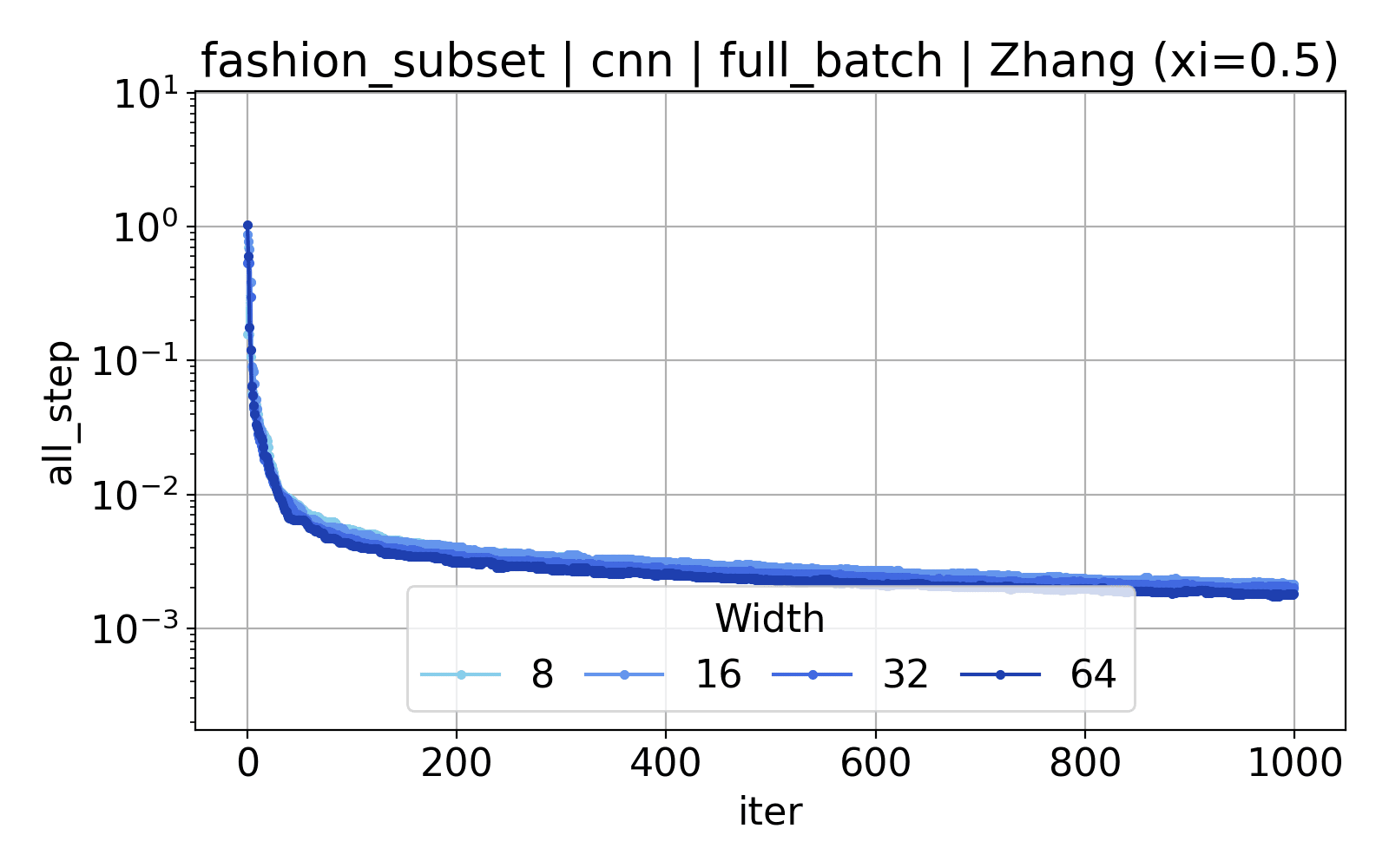}
    \includegraphics[width=0.28\linewidth]{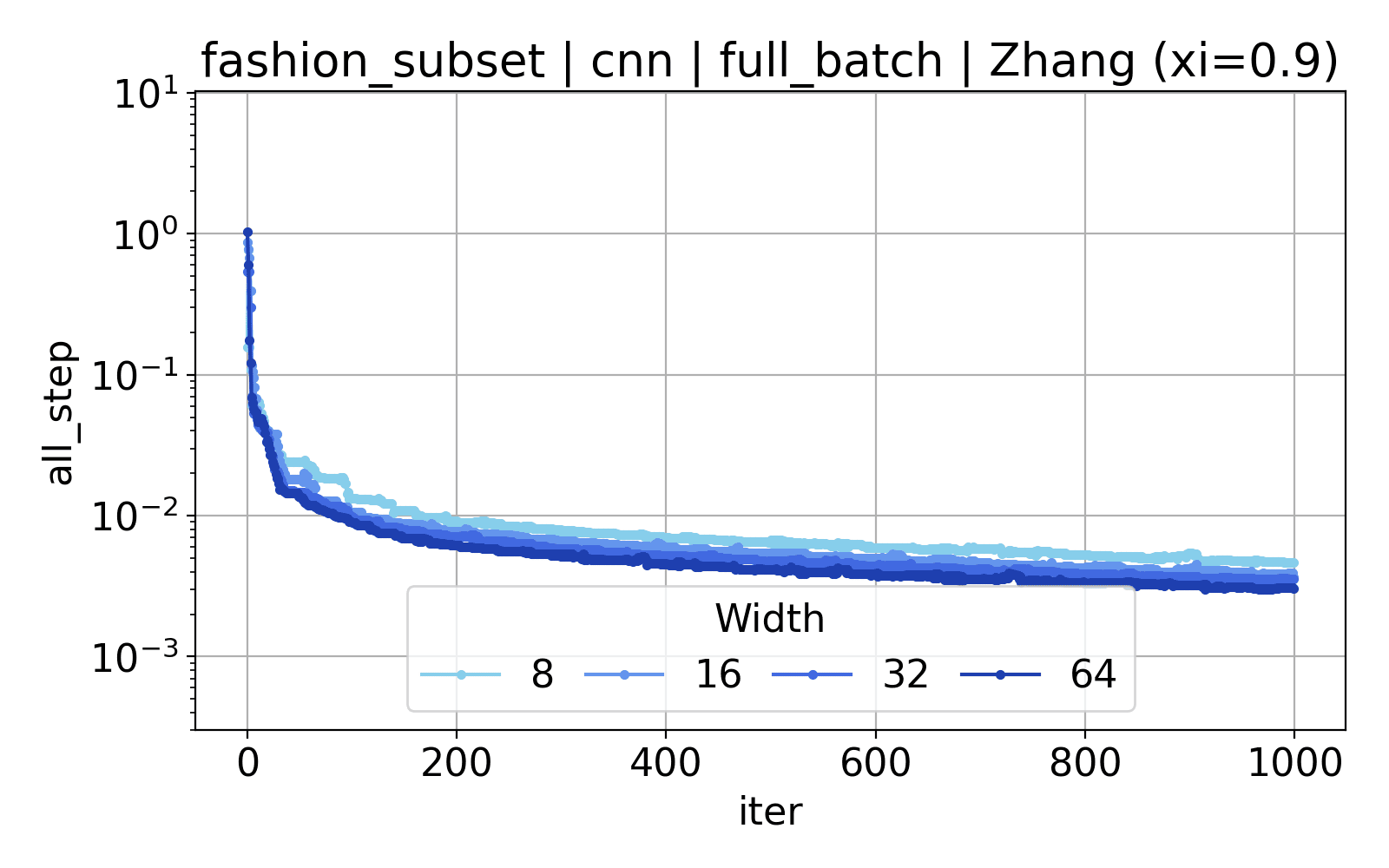}
    \caption{Step sizes yielded by a monotone (first column) or a nonmonotone (other columns) line search on deterministic problems considering different model widths.} 
    \label{fig:width_full_batch}
\end{figure}

\begin{figure}[t!]
    \centering
    \includegraphics[width=0.28\linewidth]{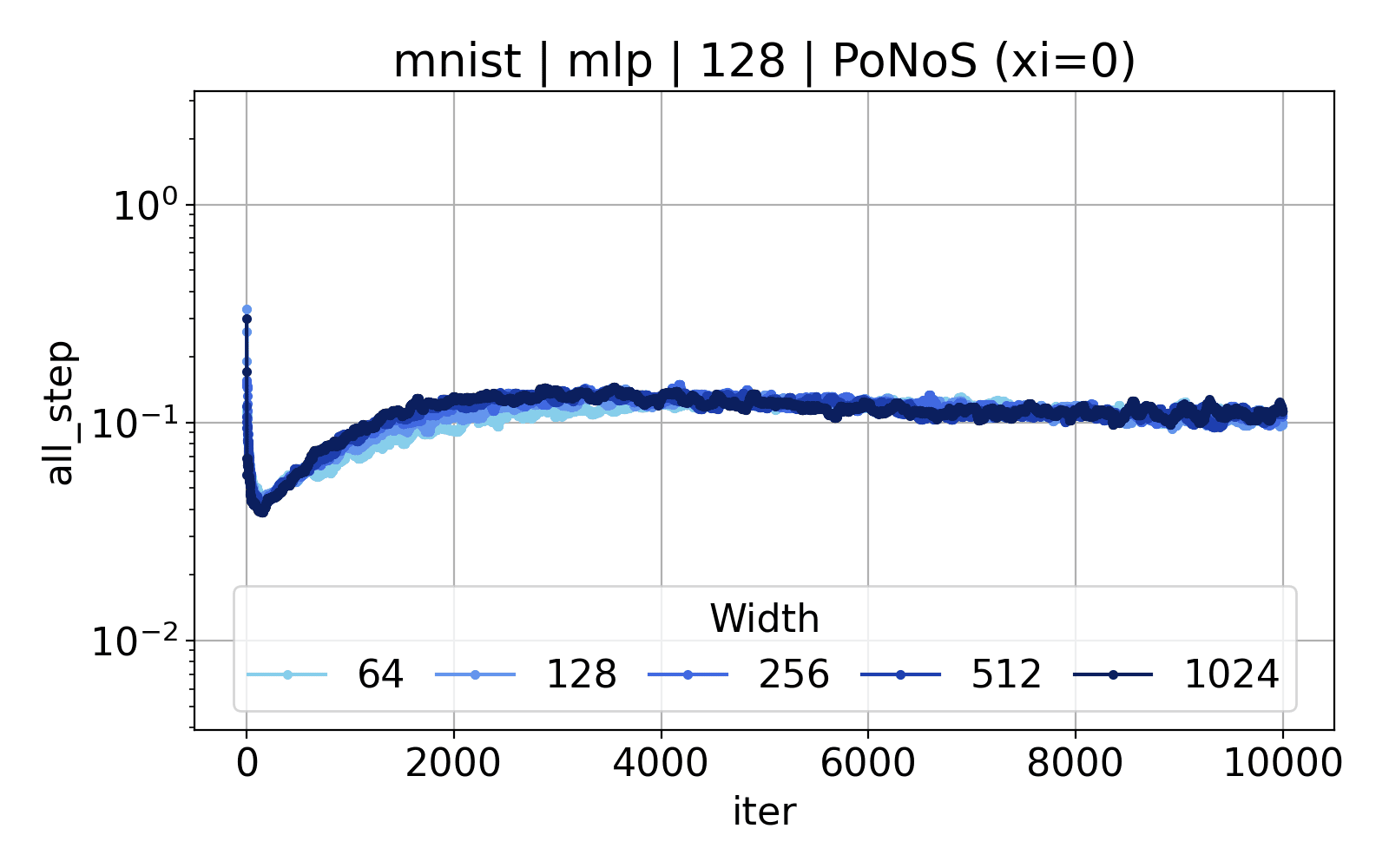}
    \includegraphics[width=0.28\linewidth]{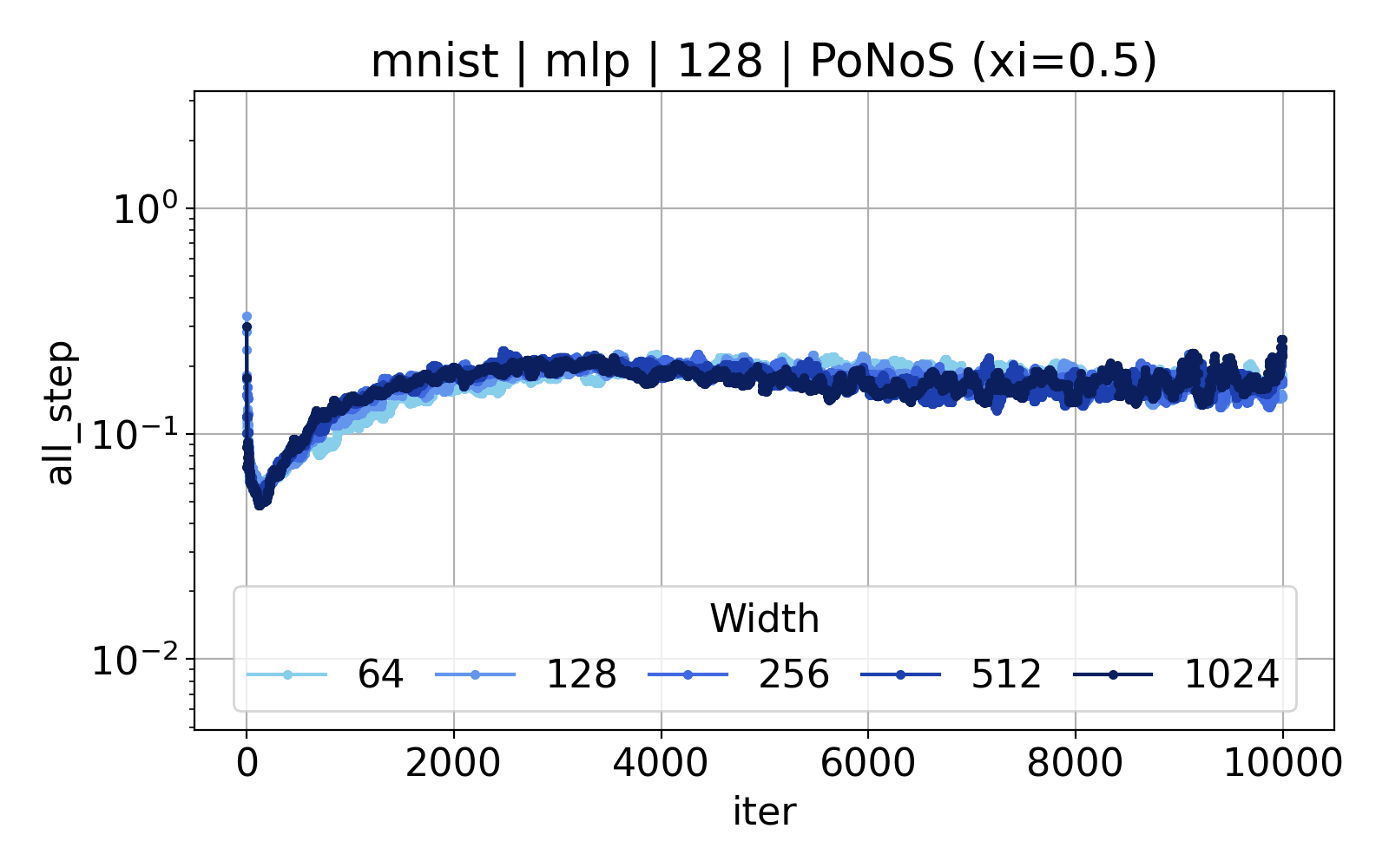}
    \includegraphics[width=0.28\linewidth]{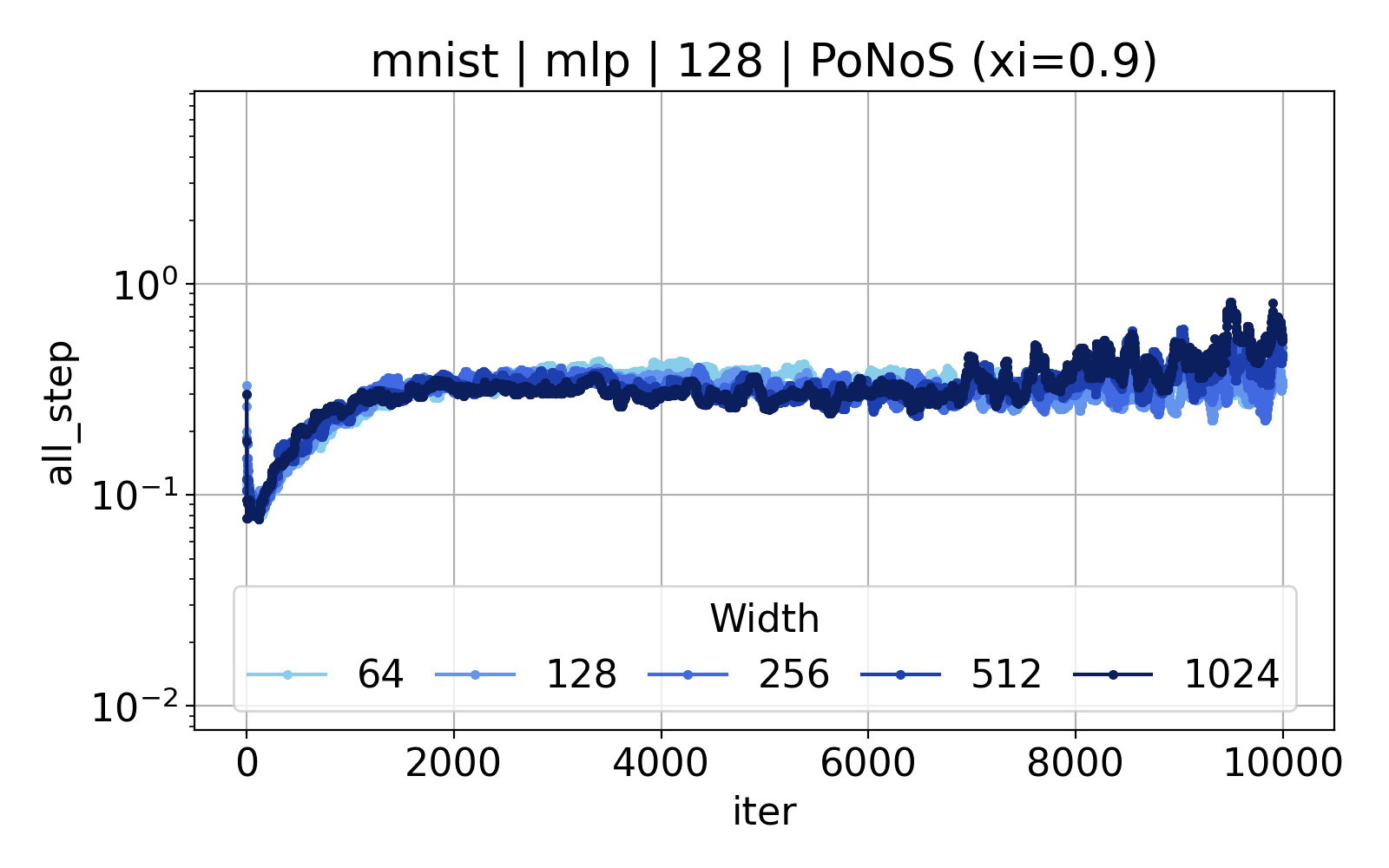}

    \includegraphics[width=0.28\linewidth]{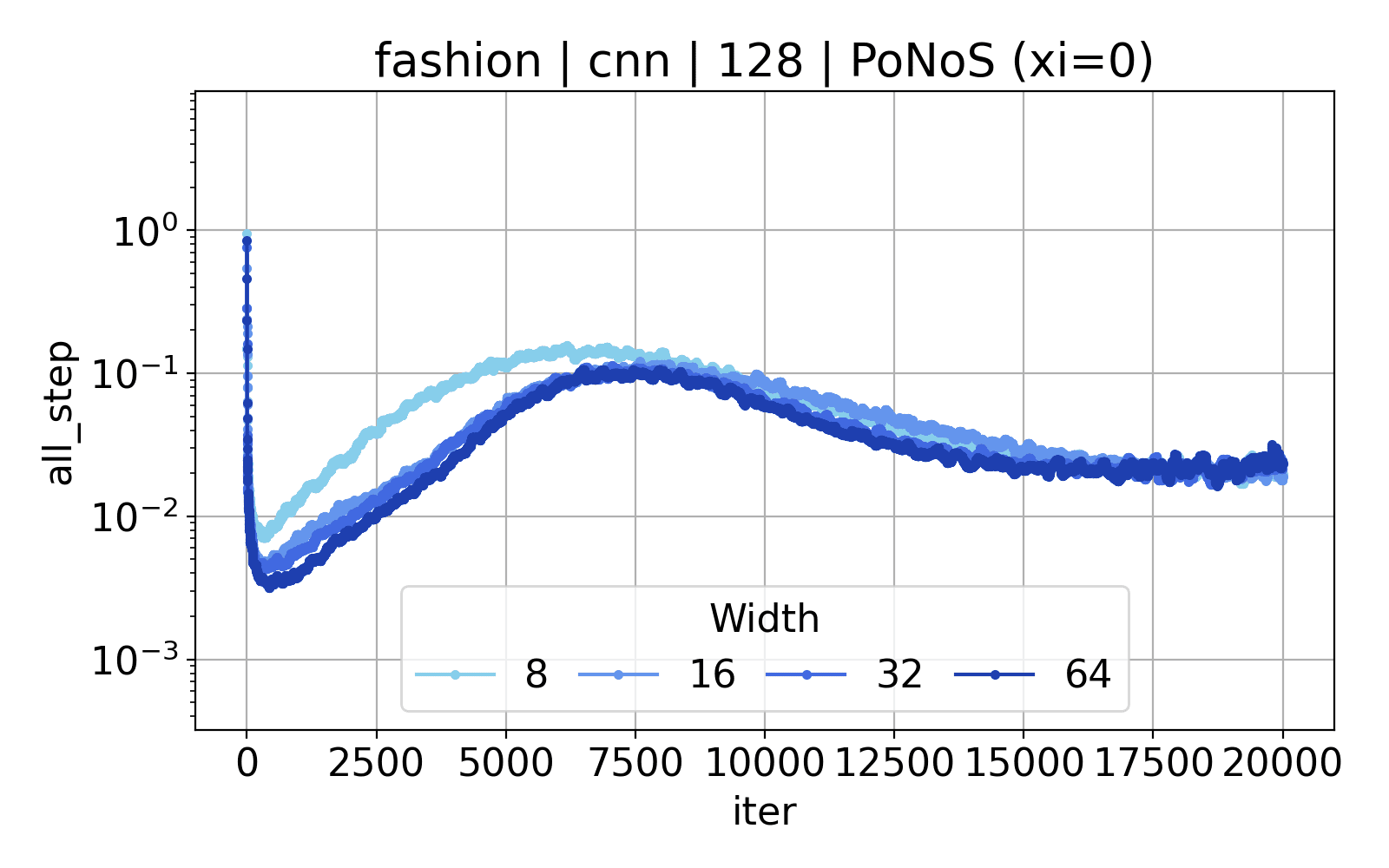}
    \includegraphics[width=0.28\linewidth]{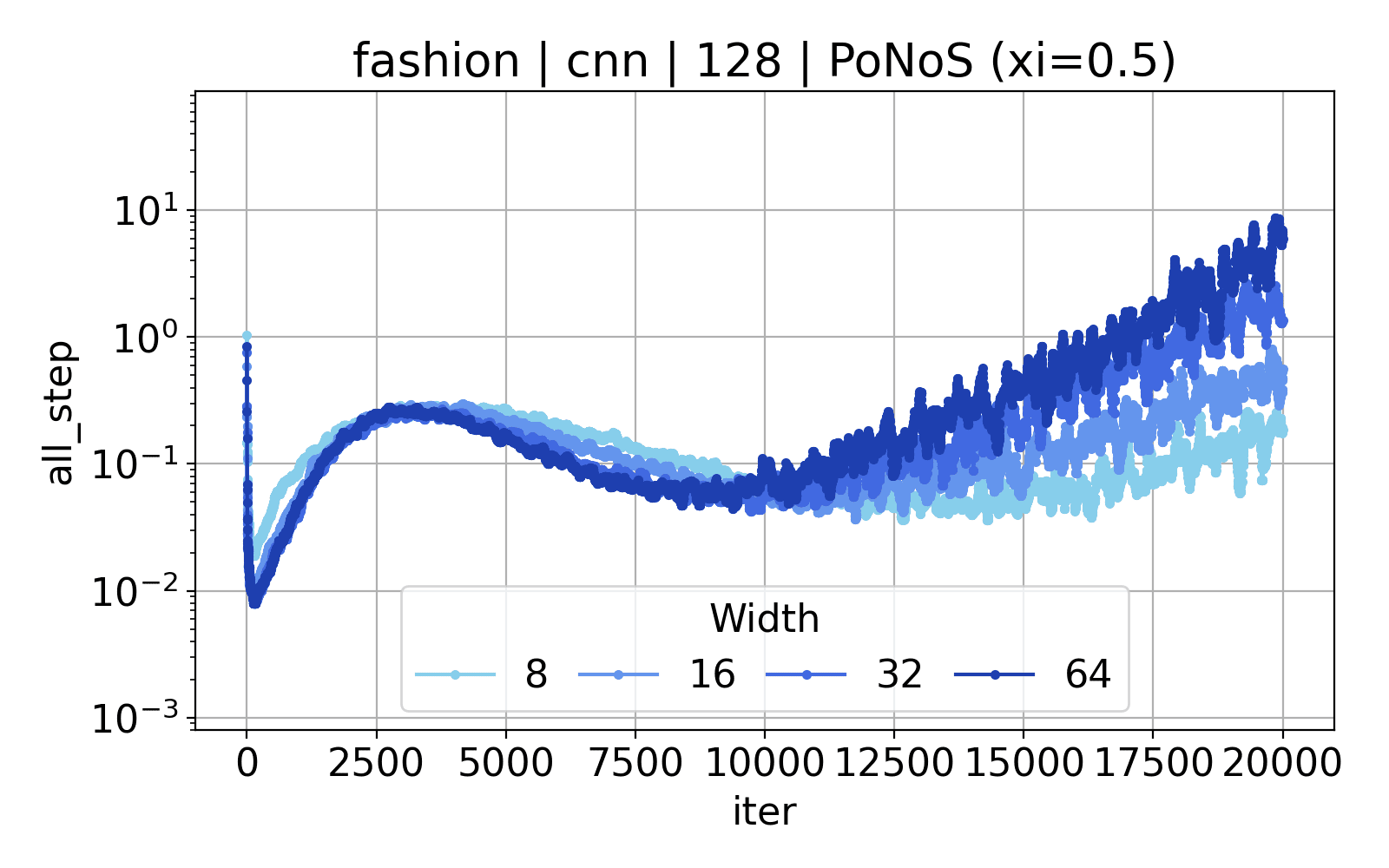}
    \includegraphics[width=0.28\linewidth]{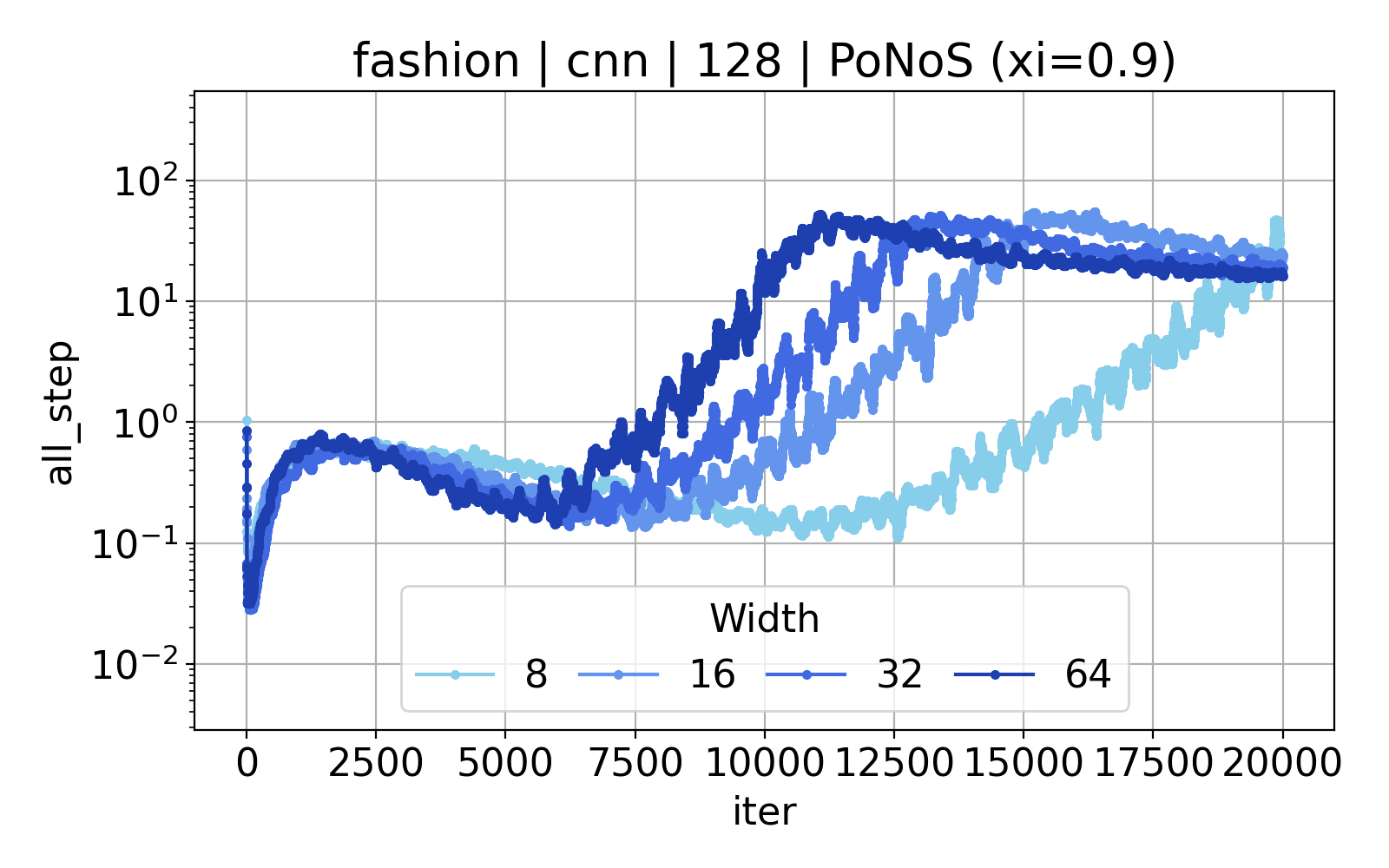}
    \caption{Step sizes yielded by a monotone (first column) or a nonmonotone (other columns) line search on stochastic problems considering different model widths.} 
    \label{fig:width_mini_batch}
\end{figure}

In Figure \ref{fig:width_full_batch} and \ref{fig:width_mini_batch} we report the experiments for the width analysis respectively on GD and SGD. In Figure \ref{fig:depth_mlp_noise} we report the experiments for the depth analysis. The plots are smoothed using a median filter with a window size of 20 for the full batch experiments, that is increased to 100 for the stochastic experiments. Each row corresponds to a different training experiment. This allows to better capture the trends of the accepted step sizes when increasing the width and the depth of the models. For the sake of completeness, we report the unfiltered plots in Appendix \ref{app:noisy_plots}. The plots highlight that the dynamics of the accepted step sizes is problem dependent, with very different behaviors across tasks. However, within the same task we observe that the accepted step sizes of the line search methods tend to follow a similar trend. On the regression problems (first row), the accepted step sizes are almost constant throughout the whole training, but they differ across widths. If one compares this row with Figure 1 from \cite{yang2021transfer}, the constant best-performing step sizes have a similar misalignment. On the other hand, when applying $\mu$P parameterization on our experiments (see Figure \ref{fig:mup_exp_noise}), the misalignment is not solved. While other works have noticed that $\mu$P may not always be enough to achieve zero-shot transfer \cite{everett2024scaling,milsom25a,dey26a}, in this case it is also worth noticing that the best-performing fixed step sizes and those selected by a line search procedure may not be the same, not even on the same exact problem. From the synthetic classification problem (second row), one can observe that the trends of the step sizes loosely agree, as they start small, they increase for most of the iterations, and then they reach a plateau towards the end of training. However, it is also clear that a single fixed transfer parameter, even if problem-specific, fails to align the curves obtained for different widths. On the MNIST experiments (third row), the accepted step sizes drastically drop in the first iterations and then roughly stabilize on the same constant value across widths. The behavior on the CNN experiments is similar to the latter, however, the accepted step sizes continue to slowly decrease towards the end. Moving on to the stochastic experiments, a loose trend of drop-increase-plateau (first row) or drop-increase-drop-increase-plateau (second row) can be observed from Figure \ref{fig:width_mini_batch}. However, it is also clear, especially from the second row, that one fixed transfer parameter does not suffice to align these curves.

This analysis reveals that, while accepted step-size sequences exhibit similarities within the same task, they are affected by significant noise and complex, task-dependent dynamics that are difficult to determine a priori, making zero-shot transfer hard to devise.

\section{An Adaptive Transfer Method}
\label{sec:adaptive_transfer}
Motivated by the study in Section \ref{sec:scaling}, we develop a new algorithm to adaptively transfer the accepted step sizes from a small network to a larger network. The proposed Adaptive Transfer algorithm
simultaneously trains a small model and a target model. At each iteration, it first performs a line search on the small model, and then updates the target model using this accepted step size scaled by the ratio of the current gradient norms of the small and target model. The described procedure is formalized in Algorithm \ref{alg:adaptive_transfer}. We use $f_S:\mathbb{R}^{n_S} \rightarrow \mathbb{R}$ and $f_T:\mathbb{R}^{n_T} \rightarrow \mathbb{R}$ to refer to the training losses of the small and the target model respectively, and $x^k \in \mathbb{R}^{n_S}$, $y^k \in \mathbb{R}^{n_T}$ are  the respective iterates.

\
\IncMargin{1em}
\begin{algorithm}[htbp]
\caption{Adaptive Transfer}
\label{alg:adaptive_transfer}

\SetKwInput{KwIn}{Input}
\SetAlgoNoLine
\LinesNotNumbered
\DontPrintSemicolon

\KwIn{$x^0\in\mathbb{R}^{n_S}$,
$f_S:\mathbb{R}^{n_S}\to\mathbb{R}$,
$y^0\in\mathbb{R}^{n_T}$,
$f_T:\mathbb{R}^{n_T}\to\mathbb{R}$,
$\alpha_0^S>0$, $\alpha_{\min}^T>0$,
$\gamma,\delta\in(0,1)$}

\vspace{0.5em}
\For{$k=0,1,\ldots$}{

    \textbf{Small model update}\;

    \nl Find $\alpha_k^S$ such that
    $$\displaystyle
    f_S(x^k-\alpha_k^S\nabla f_S(x^k))
    \leq R_k-\gamma\alpha_k^S\|\nabla f_S(x^k)\|^2,
    \qquad \text{e.g., } R_k:=f_S(x^k).
    $$\label{step:ls}\;

    \nl $x^{k+1}\gets x^k-\alpha_k^S\nabla f_S(x^k)$\;

    \vspace{0.5em}
    \textbf{Target model update}\;

    \nl $\displaystyle
    \alpha_k^T\gets
    \max\left\{
        \frac{\|\nabla f_S(x^k)\|}{\|\nabla f_T(y^k)\|}
        \alpha_k^S,\,
        \alpha_{\min}^T
    \right\}$\label{step:ratio}\;

    \nl $y^{k+1}\gets y^k-\alpha_k^T\nabla f_T(y^k)$\;
}
\end{algorithm}

\noindent The motivation behind the adaptive scaling performed at step \ref{step:ratio} of Algorithm \ref{alg:adaptive_transfer} is the following: 1) if the norm of the gradient of the surrogate function is large w.r.t. that of the target function, $\alpha_k^S$ should be scaled up, as the line search on $f_S$ has likely selected a conservative step to counterbalance $\|\nabla f_S(x^k)\|^2$; 2) on the other hand, when $\|\nabla f_S(x^k)\|$ is small w.r.t. $\|\nabla f_T(y^k)\|$ the line-searched step size may be too aggressive for $f_T$, and $\alpha_k^S$ should be scaled down accordingly. The use of the gradients ratio as a transfer parameter is in fact key for the convergence of Algorithm \ref{alg:adaptive_transfer}. This choice allows us to transfer not only the adaptive step sizes, but also the convergence guarantees associated with the optimization of the small network to that of the target network. In fact, the convergence of the proposed method is driven by the control that the line search on the small network provides over the gradient norm $\|\nabla f_S(x^k)\|$ and, in particular, over the squared update length $(\alpha_k^S\|\nabla f_S(x^k)\|)^2$.


\begin{theorem}
\label{th:deterministic}
Let $f_S:\mathbb{R}^{n_S}\to\mathbb{R}$ and
$f_T:\mathbb{R}^{n_T}\to\mathbb{R}$ be respectively
$L_S$-smooth and $L_T$-smooth functions, bounded below by
$f_S^*$ and $f_T^*$.
Let $\{x^k\}\subset\mathbb{R}^{n_S}$ be the sequence generated
by gradient descent with $\alpha_k^S$ selected by the monotone
Armijo line search in Step \ref{step:ls} of Algorithm
\ref{alg:adaptive_transfer}, with tentative step sizes bounded
from above, i.e., $\alpha_k^{(0)}\leq A$ for $A>0$ and $\forall k$. Let $\{y^k\}\subset\mathbb{R}^{n_T}$ be the sequence generated
by gradient descent with
\[
\alpha_k^T=\max\left\{
\frac{\|\nabla f_S(x^k)\|}{\|\nabla f_T(y^k)\|}
\alpha_k^S,\alpha_{\min}^T
\right\},
\]
where $0<\alpha_{\min}^T<2/L_T$. Then, for any $K\geq 1$, it holds that
\begin{equation}\label{eq:rate}
\min_{0\leq k\leq K-1}\|\nabla f_T(y^k)\|^2
\leq
\frac{1}{BK}
\left[
f_T(y^0)-f_T^*
+\frac{L_T A}{2\gamma}\left(f_S(x^0)-f_S^*\right)
\right],
\end{equation}
where
\[
B:=\alpha_{\min}^T
\left(1-\frac{L_T\alpha_{\min}^T}{2}\right)>0.
\]
Moreover, it holds that
\[
\lim_{k\to\infty}\|\nabla f_T(y^k)\|=0.
\]
\end{theorem}
\begin{proof}
Let us define
\[
g_k^T:=\|\nabla f_T(y^k)\|, \qquad
g_k^S:=\|\nabla f_S(x^k)\|, \qquad
\underline{\alpha}:=\alpha_{\min}^T.
\]
Then,
\[
c_k:=\frac{g_k^S}{g_k^T}, \qquad
\alpha_k^T=\max\left\{c_k\alpha_k^S,\underline{\alpha}\right\}
\geq\underline{\alpha}.
\]
By applying the descent lemma (Lemma \ref{lemma:descent_lemma}) to $f_T$, we obtain
\begin{align*}
f_T(y^{k+1})
&\leq f_T(y^k)
-\alpha_k^T\left(1-\frac{L_T\alpha_k^T}{2}\right)(g_k^T)^2\\
&=f_T(y^k)-\alpha_k^T(g_k^T)^2
+\frac{L_T}{2}(\alpha_k^T g_k^T)^2.
\end{align*}
Since $\alpha_k^T\geq\underline{\alpha}$ and
\begin{align*}
(\alpha_k^T g_k^T)^2 =\max\left\{(\alpha_k^S g_k^S)^2,
(\underline{\alpha}g_k^T)^2\right\} \leq(\alpha_k^S g_k^S)^2
+(\underline{\alpha}g_k^T)^2,
\end{align*}
it follows that
\begin{equation}
f_T(y^{k+1})
\leq f_T(y^k)
-\underline{\alpha}
\left(1-\frac{L_T\underline{\alpha}}{2}\right)(g_k^T)^2
+\frac{L_T}{2}(\alpha_k^S g_k^S)^2.
\label{eq:target_descent}
\end{equation}
Let us define
\[
B:=\underline{\alpha}
\left(1-\frac{L_T\underline{\alpha}}{2}\right)>0,
\]
where the inequality follows from
$0<\underline{\alpha}<2/L_T$.

Let us now control $(\alpha_k^S g_k^S)^2$ by exploiting
the line search on the small network. From the Armijo condition,
\[
f_S(x^{k+1})
\leq f_S(x^k)-\gamma\alpha_k^S(g_k^S)^2,
\]
we obtain
\[
\alpha_k^S(g_k^S)^2
\leq\frac{f_S(x^k)-f_S(x^{k+1})}{\gamma}.
\]
Moreover, since $\alpha_k^S \leq \alpha_k^{(0)}$, and $ \alpha_k^{(0)} \leq A$ by assumption, we have that
\[
(\alpha_k^S g_k^S)^2
\leq A\alpha_k^S(g_k^S)^2
\leq\frac{A}{\gamma}
\left(f_S(x^k)-f_S(x^{k+1})\right).
\]
Substituting this inequality into \eqref{eq:target_descent}
and summing over $k=0,\ldots,K-1$, we obtain
\begin{align*}
K\min_{0\leq k\leq K-1}(g_k^T)^2
\leq\sum_{k=0}^{K-1}(g_k^T)^2\leq\frac{1}{B}\left[
f_T(y^0)-f_T^*
+\frac{L_T A}{2\gamma}
\left(f_S(x^0)-f_S^*\right)
\right],
\end{align*}
which proves \eqref{eq:rate}. Since the right-hand side is independent of the number of iterations $K$,
we have $\sum_{k=0}^{\infty}(g_k^T)^2<\infty,$
which implies
\[
\lim_{k\to\infty}\|\nabla f_T(y^k)\|=0.
\]
\end{proof}
Remarkably, the convergence guarantees established in Theorem \ref{th:deterministic} match those of classical gradient descent on smooth nonconvex functions, despite the absence of an upper bound on the step sizes employed on the target network. 

Another key element in the current convergence analysis is the safeguard in Step \ref{step:ratio} and its dependence on $L_T$. In fact, if at some point the optimization process on the target network starts behaving poorly (i.e., its gradient norm remains bounded away from zero), the ratio of the gradient norms becomes increasingly small, eventually enforcing the use of the safe step size $\alpha_{\min}^T$.

We point out that this safeguard does not hinder the practical applicability of the method. Indeed, provided that $L_T$ exists, the theoretical requirement can always be satisfied by a sufficiently small choice of $\alpha_{\min}^T$. In our experiments, we set $\alpha_{\min}^T=10^{-8}$ and observe that this lower bound is never attained. Thus, although the safeguard plays an important role in the convergence analysis, the step sizes employed in practice are entirely determined by the adaptive transfer rule at Step \ref{step:ratio}. Removing the dependence of the safeguard on $L_T$ is a natural direction for future work. 

\section{Experimental Results}
\label{sec:experimental_res}

\begin{figure}[t!]
    \centering
    \includegraphics[width=0.28\linewidth]{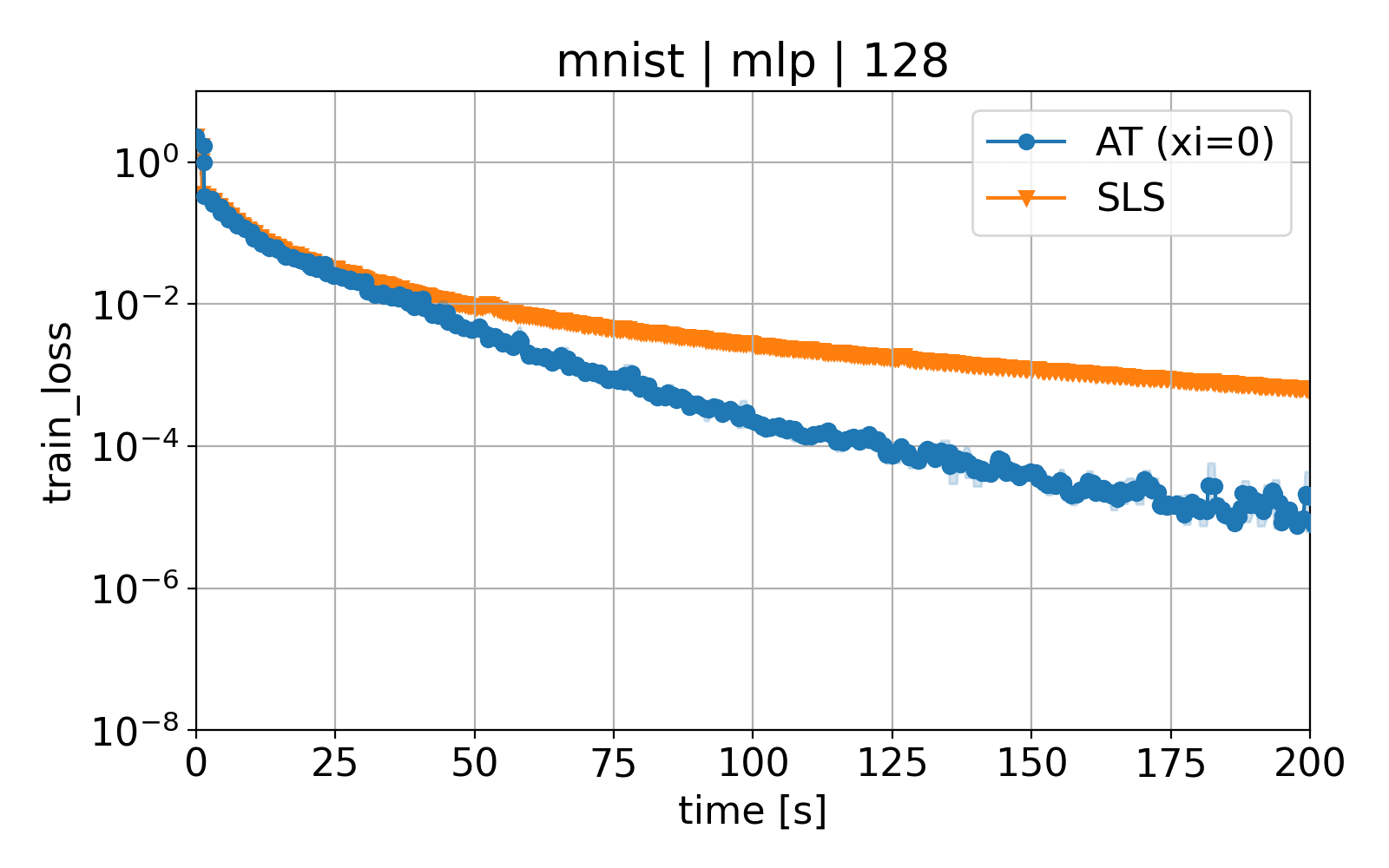}
    \includegraphics[width=0.28\linewidth]{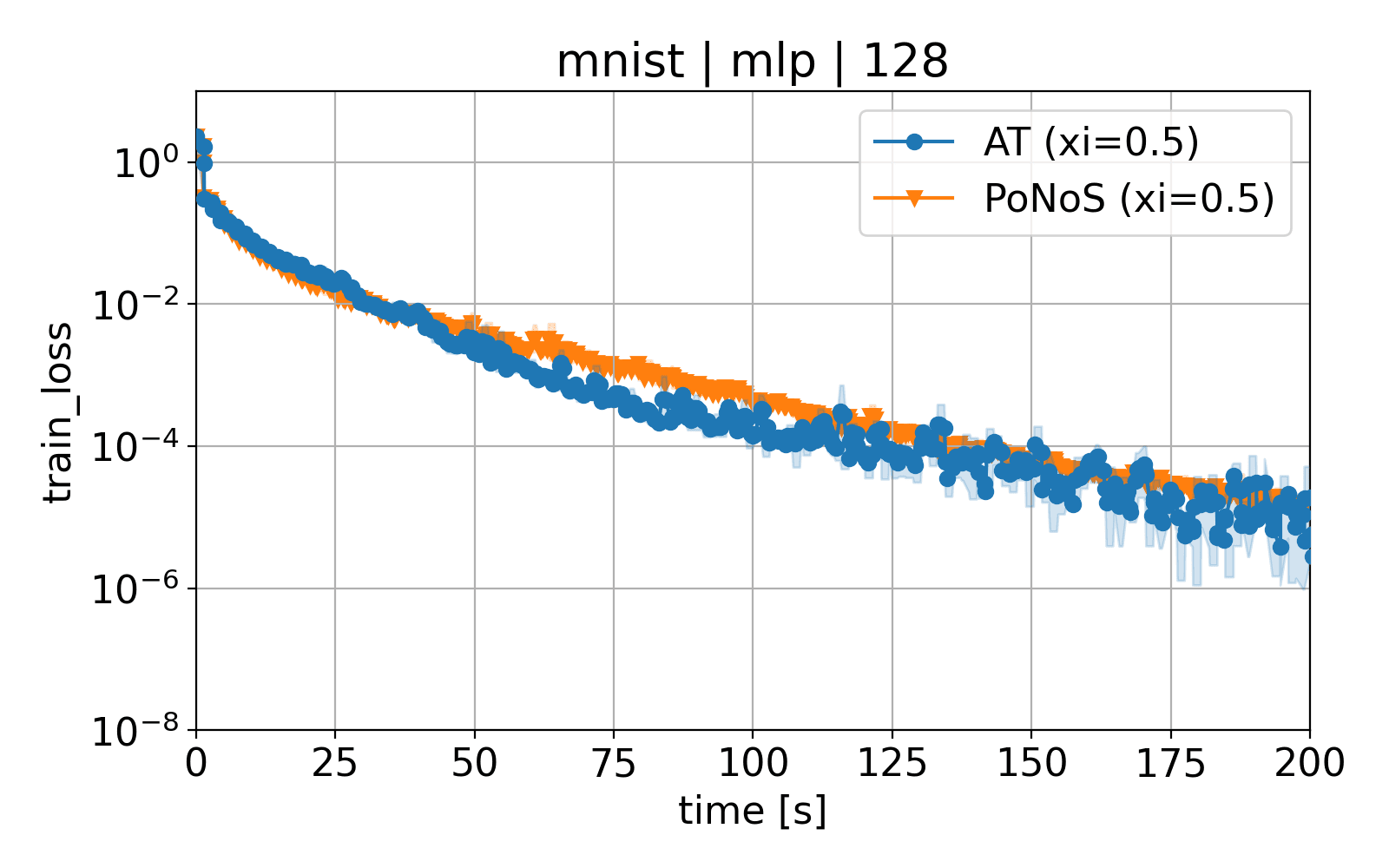}
    \includegraphics[width=0.28\linewidth]{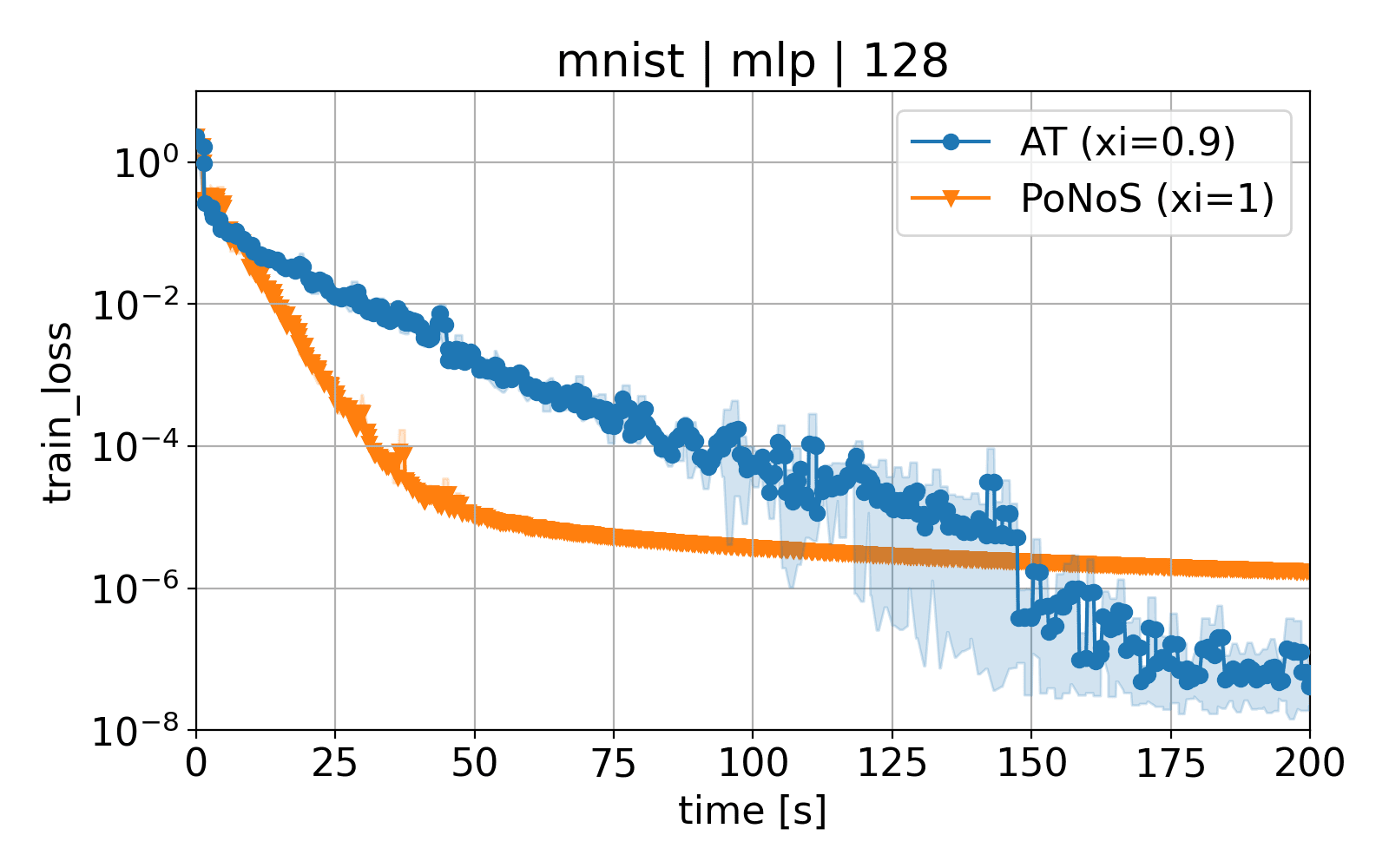}
    
    \includegraphics[width=0.28\linewidth]{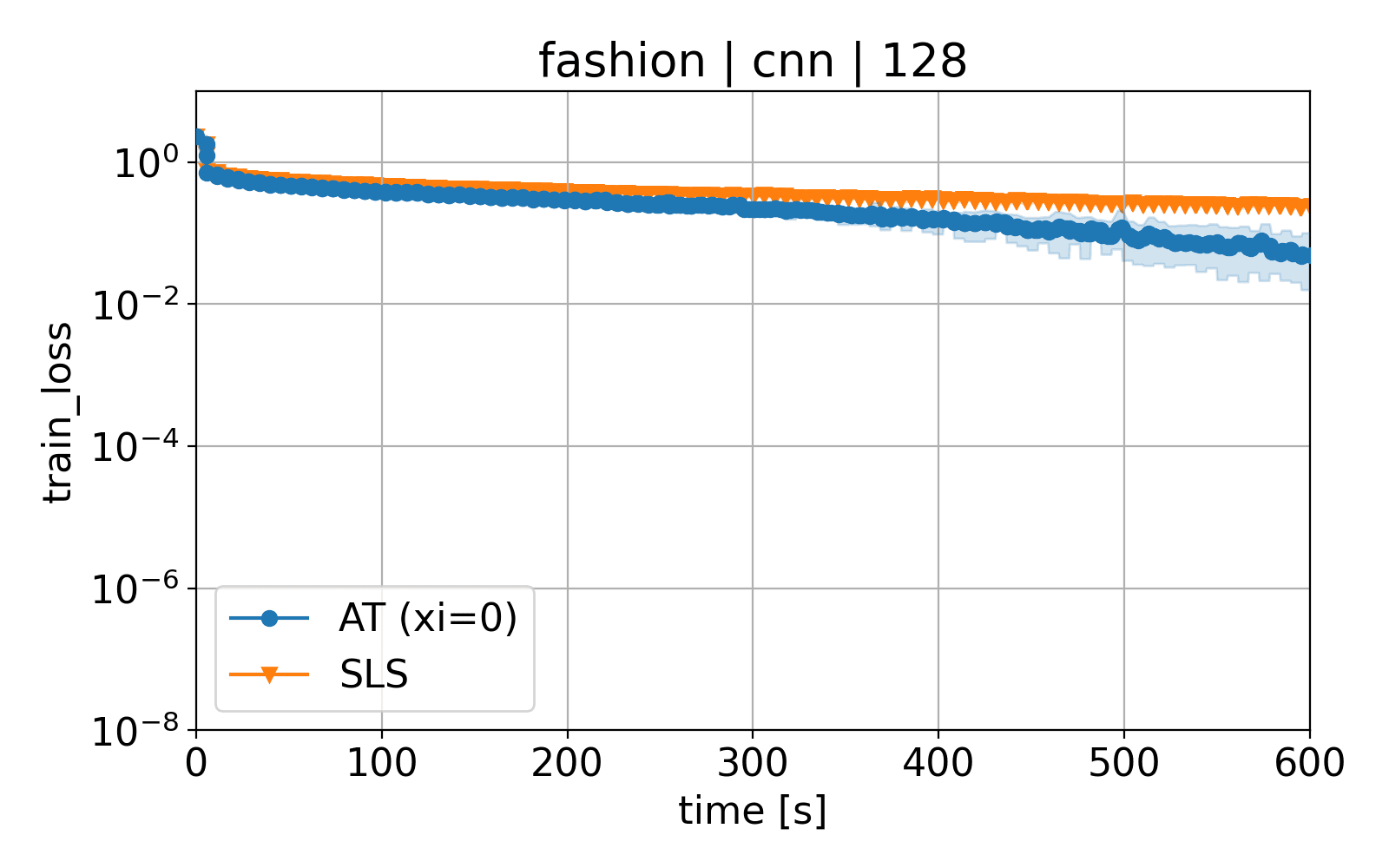}
    \includegraphics[width=0.28\linewidth]{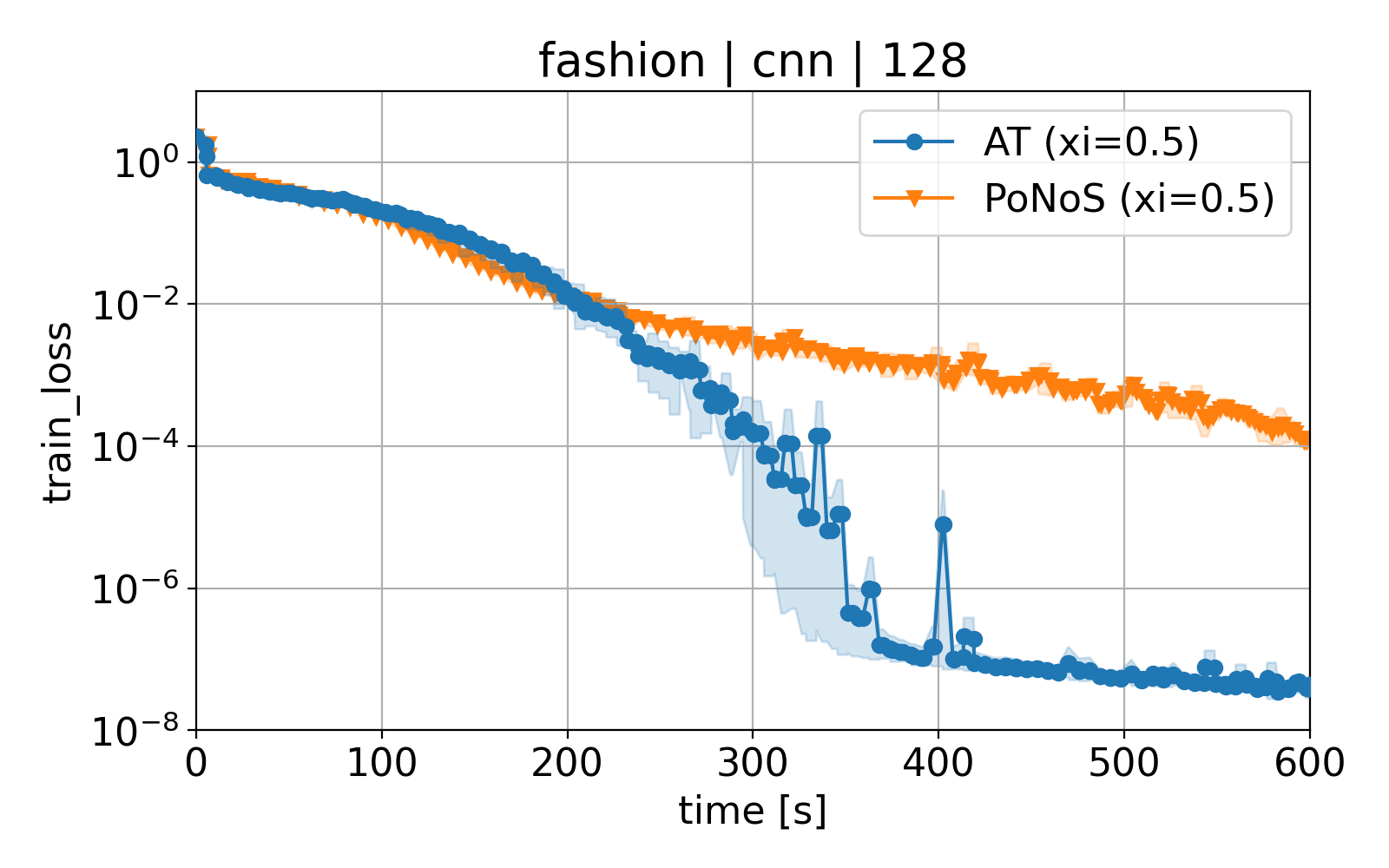}
    \includegraphics[width=0.28\linewidth]{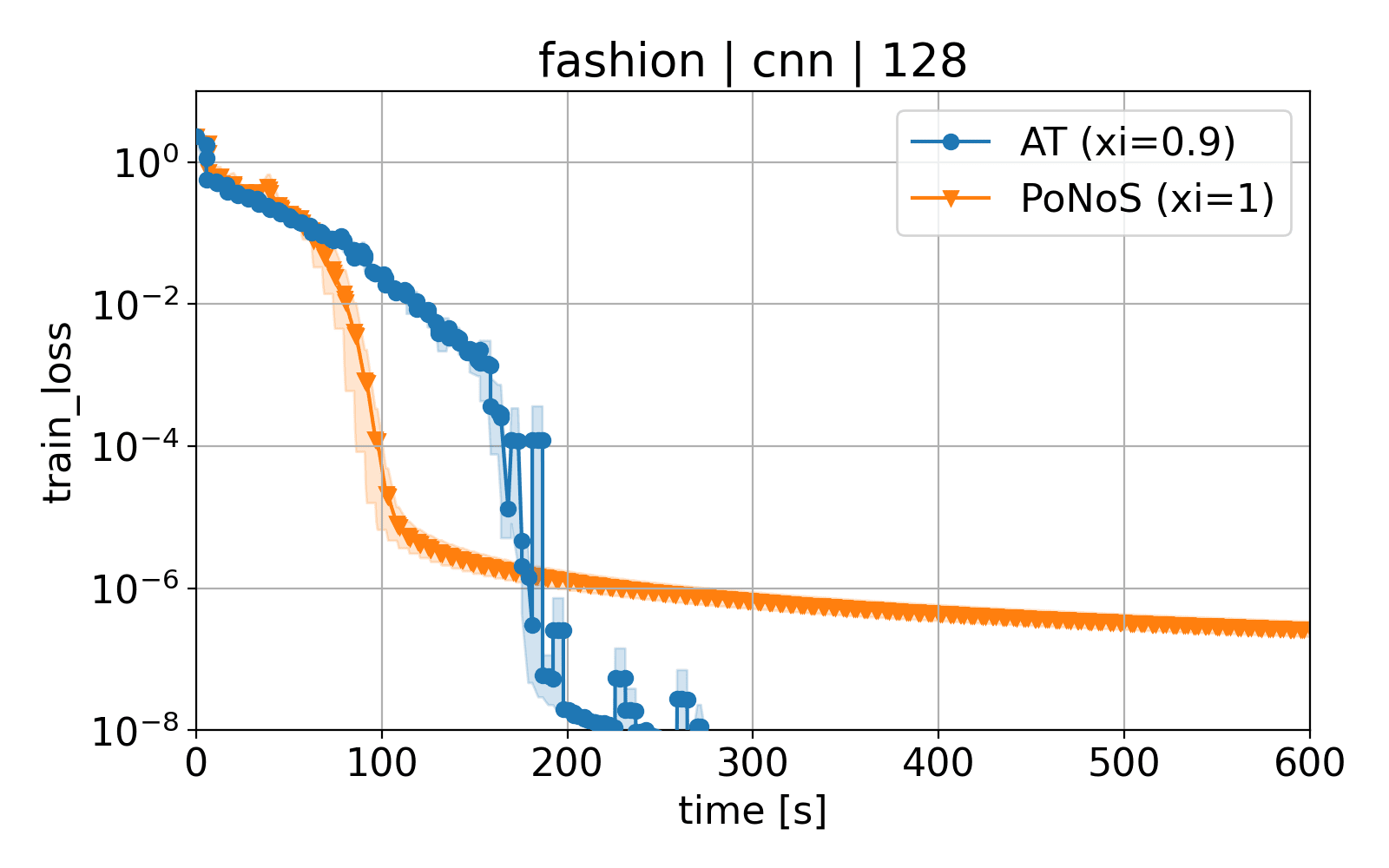}
    
    \includegraphics[width=0.28\linewidth]{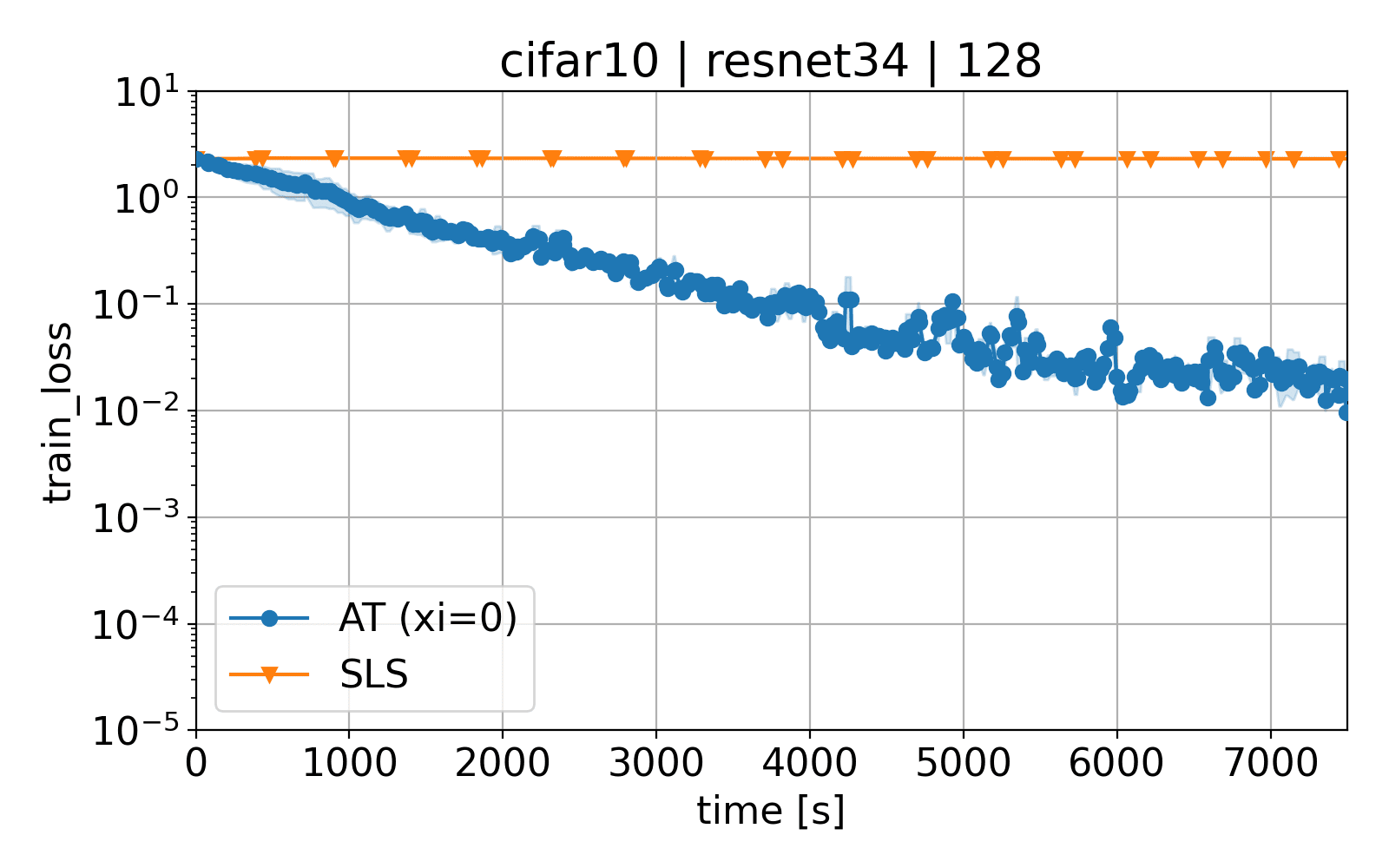}
    \includegraphics[width=0.28\linewidth]{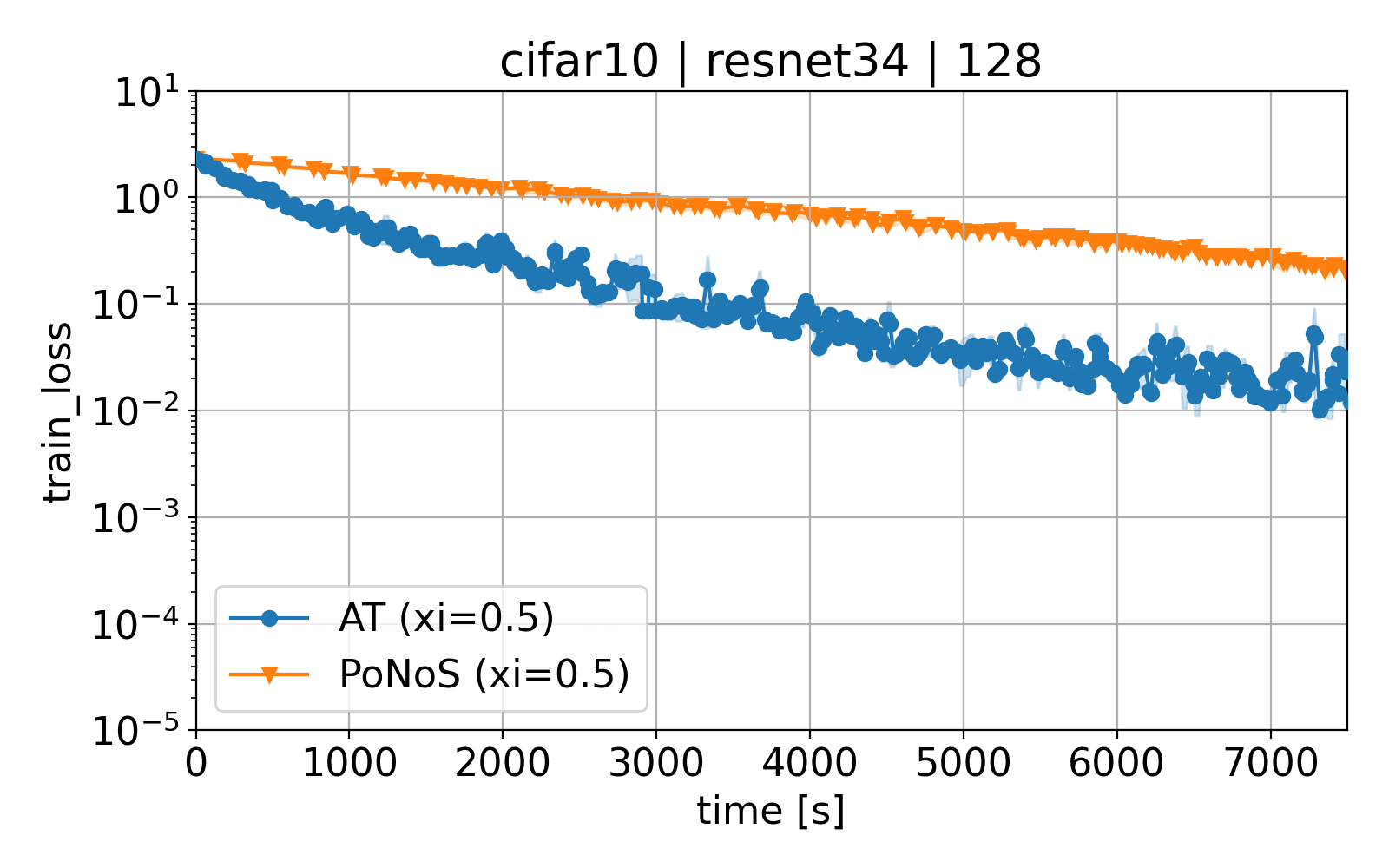}
    \includegraphics[width=0.28\linewidth]{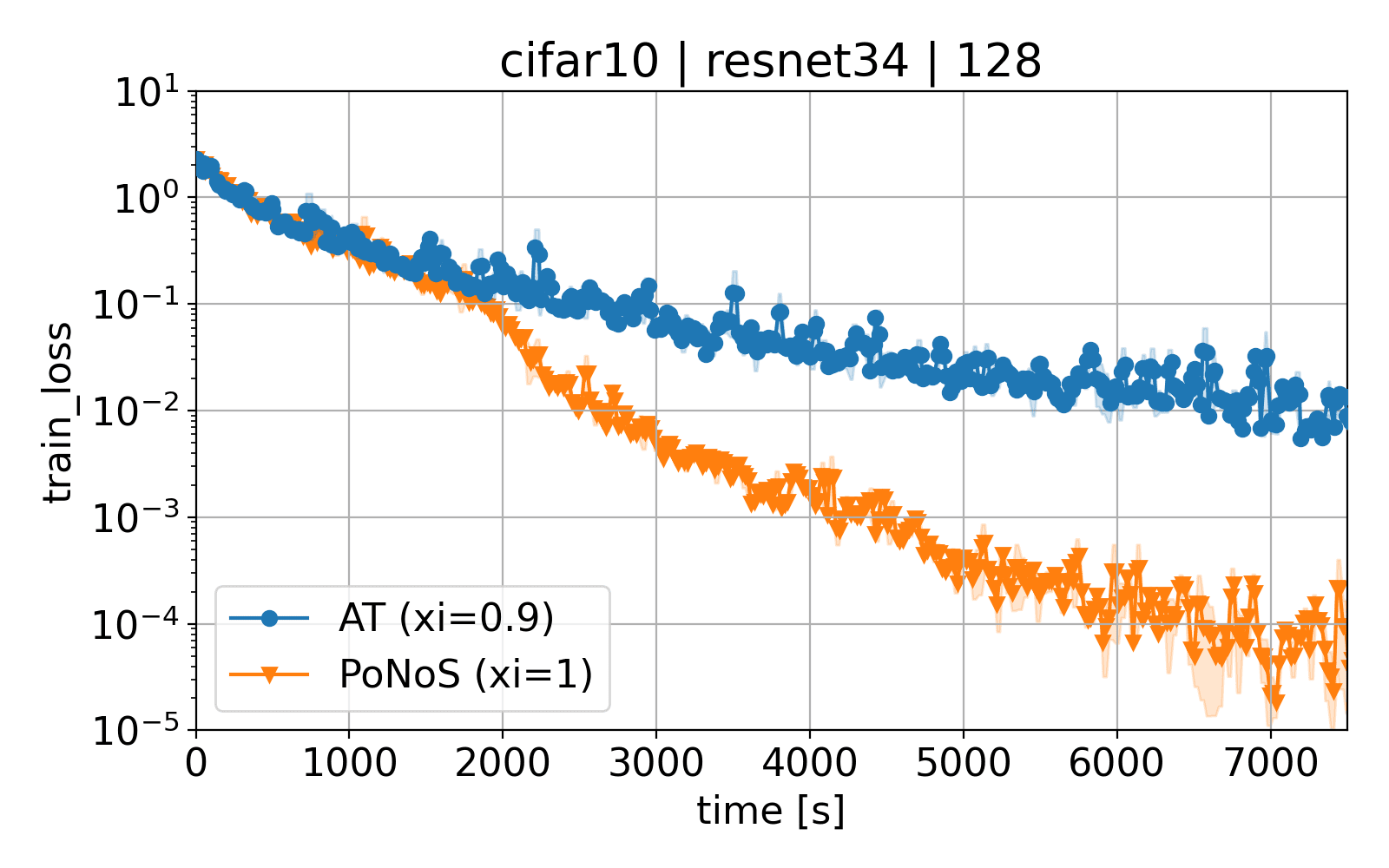}
    
    \caption{Training loss as a function of the elapsed time during training using adaptive transfer and monotone (first column) and nonmonotone (other columns) stochastic line searches. The average of three runs is reported, with the shaded area indicating the minimum and maximum values.}
    \label{fig:comparison_mini_batch}
\end{figure}

To numerically assess the proposed adaptive transfer as a strategy for training deep neural networks, we compare it against methods that apply state-of-the-art stochastic line searches on the target model directly. We first report the stochastic experiments in Figure \ref{fig:comparison_mini_batch} and remand the deterministic ones to the appendix (Figure \ref{fig:comparison_full_batch}). 
We train an MLP with a single hidden layer of 4096 units on MNIST, a CNN with three convolutional layers of 128 channels each followed by a 512-unit fully connected layer on Fashion-MNIST, and a ResNet-34 \citep{he2016resnet} on CIFAR-10 \citep{krizhevsky2009learning}. The corresponding small models have 64 units (MLP), 8 channels (CNN) and one-fourth of the channels (ResNet-34). We compare Adaptive Transfer (AT) with the SLS \cite{vaswani2019painless}, with PoNoS \cite{galli2023dont} with $\xi=0.5$, and the original PoNoS ($\xi=1$). The rest of the experimental setup can be found in Appendix \ref{app:exp_details}.

In Figure \ref{fig:comparison_mini_batch}, we report the training loss as a function of time.
From the first 2 columns, we can observe that AT is particularly effective against the monotone and the mildly nonmonotone ($\xi=0.5$) line search algorithms, because it correctly identifies that these step sizes are too conservative, and it scales them up. 
Focusing now on the last column, the step sizes selected by PoNoS are notoriously very aggressive, while AT needs to be more conservative, as it has no safety net (i.e., no line search on the target model). On two of the problems, these step sizes seem to favor the identification of narrower valleys that allow to find even better minimizer. PoNoS is instead finding better solutions in the case of the ResNet34 on CIFAR10. Figures \ref{fig:comparison_validation_full_batch} and \ref{fig:comparison_validation_mini_batch} from Appendix \ref{app:res_val} confirm that better training loss translates into better test accuracy. The step sizes employed on these problems are reported in Figures \ref{fig:accepted_steps_deterministc} and \ref{fig:accepted_steps_mini_batch}. 
In the appendix, we further report the minimum, average, and maximum runtime over the iterations for the deterministic experiments (Table \ref{tab:deterministic}), and over the epochs for the stochastic ones (in Table \ref{tab:stochastic}). When the number of parameters in the network is large, AT is always per-iteration/epoch faster than directly applying a line search on the target model. Surprisingly enough, already in the case of the CNN ($\sim$3 million parameters), the average runtime of 4-5 forward passes over the large network (i.e., 3 passes for SGD and 1-2 more for the line search) is slightly higher than the runtime required for the same 4-5 forwards on the small network and one SGD update on the target network (i.e., 3 forward passes).

\section{Conclusion}
By employing an adaptive transfer parameter that scales the step size found on the small network accordingly, our paper shows that it is possible to achieve hyper-parameter transfer on a whole sequence of line-searched step sizes. Our convergence analysis in the deterministic setting shows that transferring adaptive step sizes does not compromise the classical convergence guarantees of gradient descent, even when the transferred step sizes exceed the standard smoothness-based threshold $2/L_T$. The numerical study suggests that the proposed method scales very well with the size of the network, and we plan to test it on larger models and transformer-based architectures. While a deeper understanding of how loss landscapes evolve with network size could further advance hyper-parameter transfer, our results demonstrate that adaptive transfer can be effective even without such knowledge.
\section*{AI use statement}
In this work, we used generative AI tools for editing purposes, more specifically for spelling and grammar corrections throughout the manuscript and for rephrasing selected passages. Furthermore, AI tools have been used to refine a first \textit{lim-inf} convergence analysis, here not included, into Theorem \ref{th:deterministic}. We have not used generative AI tools to design the algorithm or the experiments. Their use was limited to a few lines of code written for the experiments. We take responsibility for the final content of this work, including text, claims, or artifacts produced with the aid of generative AI. 
\bibliographystyle{plainnat}
\bibliography{sample}
\newpage

\appendix

\section{Supplements for the convergence analysis}
\label{app:results_deterministic}
\newcommand{\Rn}{\mathbb{R}^n}

\setcounter{theorem}{0}
\begin{definition}
A differentiable function $f:\mathbb{R}^n \rightarrow \mathbb{R}$ is $L$-smooth if the gradient $\nabla f$ is Lipschitz-continous with constant $L$. In this case, we say that $f\in \LC(\Rn)$.
\end{definition}

\begin{lemma}[Descent Lemma (part 1)] Let $f\in \LC(\Rn)$. Then for any $x,y \in \Rn$
	\begin{equation*}
		f(y) \leq f(x) + \nabla f(x)^T(y-x) + \frac{L}{2} \|x-y\|^2.
	\end{equation*}
\end{lemma}
\begin{proof}
From the fundamental theorem of calculus and differentiability of $f$ we have 
\begin{equation*}
	\begin{split}
		f (y) & = f(x) + \int_{0}^{1} \nabla f((1-t)x + t y)^T\! (y-x) \; dt\\
		& = f(x) + \int_{0}^{1} \nabla f((1-t)x + t y)^T\! (y-x) - \nabla f(x)^T(y-x) \; dt + \nabla f(x)^T(y-x)\\ 
		&\leq f(x) + \int_{0}^{1} \| \nabla f((1-t)x + t y) - \nabla f(x)\|\! \cdot\! \|y-x\| \; dt + \nabla f(x)^T(y-x)\\  
		& \leq f(x) + \int_{0}^{1} L \| t(y-x) \|\! \cdot\! \|y-x\| \; dt + \nabla f(x)^T(y-x)\\
		& = f(x) + L\|y-x\|^2 \cdot \frac{t^2}{2} \Big|_0^1 + \nabla f(x)^T(y-x)\\
		& = f(x) + \nabla f(x)^T(y-x) + \frac{L}{2} \|y-x\|^2,
	\end{split}
\end{equation*}
where the second inequality follows from the Lipschitz continuity of $\nabla f$.
\end{proof}

\begin{lemma}[Descent Lemma (part 2)]\label{lemma:descent_lemma} Let $f\in \LC(\Rn)$. Then for any $x \in \Rn$ and $t>0$
	\begin{equation*}
		f(x) - f(x-t\nabla f(x)) \geq t (1-\frac{Lt}{2}) \| \nabla f(x)\|^2.
	\end{equation*}
\end{lemma}
\begin{proof}
	The result simply follows by applying the descent lemma (prequel) on $x$ and $y=x-\nabla f(x)$
	\begin{equation*}
		f(x-t\nabla f(x))\leq f(x) -t ||\nabla f(x)\|^2 + \frac{Lt^2}{2} \|\nabla f(x)\|^2 = f(x) - t (1-\frac{Lt}{2}) \| \nabla f(x)\|^2
	\end{equation*}
\end{proof}

\section{Experimental Details}
\label{app:exp_details}
The experiments reported in the paper are executed on an Ubuntu 24.04 machine with an RTX 4060, except for those involving the ResNet, which are executed on an Ubuntu 24.04 machine with an RTX 5060 Ti. 

\subsection{Datasets}
In the synthetic regression dataset, the input data consist of 256 samples from a 20-dimensional standard Gaussian distribution, while the targets are generated by applying a linear transformation to the inputs and adding zero-mean Gaussian noise with unit variance. The synthetic 10-class classification task consists of 1000 samples, belonging to 10 Gaussian clusters in $\mathbb{R}^{20}$ with standard deviation 0.5 and randomly generated centers sampled uniformly from the hyper-box $[-1, 1]^{20}$. 

We use a one-tenth subset of the samples in the full batch experiments involving MNIST and Fashion-MNIST datasets to reduce the GPU memory consumption.

\subsection{Architectures}
The CNN considered is made up of three convolutional layers followed by a fully connected layer with 512 units. 
Regarding the depth analysis, we only consider the MLP experiments, keeping the width fixed to 256 units, and considering from 1 to 5 consecutive hidden layers.

\subsection{Parameters of the experiments of Section \ref{sec:scaling}}
We use $\gamma=0.5$ and $\delta=0.9$ for the line-search.

\subsection{Parameters of the experiments of Section \ref{sec:experimental_res}}
We consider as reference algorithms GD with the monotone line search (LS), that uses the heuristic on the initial step size $\alpha_k^{(0)} = c \alpha_{k-1}$ with a problem dependent $c>1$, $\gamma=0.5$ and $\delta=0.9$; and GD with the nonmonotone line search of \cite{zhang2004nonmonotone} with the Polyak step size as tentative starting point, with $c_p=0.2$, $\gamma=0.5$ and $\delta=0.5$. We test $\xi=0.5, 1$ for completeness, using the backtrack heuristic \cite{galli2023dont}, i.e. $\alpha_k^{(0)} = \alpha_k^{\text{Polyak}} \delta ^{\max\{0, b-1\}}$ where $b$ denotes the number of backtracking steps at the previous iteration. Moving to the stochastic setting, the two algorithms coincide respectively with SLS by \cite{vaswani2019painless} and PoNoS by \cite{galli2023dont}. The adaptive transfer (AT) algorithm uses the same nonmonotone line search by \cite{zhang2004nonmonotone} with Polyak step size for the small model, setting $\xi=0$ when compared to the monotone line search, and $\xi=0.5$ or $\xi=1$ otherwise. In the stochastic problems we consider $\xi=0.9$ instead of $\xi=1$ as it showed better stability in preliminary experiments not reported here for the sake of brevity. Notice that AT is adapted to the stochastic setting by replacing $f_S,f_T, \nabla f_S, \nabla f_T$ with their stochastic counterparts $f_S^{(k)}, f_T^{(k)}, \nabla f_S^{(k)}, \nabla f_T^{(k)}$, where we use the same mini-batch of data for both the small and the target model. Consequently, $x^k$ and $y^k$ are the weights of the small and the target model, respectively, after $k$ iterations, obtained using the same sequence of mini-batches. We consider three random seeds in the experiments.

\section{The Effect of Depth on Line-Searched Step Sizes}

\begin{figure}[h!]
    \centering
    \includegraphics[width=0.28\linewidth]{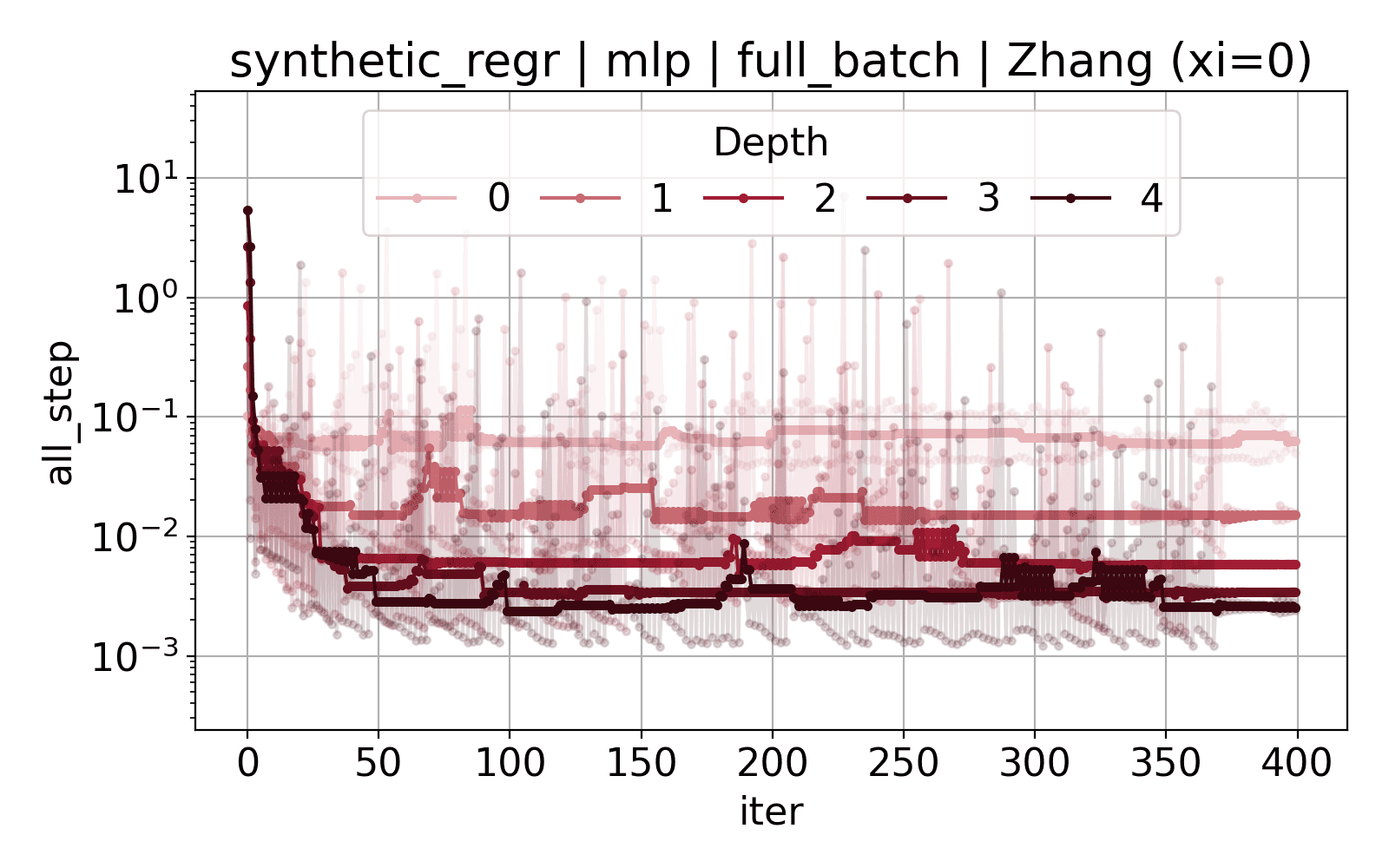}
    \includegraphics[width=0.28\linewidth]{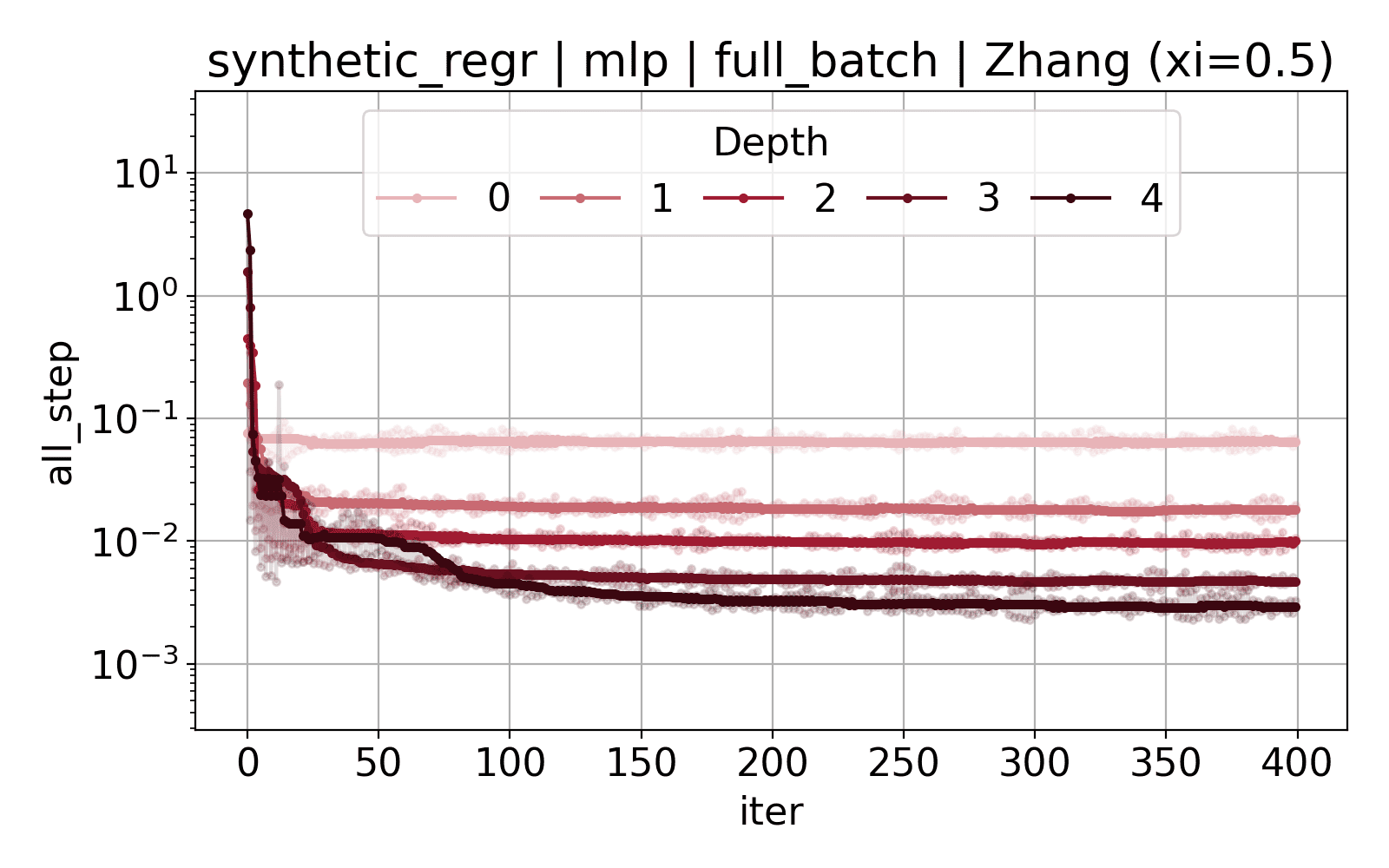}
    \includegraphics[width=0.28\linewidth]{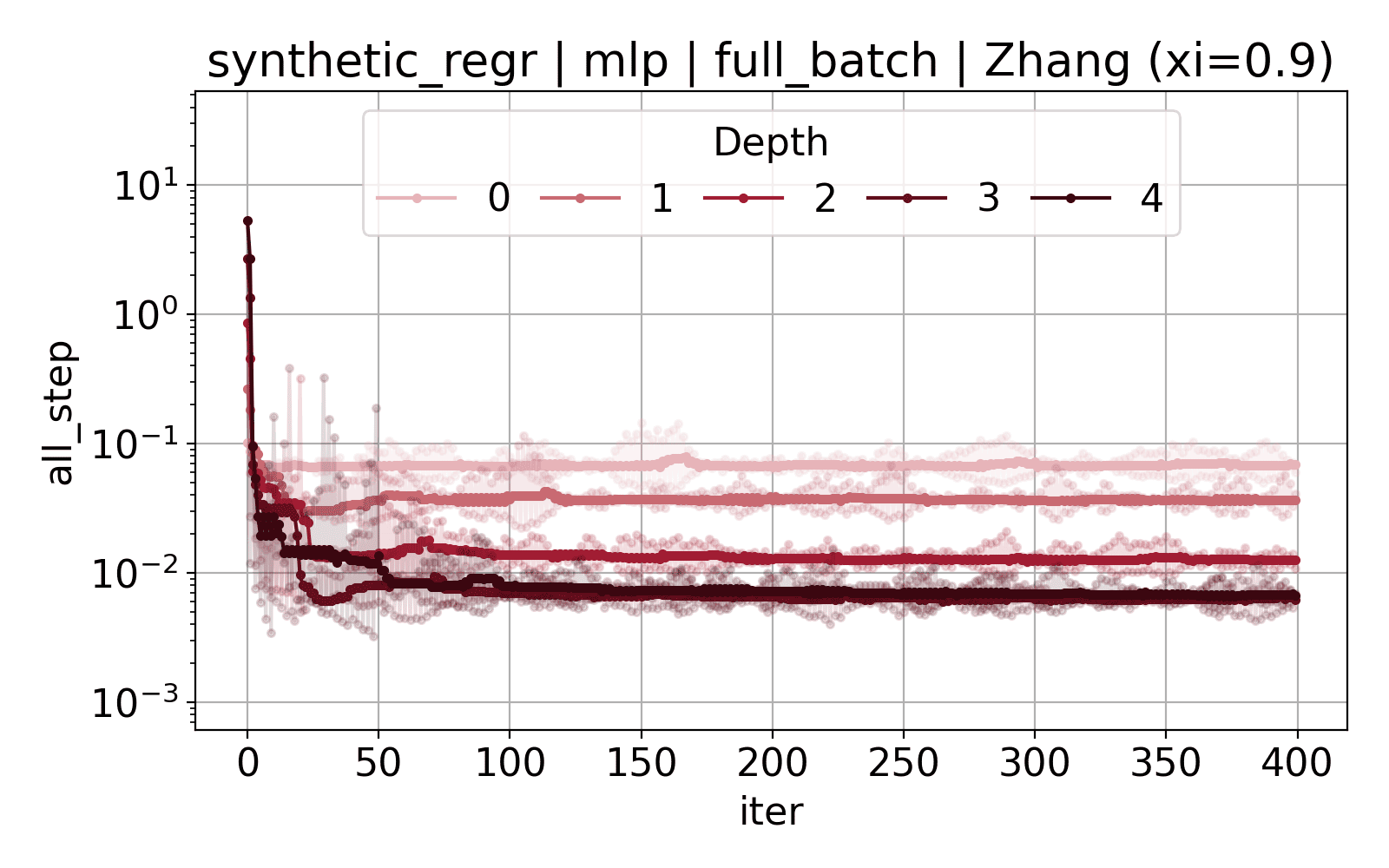}
    
    \includegraphics[width=0.28\linewidth]{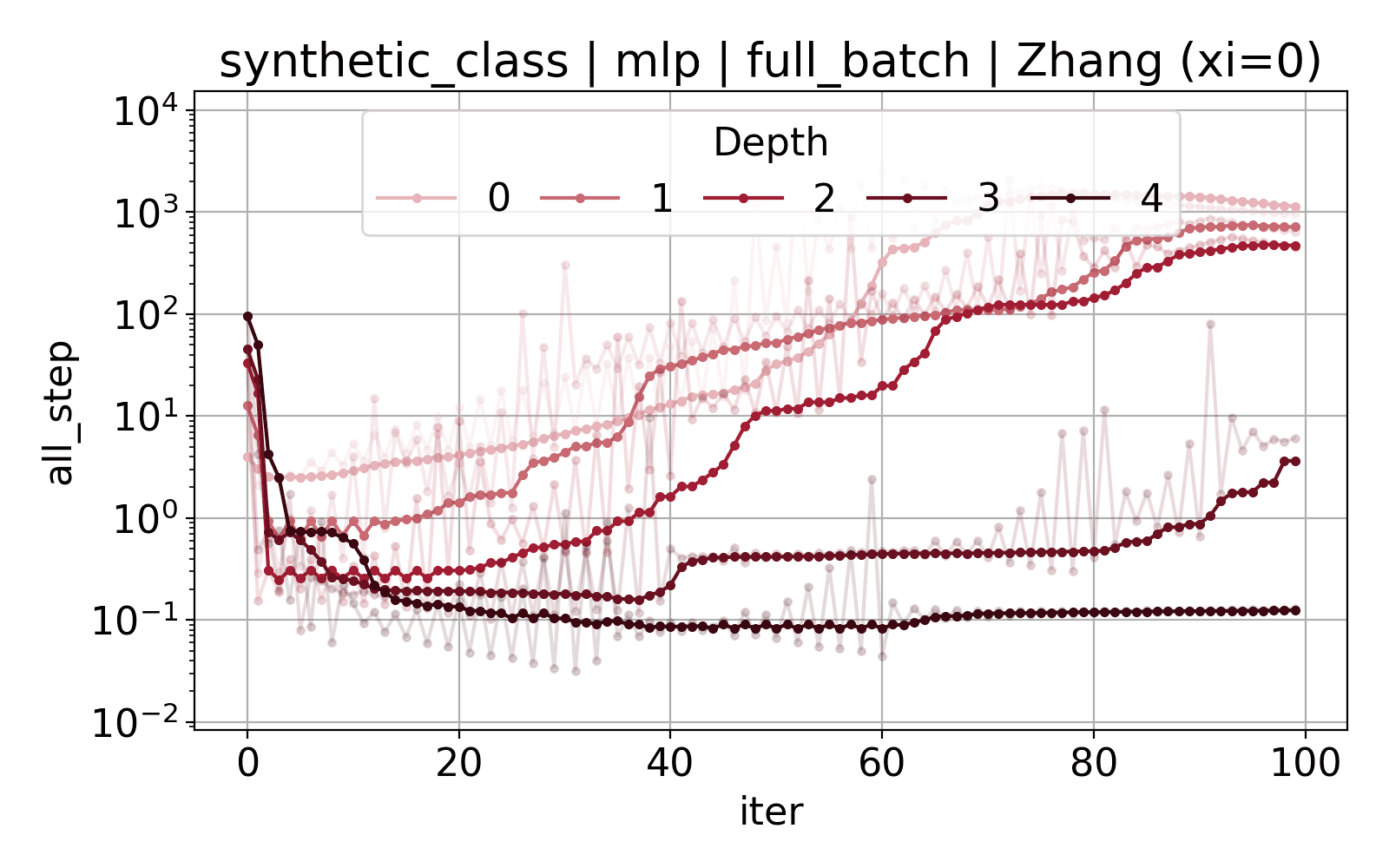}
    \includegraphics[width=0.28\linewidth]{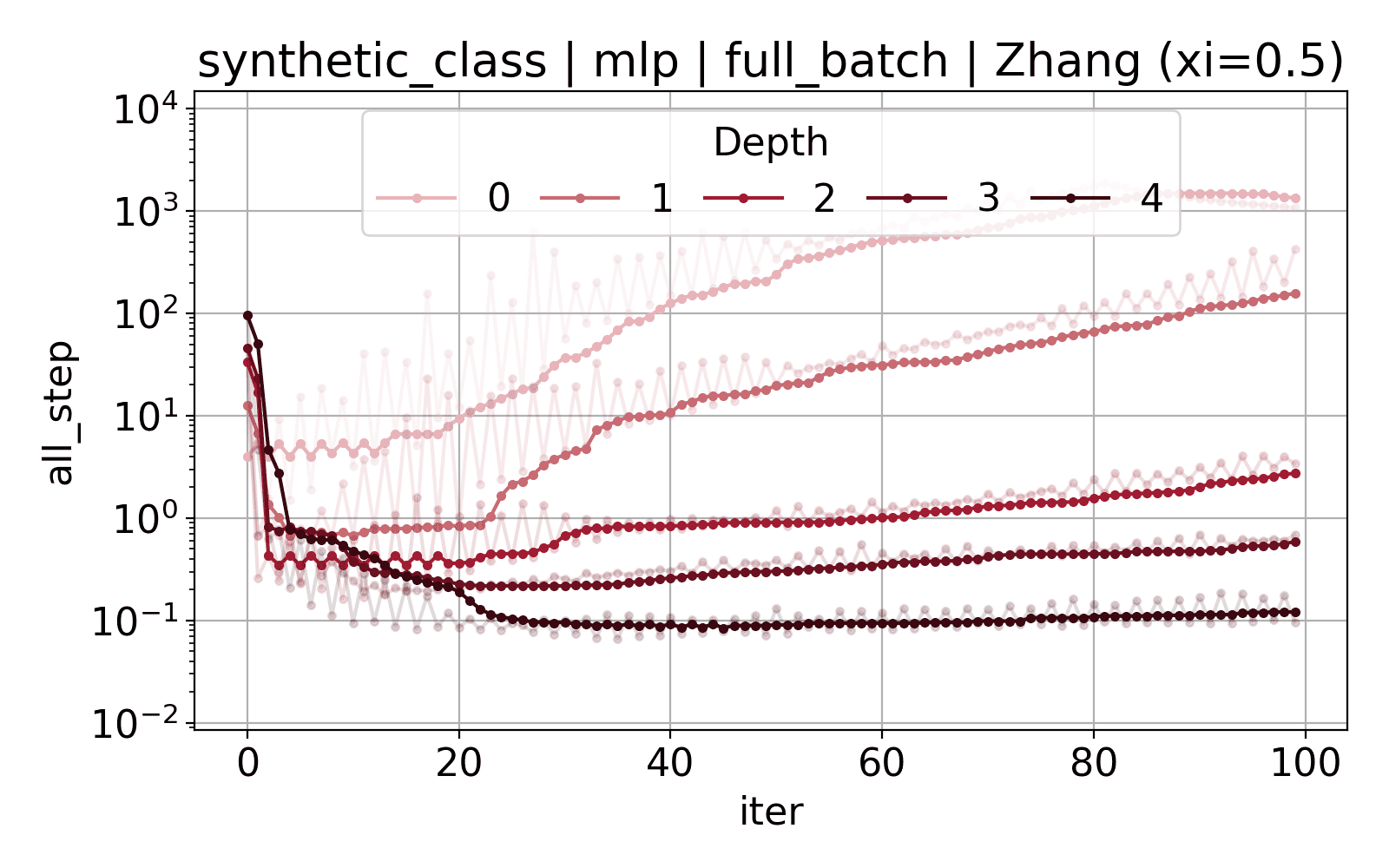}
    \includegraphics[width=0.28\linewidth]{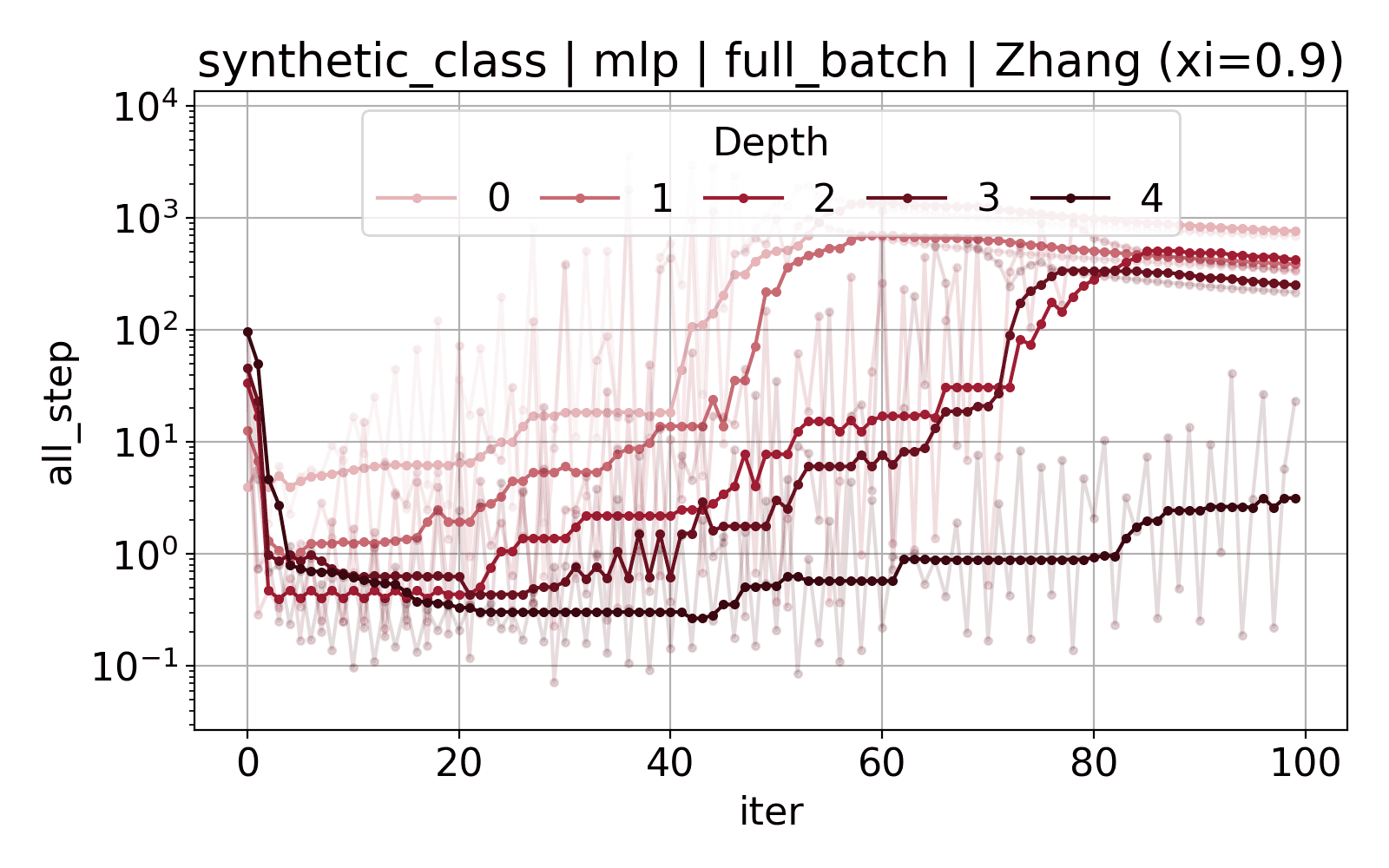}

    \includegraphics[width=0.28\linewidth]{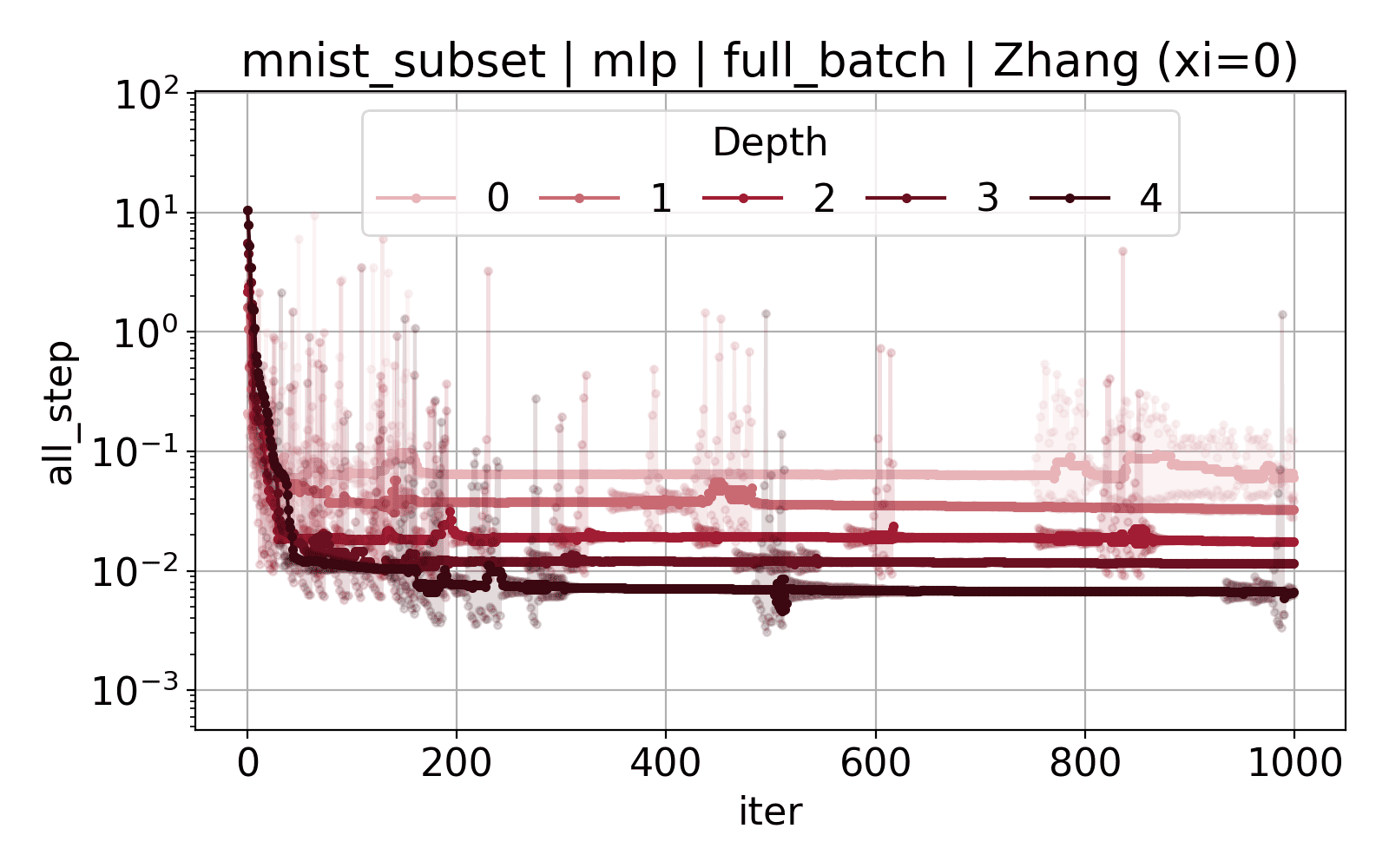}
    \includegraphics[width=0.28\linewidth]{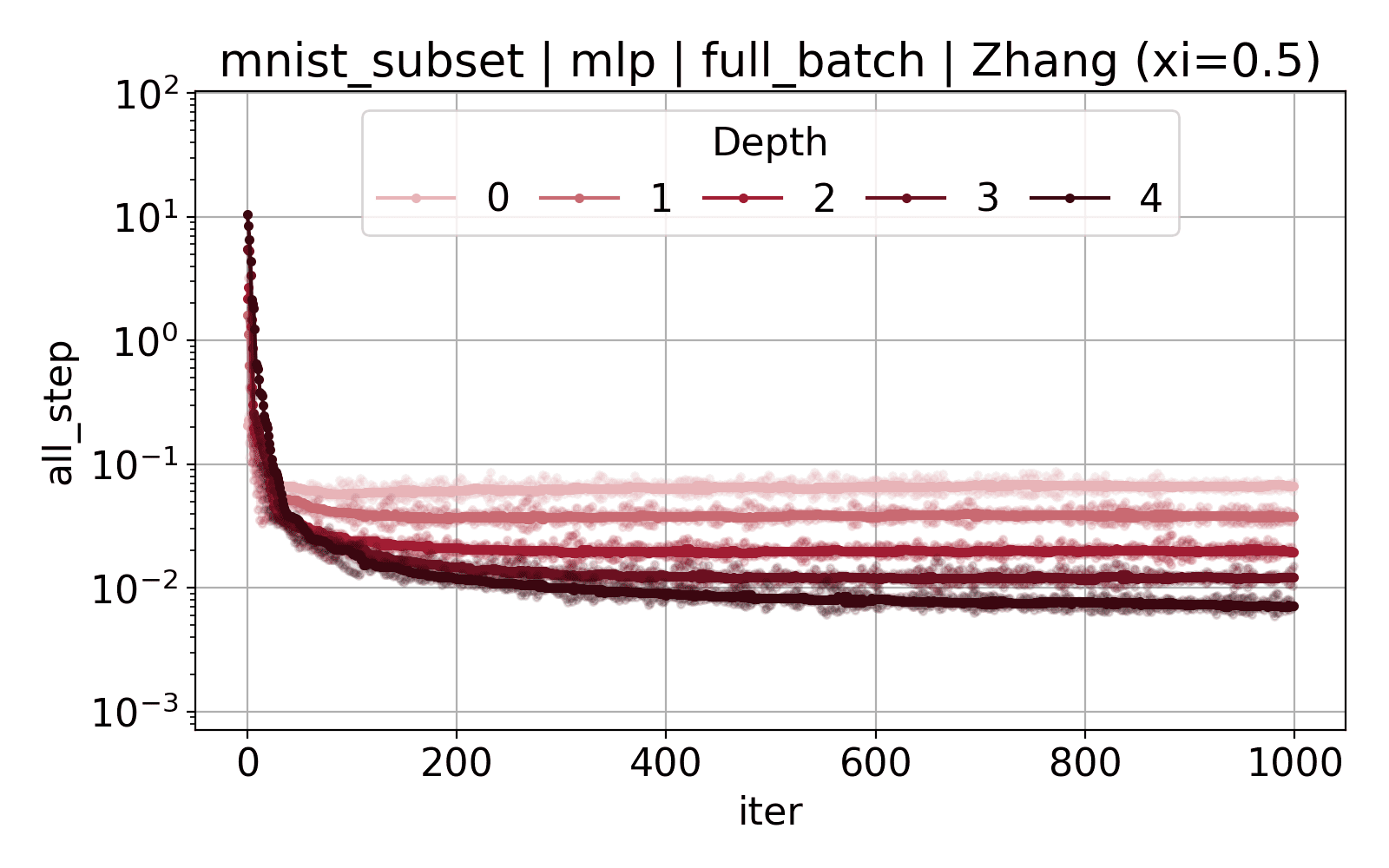}
    \includegraphics[width=0.28\linewidth]{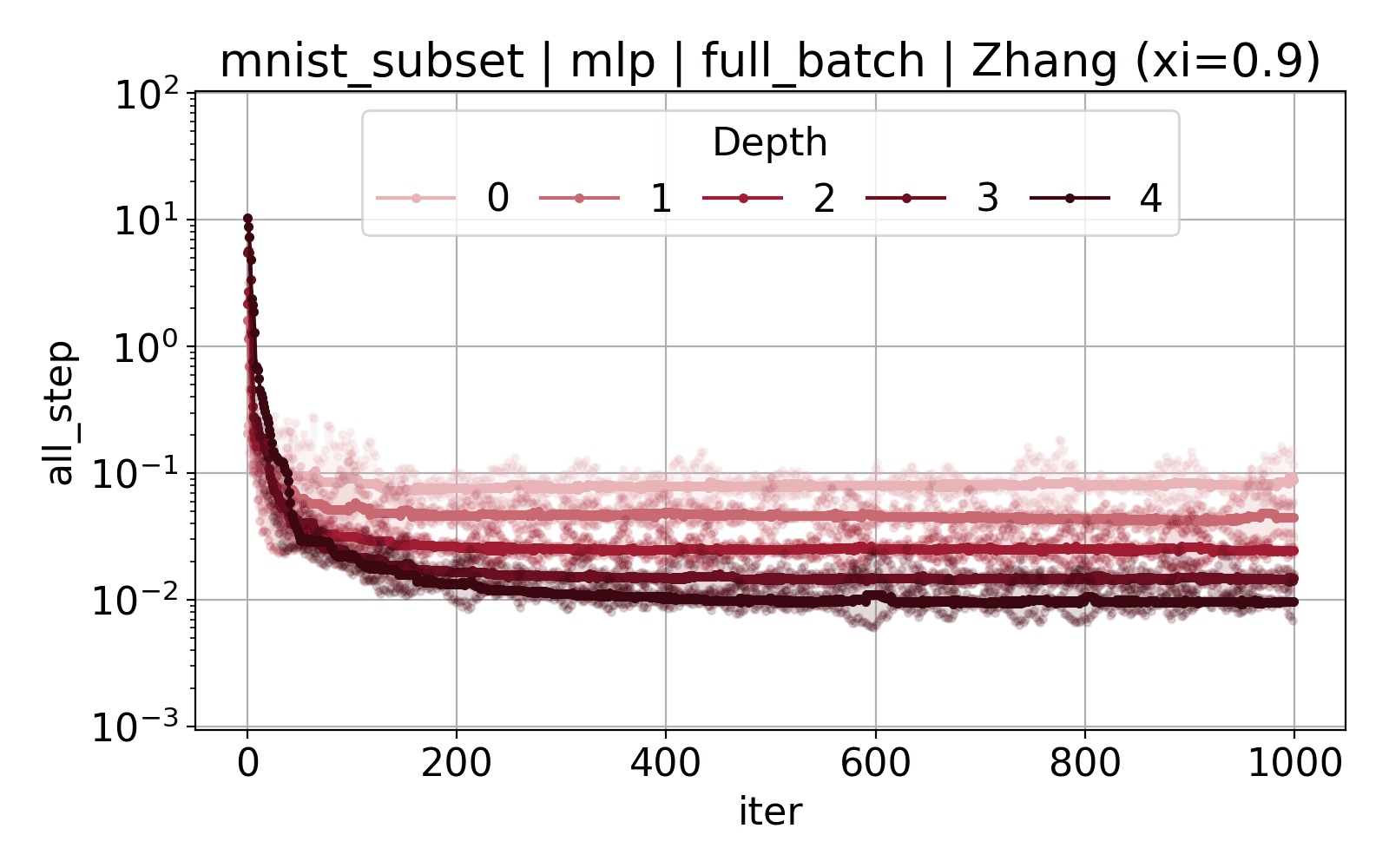}

    \includegraphics[width=0.28\linewidth]{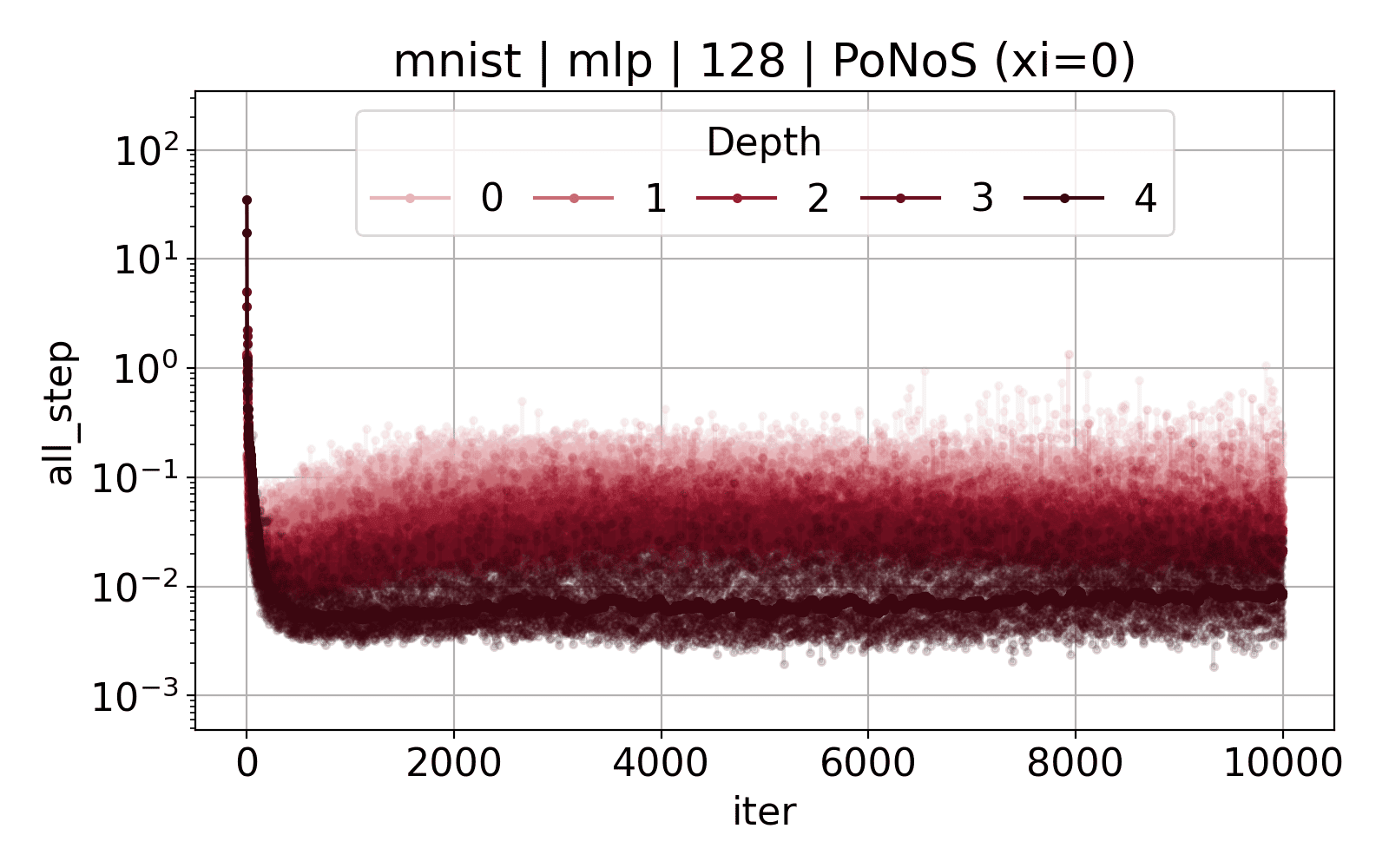}
    \includegraphics[width=0.28\linewidth]{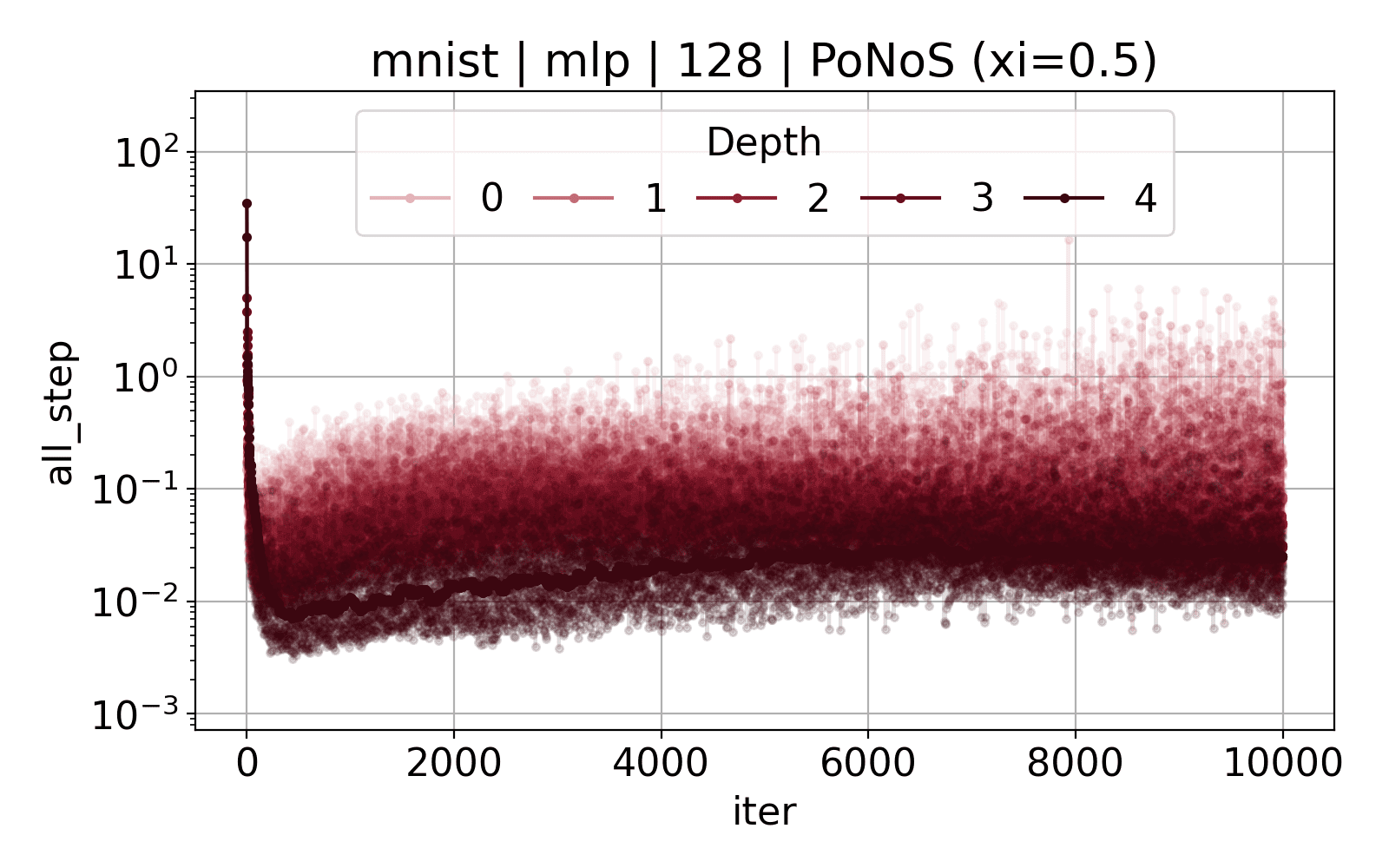}
    \includegraphics[width=0.28\linewidth]{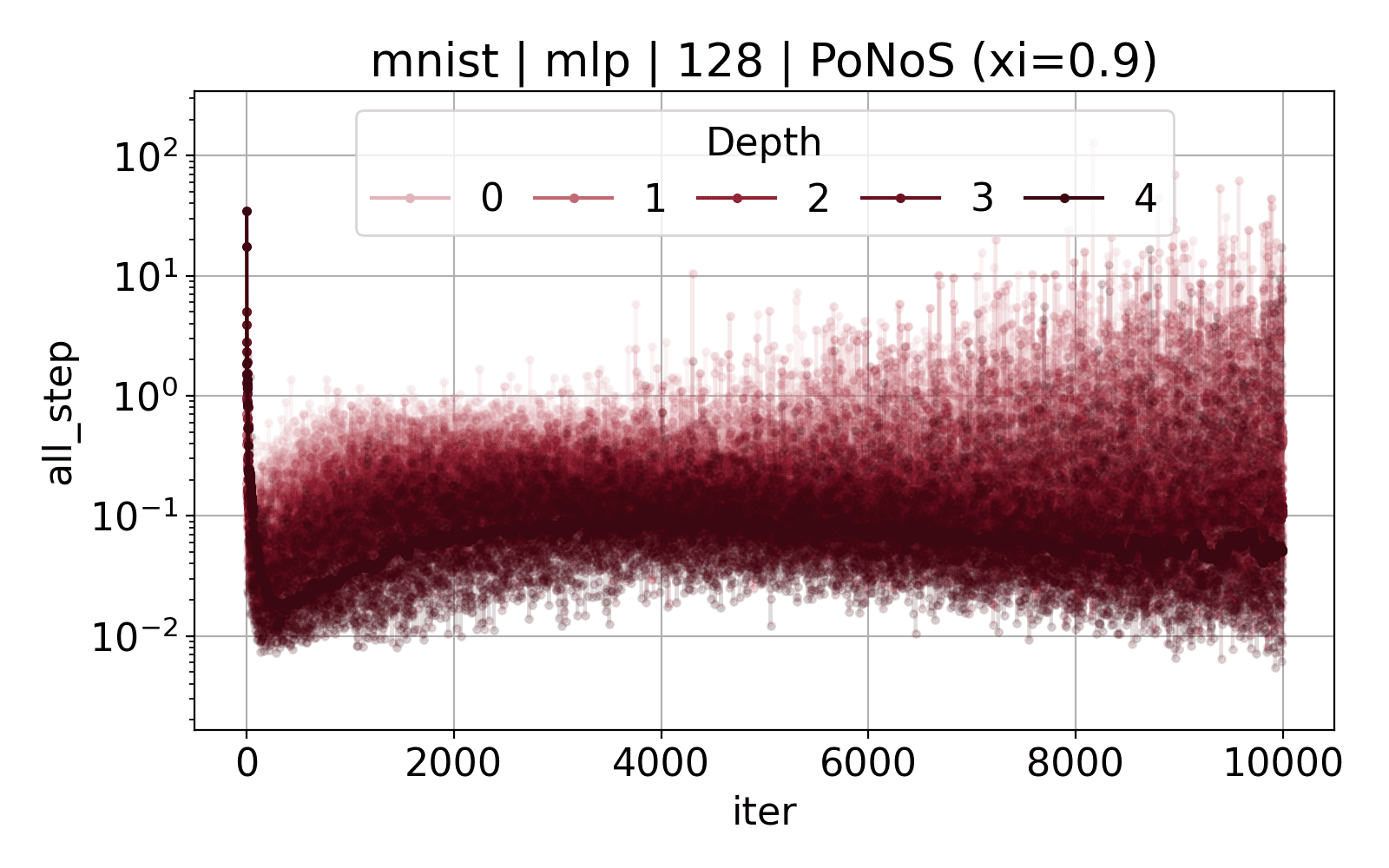}

    \caption{Accepted step sizes using monotone (first column) and nonmonotone (other columns) line search considering different model depth.}
    \label{fig:depth_mlp_noise}
\end{figure}

\newpage

\section{Unfiltered plots of Section \ref{sec:scaling}}
\label{app:noisy_plots}

\begin{figure}[h!]
    \centering
    \includegraphics[width=0.28\linewidth]{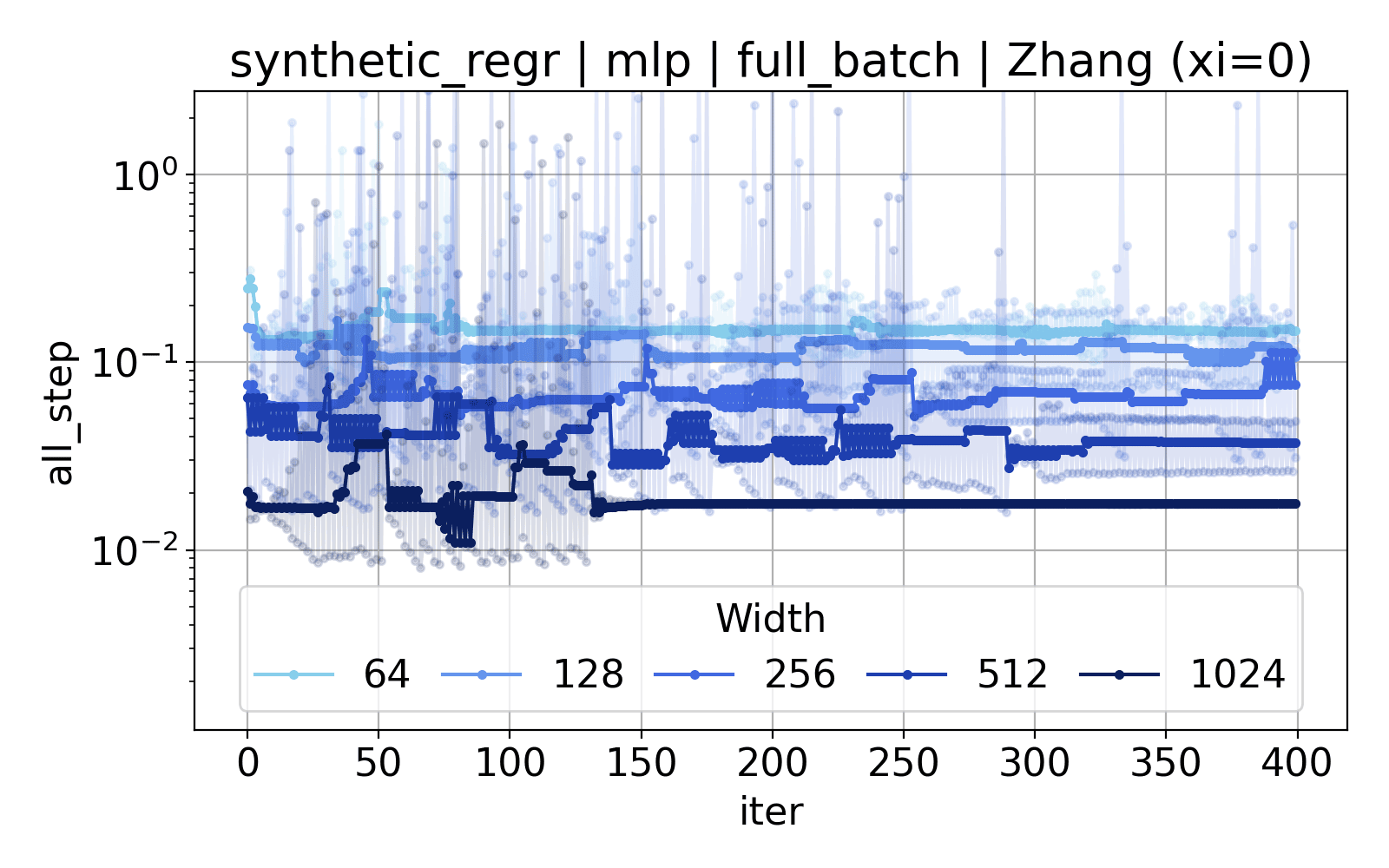}
    \includegraphics[width=0.28\linewidth]{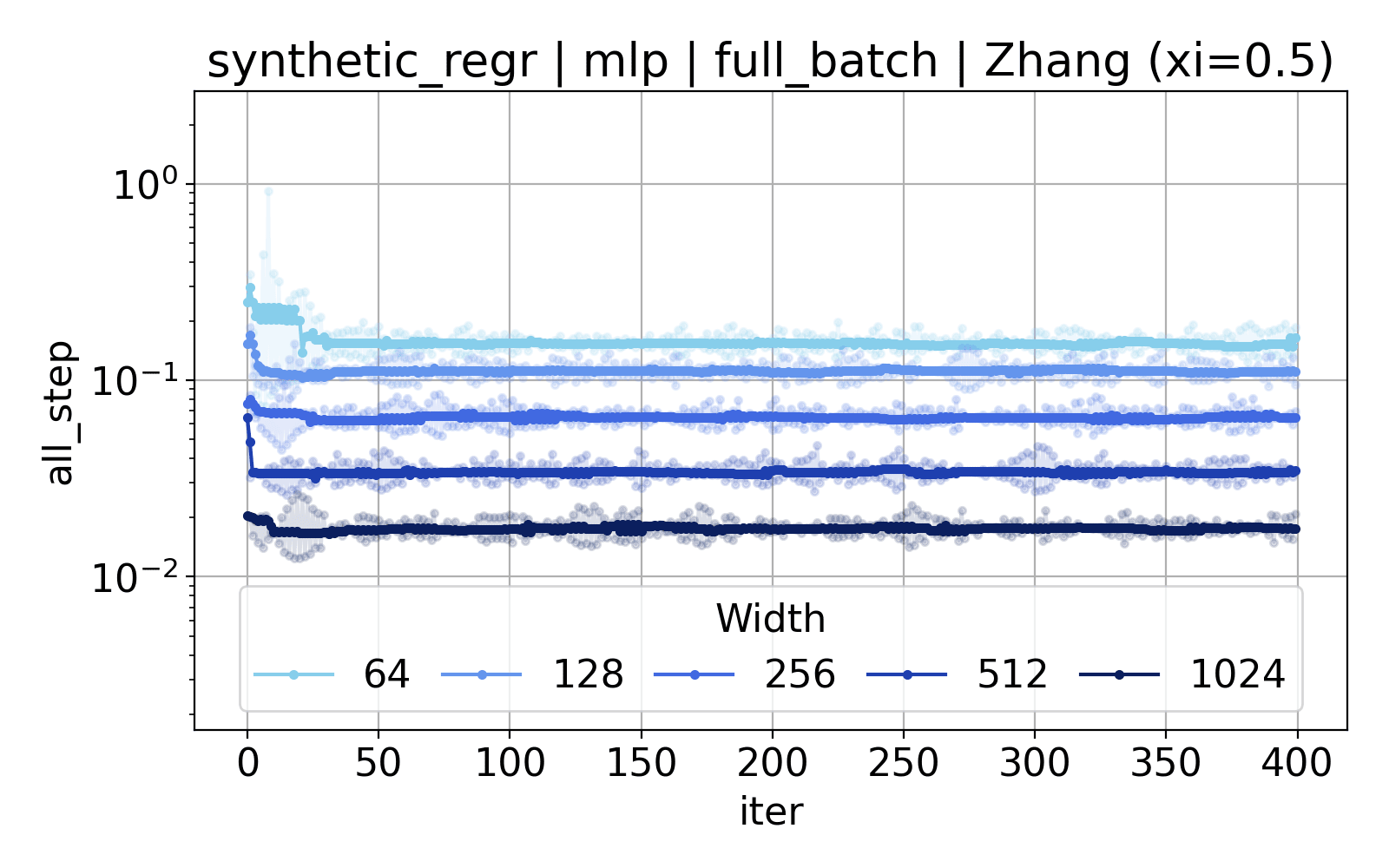}
    \includegraphics[width=0.28\linewidth]{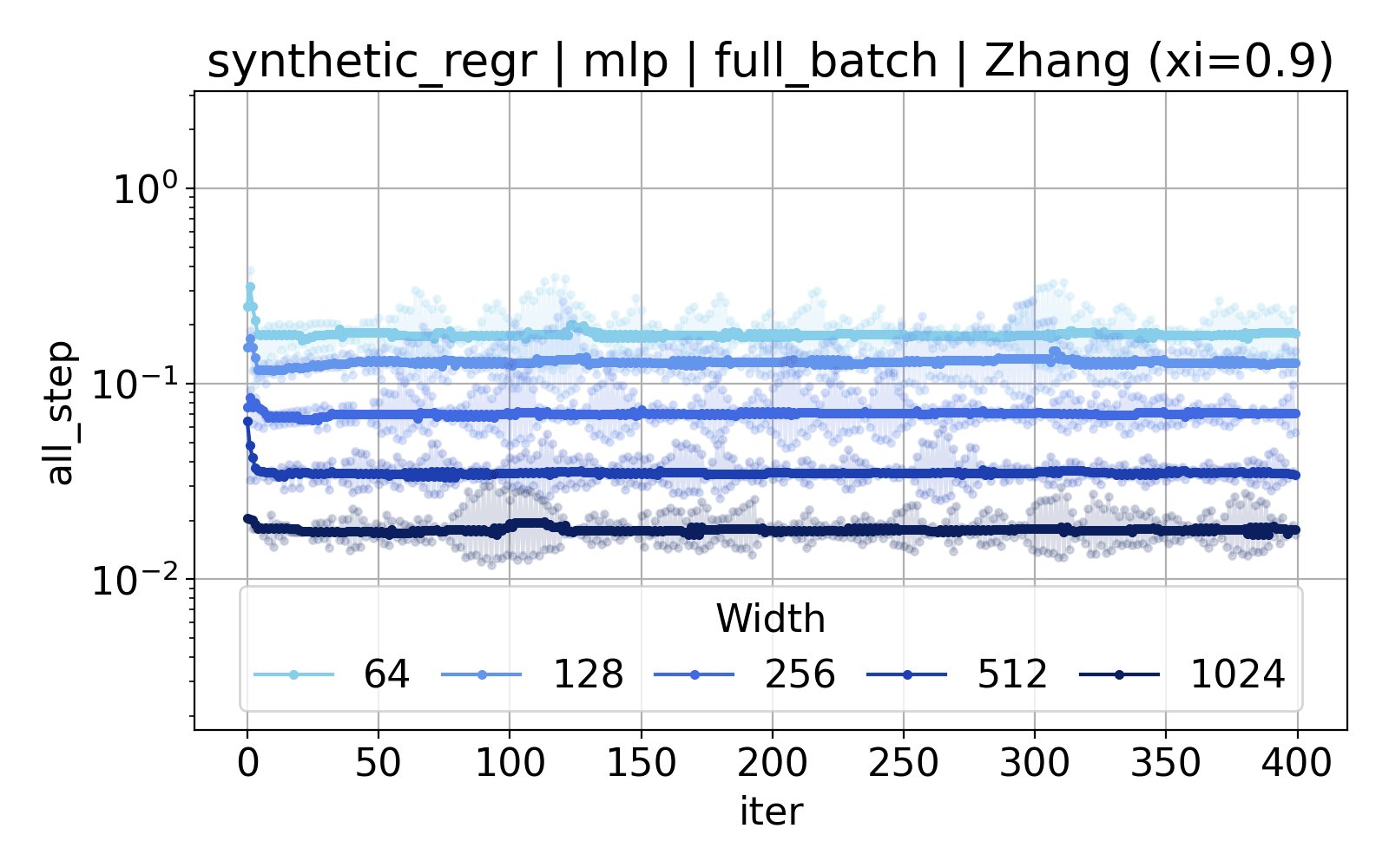}
    
    \includegraphics[width=0.28\linewidth]{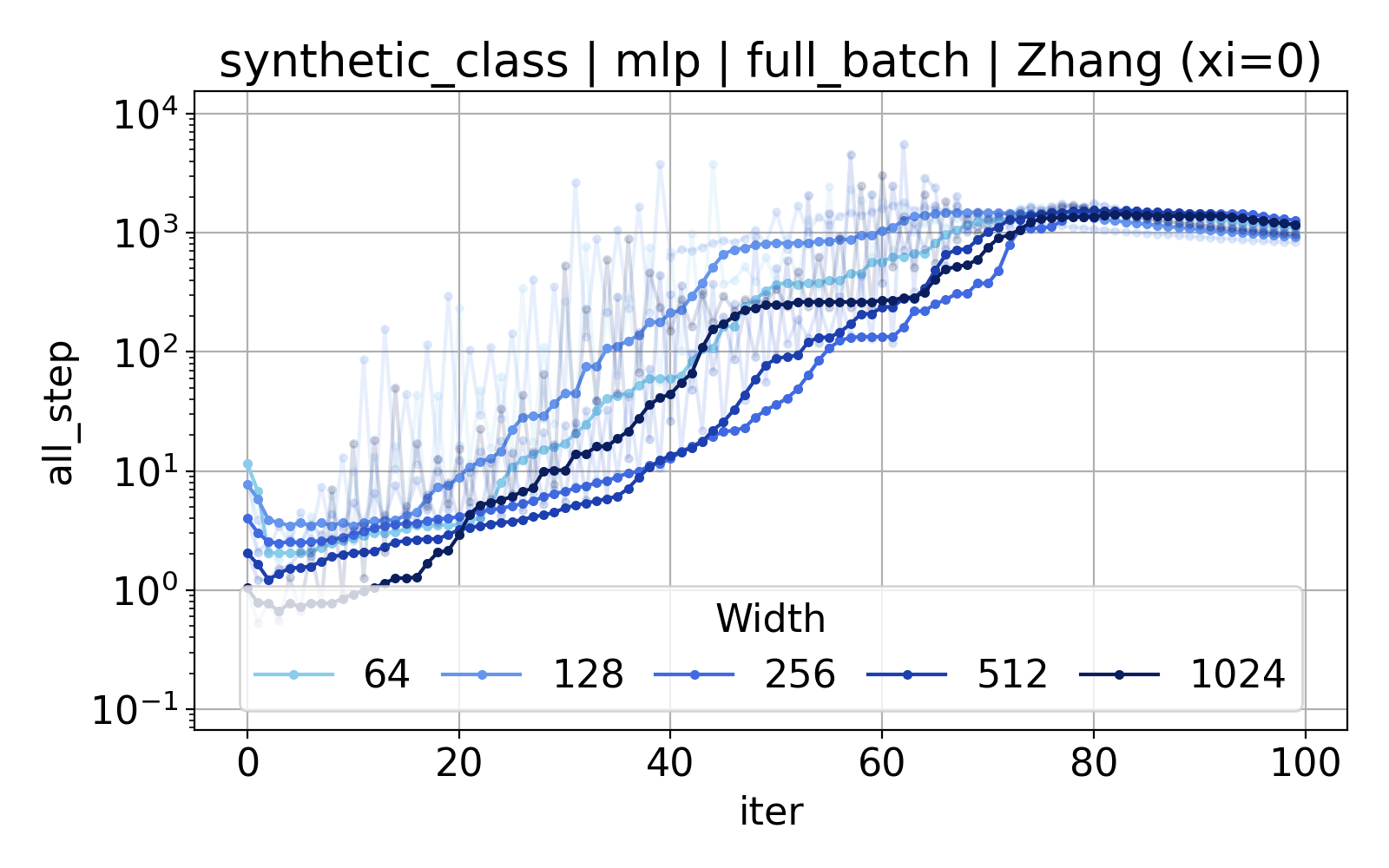}
    \includegraphics[width=0.28\linewidth]{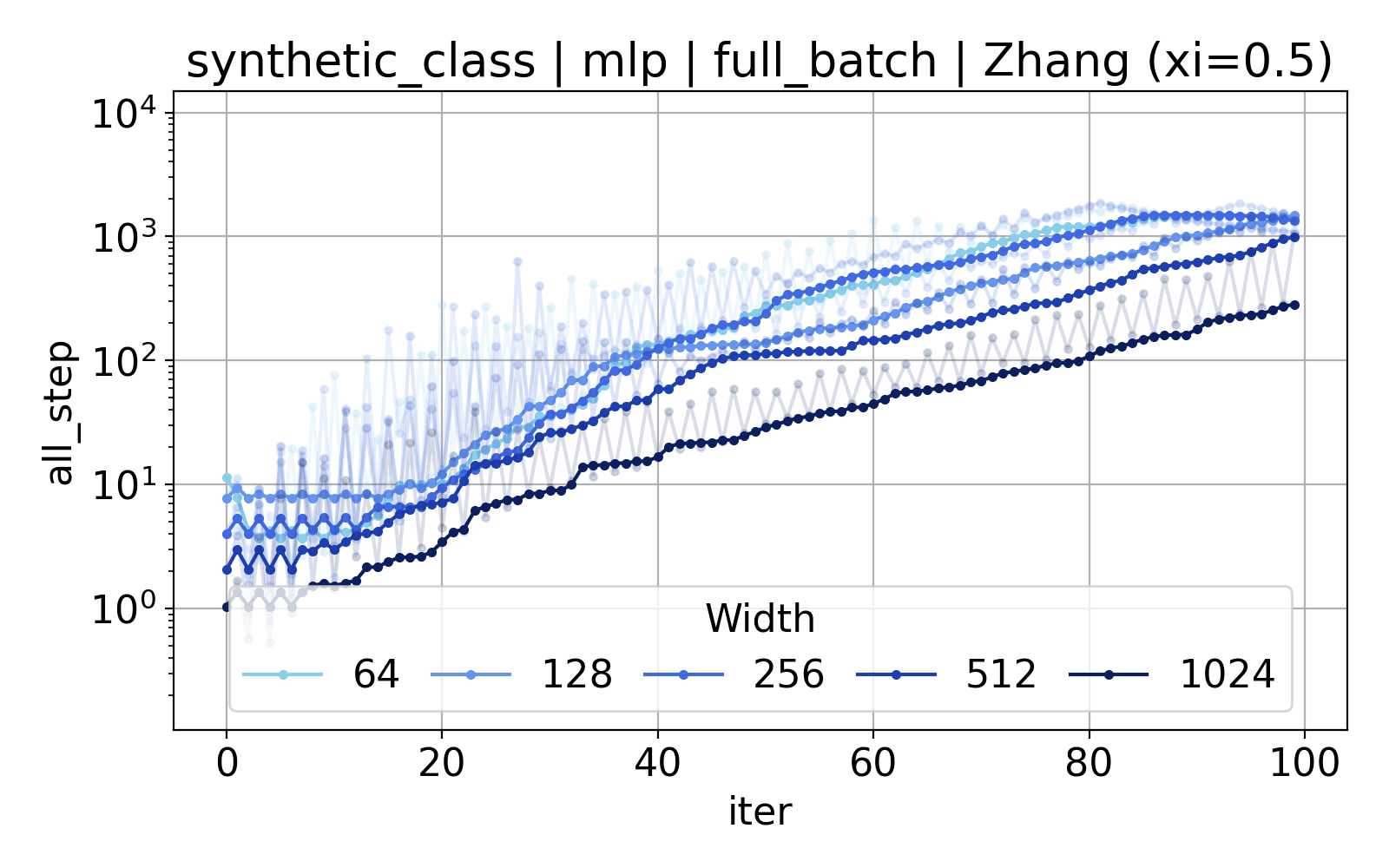}
    \includegraphics[width=0.28\linewidth]{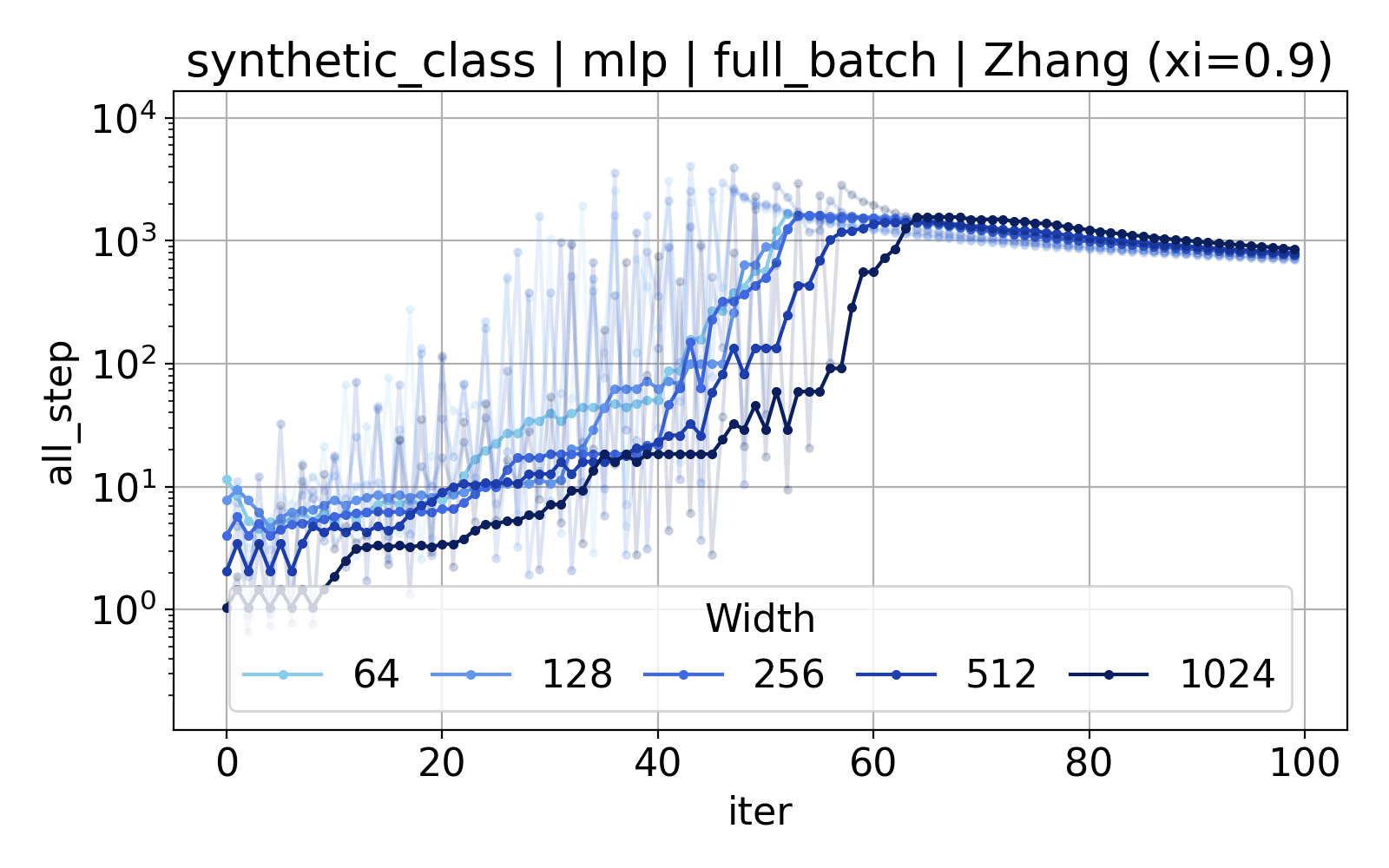}

    \includegraphics[width=0.28\linewidth]{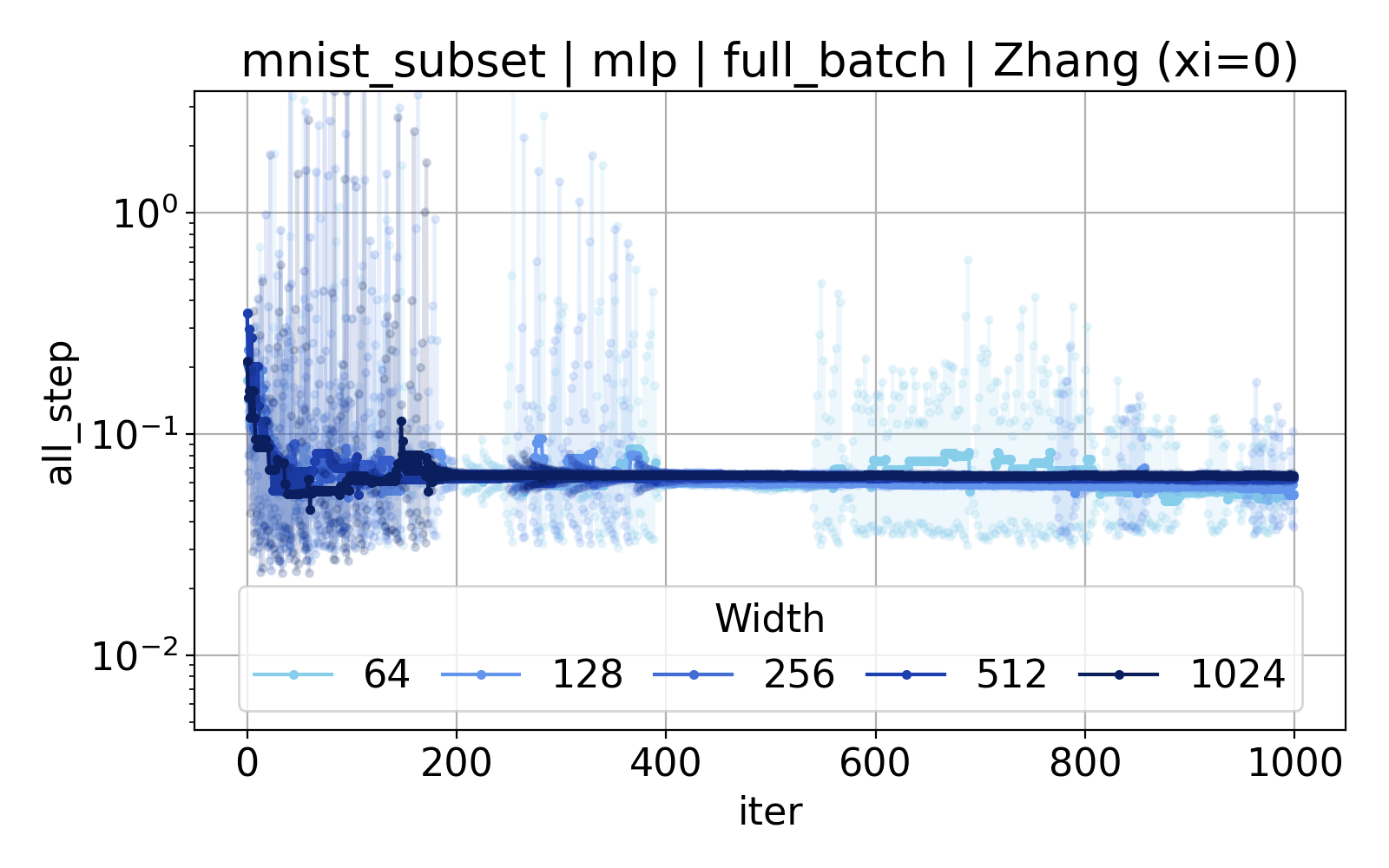}
    \includegraphics[width=0.28\linewidth]{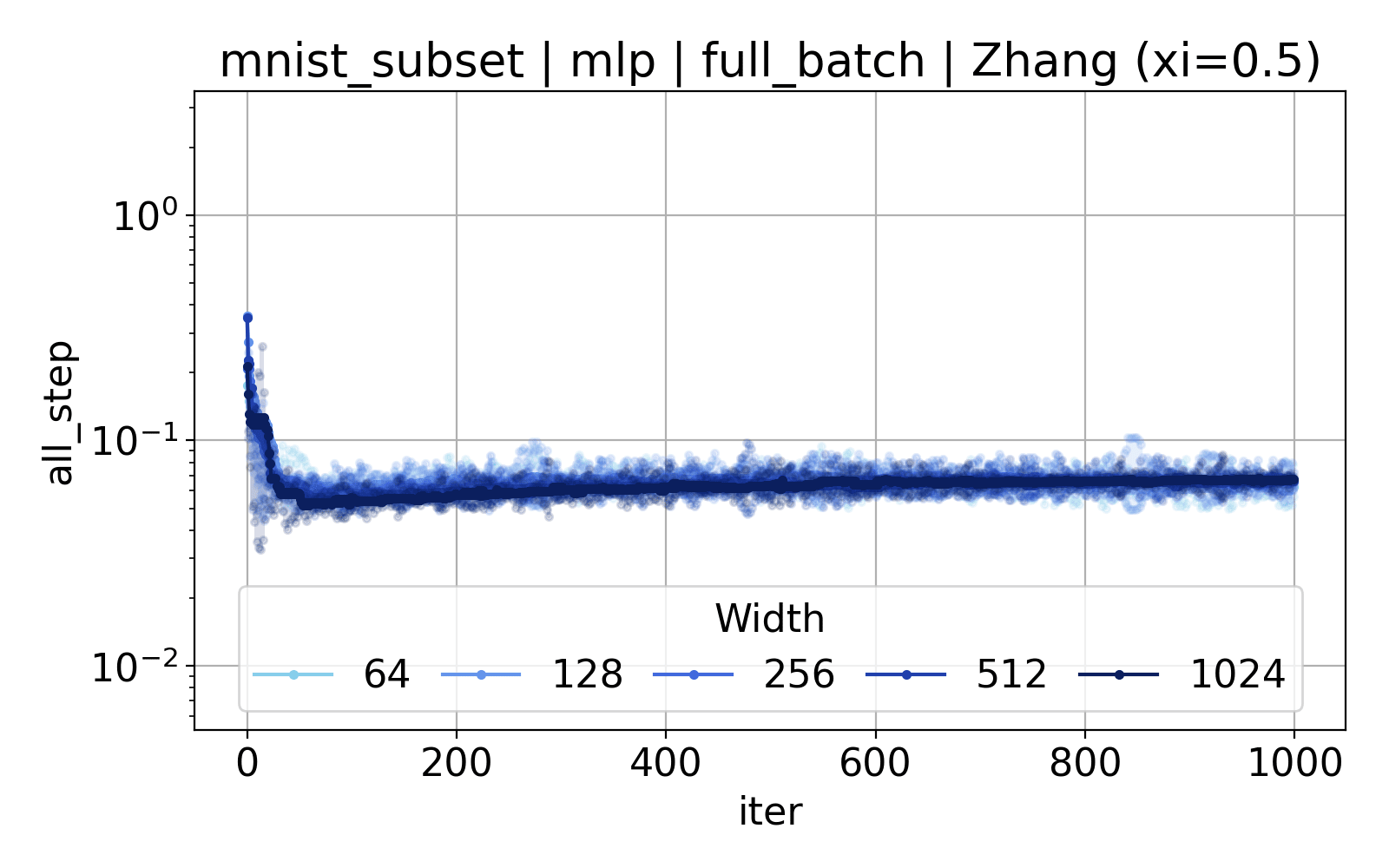}
    \includegraphics[width=0.28\linewidth]{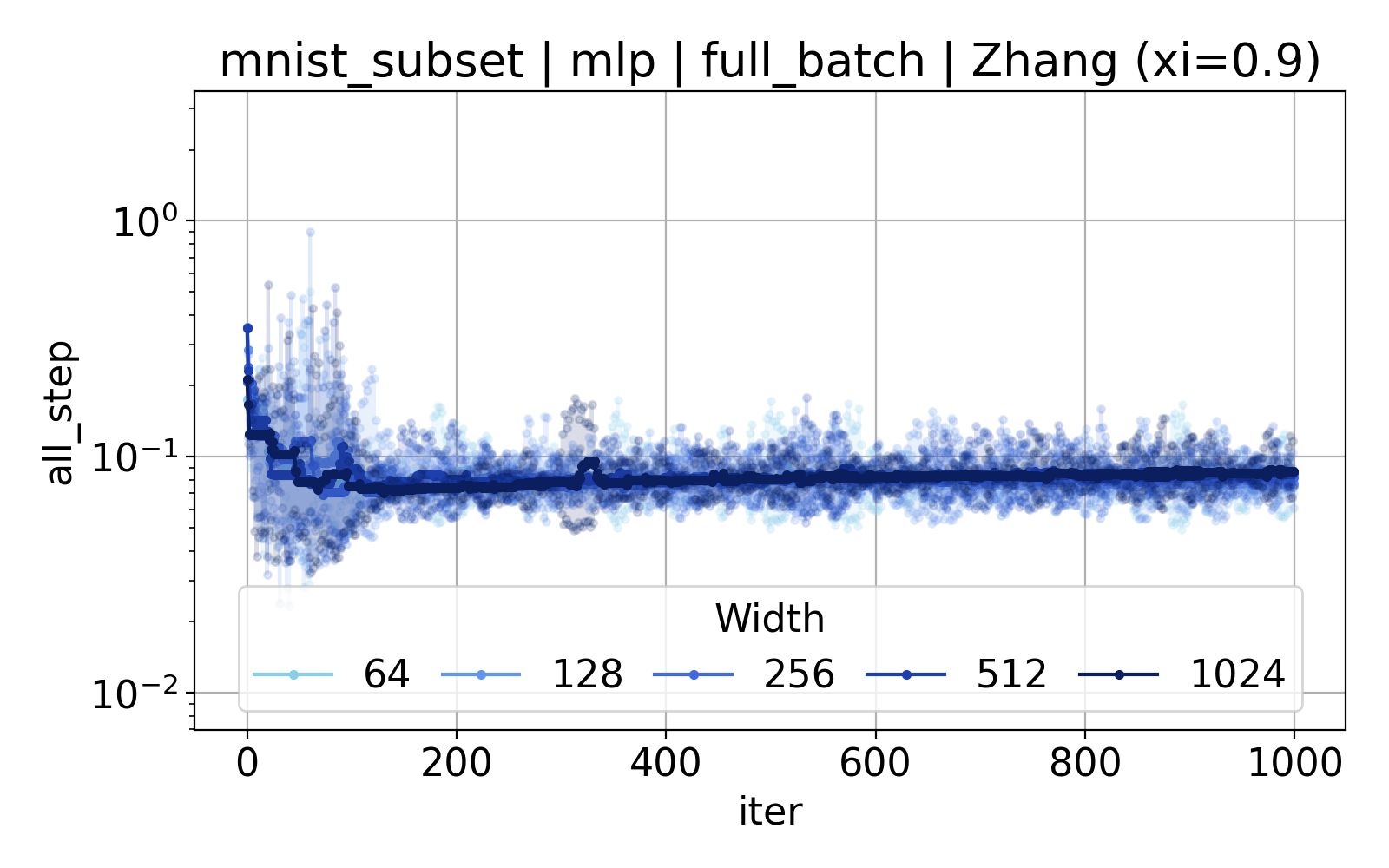}

    \includegraphics[width=0.28\linewidth]{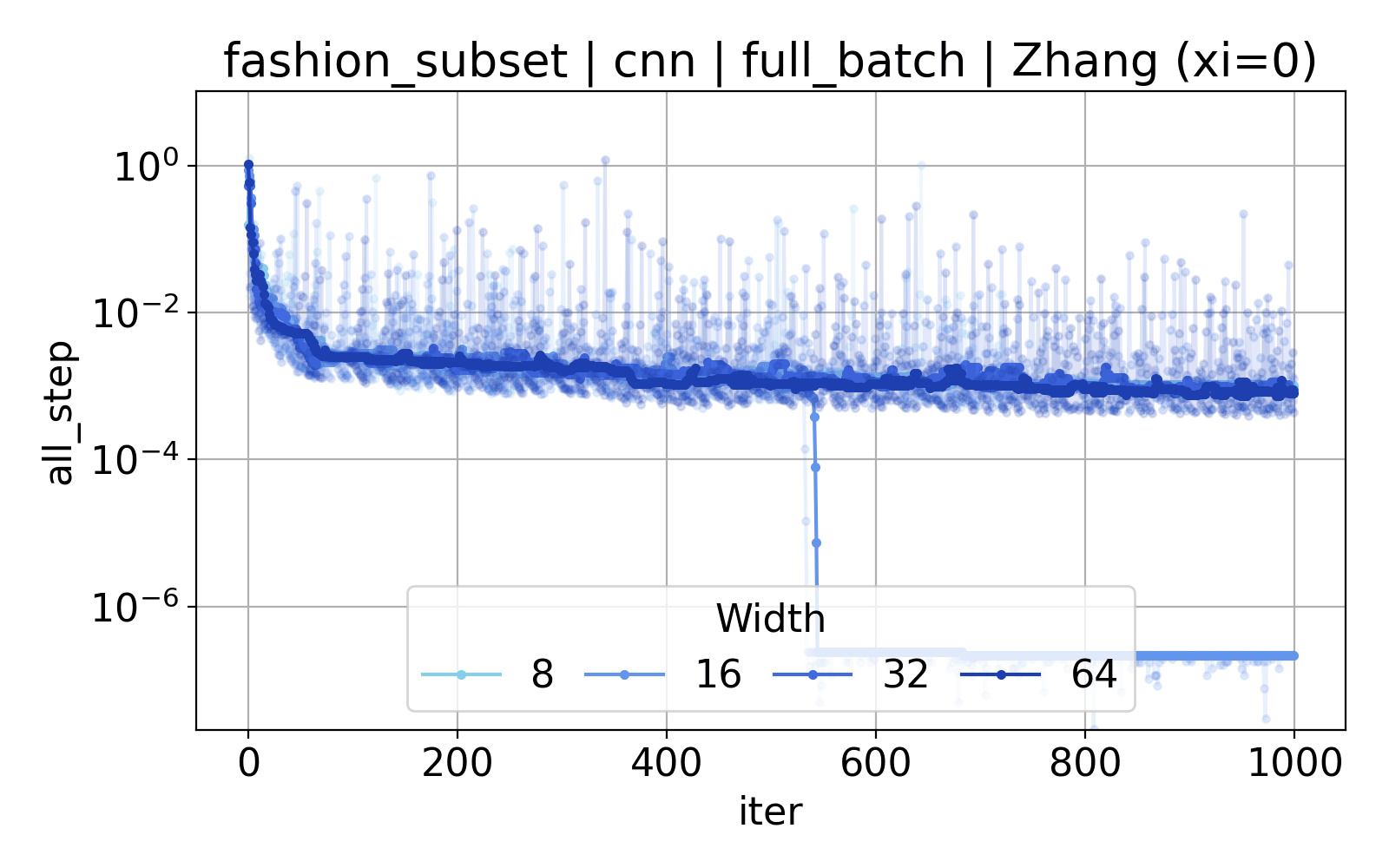}
    \includegraphics[width=0.28\linewidth]{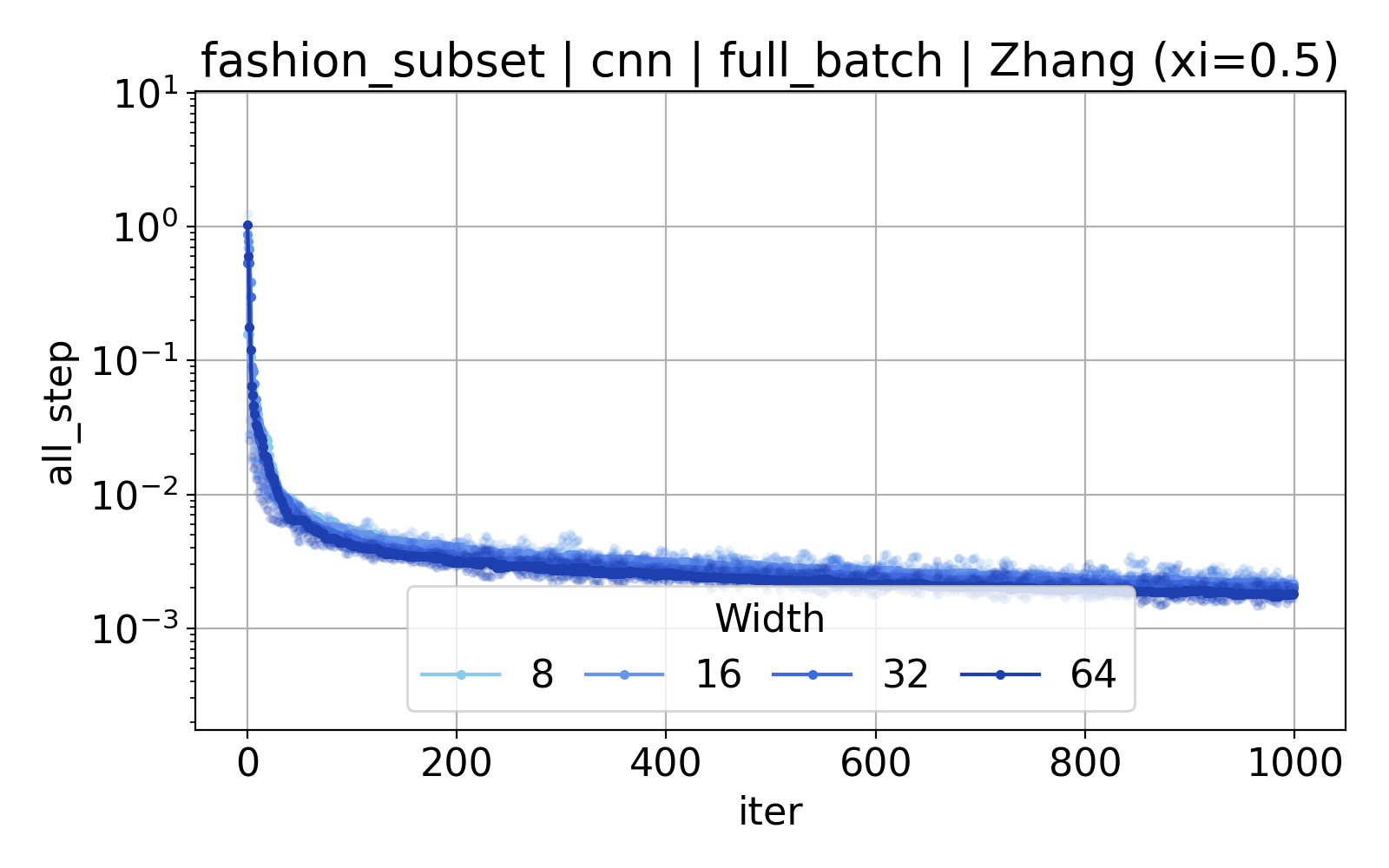}
    \includegraphics[width=0.28\linewidth]{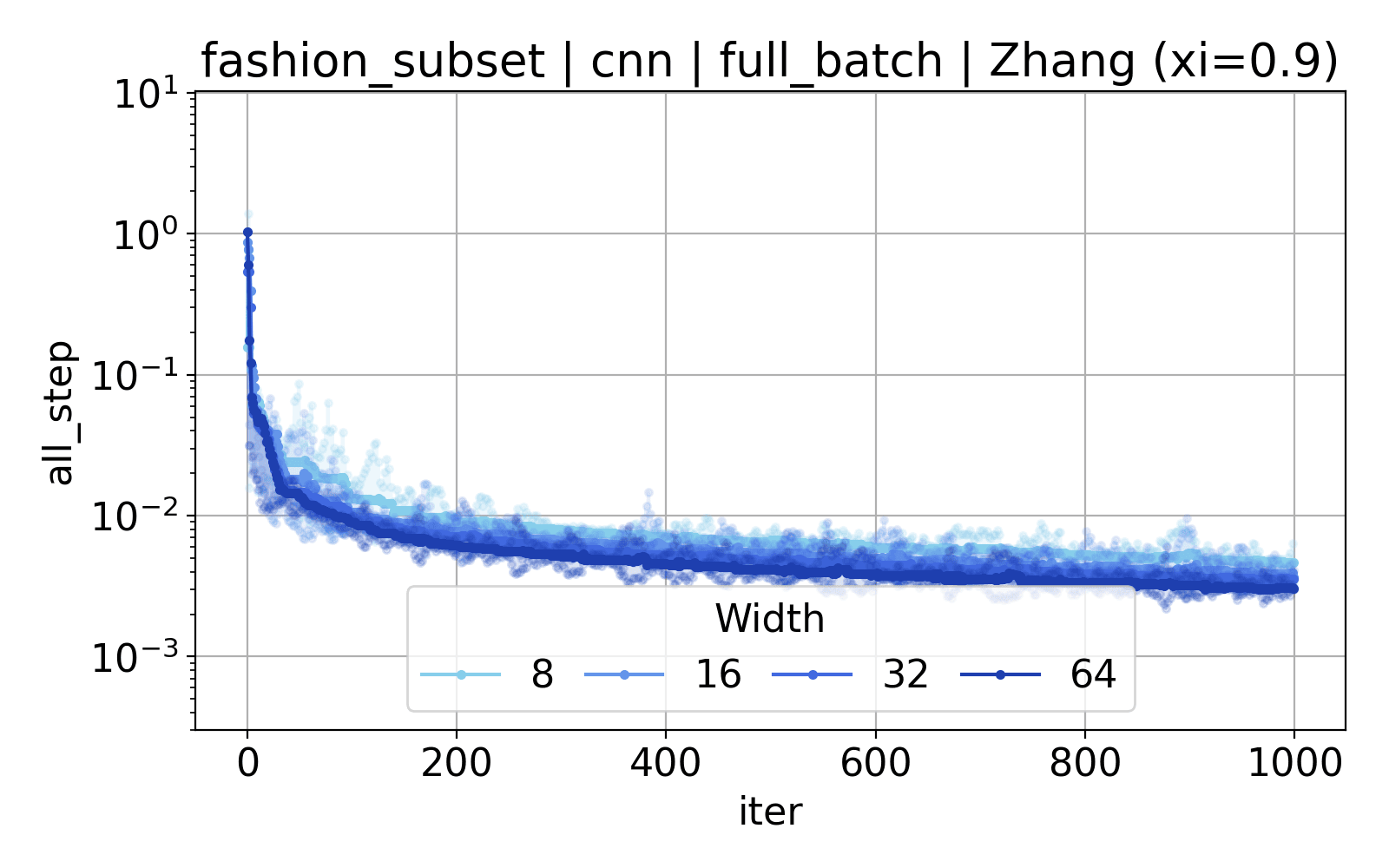}
    \caption{Accepted step sizes using monotone (first column) and nonmonotone (other columns) line search on deterministic problems considering different model width.}
    \label{fig:width_full_batch_noise}
\end{figure}

\begin{figure}[h!]
    \centering
    \includegraphics[width=0.28\linewidth]{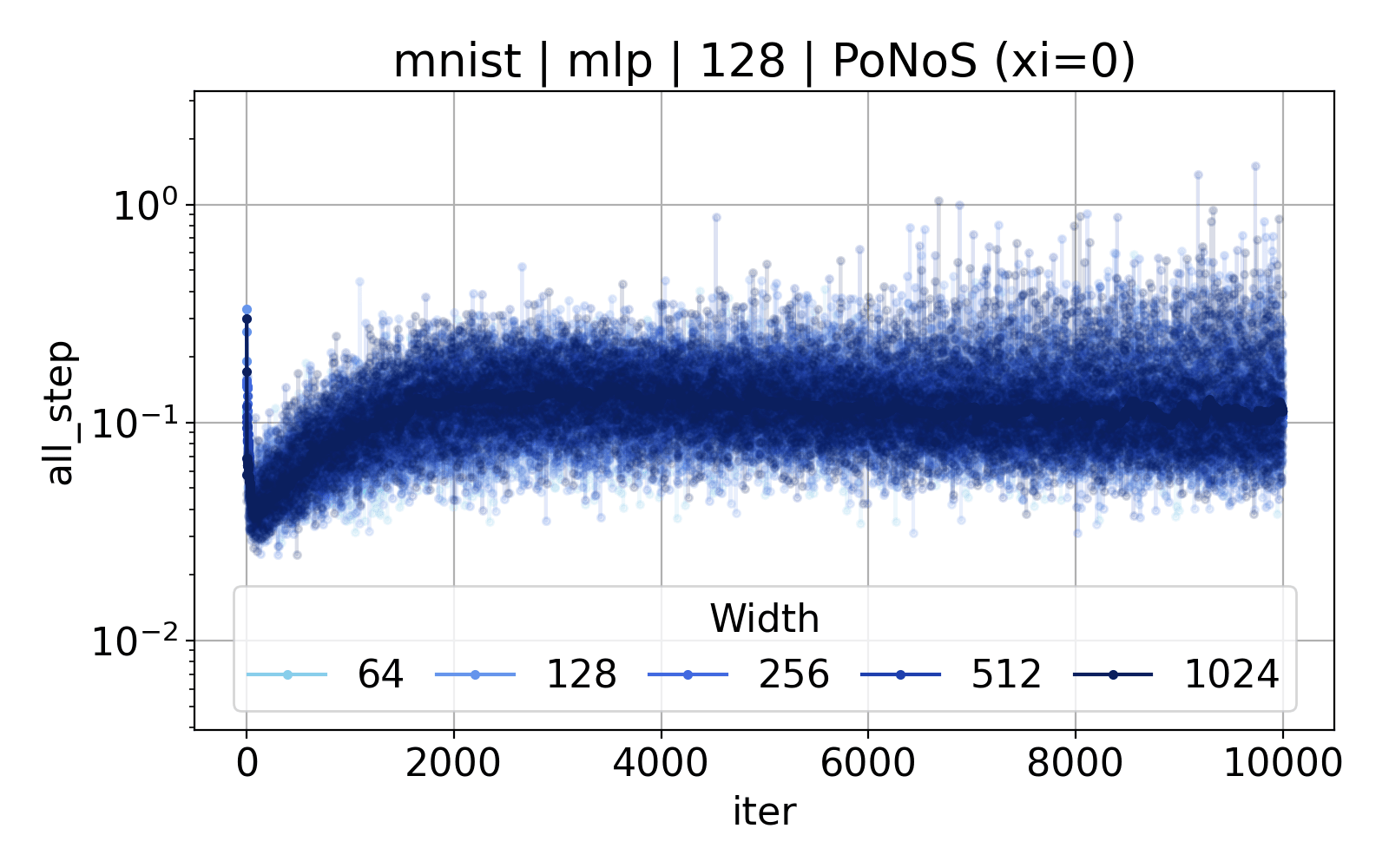}
    \includegraphics[width=0.28\linewidth]{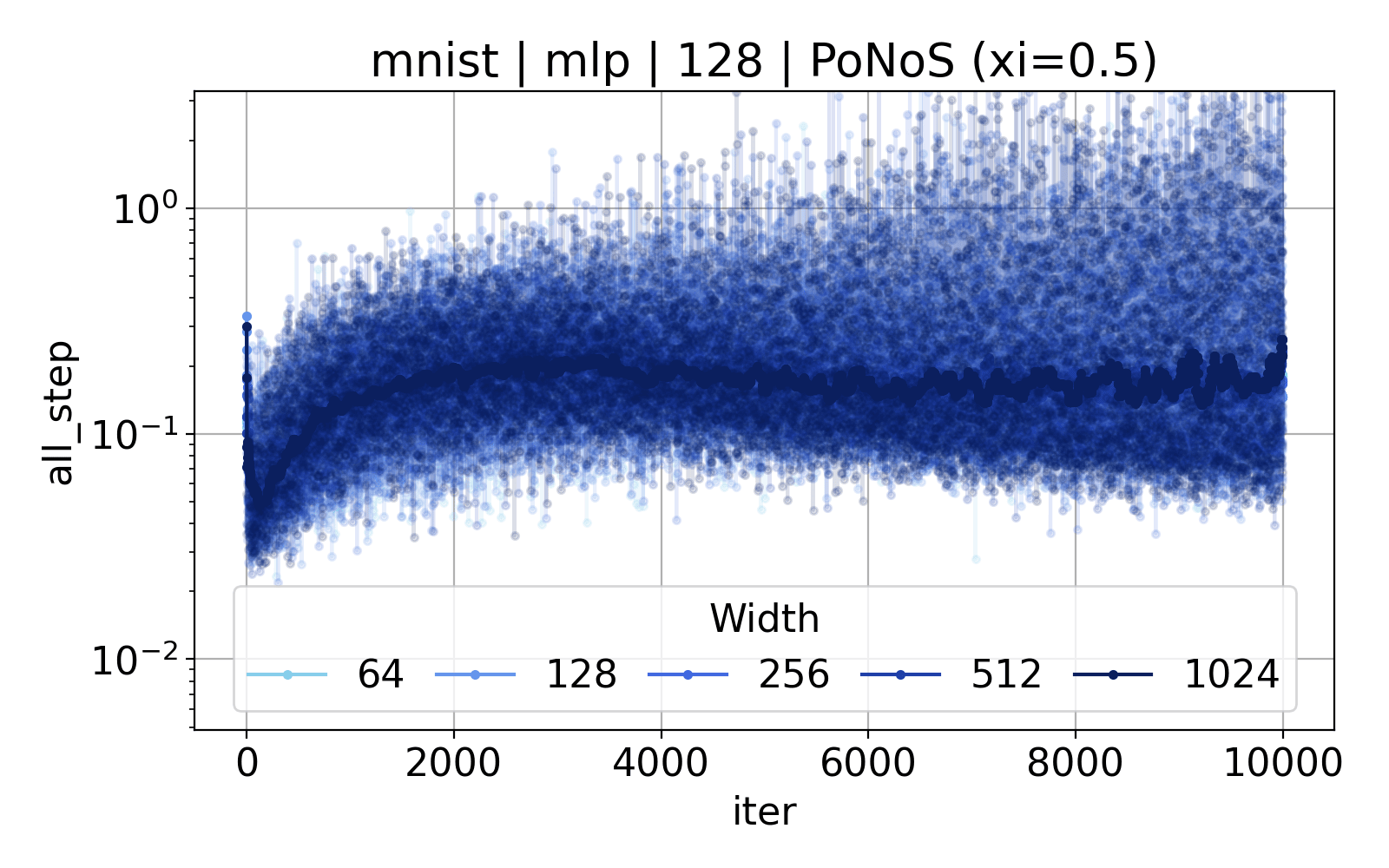}
    \includegraphics[width=0.28\linewidth]{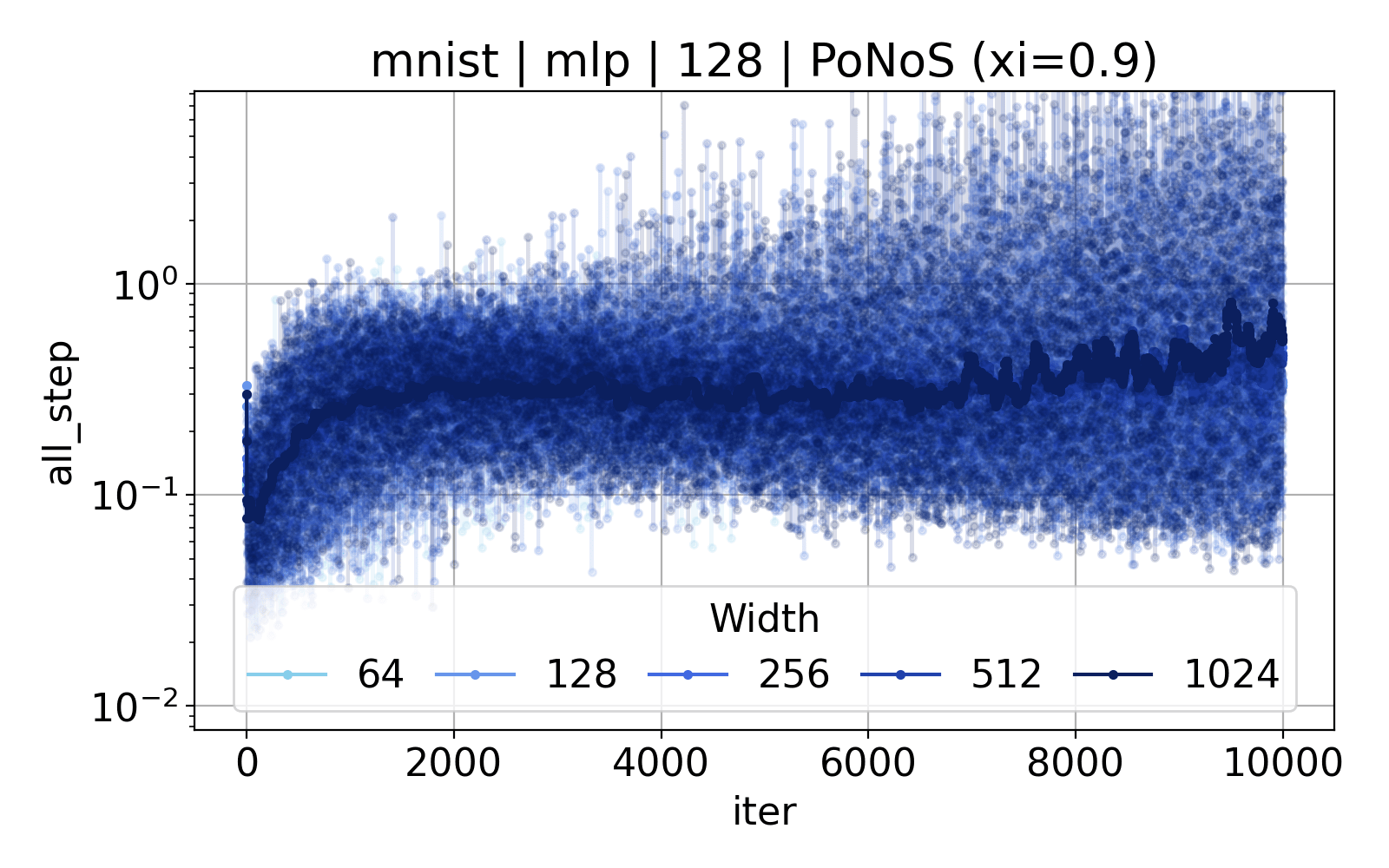}

    \includegraphics[width=0.28\linewidth]{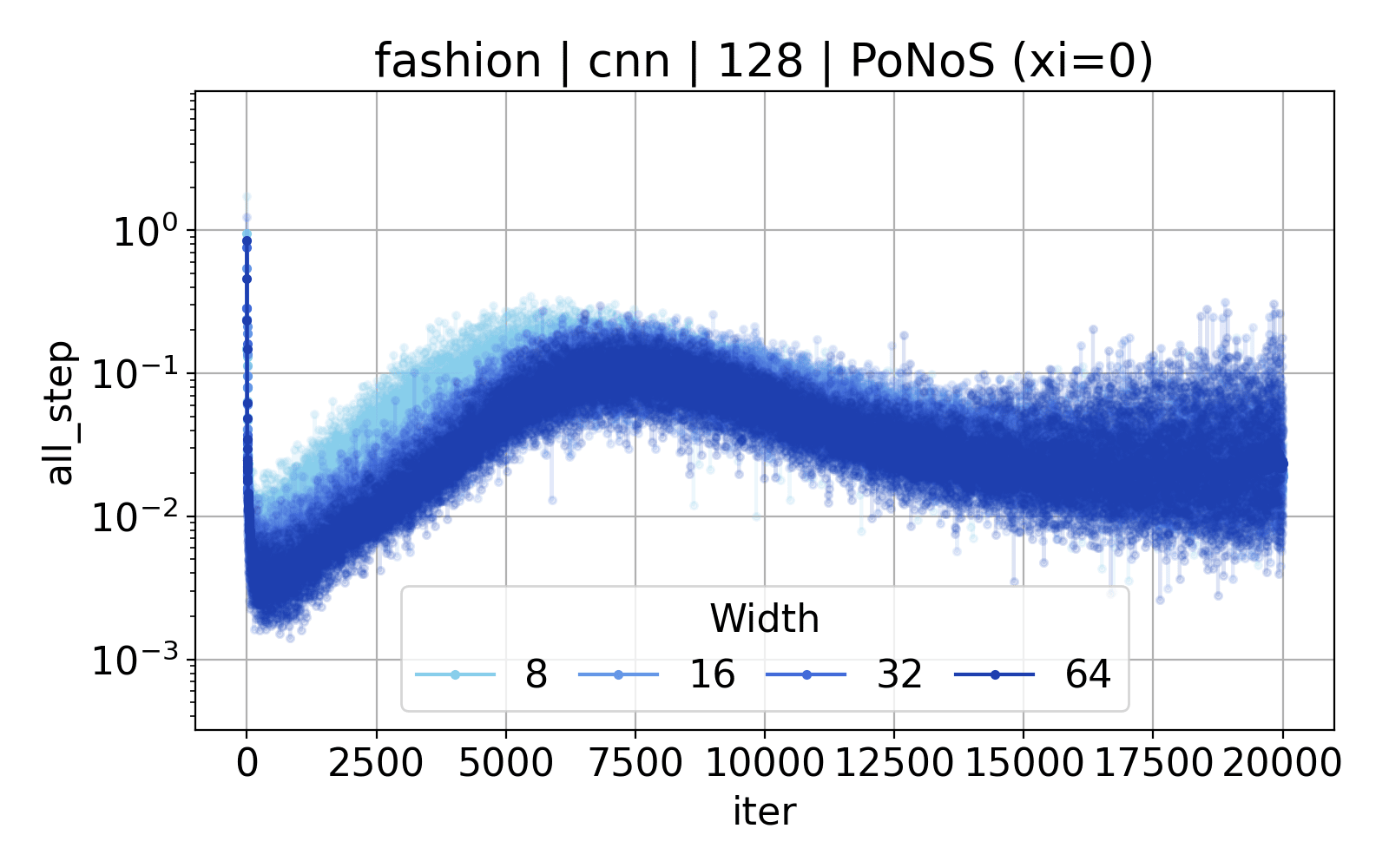}
    \includegraphics[width=0.28\linewidth]{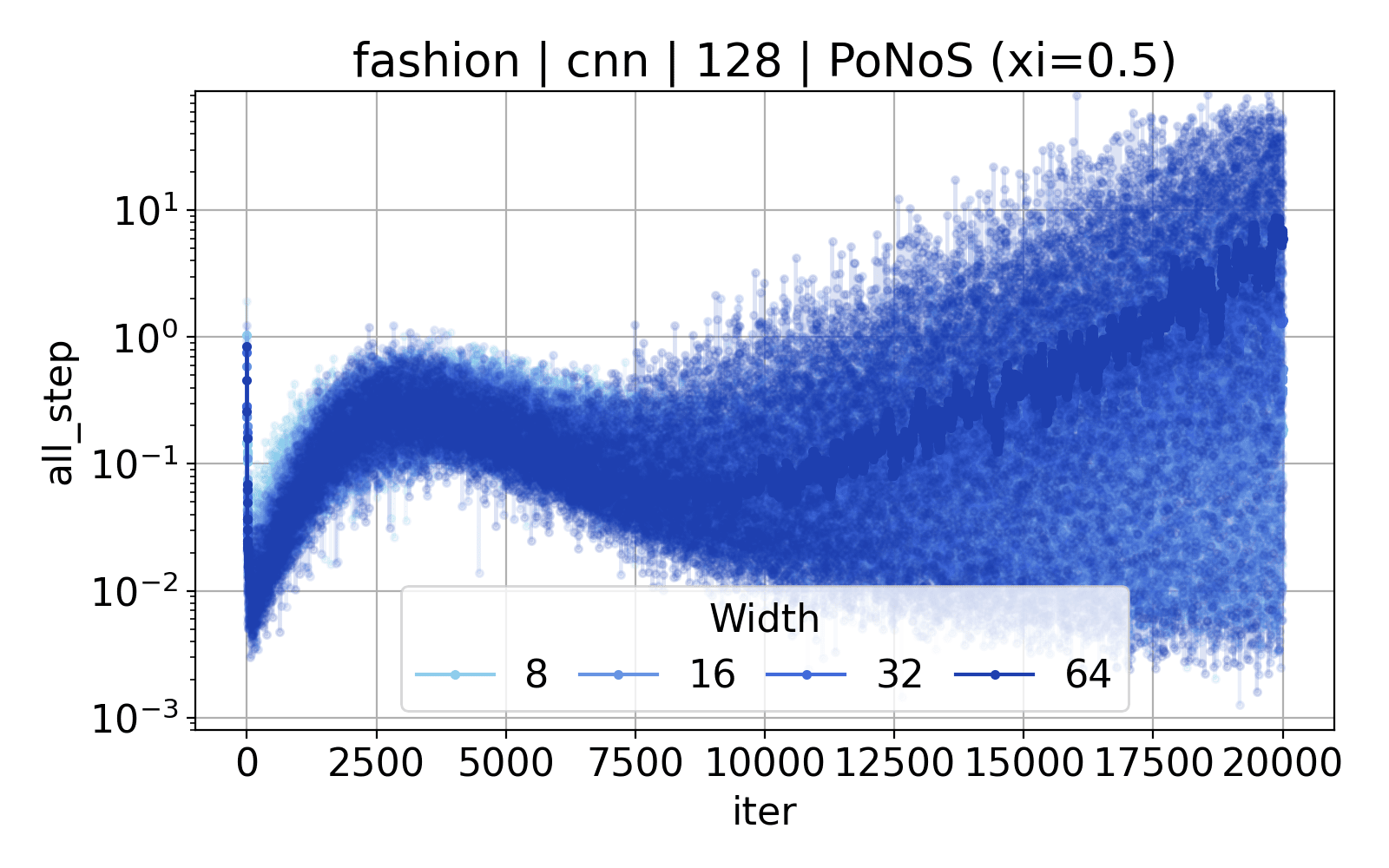}
    \includegraphics[width=0.28\linewidth]{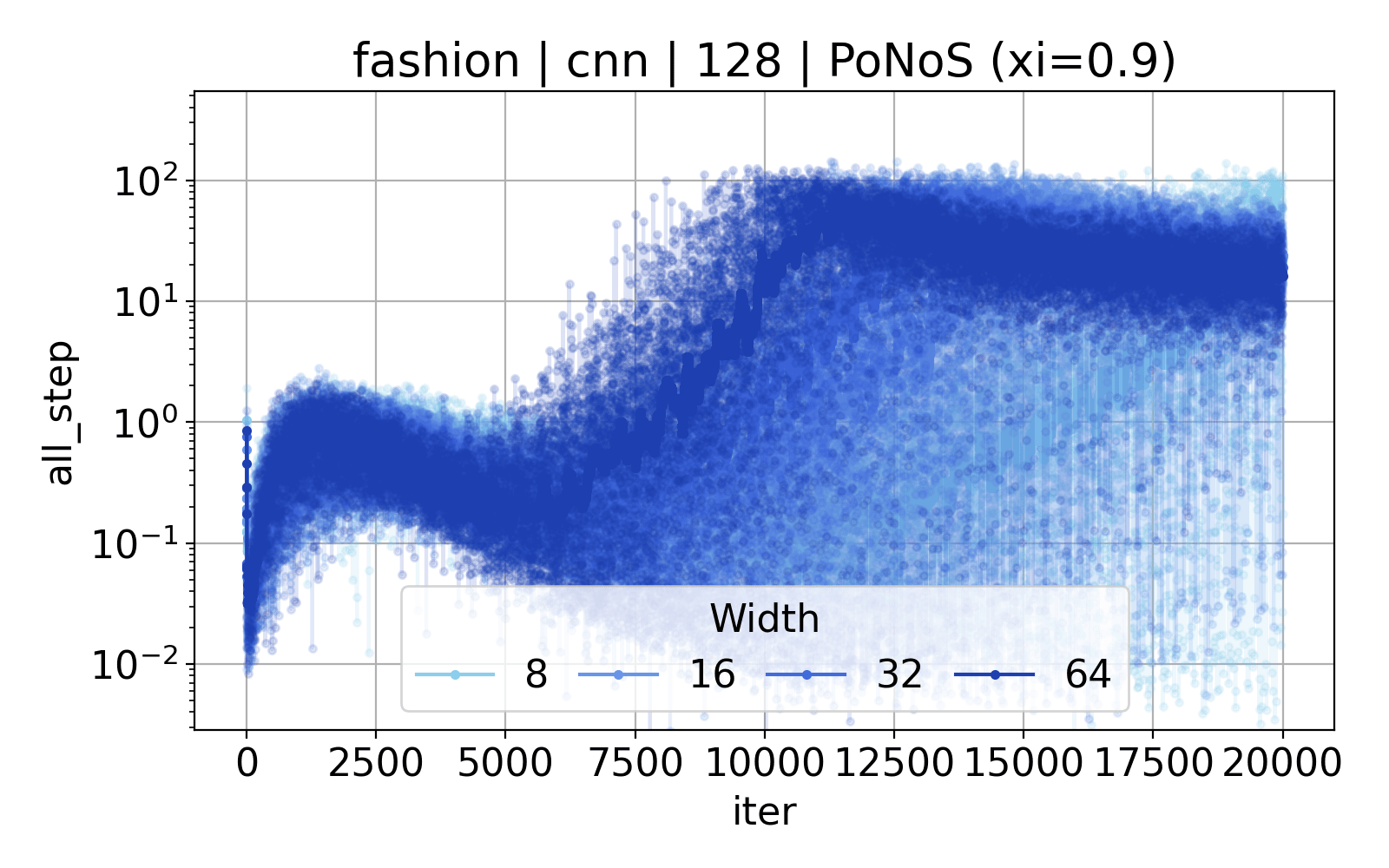}
    \caption{Accepted step sizes using monotone (first column) and nonmonotone (other columns) line search on stochastic problems considering different model width.}
    \label{fig:width_mini_batch_noise}
\end{figure}

\newpage

\section{Line-searched step sizes with the Maximal Update Parameterization}
\label{app:mup_exp}
\begin{figure}[h!]
    \centering
    \includegraphics[width=0.28\linewidth]{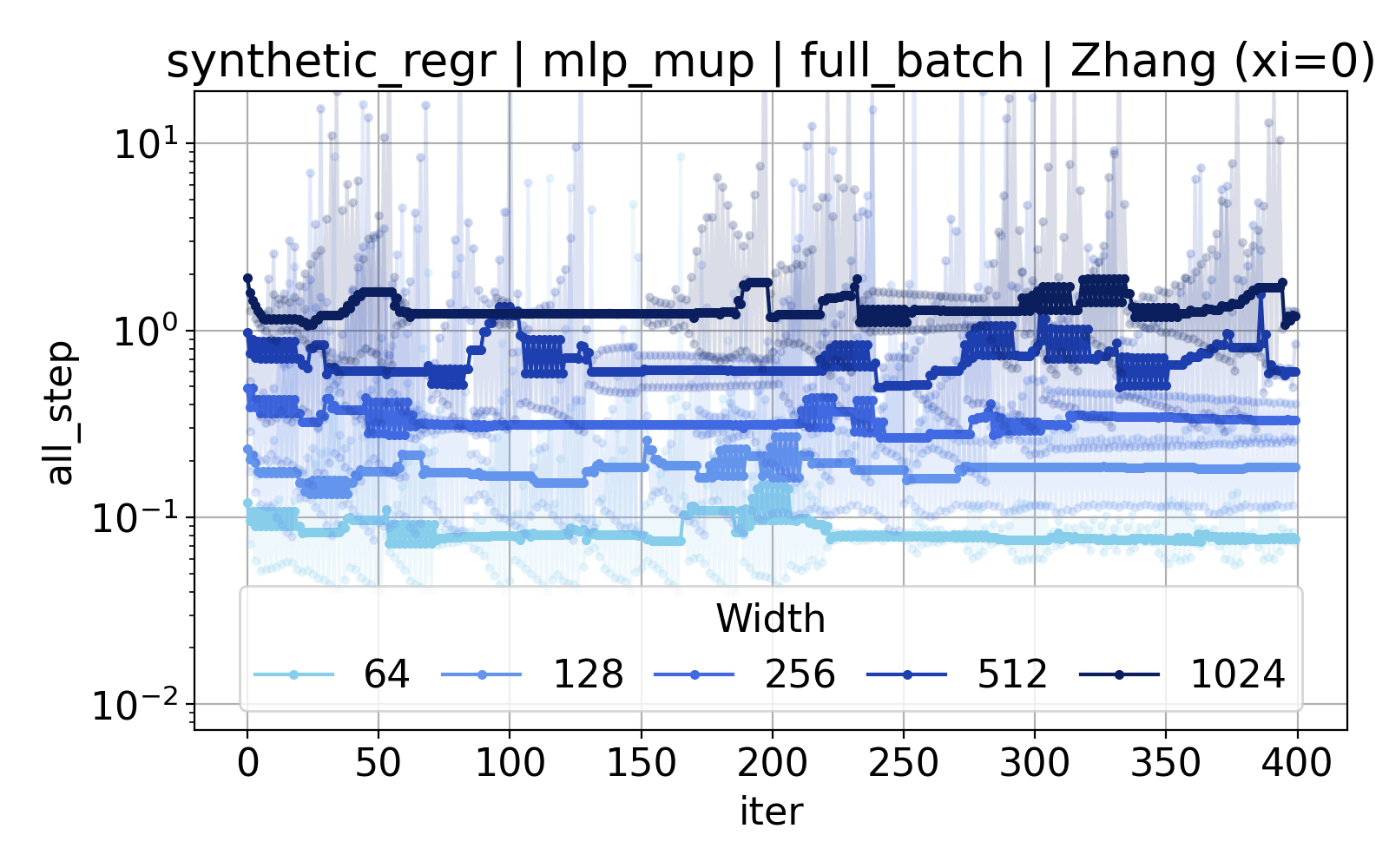}
    \includegraphics[width=0.28\linewidth]{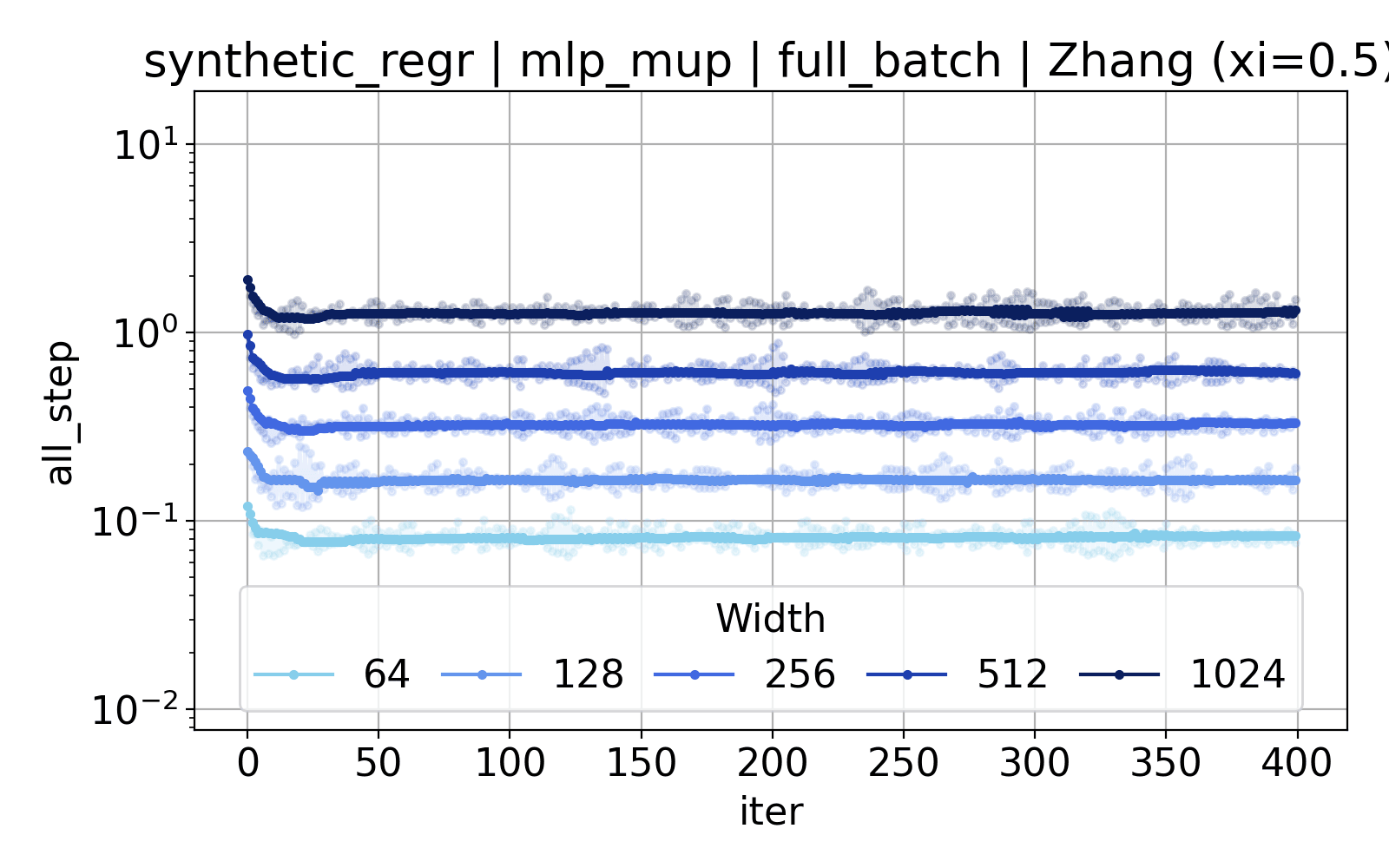}
    \includegraphics[width=0.28\linewidth]{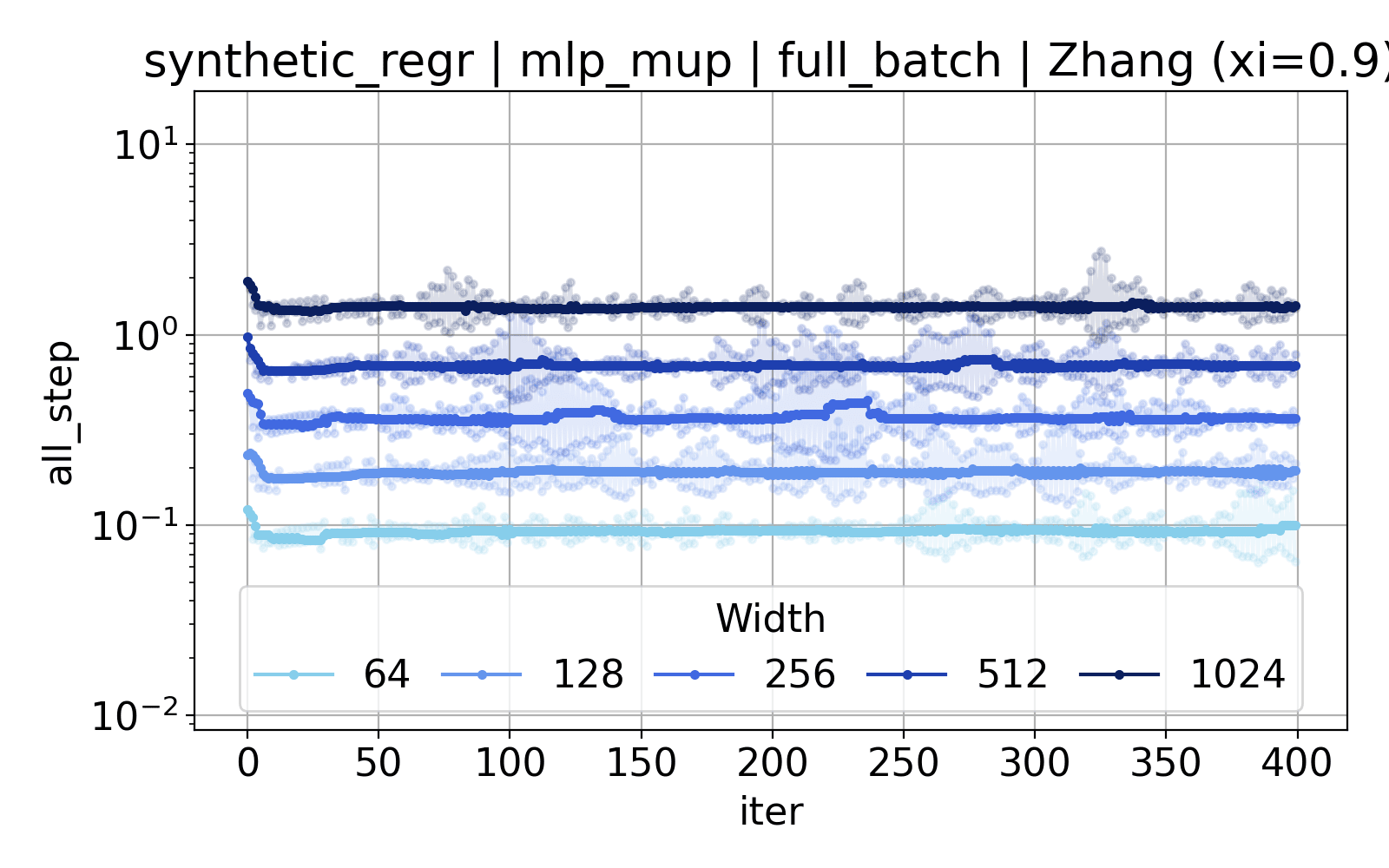}
    
    \includegraphics[width=0.28\linewidth]{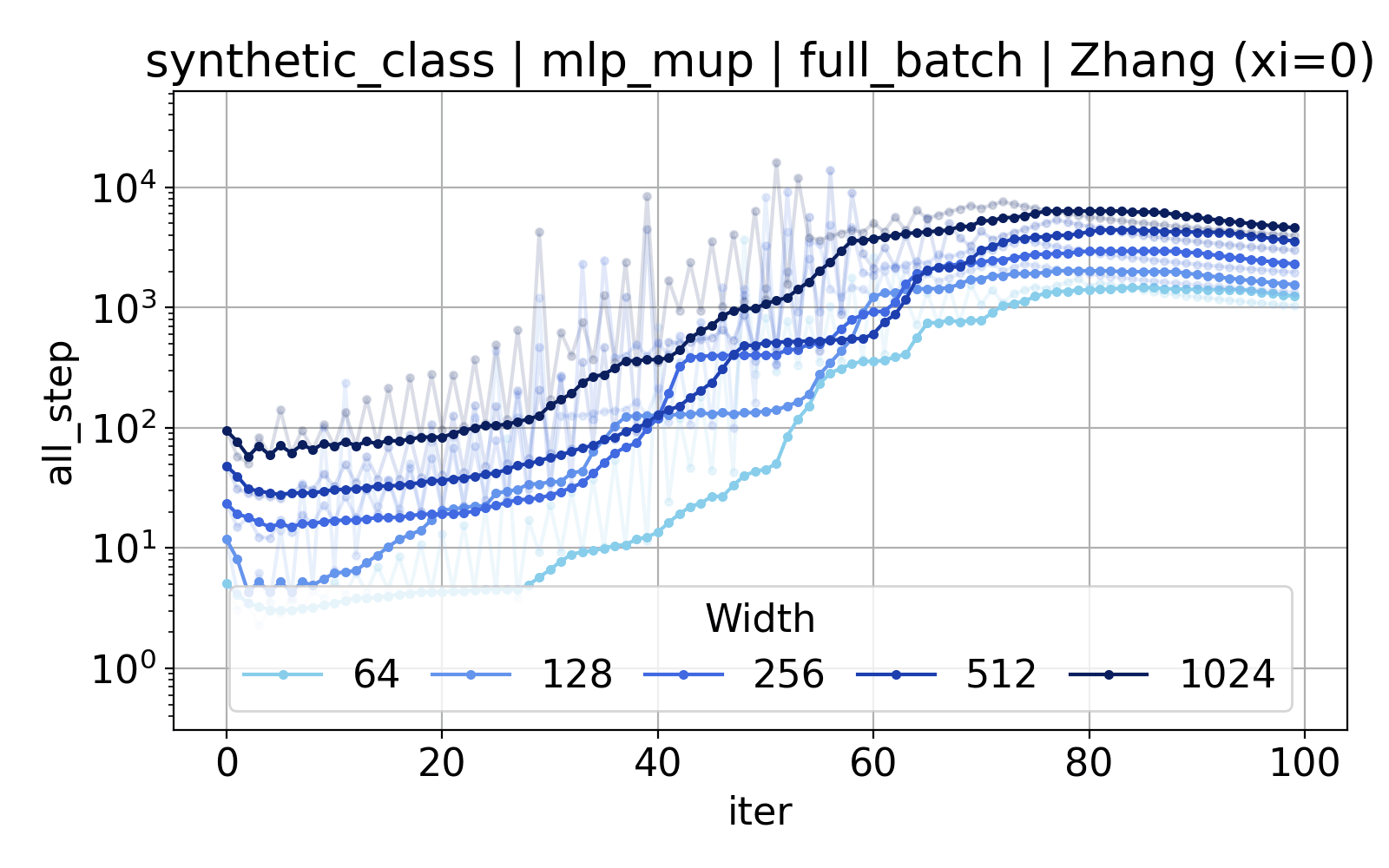}
    \includegraphics[width=0.28\linewidth]{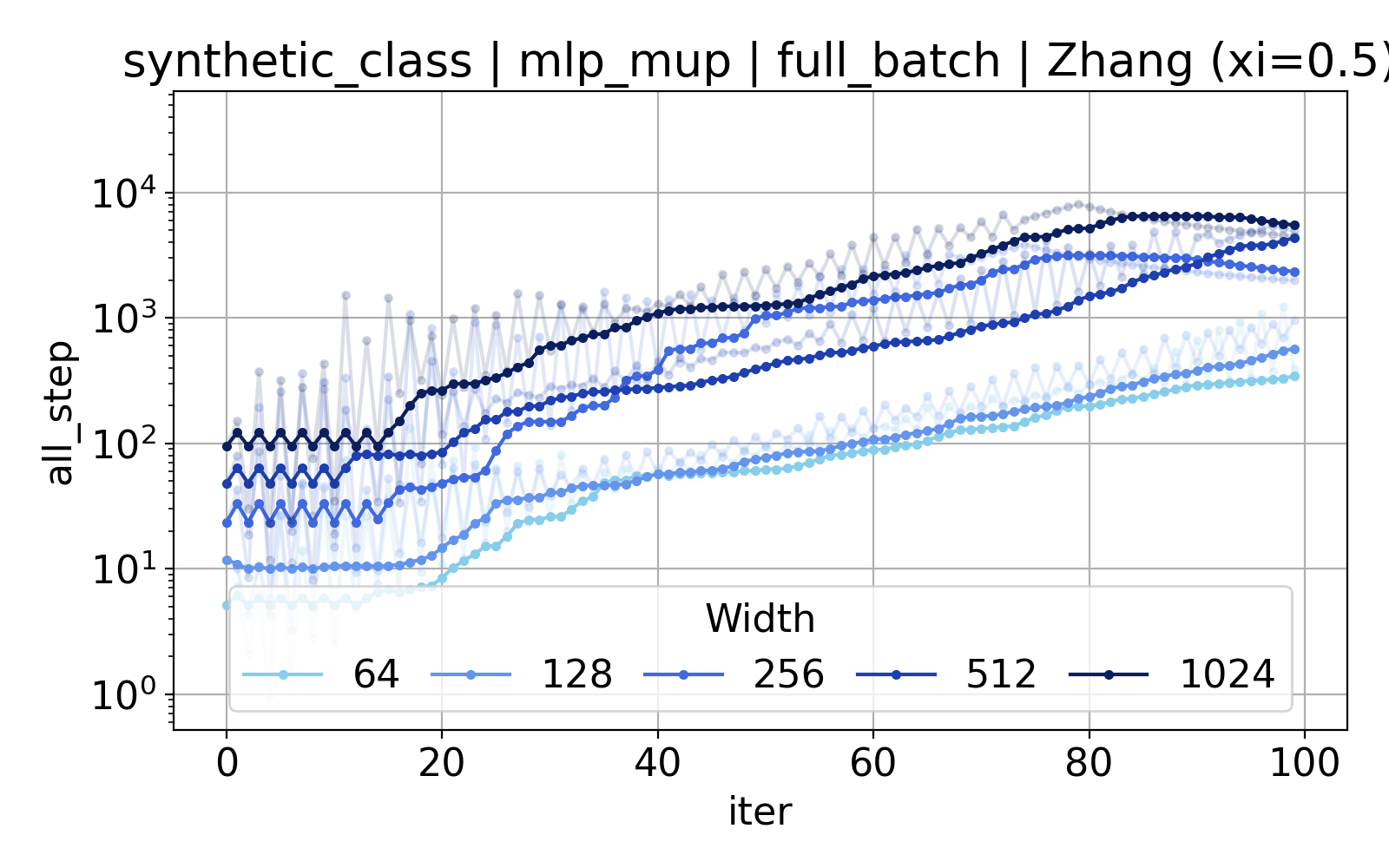}
    \includegraphics[width=0.28\linewidth]{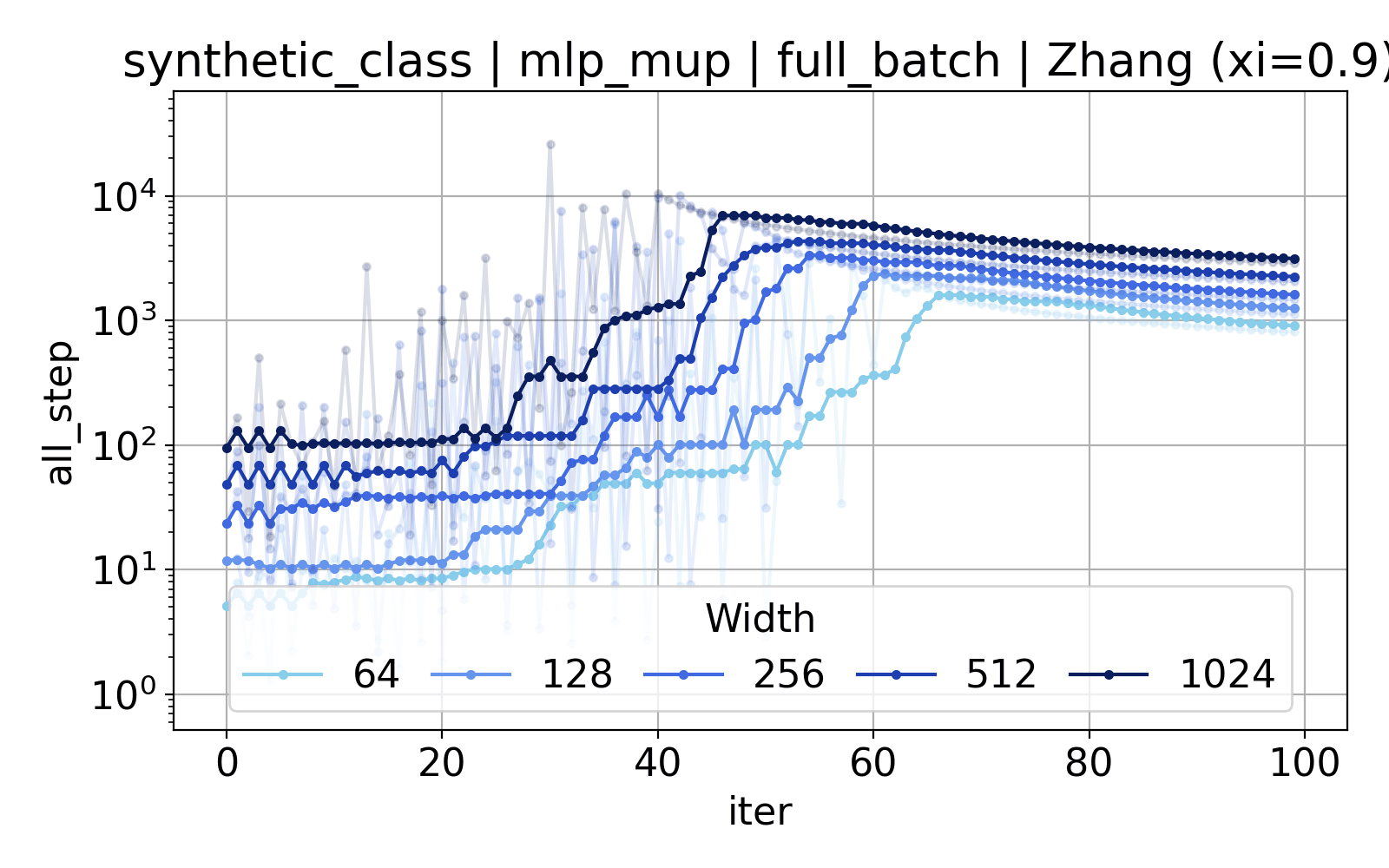}

    \includegraphics[width=0.28\linewidth]{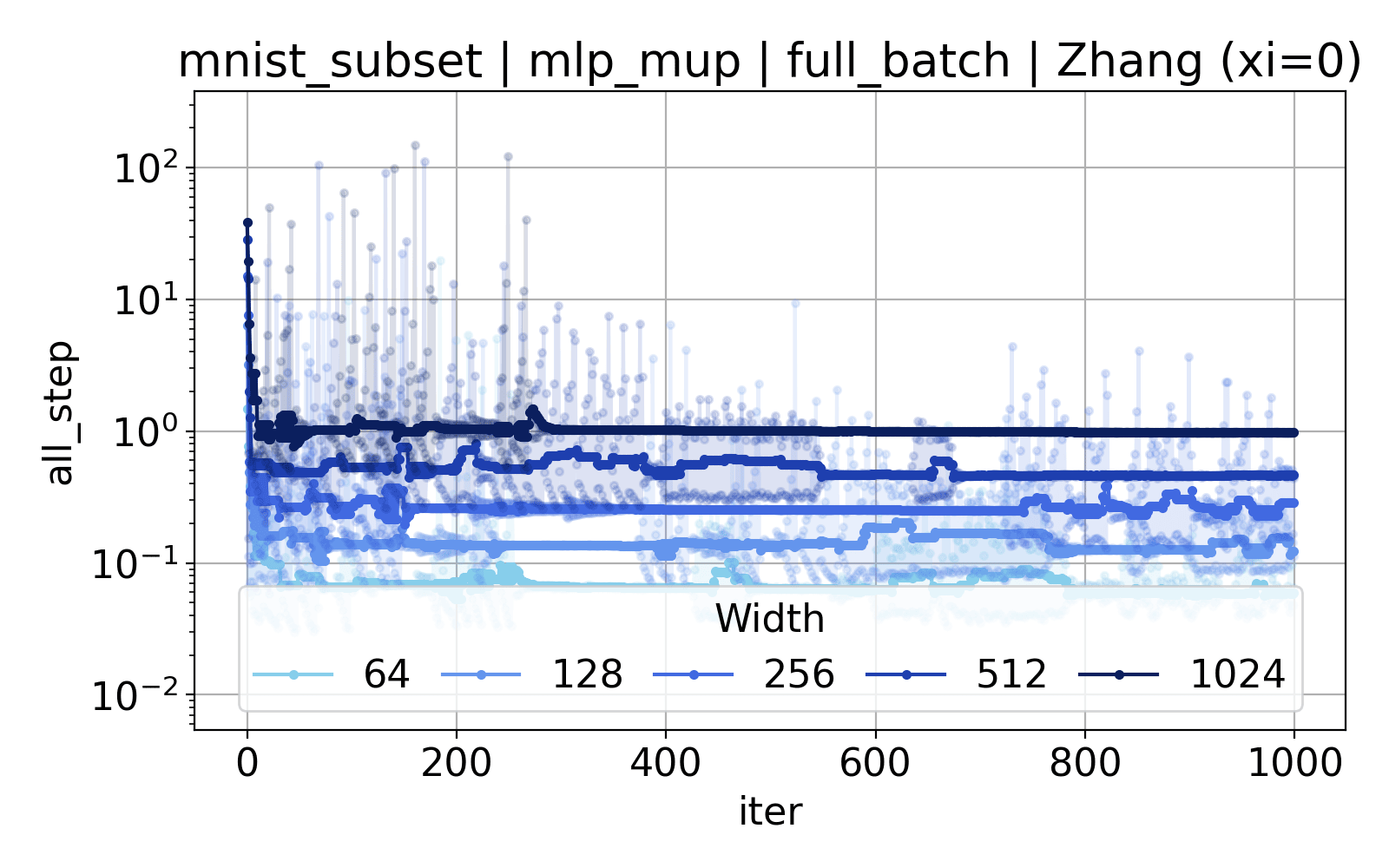}
    \includegraphics[width=0.28\linewidth]{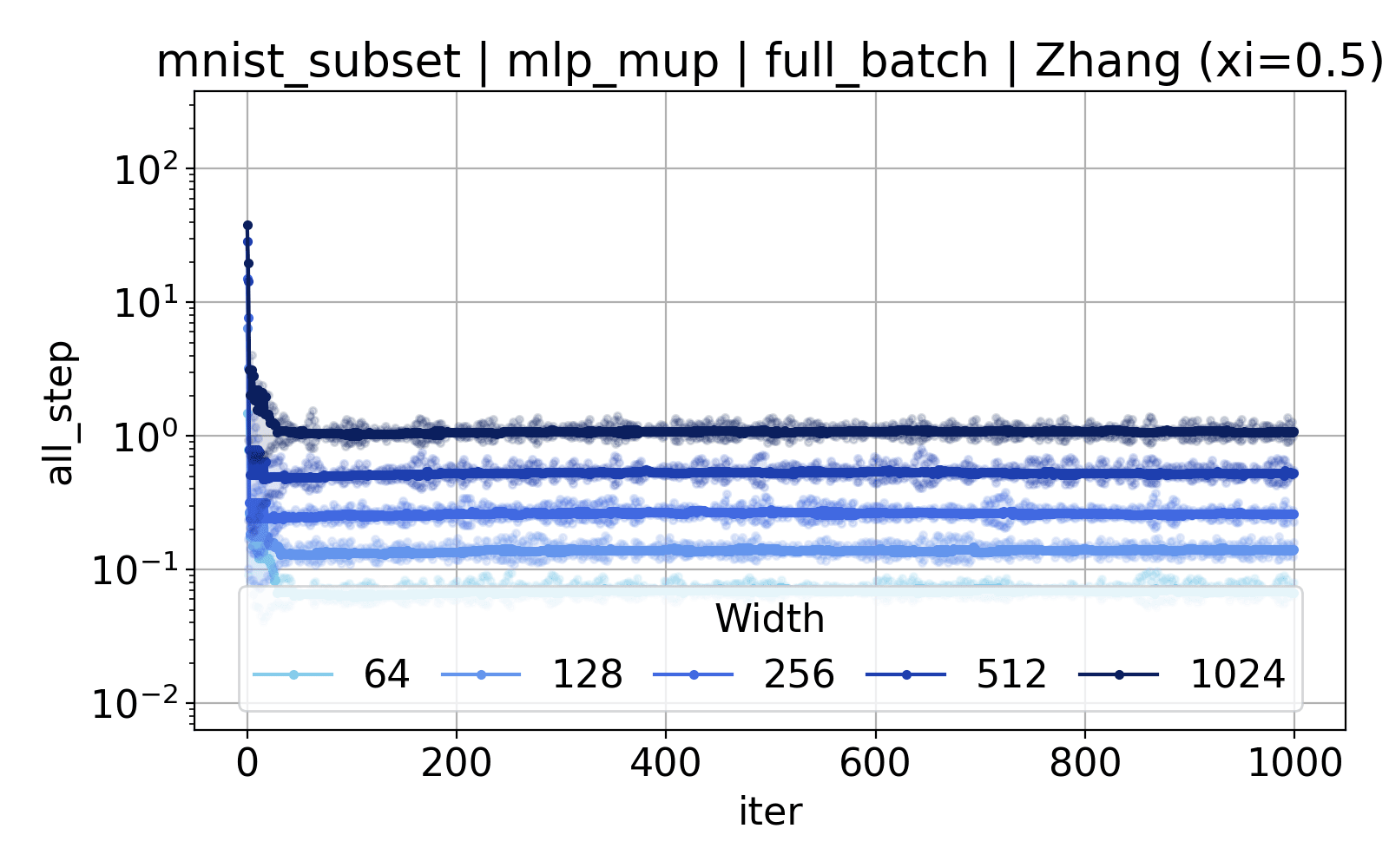}
    \includegraphics[width=0.28\linewidth]{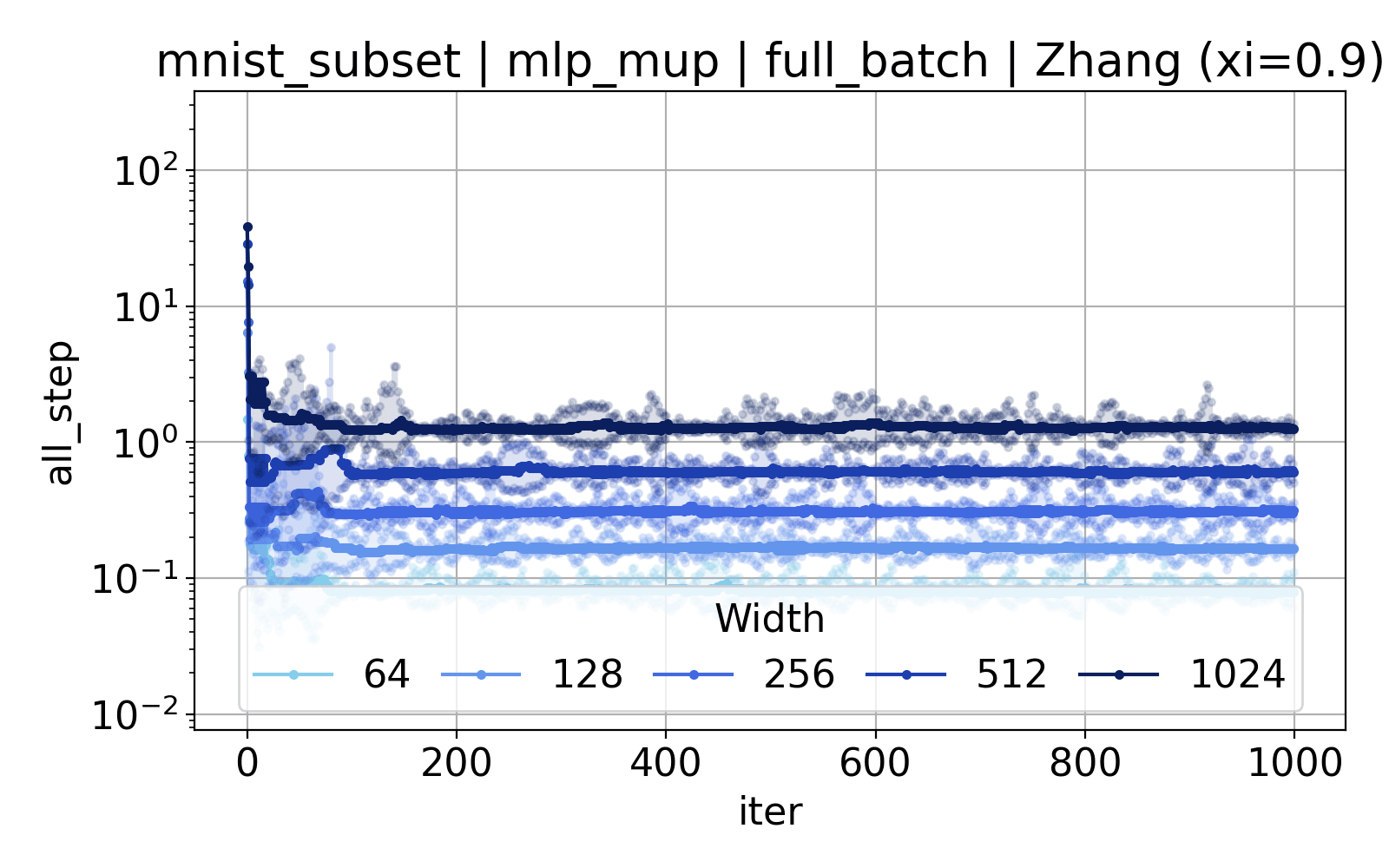}

    \includegraphics[width=0.28\linewidth]{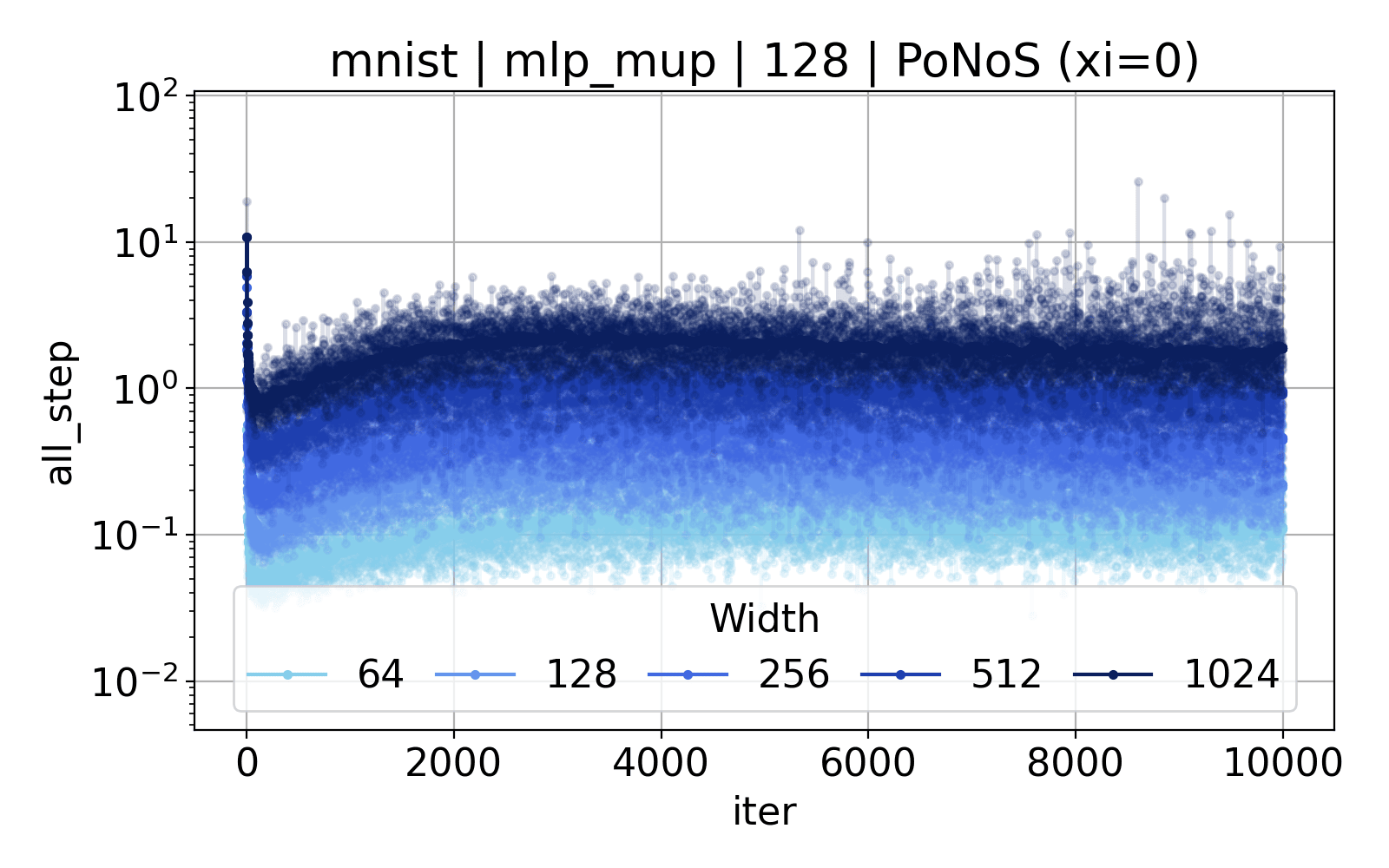}
    \includegraphics[width=0.28\linewidth]{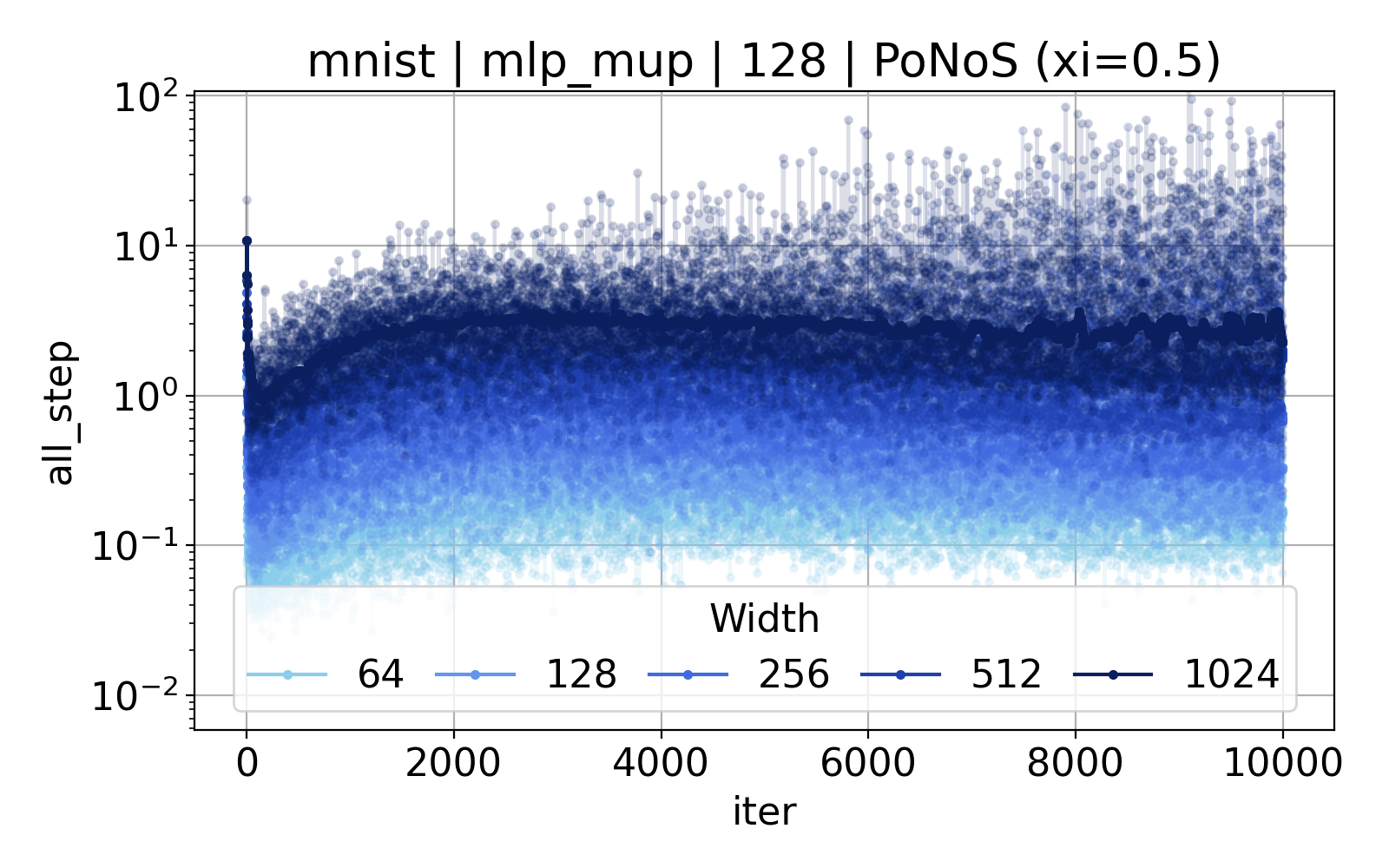}
    \includegraphics[width=0.28\linewidth]{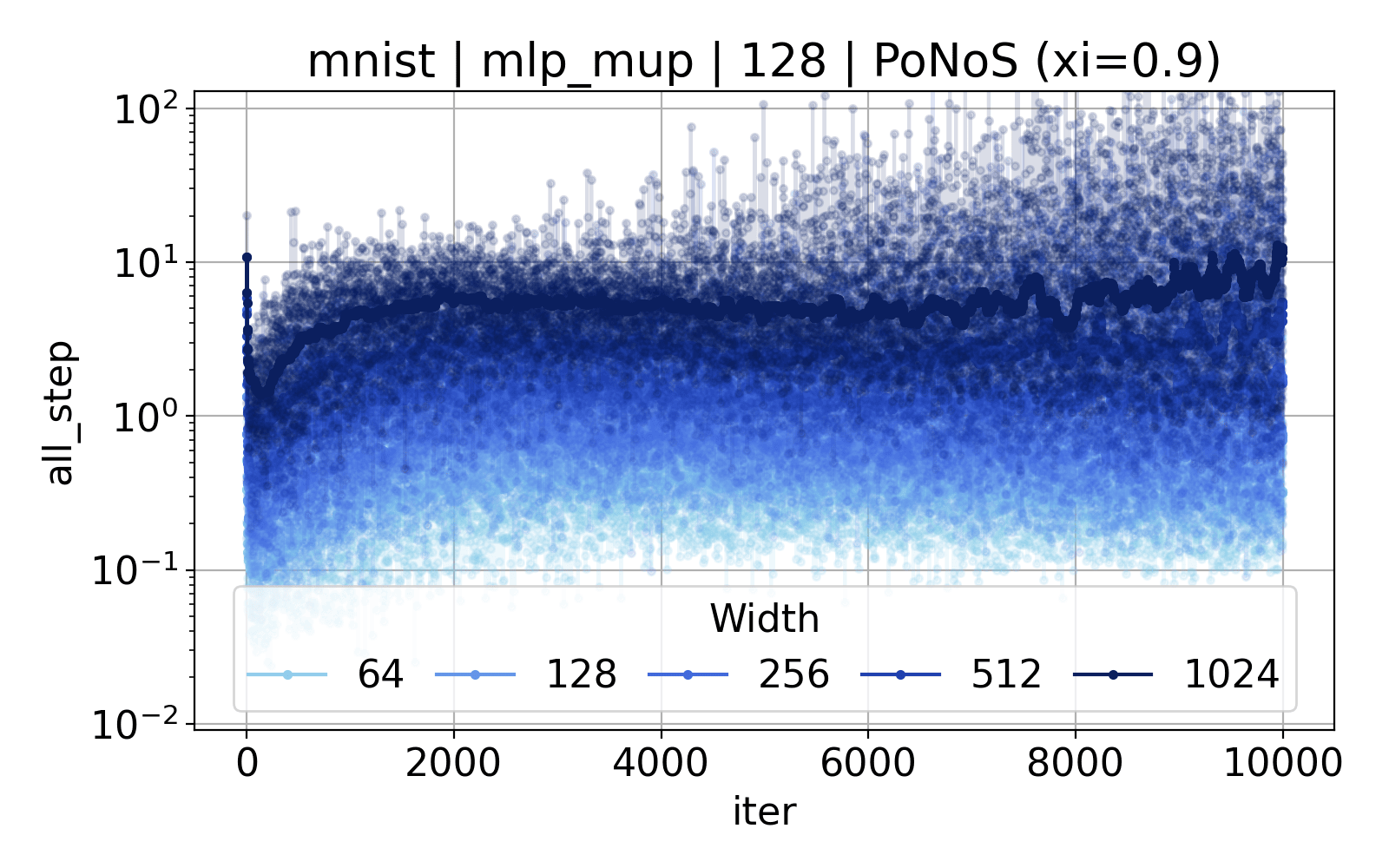}

    \caption{Accepted step sizes using monotone (first column) and nonmonotone (other columns) line search considering different model with when the maximal update parameterization is used.}
    \label{fig:mup_exp_noise}
\end{figure}

We report in this Appendix an empirical investigation concerning the effect of changing the width of a model to the accepted step sizes in gradient descent when a line search is employed, using the maximal update parameterization ($\mu $P) proposed by \cite{yang2021tp4} instead of the standard parameterization that we employed in the experiments reported in Section \ref{sec:scaling} of the main paper. We report in Figure \ref{fig:mup_exp_noise} the results obtained, considering the experiments that employ a MLP introduced in Section \ref{sec:scaling}. Interestingly, using the maximal update parameterization we observe that when using larger width the line search algorithm tends to accept larger step sizes, that is exactly the opposite that we observed with the standard parameterization. The accepted step sizes show also in this case a similar trend within the same problem, suggesting that the adaptive transfer method could be applicable also with this parameterization.

\newpage

\section{Additional Experimental Results}
\label{app:res_val}

\begin{figure}[h!]
    \centering
    \includegraphics[width=0.28\linewidth]{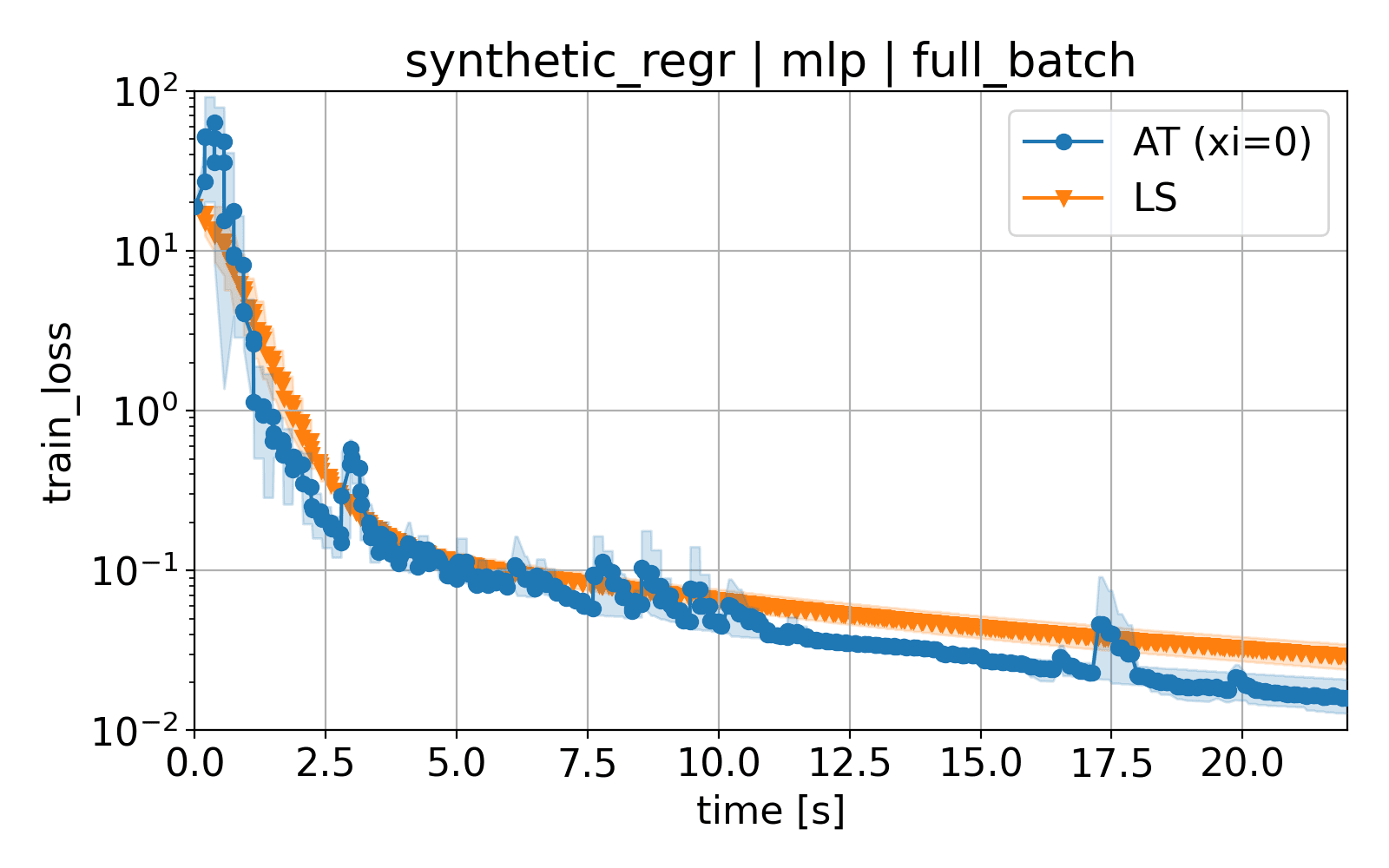}
    \includegraphics[width=0.28\linewidth]{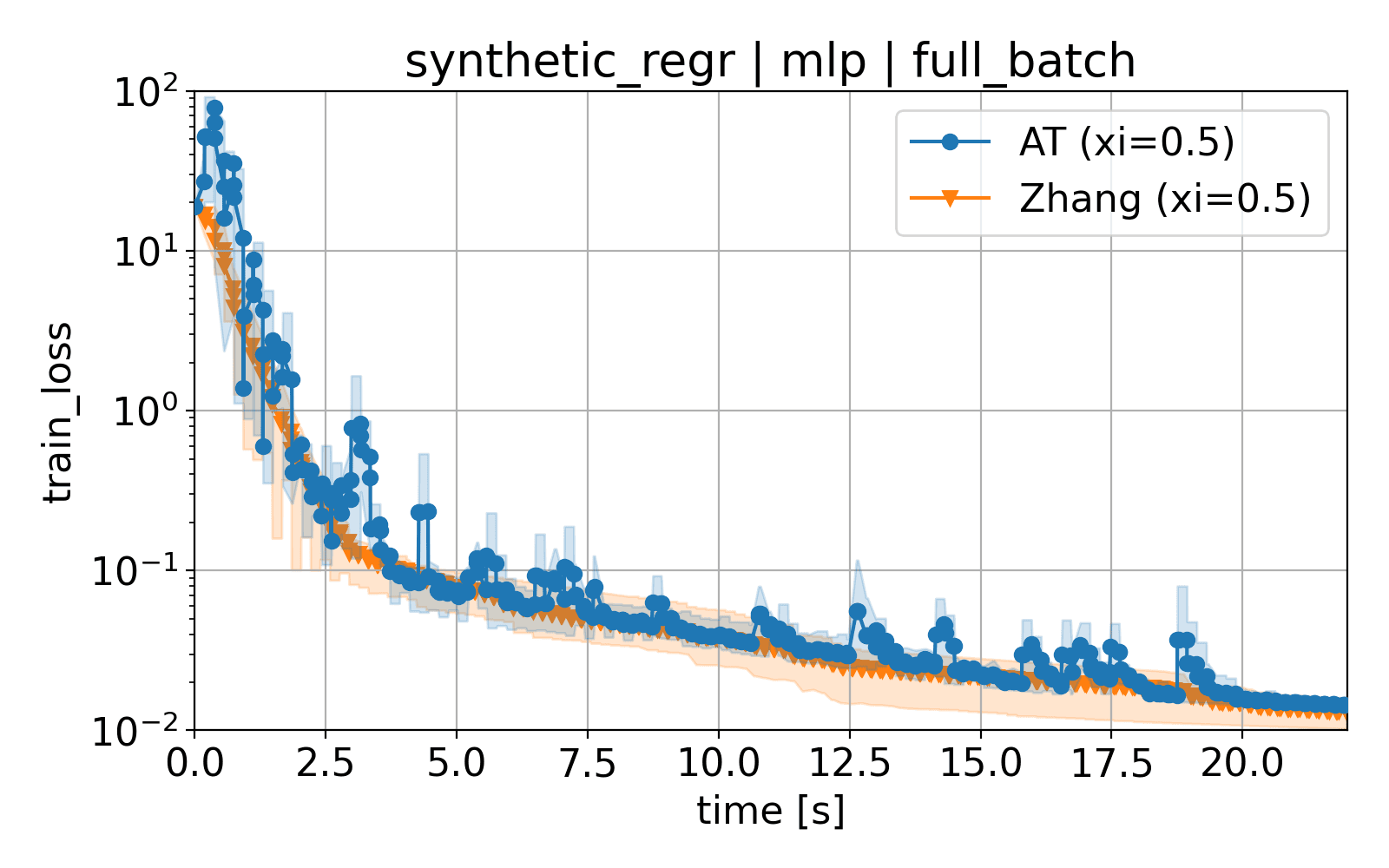}
    \includegraphics[width=0.28\linewidth]{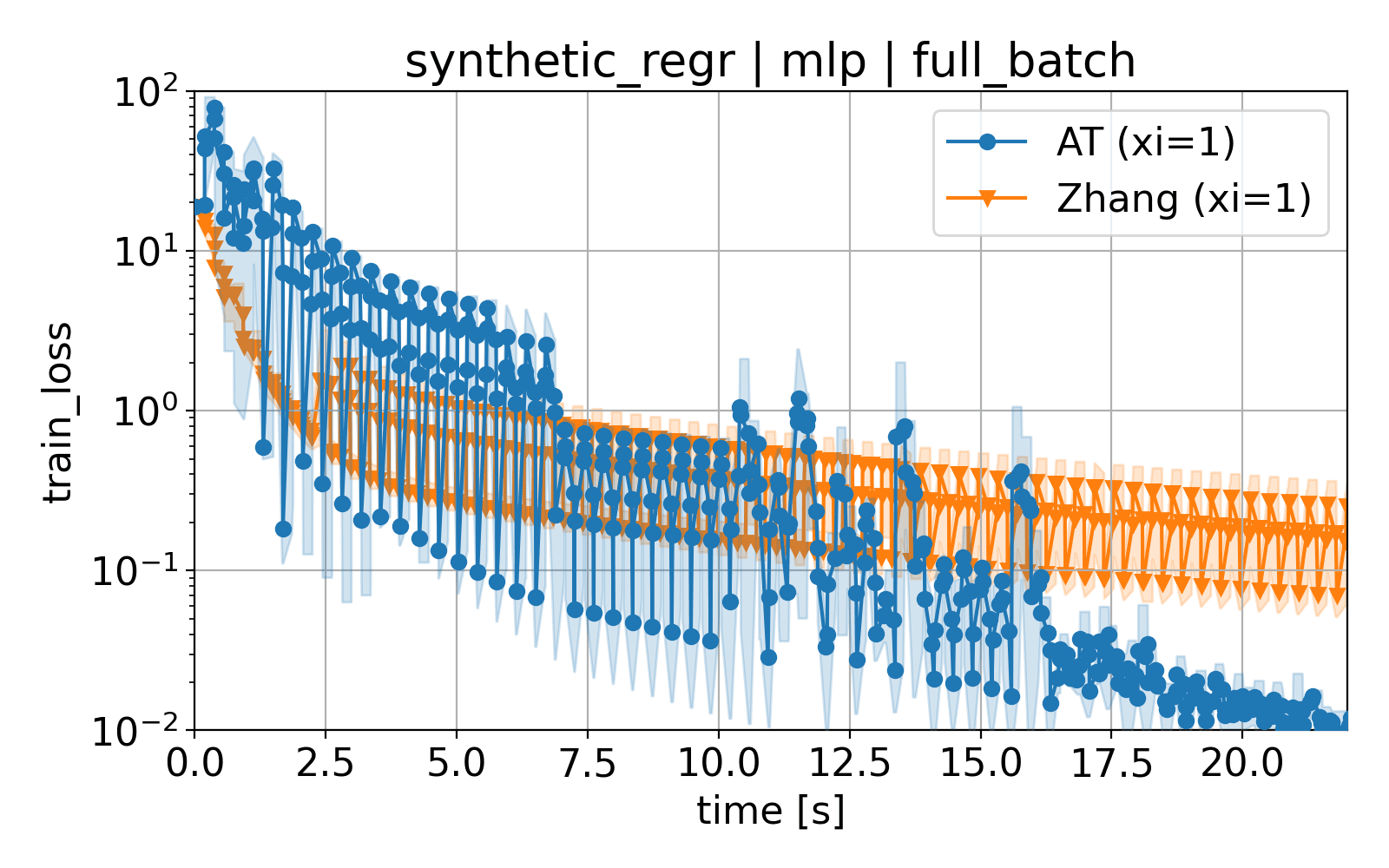}
    
    \includegraphics[width=0.28\linewidth]{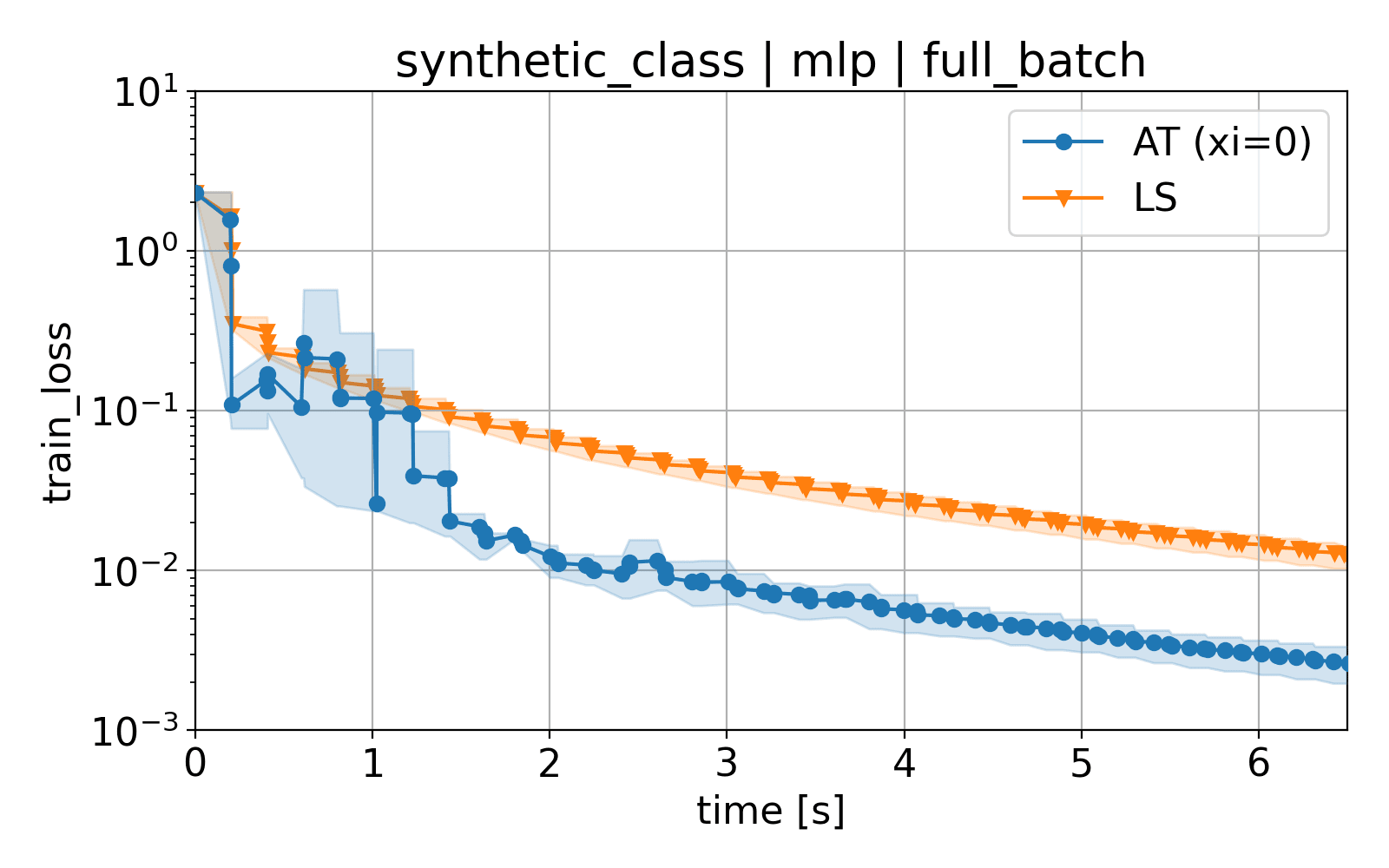}
    \includegraphics[width=0.28\linewidth]{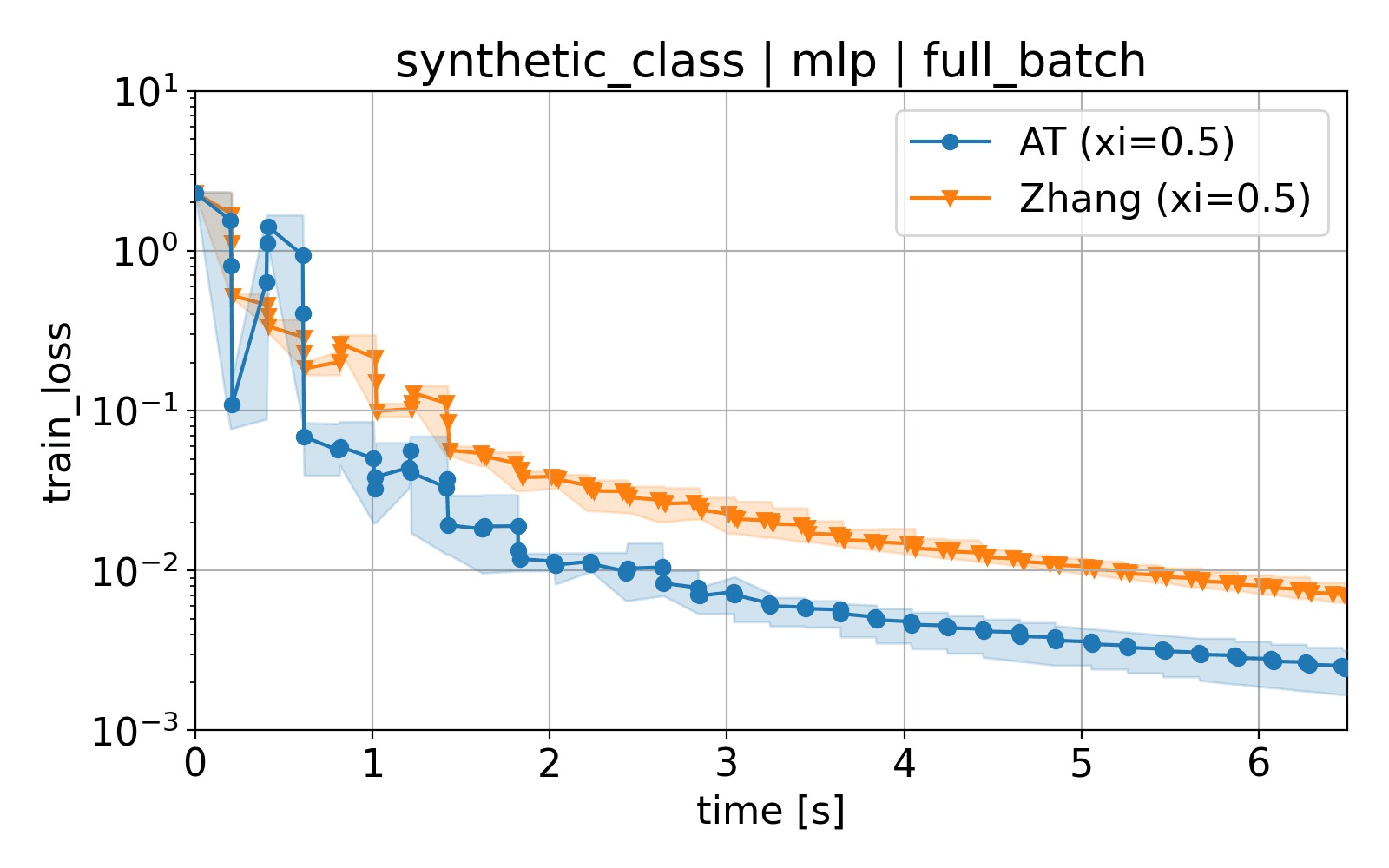}
    \includegraphics[width=0.28\linewidth]{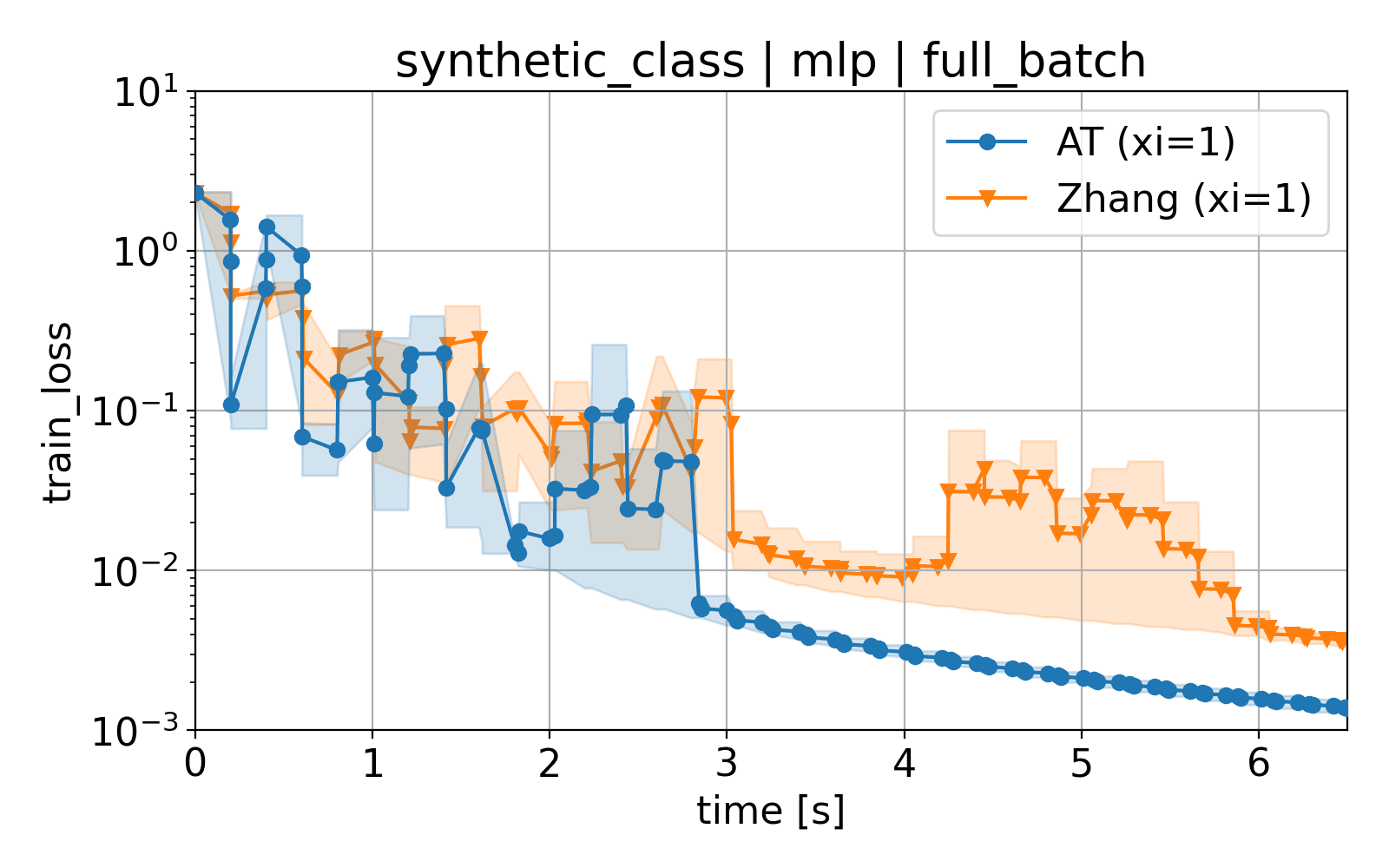}
    
    \includegraphics[width=0.28\linewidth]{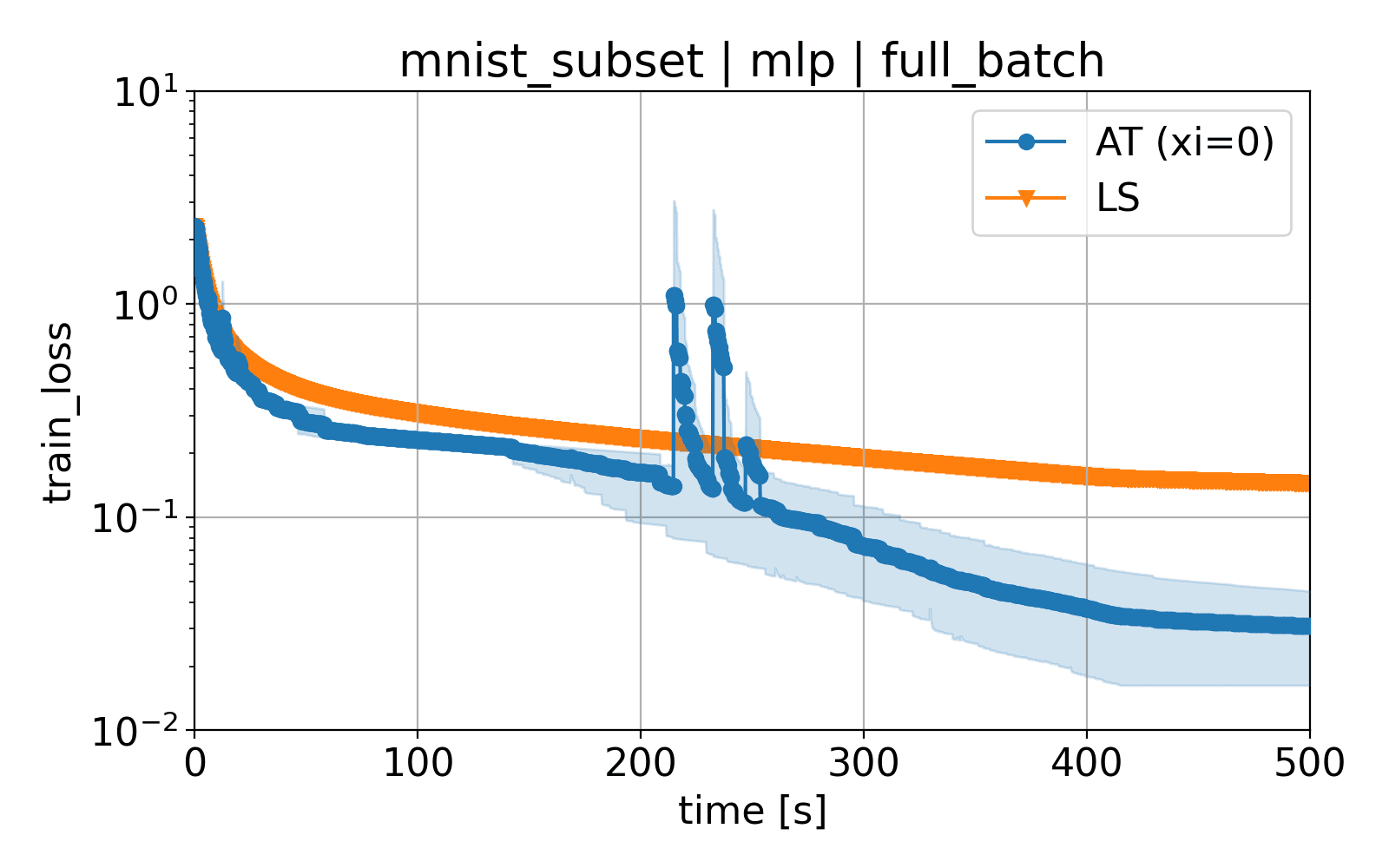}
    \includegraphics[width=0.28\linewidth]{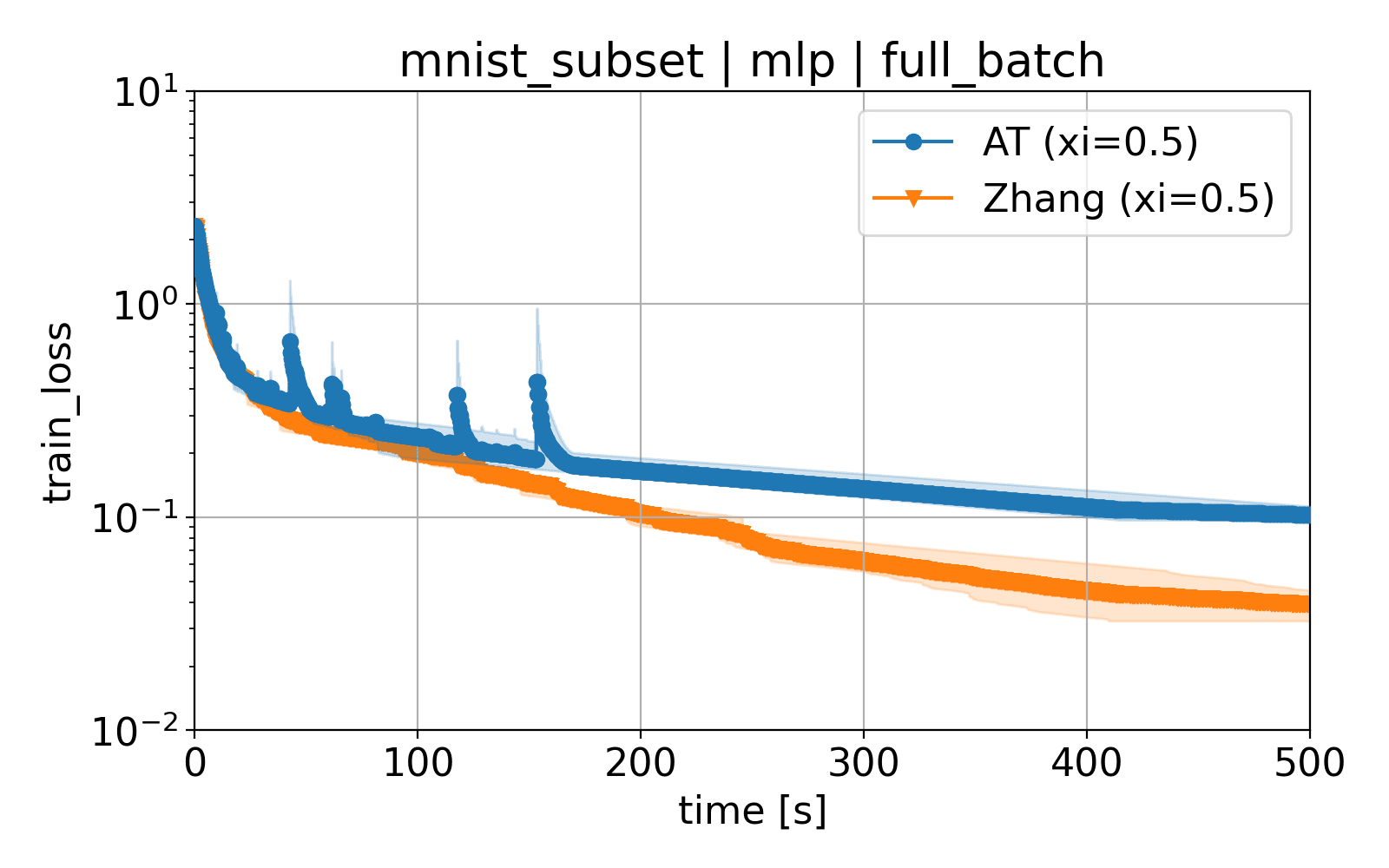}
    \includegraphics[width=0.28\linewidth]{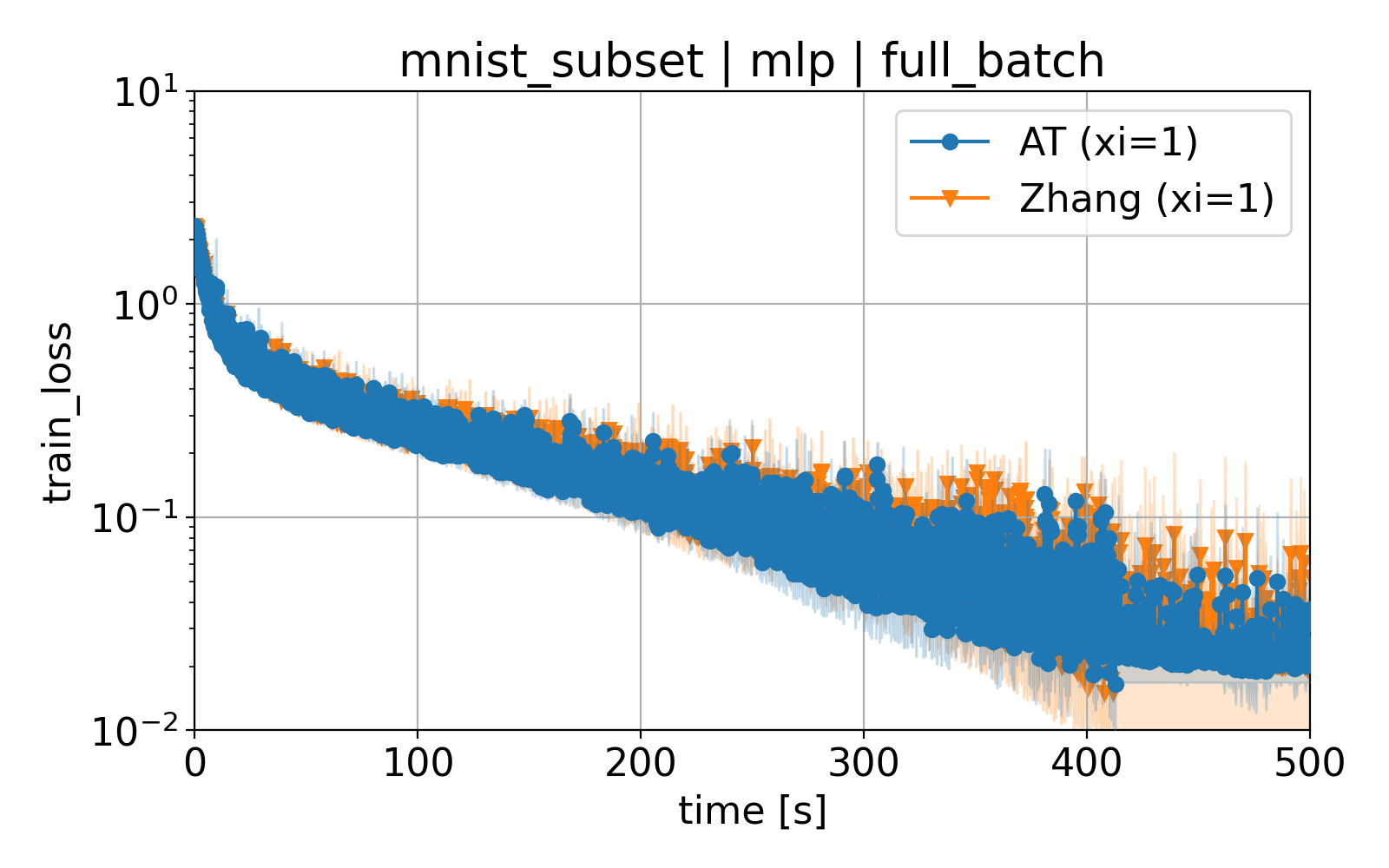}
    
    \includegraphics[width=0.28\linewidth]{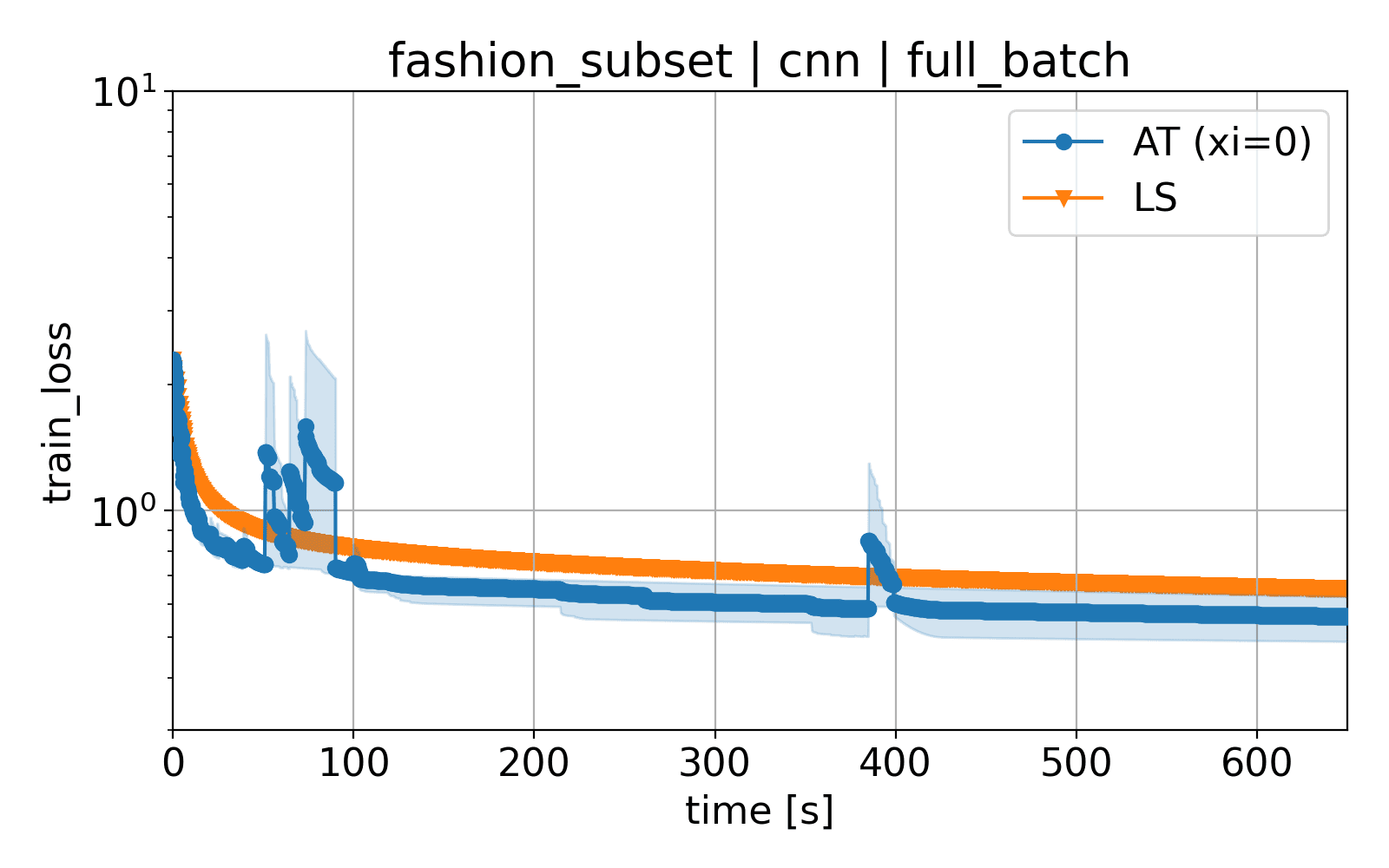}
    \includegraphics[width=0.28\linewidth]{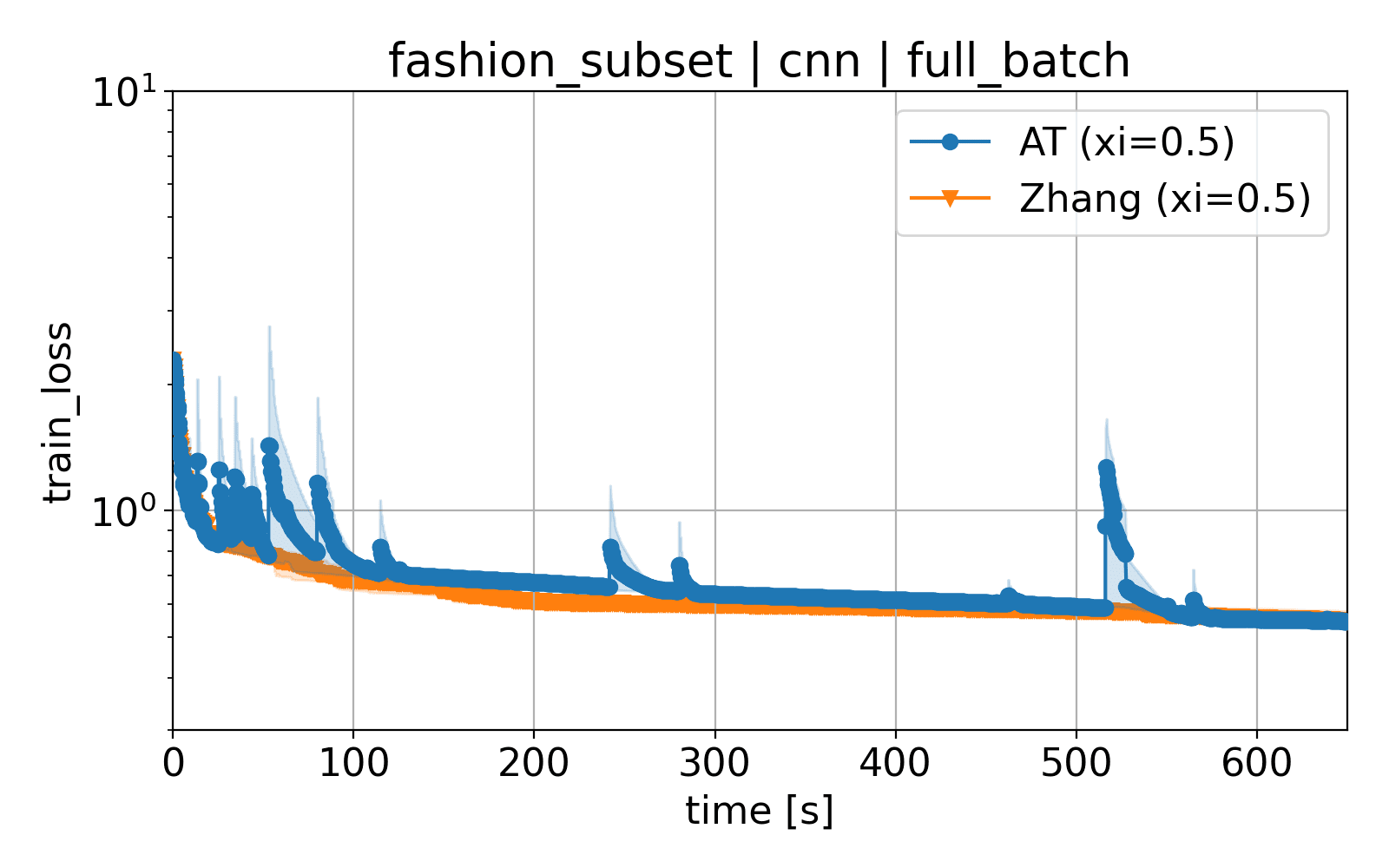}
    \includegraphics[width=0.28\linewidth]{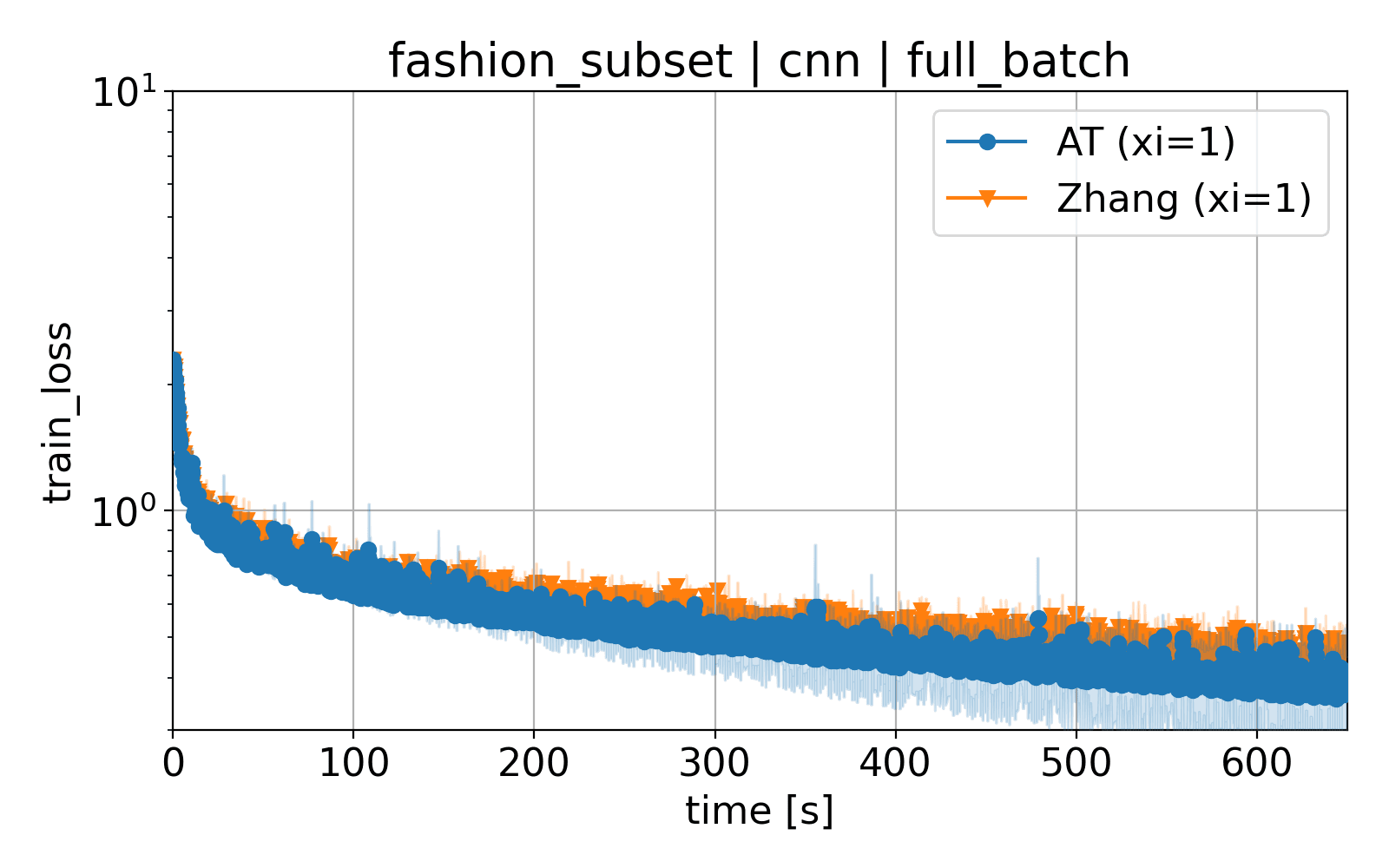}
    
    \caption{Training loss as a function of the elapsed time during training using adaptive transfer and monotone (first column) and nonmonotone (other columns) line search methods in deterministic problems. The average of three runs is reported, with the shaded area indicating the minimum and maximum values.}
    \label{fig:comparison_full_batch}
\end{figure}

We report in this Appendix the experimental results that did not find space in the main body of the paper. In Figure \ref{fig:comparison_full_batch} we report the training loss as a function of time in the deterministic experiments. It is possible to observe that in this case the adaptive transfer method is very effective, obtaining in most cases better solutions compared to using line search directly on the target, with the only exception being the MNIST subset experiment, where Zhang's mildly nonmonotone line search turned out to be more effective.

We report the minimum, average, and maximum runtime over the iterations for the deterministic experiments in Table \ref{tab:deterministic}, and over the epochs for the stochastic ones in Table \ref{tab:stochastic}.

\newpage

\begin{table}[h]
\footnotesize
\centering
\caption{Minimum, average, and maximum iteration times (in seconds) over three runs for the deterministic experiments.}
\label{tab:deterministic}
\begin{tabular}{|l|rrr|rrr|}
\toprule
& \multicolumn{3}{c|}{\texttt{synthetic\_regr|mlp}} & \multicolumn{3}{c|}{\texttt{synthetic\_class|mlp}} \\ \midrule
Algorithm & Min & Mean & Max & Min & Mean & Max \\
\midrule \midrule
SLS & \textbf{0.1673} & \textbf{0.1812} & 0.6784 & \textbf{0.1951 }&\textbf{ 0.2022} & 0.2124 \\
AT ($\xi=0$) & 0.1809 & 0.1859 &\textbf{ 0.1965} & 0.1953 & 0.2023 & \textbf{0.2114} \\
\midrule
PoNoS ($\xi=0.5$) & \textbf{0.1792} &\textbf{ 0.1853} & 0.5410 & \textbf{0.1951} &\textbf{ 0.2016} & \textbf{0.2116} \\
AT ($\xi=0.5$) & 0.1804 & 0.1858 &\textbf{ 0.1969} & 0.1962 & 0.2025 & 0.2129 \\
\midrule
PoNoS ($\xi=1$) & \textbf{0.1795} & \textbf{0.1845} & 0.1965 & \textbf{0.1944} & \textbf{0.2013} & \textbf{0.2117} \\
AT ($\xi=1$) & 0.1799 & 0.1855 & \textbf{0.1964} & 0.1968 & 0.2022 & 0.2145 \\
\bottomrule
\addlinespace[3mm]
\toprule
& \multicolumn{3}{c|}{\texttt{mnist\_subset|mlp}} & \multicolumn{3}{c|}{\texttt{fashion\_subset|cnn}} \\ \midrule
Algorithm & Min & Mean & Max & Min & Mean & Max \\
\midrule \midrule
SLS & \textbf{0.3763} & \textbf{0.4440} & 0.6586 & 0.6459 & 0.9670 & 2.2062 \\
AT ($\xi=0$) & 0.3959 & 0.4448 & \textbf{0.5787} & \textbf{0.6430} & \textbf{0.7088} & \textbf{0.9080} \\
\midrule
PoNoS ($\xi=0.5$) & \textbf{0.3885} & 0.4464 & 0.5748 & 0.6645 & 1.0415 & 1.2516 \\
AT ($\xi=0.5$) & 0.3959 & \textbf{0.4445} & \textbf{0.5660} & \textbf{0.6466} & \textbf{0.7033} & \textbf{0.8941} \\
\midrule
PoNoS ($\xi=1$) & \textbf{0.3909} & \textbf{0.4428} & 0.5740 & 0.6603 & 0.7268 & 0.9527 \\
AT ($\xi=1$) & 0.3937 & 0.4439 & \textbf{0.5636} & \textbf{0.6400} & \textbf{0.6681} & \textbf{0.8514} \\
\bottomrule
\end{tabular}
\end{table}

\begin{table}[h]
\footnotesize
\centering
\caption{Minimum, average, and maximum epoch times (in seconds) over three runs for the stochastic experiments.}
\label{tab:stochastic}
\begin{tabular}{|l|rrr|rrr|rrr|}
\toprule 
& \multicolumn{3}{c|}{\texttt{mnist|mlp}} & \multicolumn{3}{c|}{\texttt{fashion|cnn}} & \multicolumn{3}{c|}{\texttt{cifar10|resnet34}} \\ \midrule
Algorithm & Min & Mean & Max & Min & Mean & Max & Min & Mean & Max \\
\midrule  \midrule
SLS & \textbf{0.9945} & \textbf{1.0509} & \textbf{1.4883} & 5.6113 & 5.6640 & 5.9172 & 388.9617 & 464.1016 & 518.9051 \\
AT ($\xi=0$) & 1.3631 & 1.4539 & 1.8491 & \textbf{5.4137} & \textbf{5.6285} & \textbf{5.8128} & \textbf{39.4755} & \textbf{46.2312} & \textbf{84.3295} \\ \midrule
PoNoS ($\xi=0.5$) & \textbf{1.0540} & \textbf{1.1822} & \textbf{1.3629} & 5.7526 & 6.2363 & 6.9319 & 50.5507 & 82.0338 & 317.7371 \\
AT ($\xi=0.5$) & 1.2793 & 1.4316 & 1.7961 & \textbf{5.3156} & \textbf{5.5872} & \textbf{5.7170} & \textbf{37.1294} & \textbf{42.8451} & \textbf{64.8542} \\ \midrule
PoNoS ($\xi=1$) & \textbf{1.0504} & \textbf{1.1193} & \textbf{1.2860} & 5.6793 & 5.7569 & 6.9195 & 39.3939 & 40.8614 & 59.0044 \\
AT  ($\xi=0.9$) & 1.2790 & 1.3994 & 1.5454 & \textbf{5.2694} & \textbf{5.5150} & \textbf{5.7304} & \textbf{36.2236} & \textbf{39.5073} & \textbf{51.2760} \\ 
\bottomrule
\end{tabular}
\end{table}

\begin{figure}[h!]
    \centering
    \includegraphics[width=0.26\linewidth]{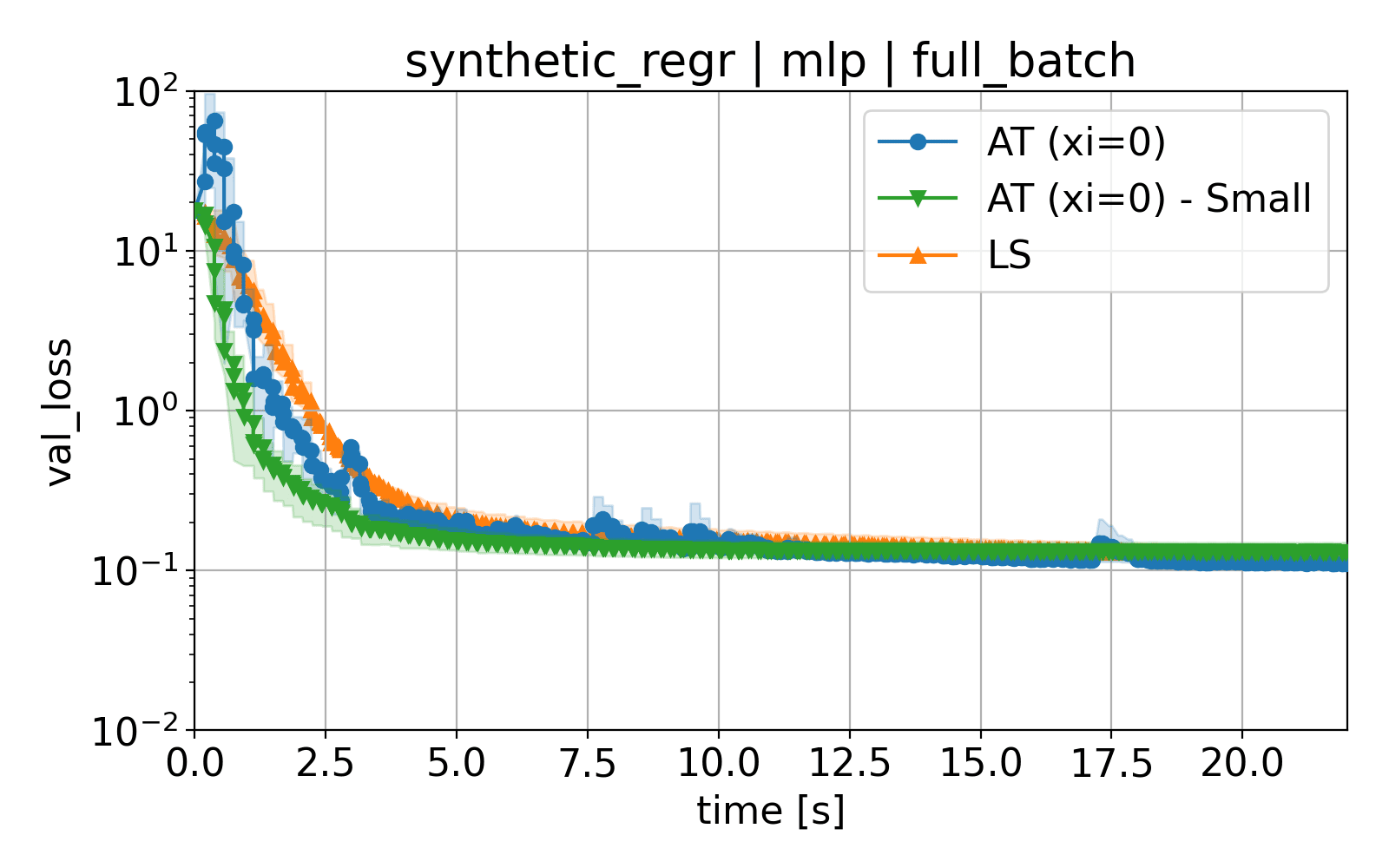}
    \includegraphics[width=0.26\linewidth]{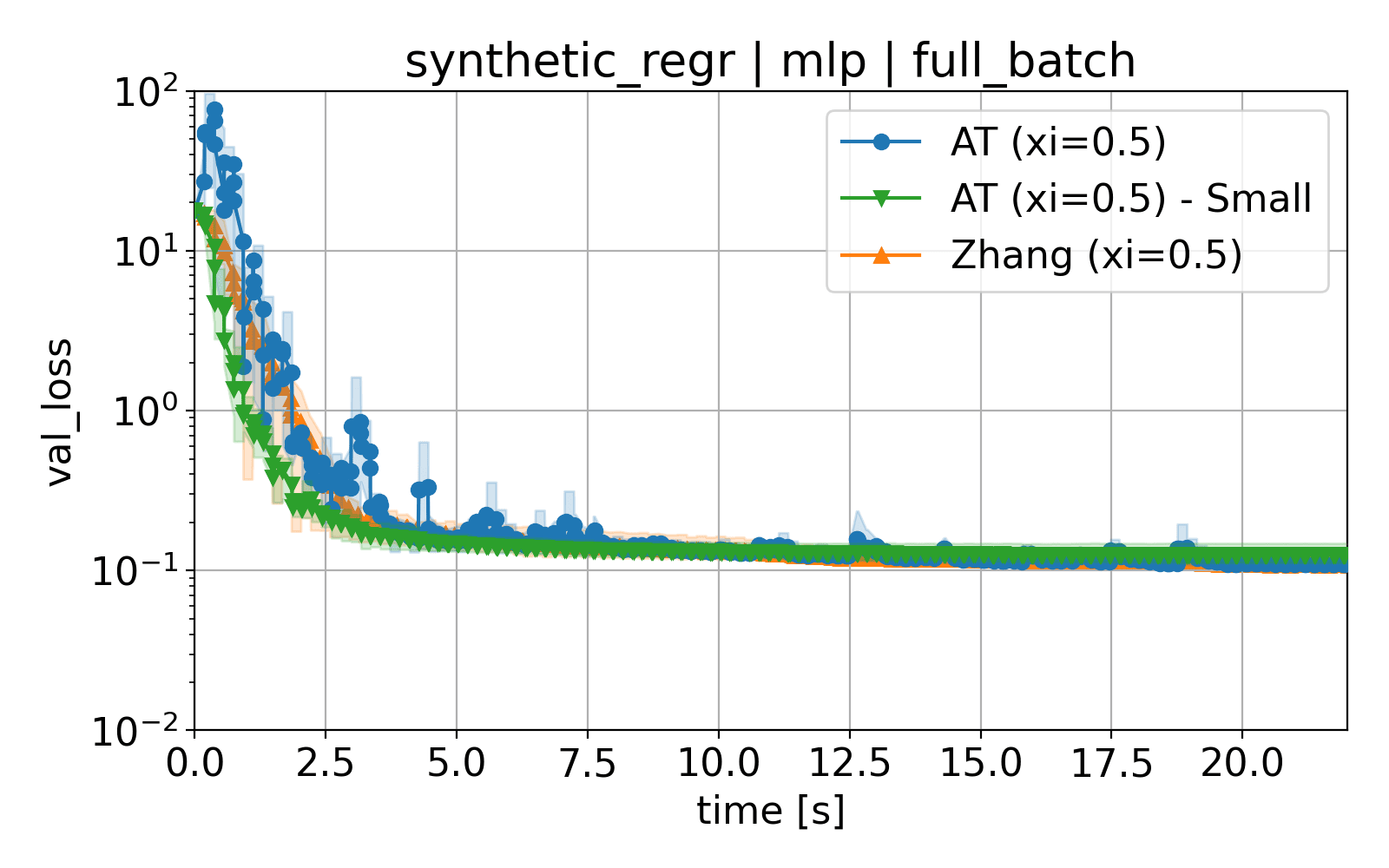}
    \includegraphics[width=0.26\linewidth]{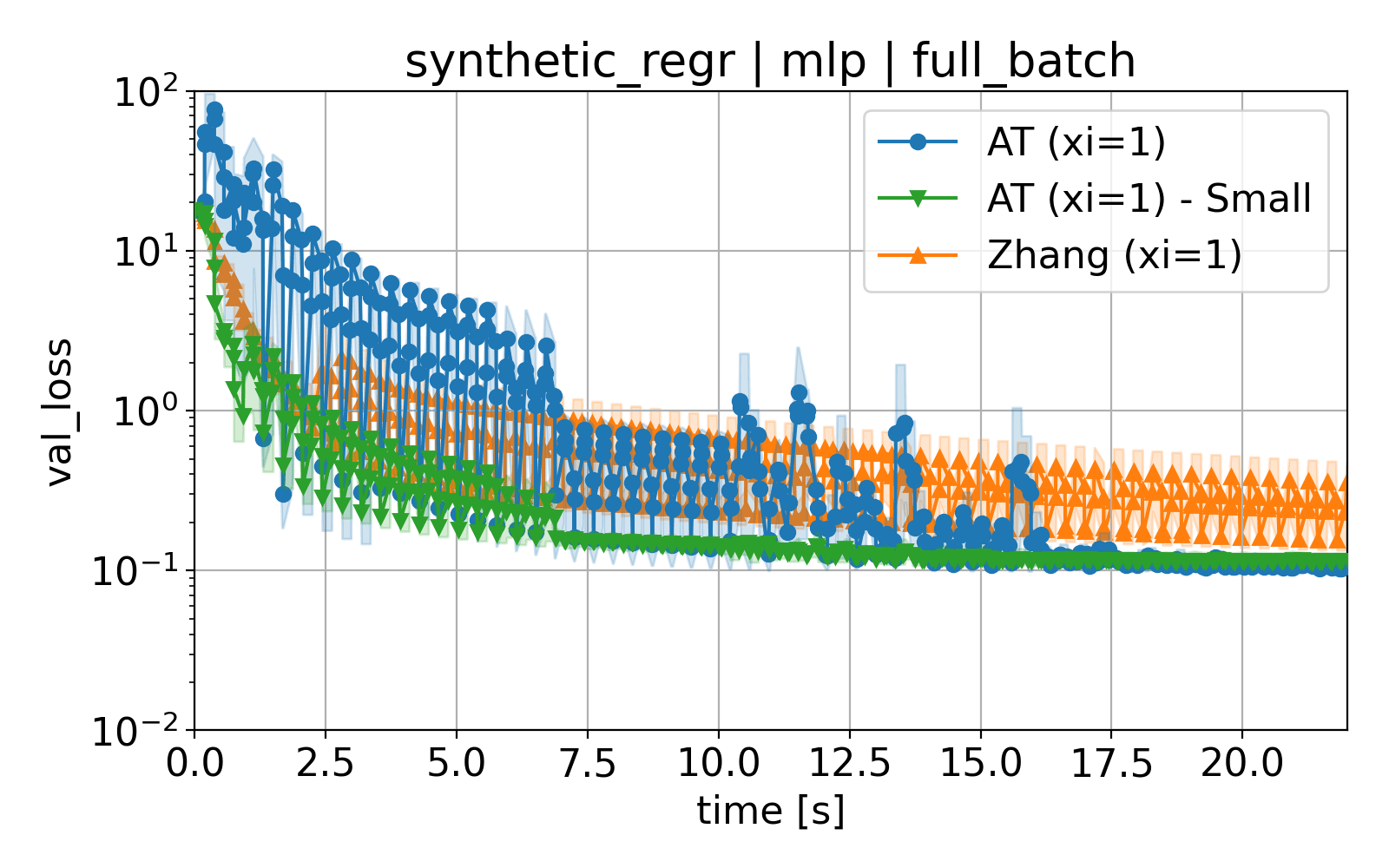}
    
    \includegraphics[width=0.26\linewidth]{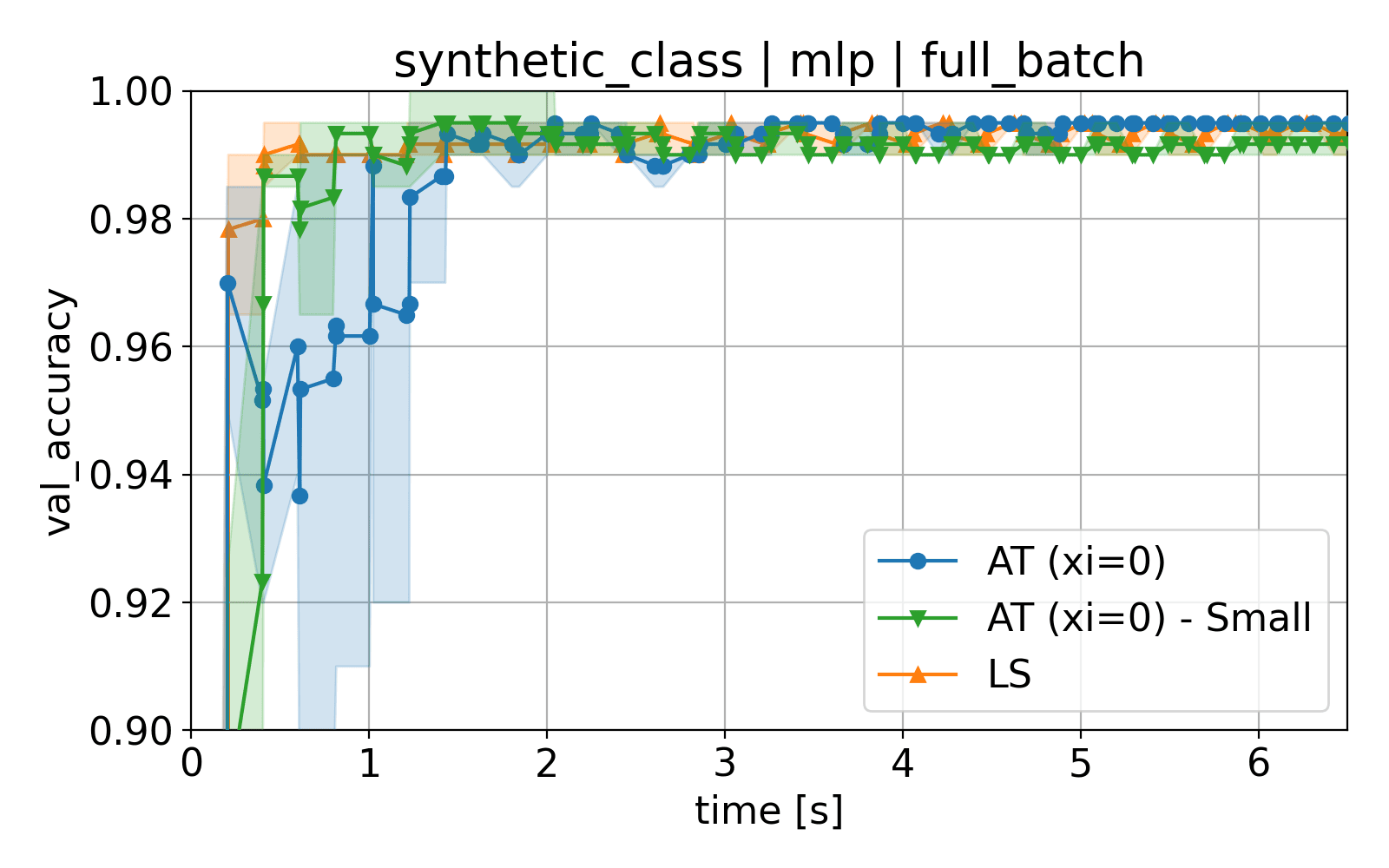}
    \includegraphics[width=0.26\linewidth]{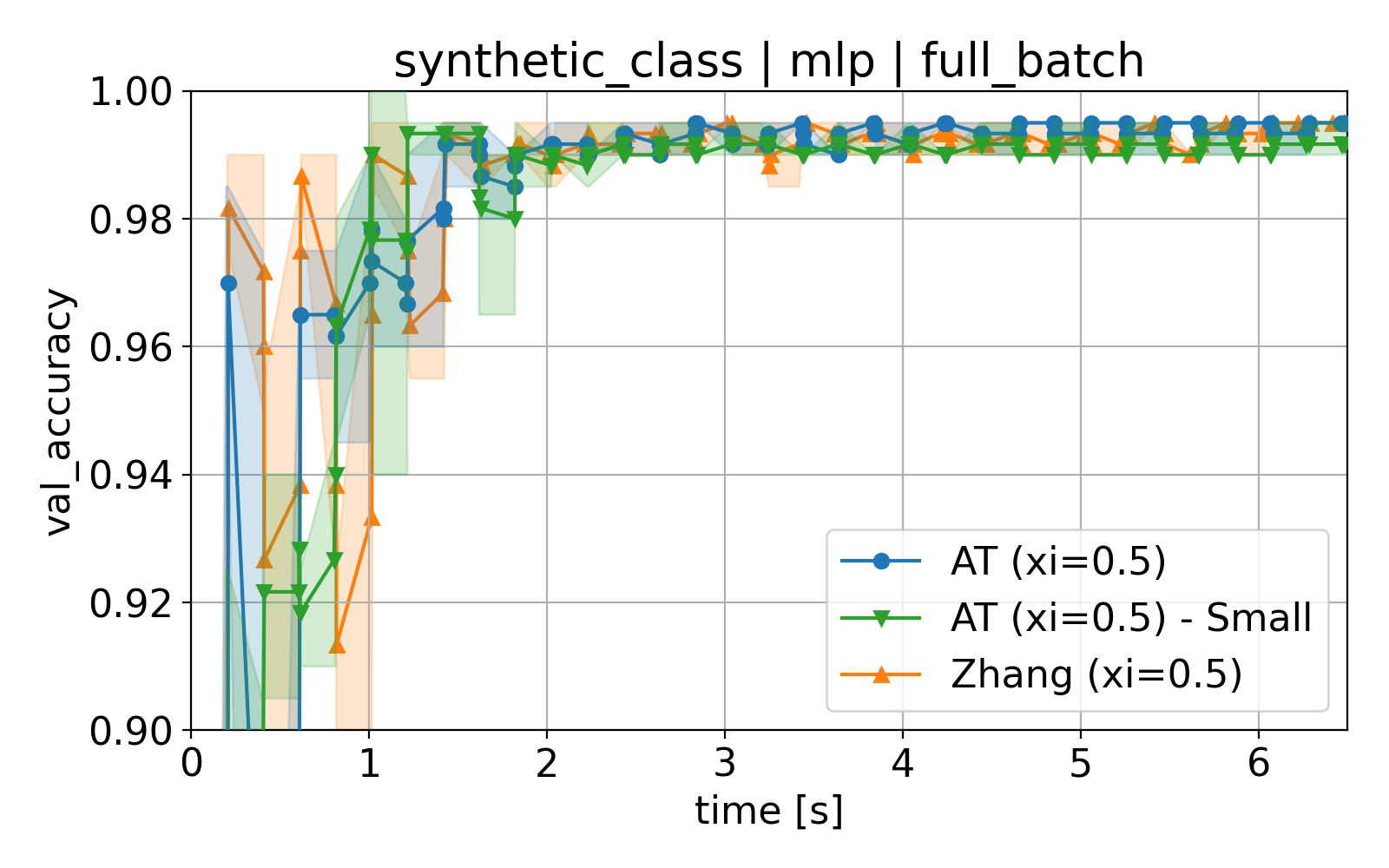}
    \includegraphics[width=0.26\linewidth]{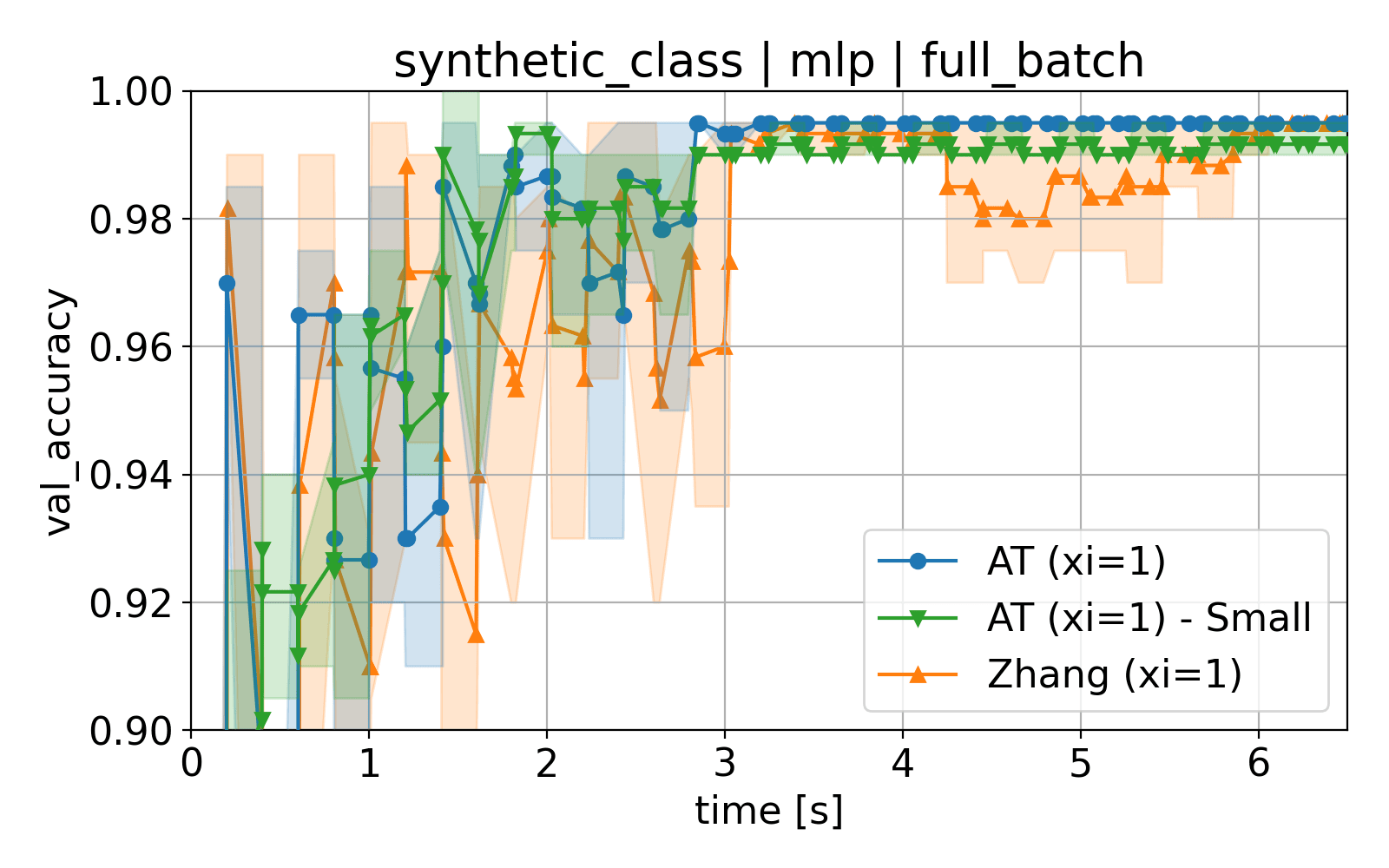}
    
    \includegraphics[width=0.26\linewidth]{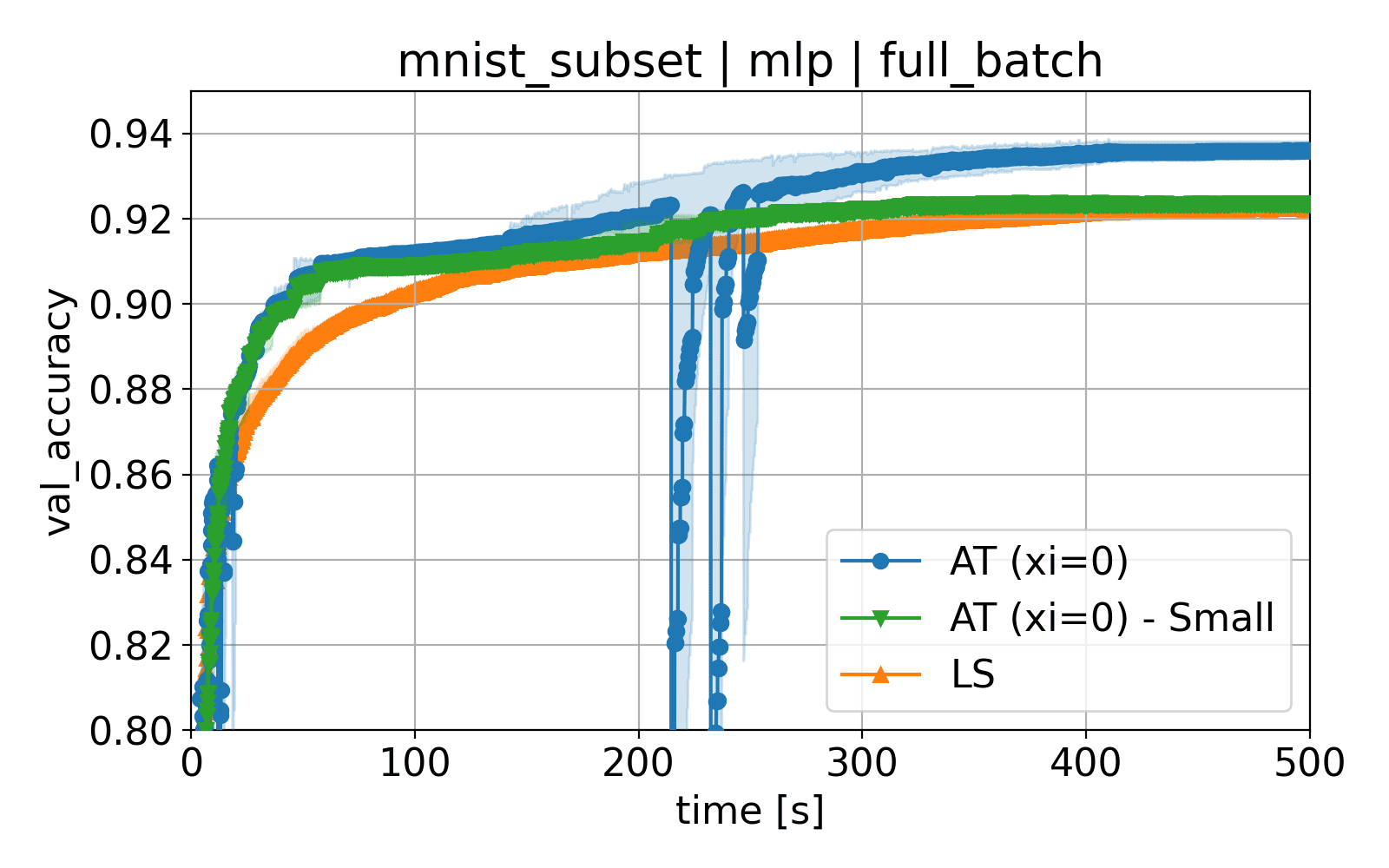}
    \includegraphics[width=0.26\linewidth]{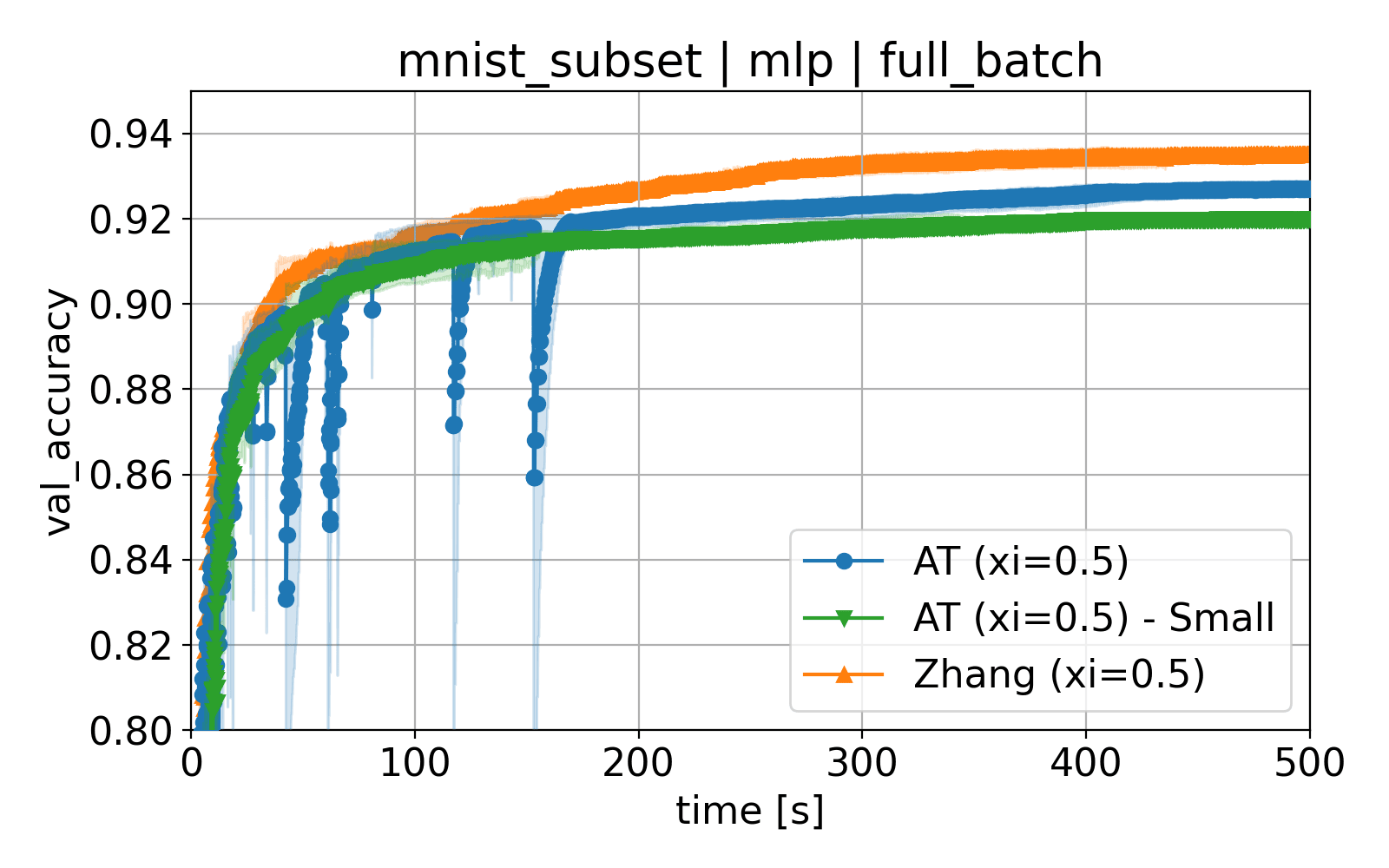}
    \includegraphics[width=0.26\linewidth]{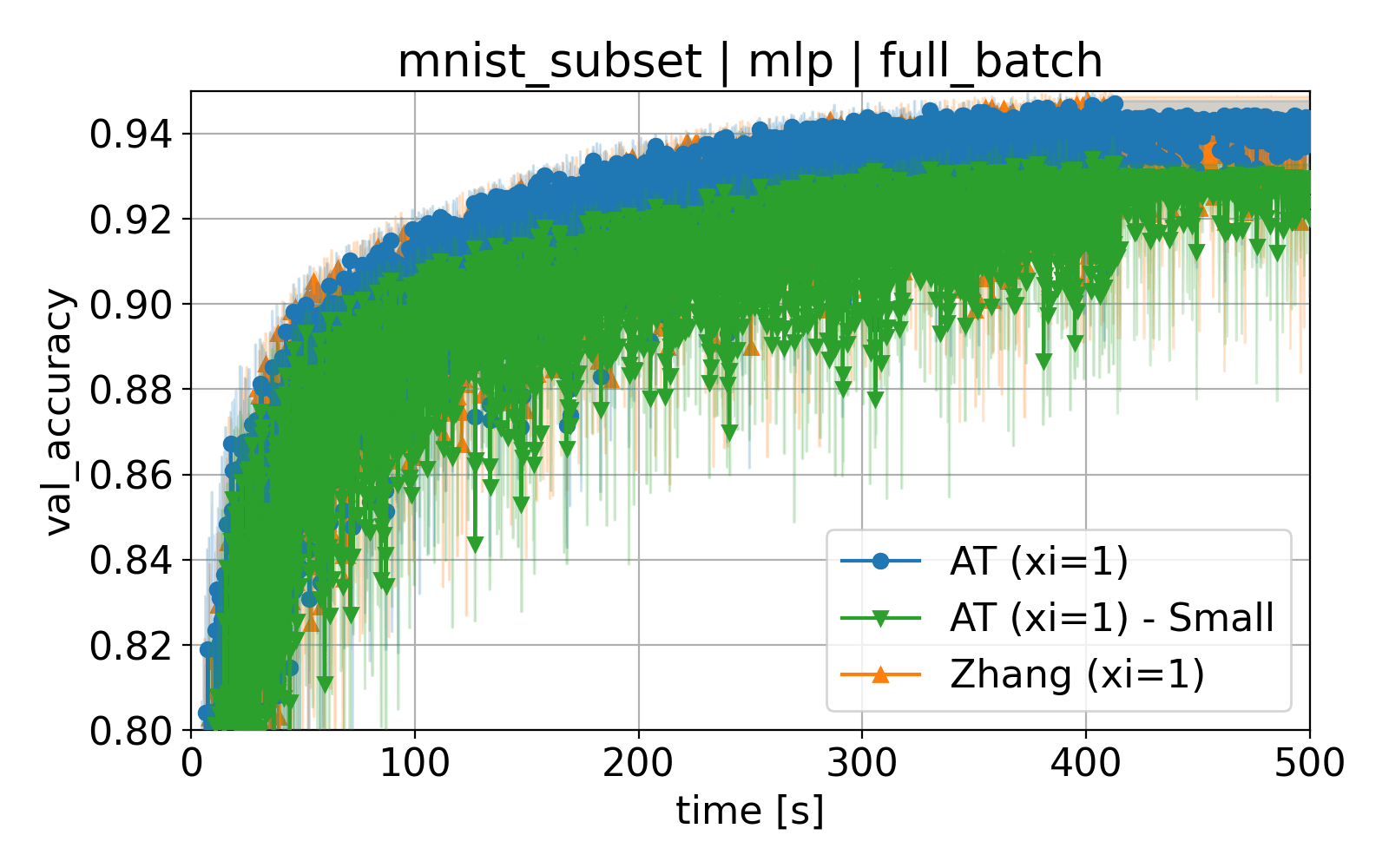}
    
    \includegraphics[width=0.26\linewidth]{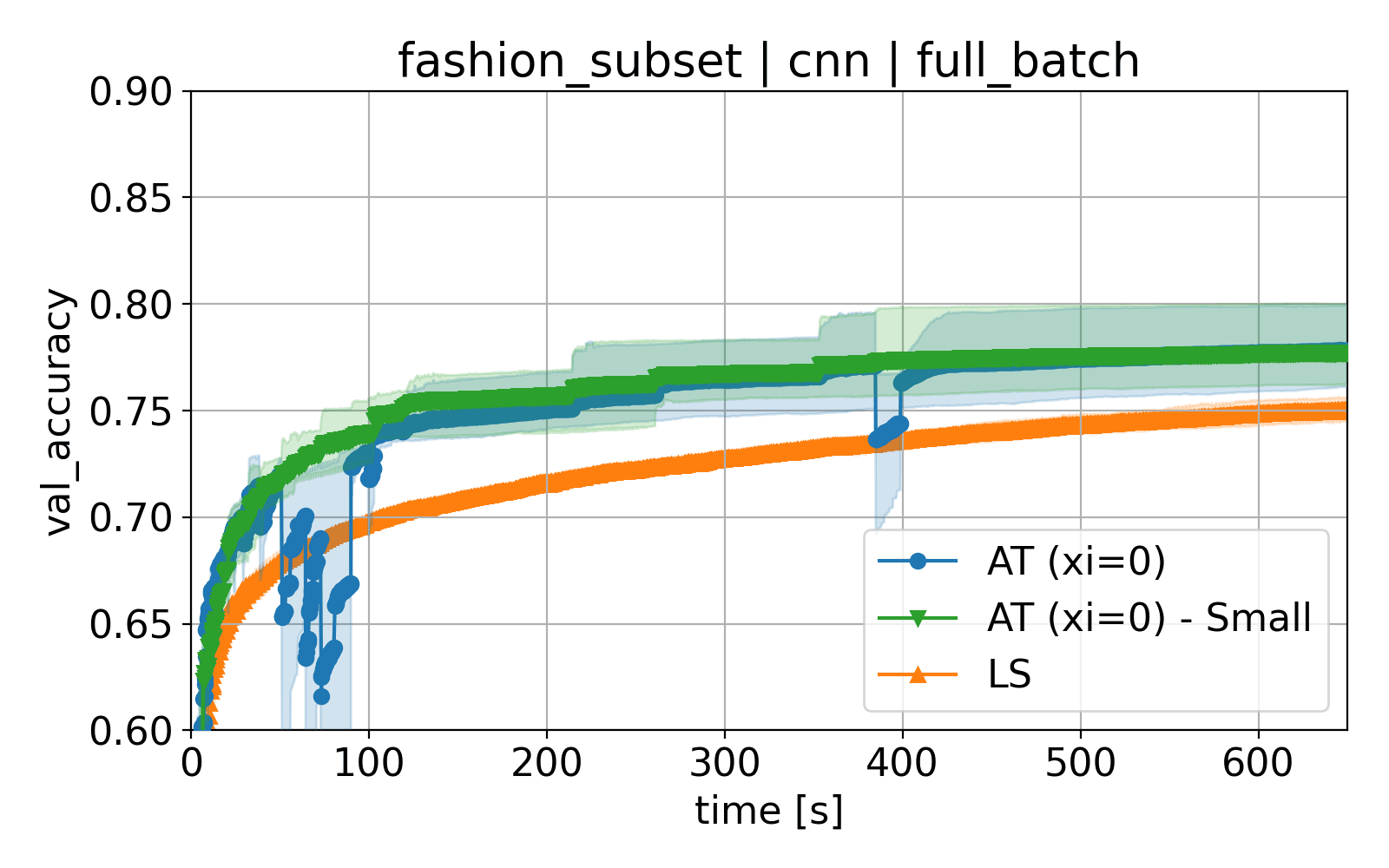}
    \includegraphics[width=0.26\linewidth]{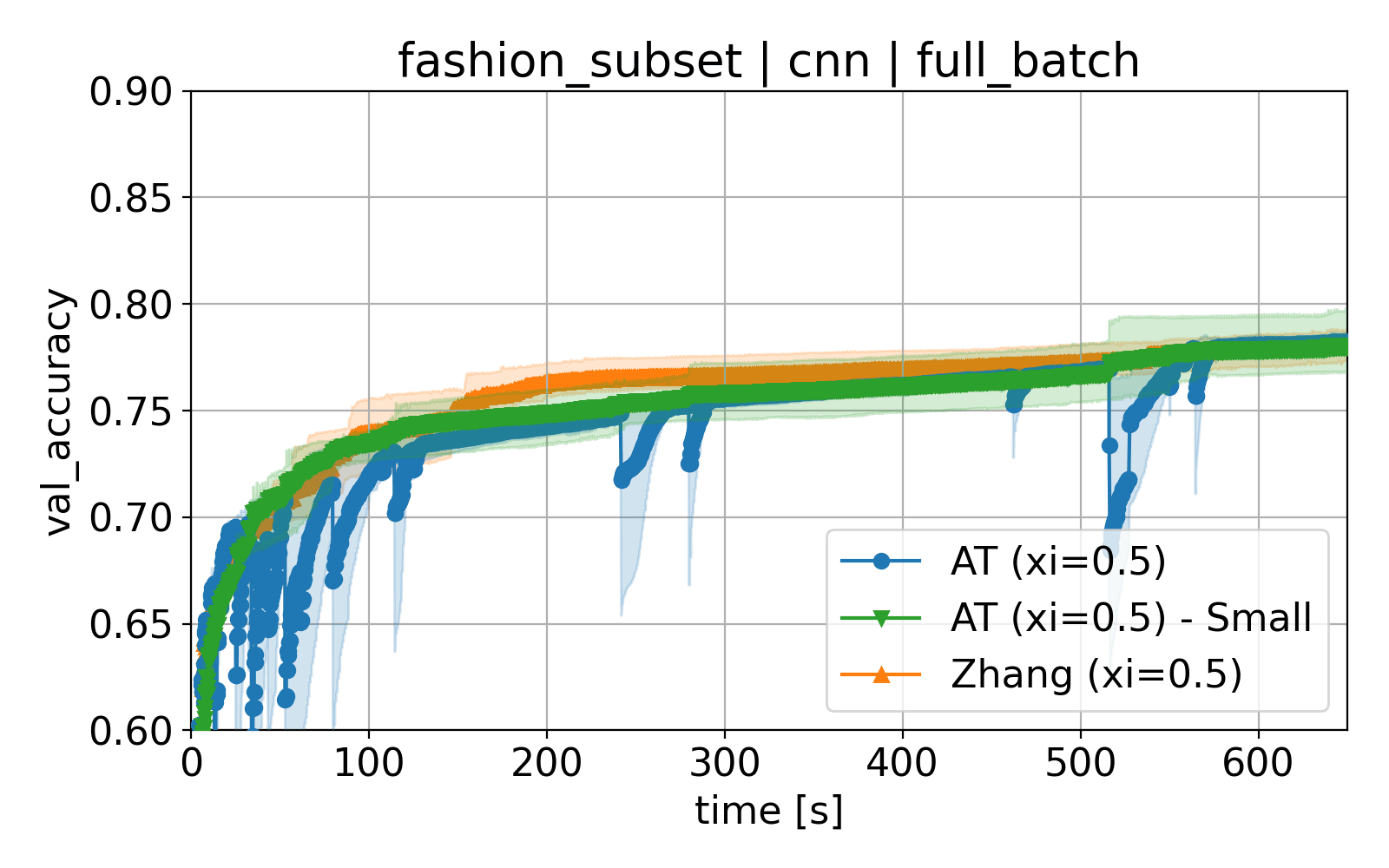}
    \includegraphics[width=0.26\linewidth]{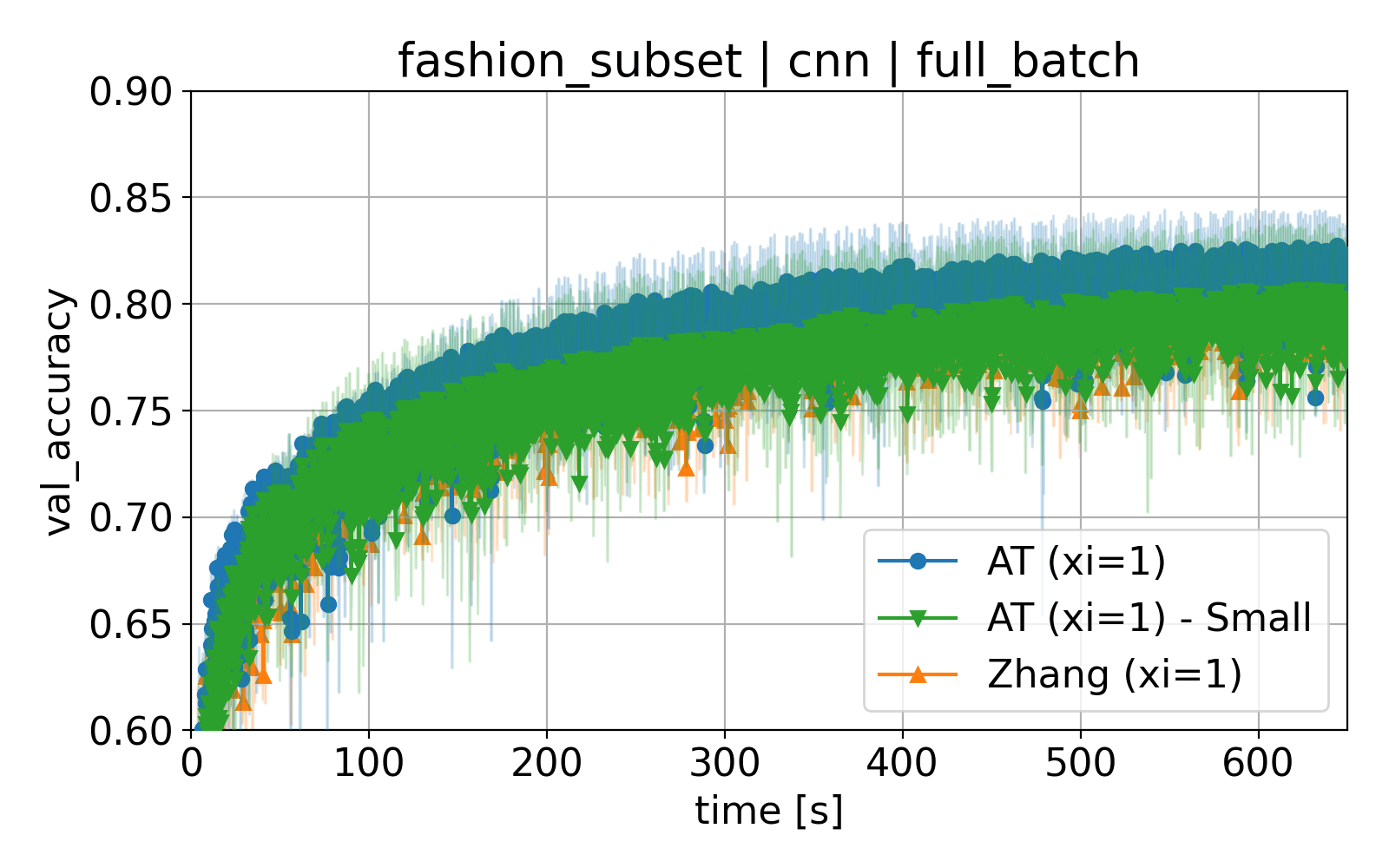}
    
    \caption{Test performances (labeled "val" in the figures) as a function of the elapsed time during training using adaptive transfer and monotone (first column) and nonmonotone (other columns) line search methods in deterministic problems. 
    }
    \label{fig:comparison_validation_full_batch}
\end{figure}

\begin{figure}[h!]
    \centering
    \includegraphics[width=0.26\linewidth]{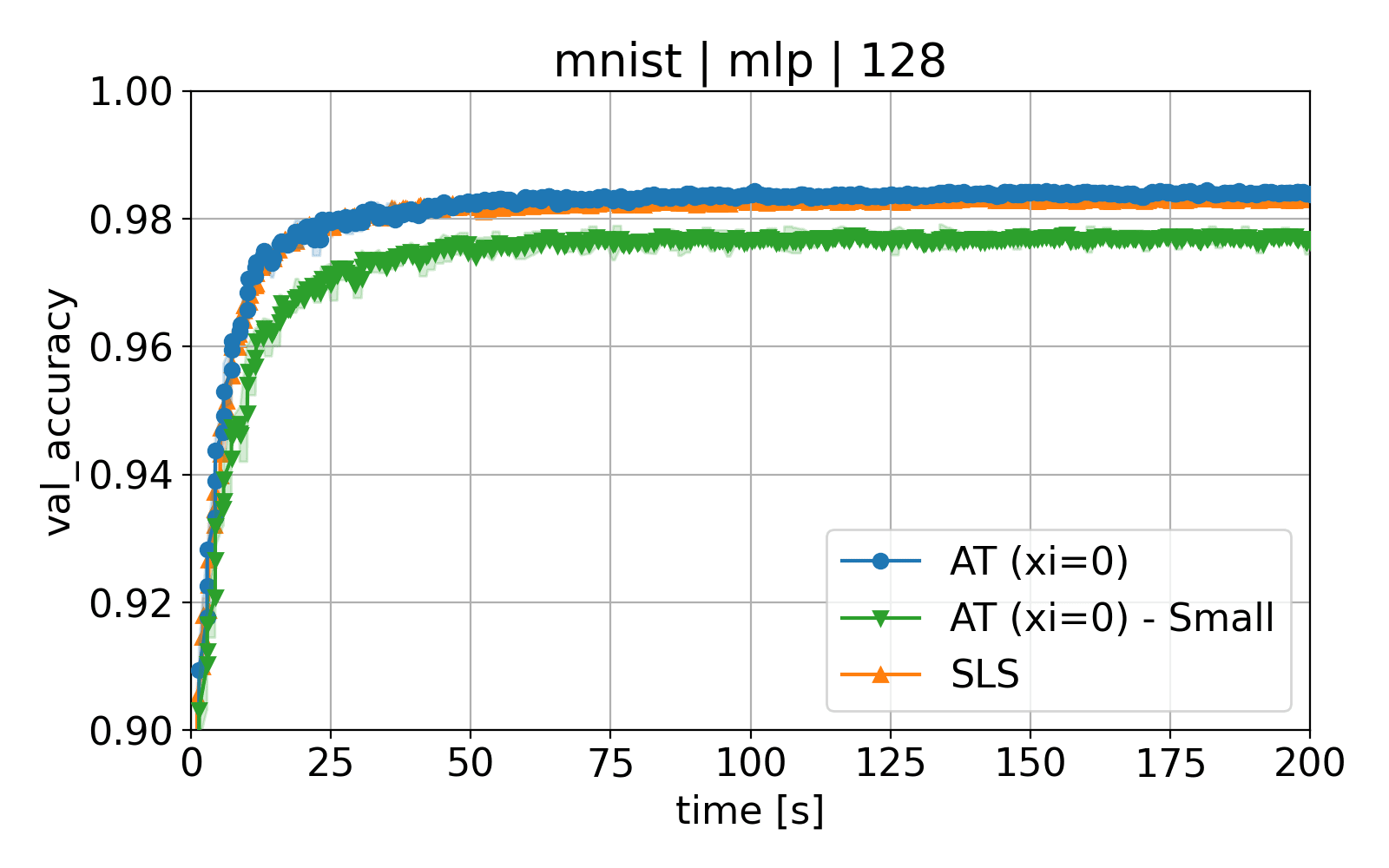}
    \includegraphics[width=0.26\linewidth]{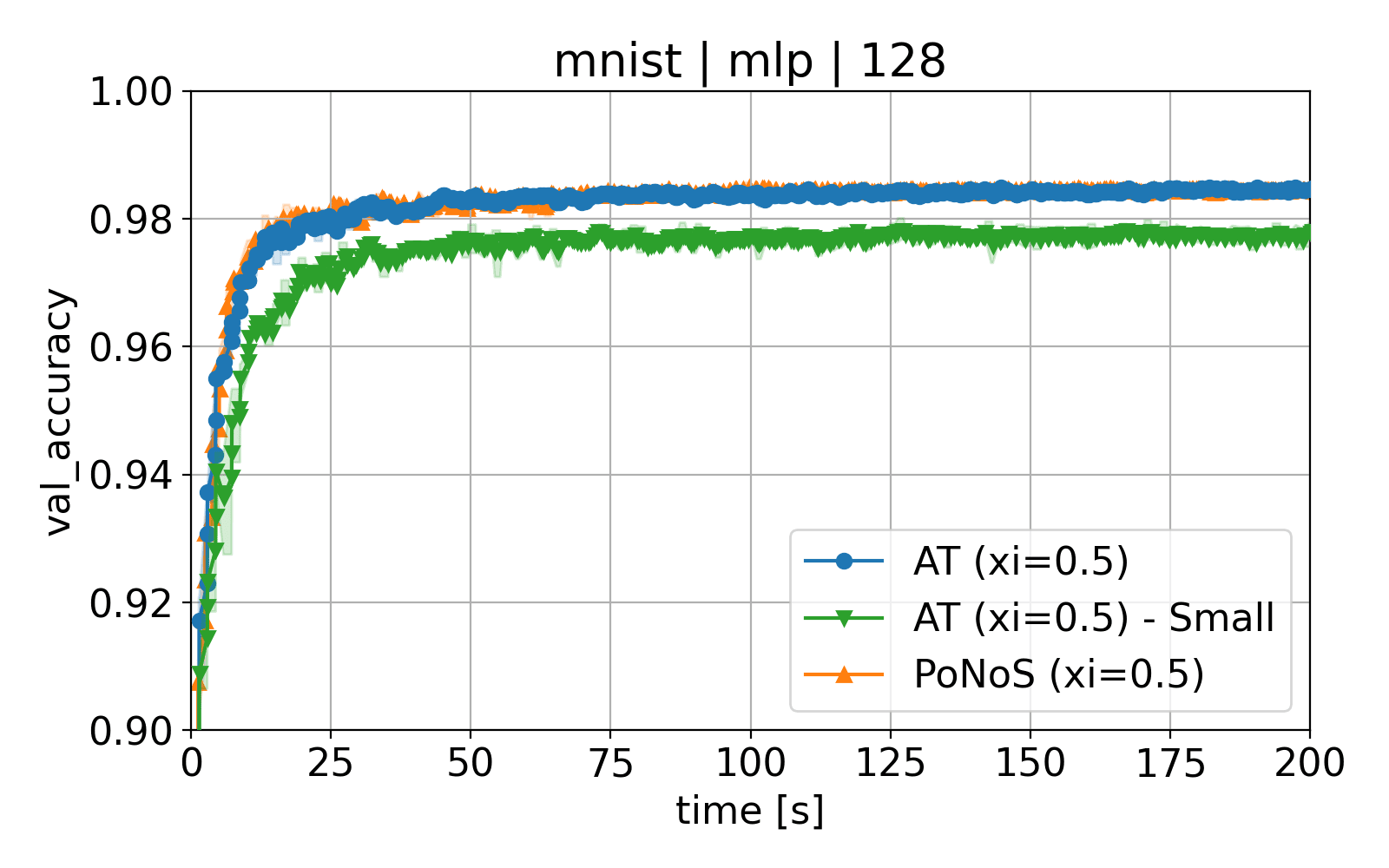}
    \includegraphics[width=0.26\linewidth]{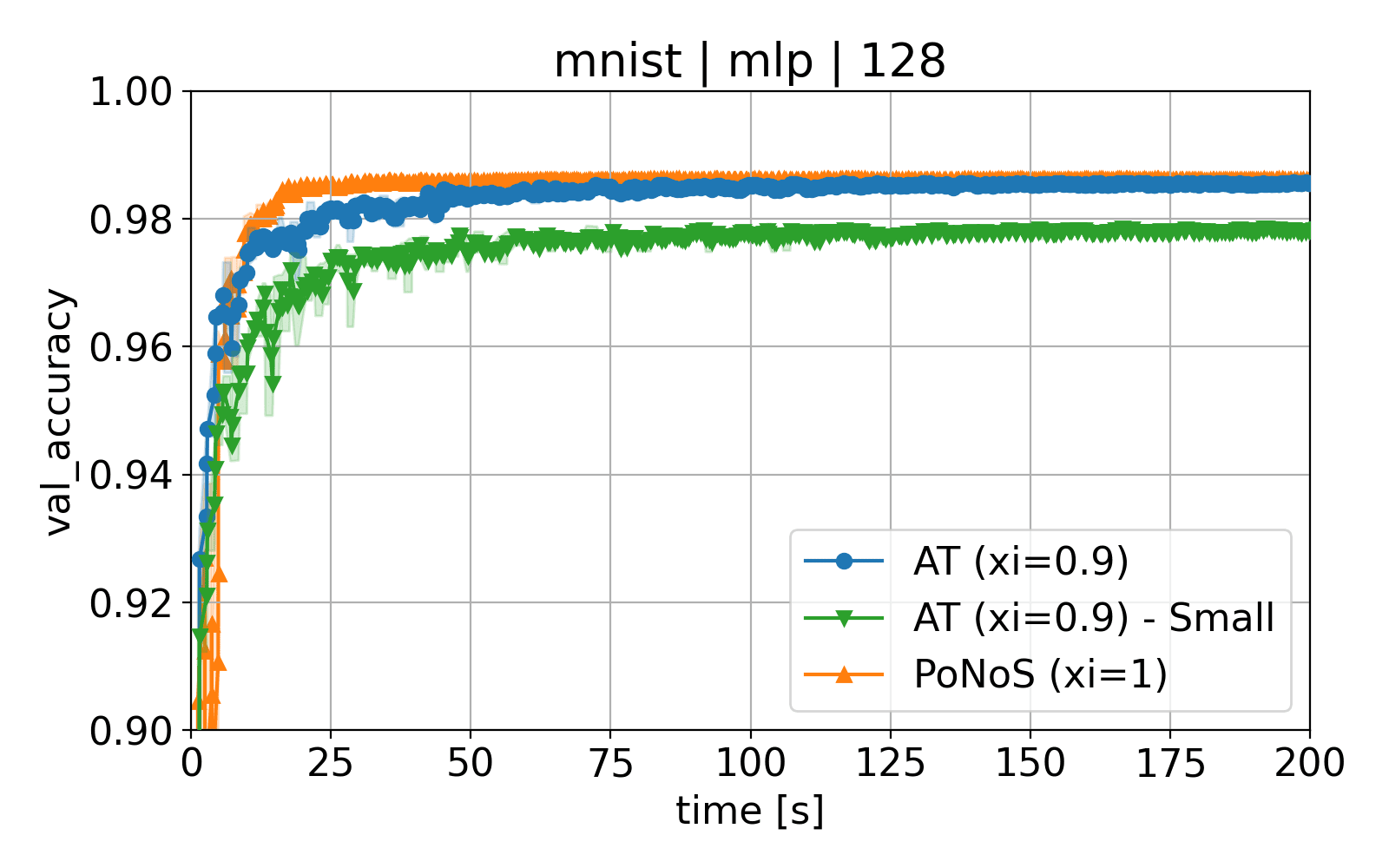}
    
    \includegraphics[width=0.26\linewidth]{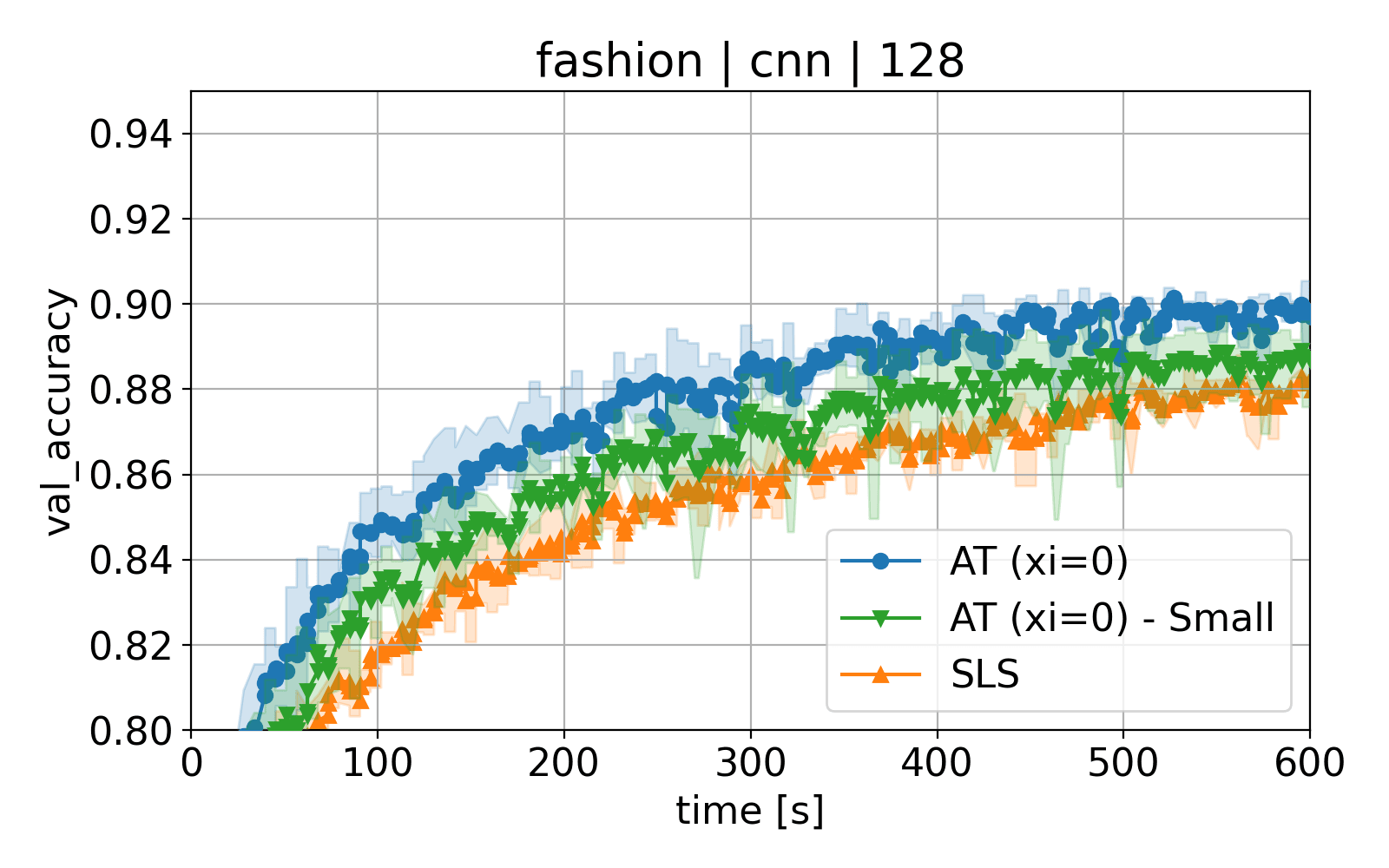}
    \includegraphics[width=0.26\linewidth]{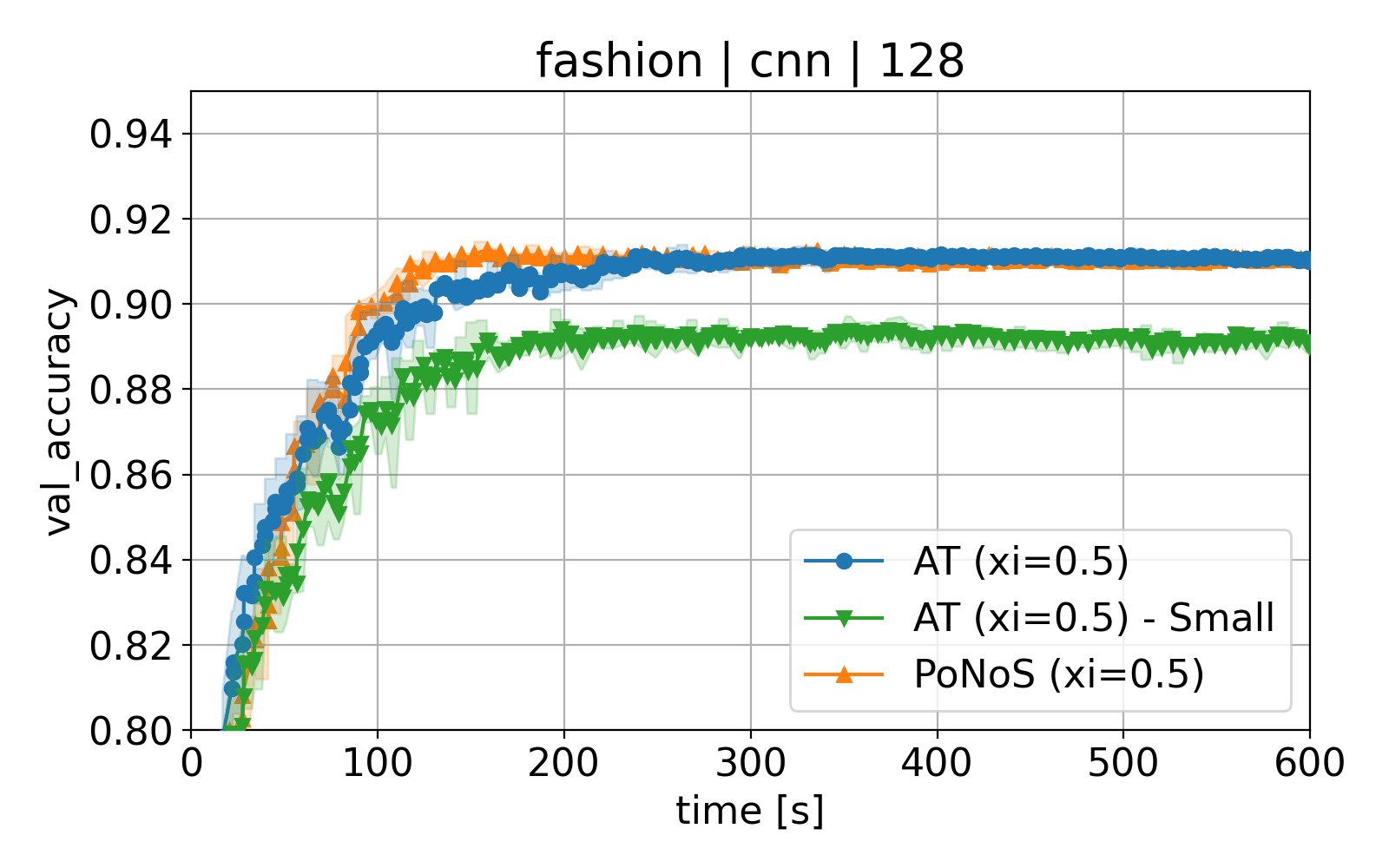}
    \includegraphics[width=0.26\linewidth]{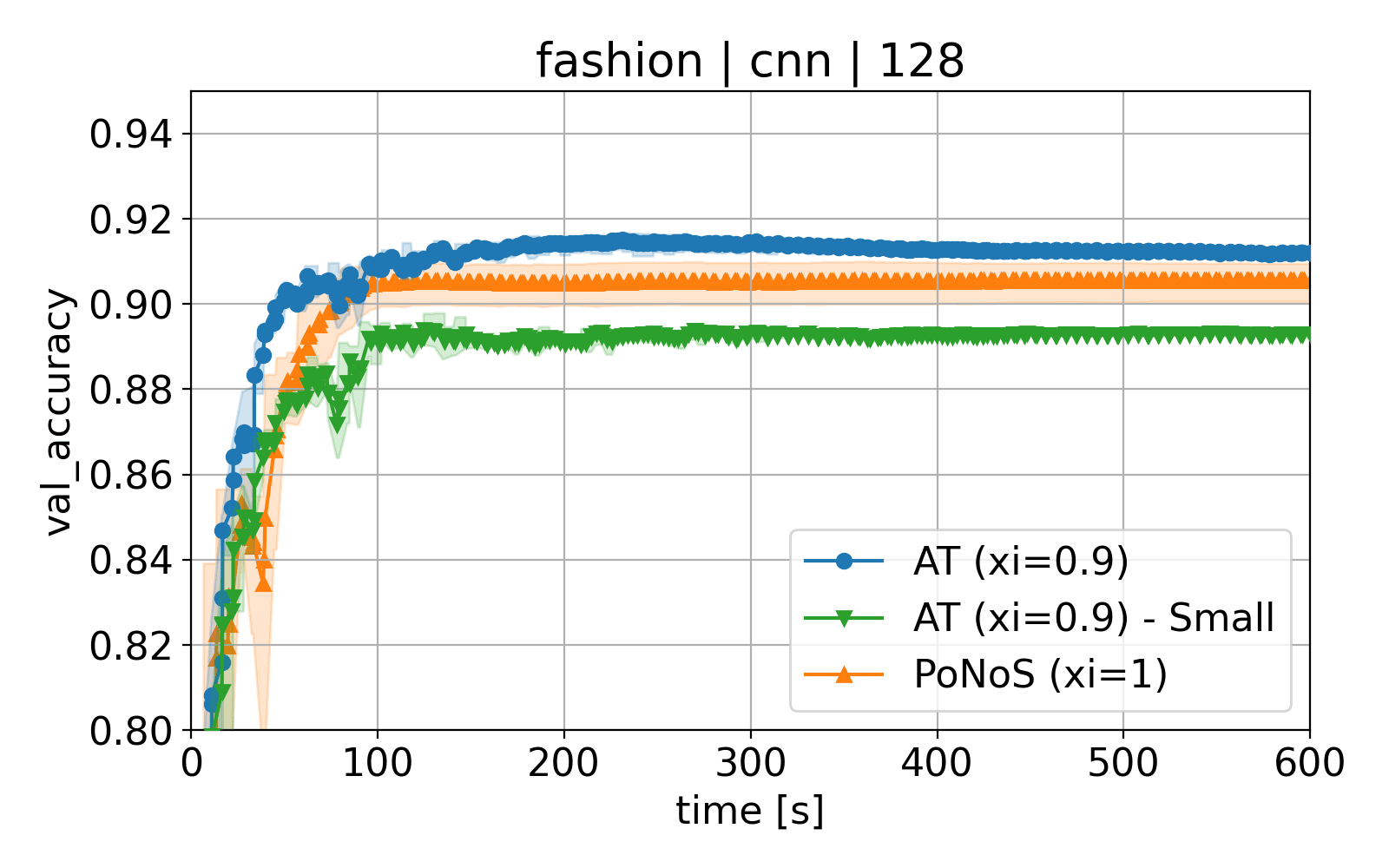}
    
    \includegraphics[width=0.26\linewidth]{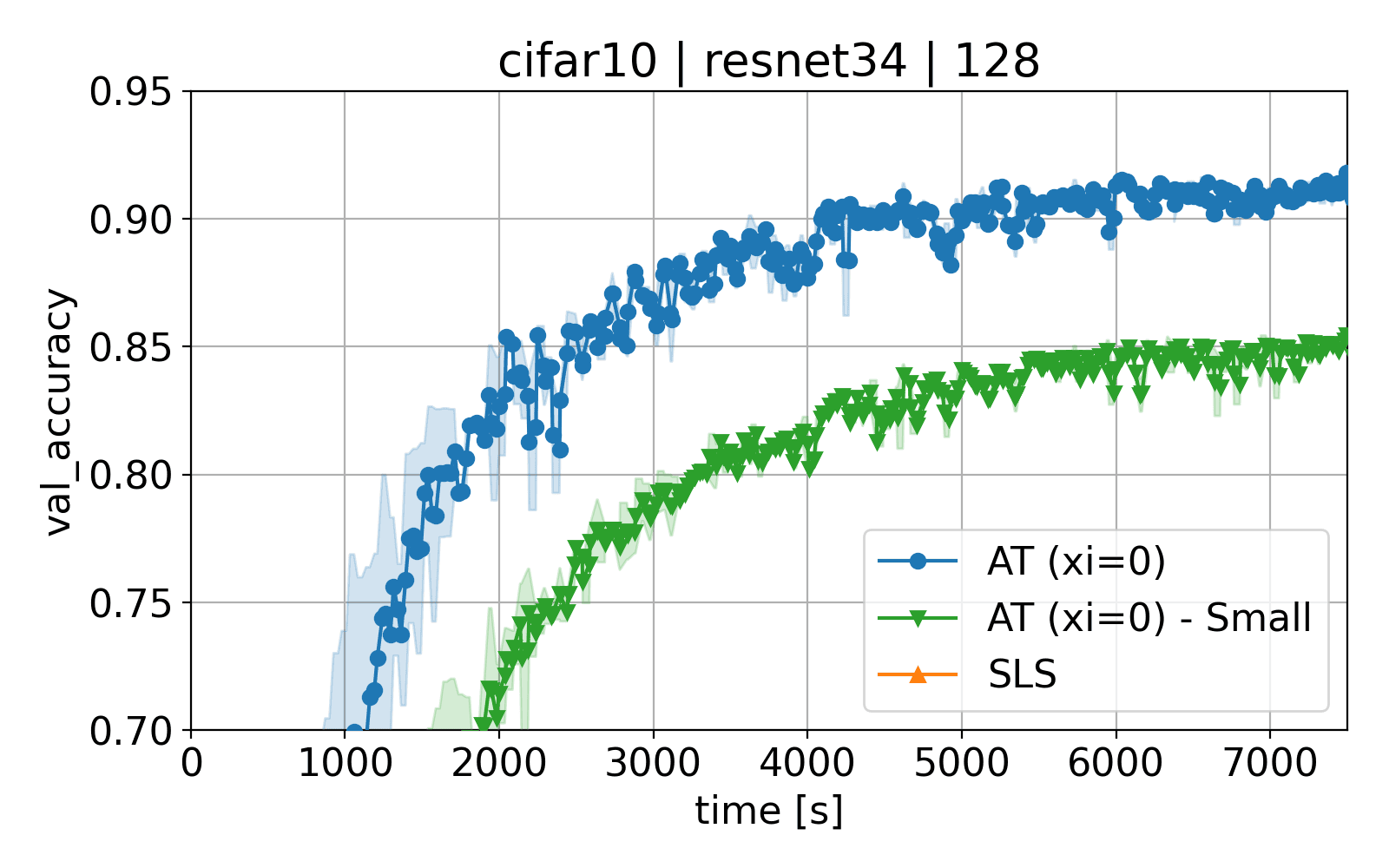}
    \includegraphics[width=0.26\linewidth]{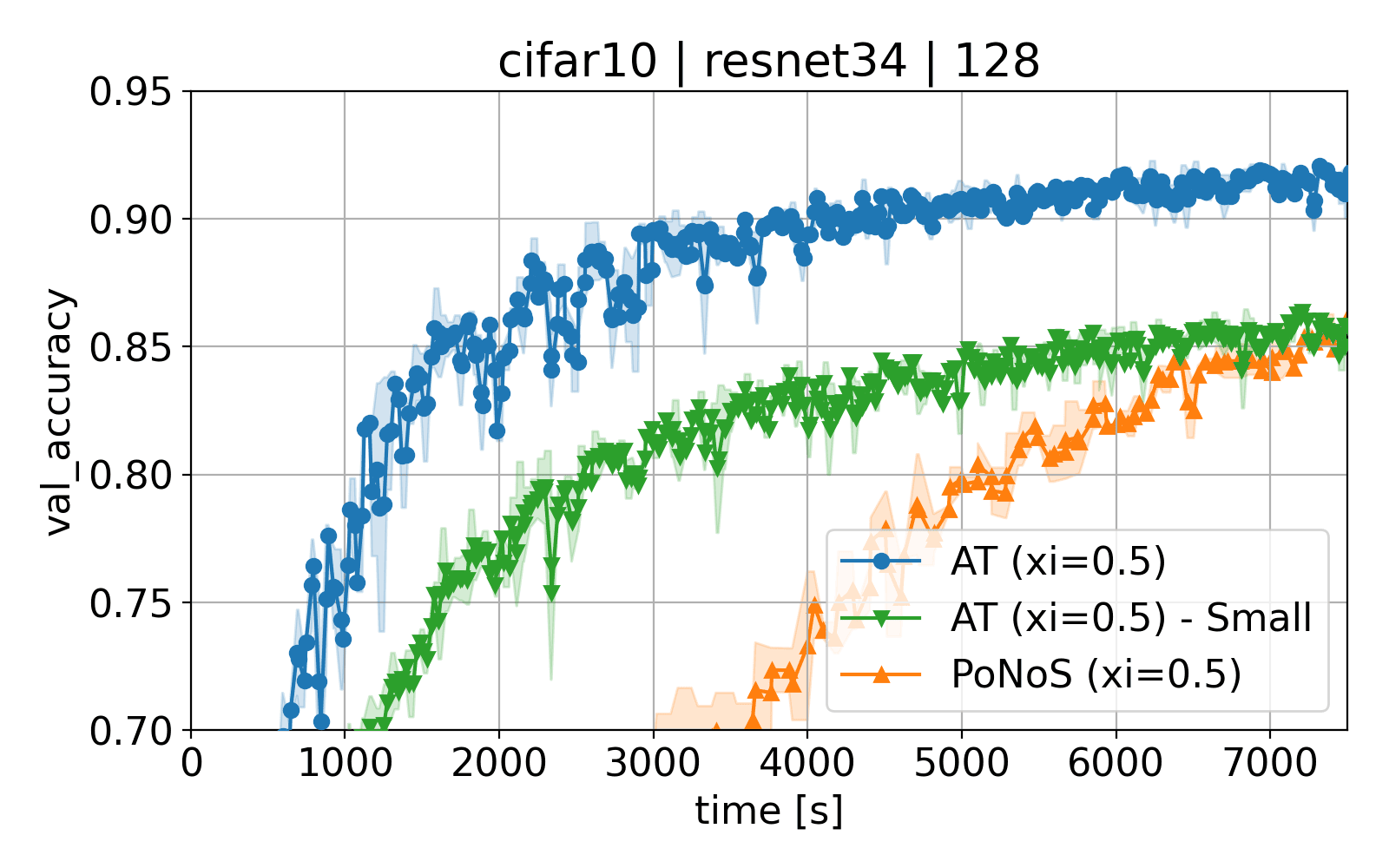}
    \includegraphics[width=0.26\linewidth]{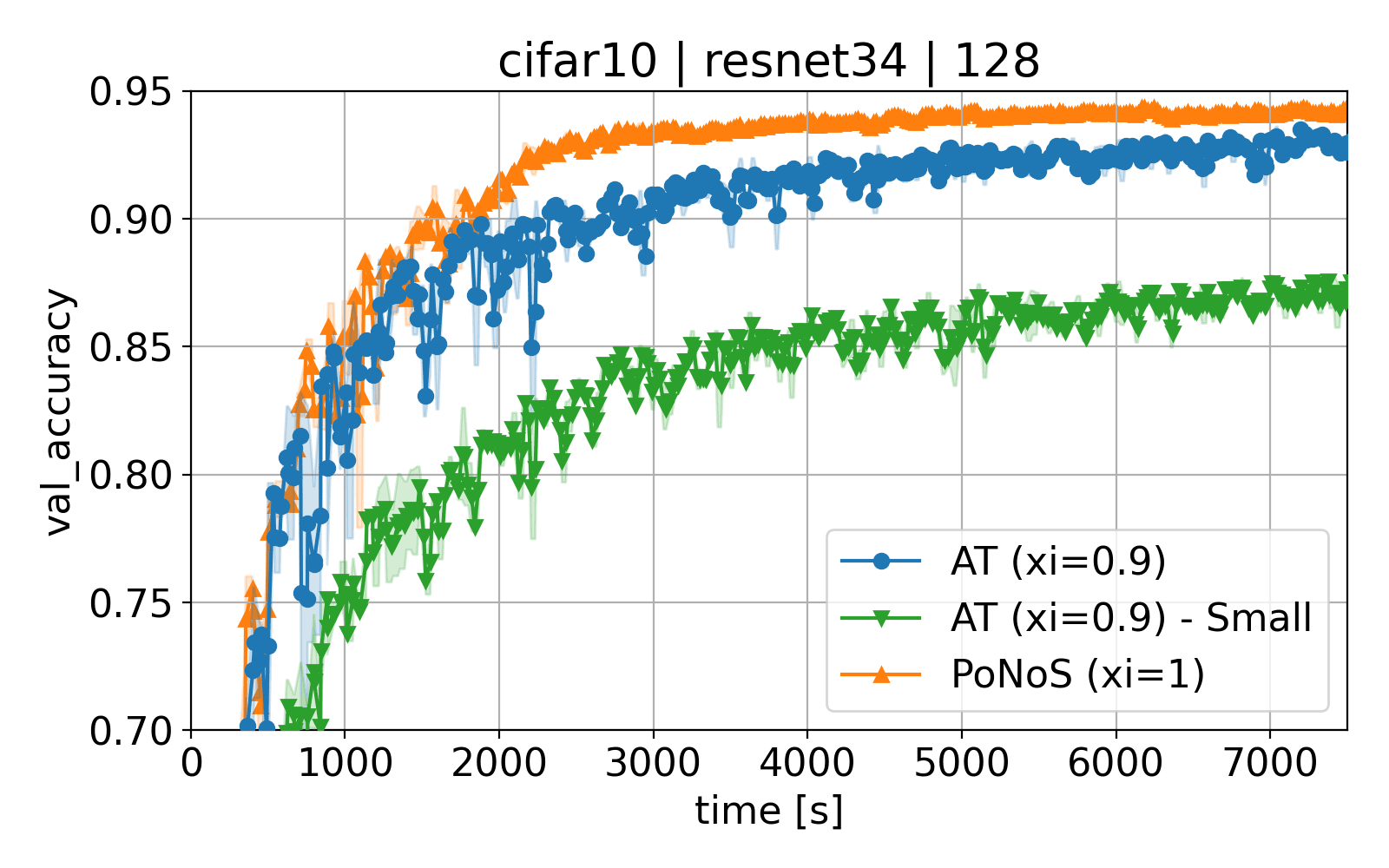}
    
    \caption{Test accuracy (labeled "val" in the figures) as a function of the elapsed time during training using adaptive transfer and monotone (first column) and nonmonotone (other columns) line search methods in stochastic problems. 
    }
    \label{fig:comparison_validation_mini_batch}
\end{figure}

We report in Figures \ref{fig:comparison_validation_full_batch} and \ref{fig:comparison_validation_mini_batch} the test performances as a function of time, showing the test loss for the regression task and the test accuracy for the classification problems. In the plots the small model performances are also reported, showing the performance gap between the small and the target models employed by AT. Each row corresponds to a different training experiment. We can also note how AT was able to reach higher quality solutions in most cases compared to its competitors. The average of three runs is reported, with the shaded area indicating the minimum and maximum values.

\begin{figure}[h!]
    \centering
    \includegraphics[width=0.26\linewidth]{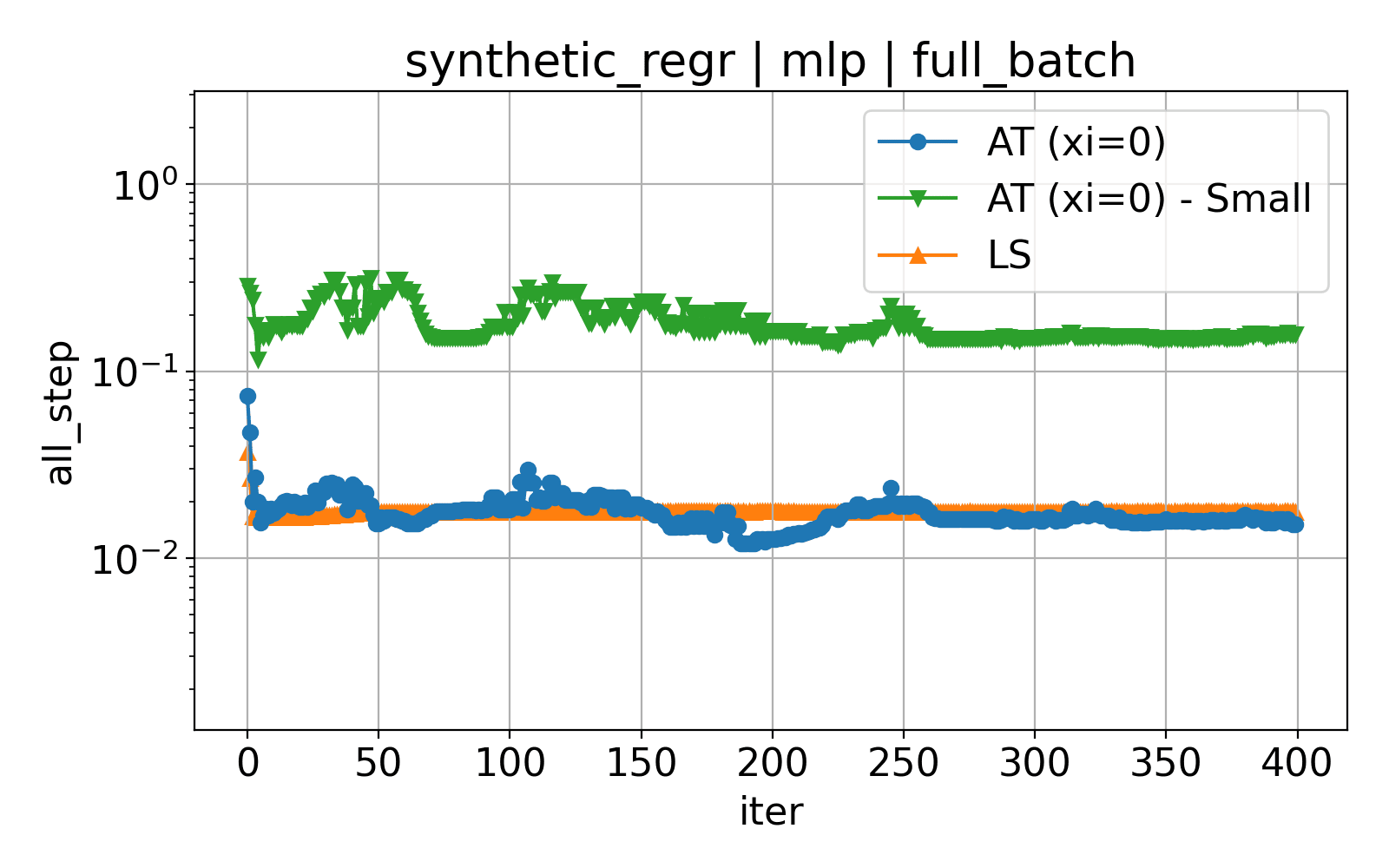}
    \includegraphics[width=0.26\linewidth]{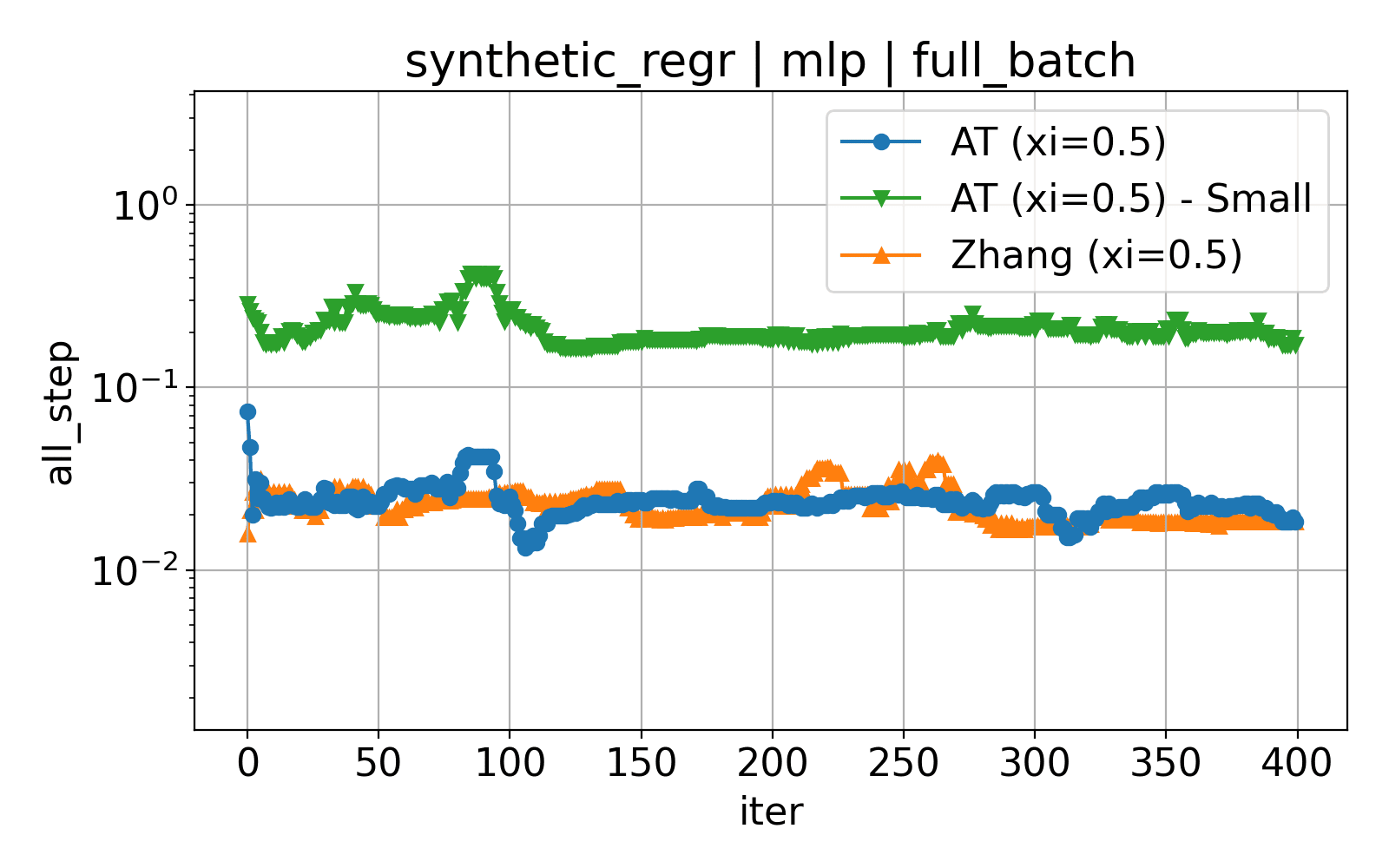}
    \includegraphics[width=0.26\linewidth]{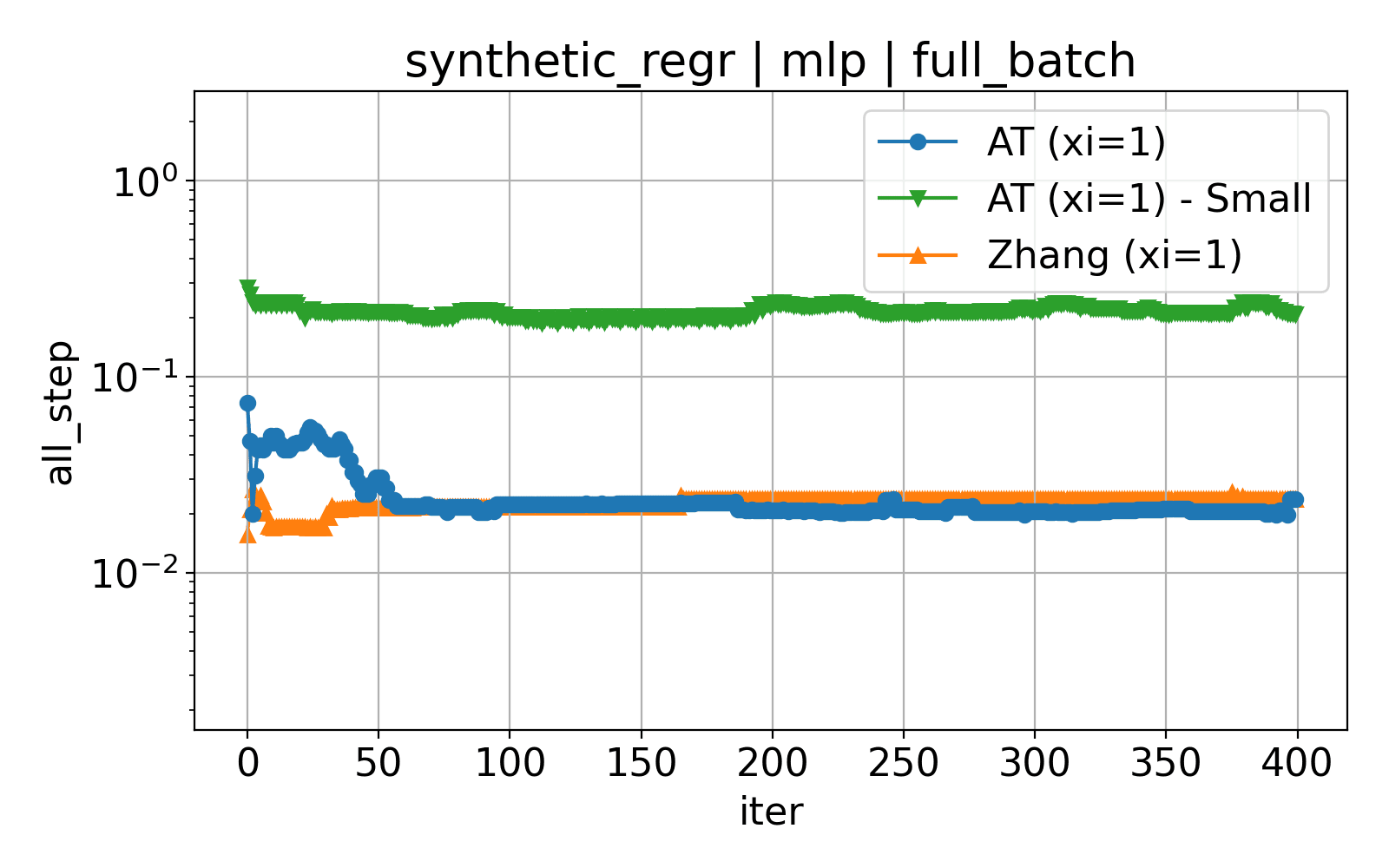}
    
    \includegraphics[width=0.26\linewidth]{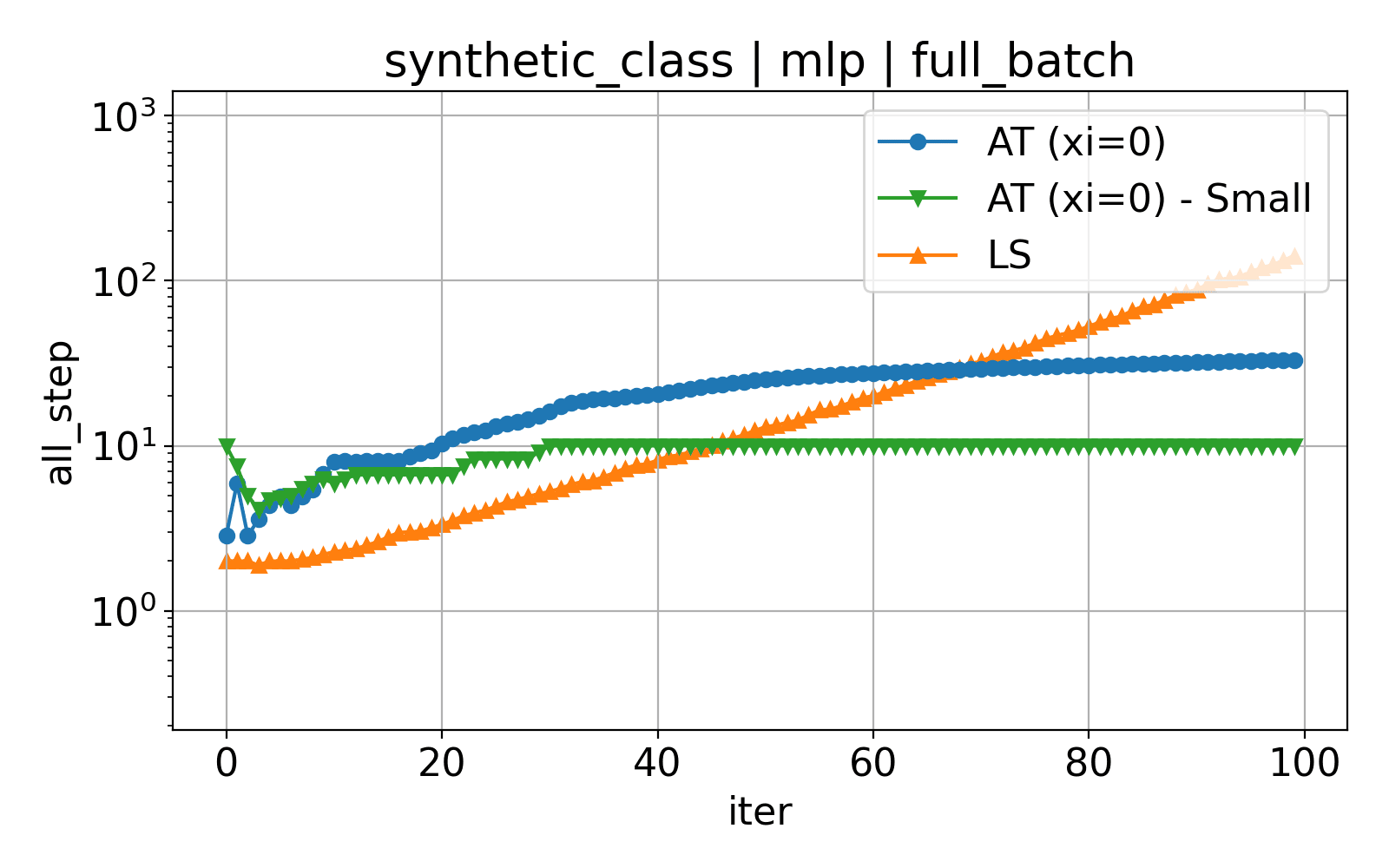}
    \includegraphics[width=0.26\linewidth]{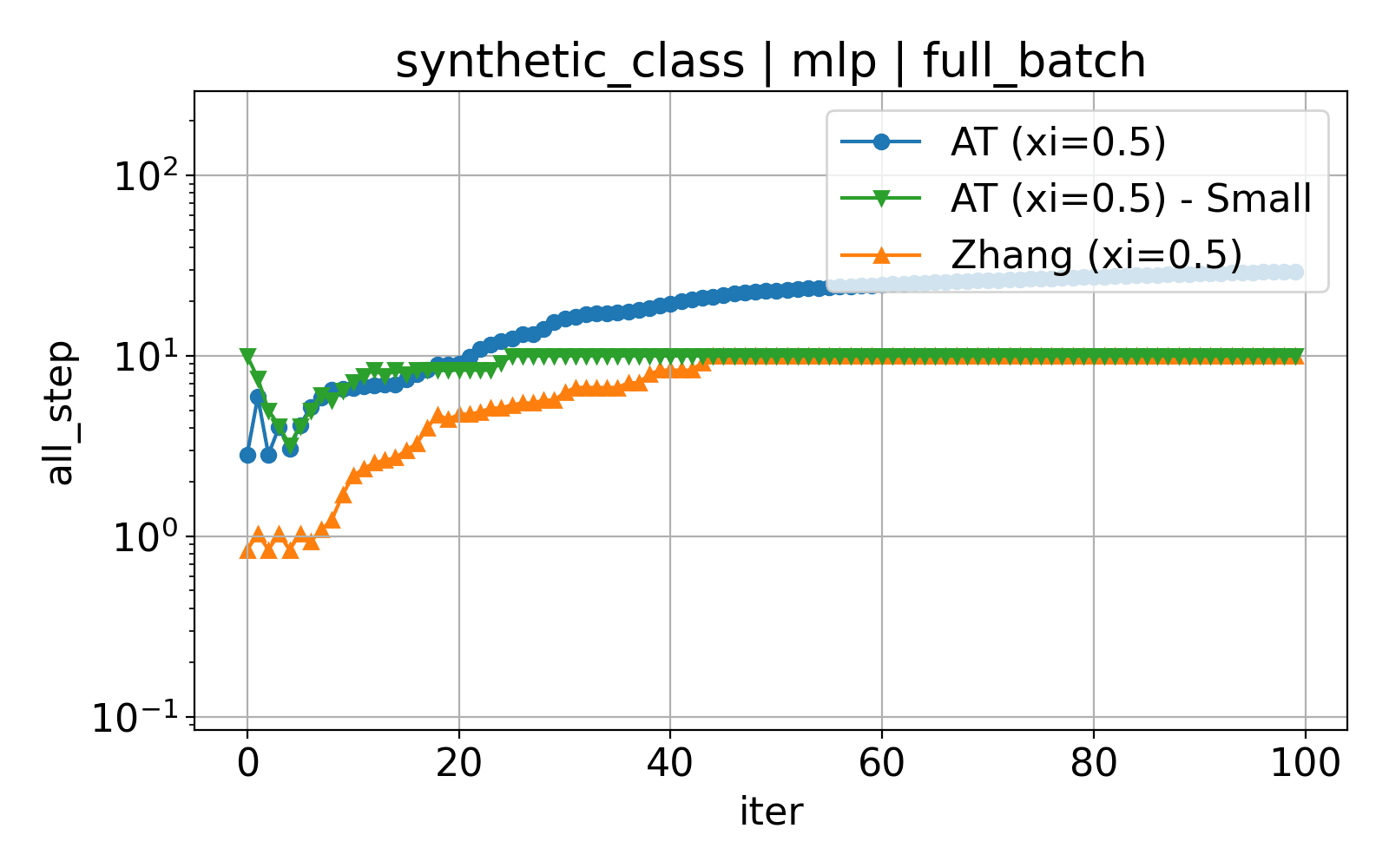}
    \includegraphics[width=0.26\linewidth]{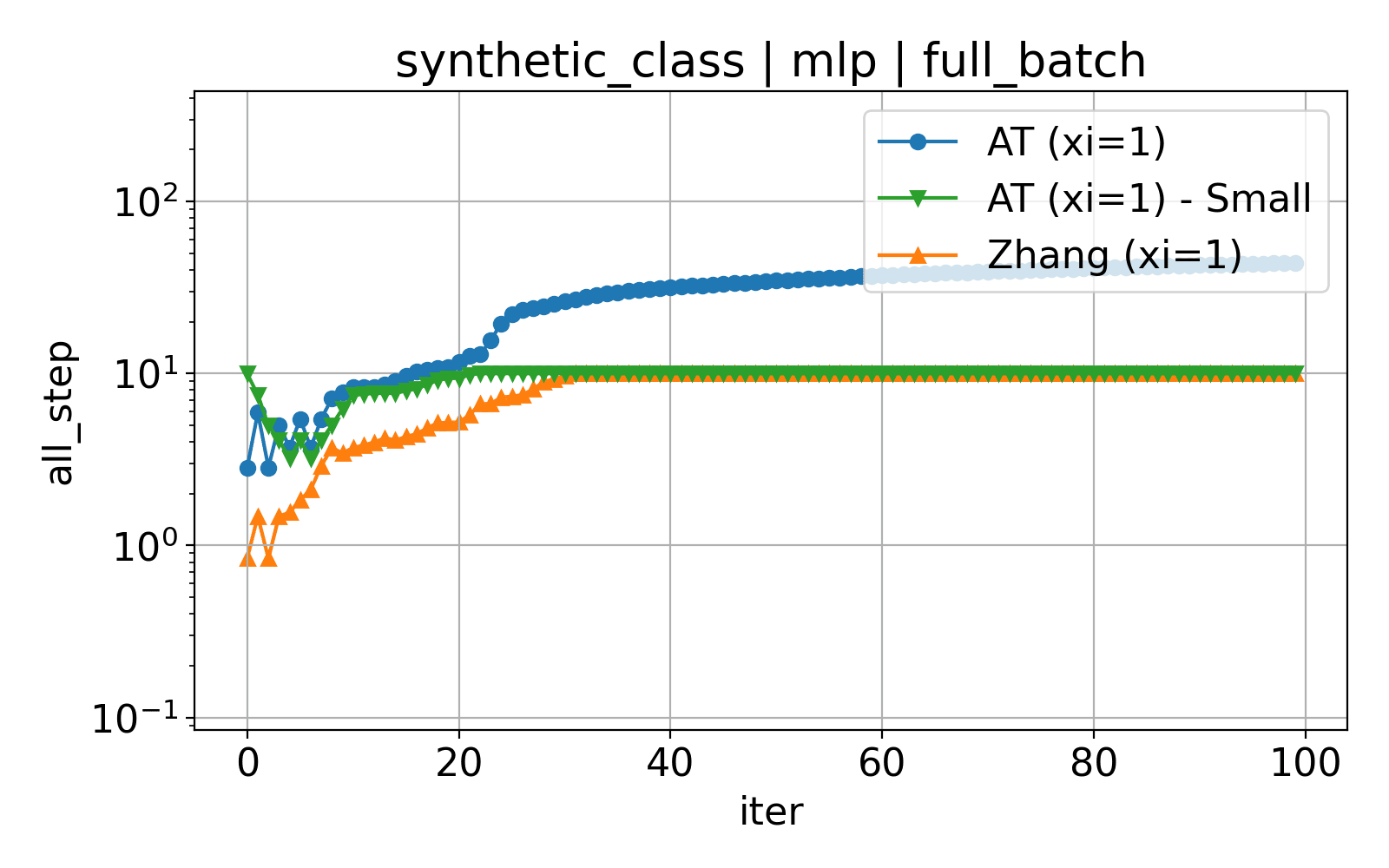}
    
    \includegraphics[width=0.26\linewidth]{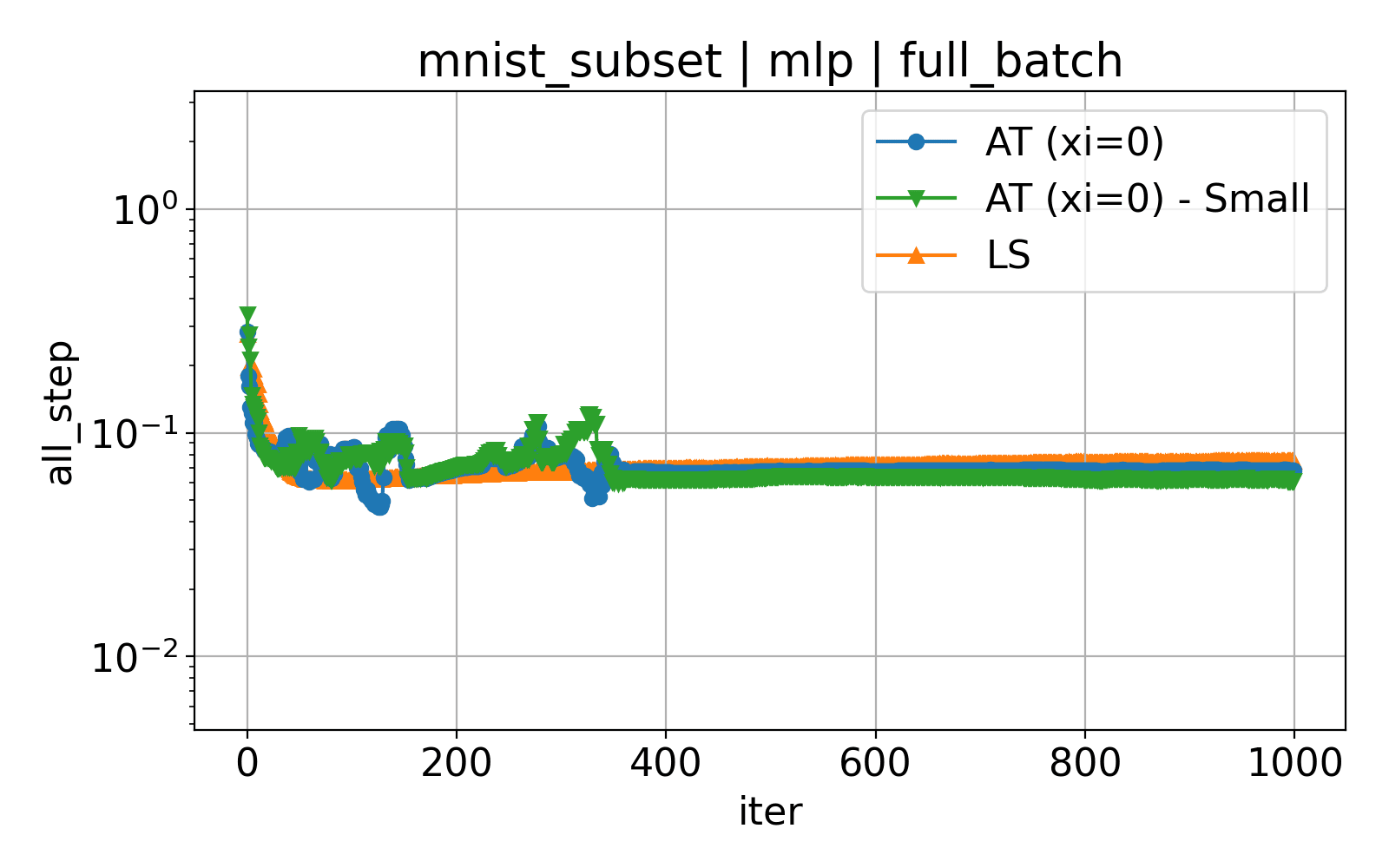}
    \includegraphics[width=0.26\linewidth]{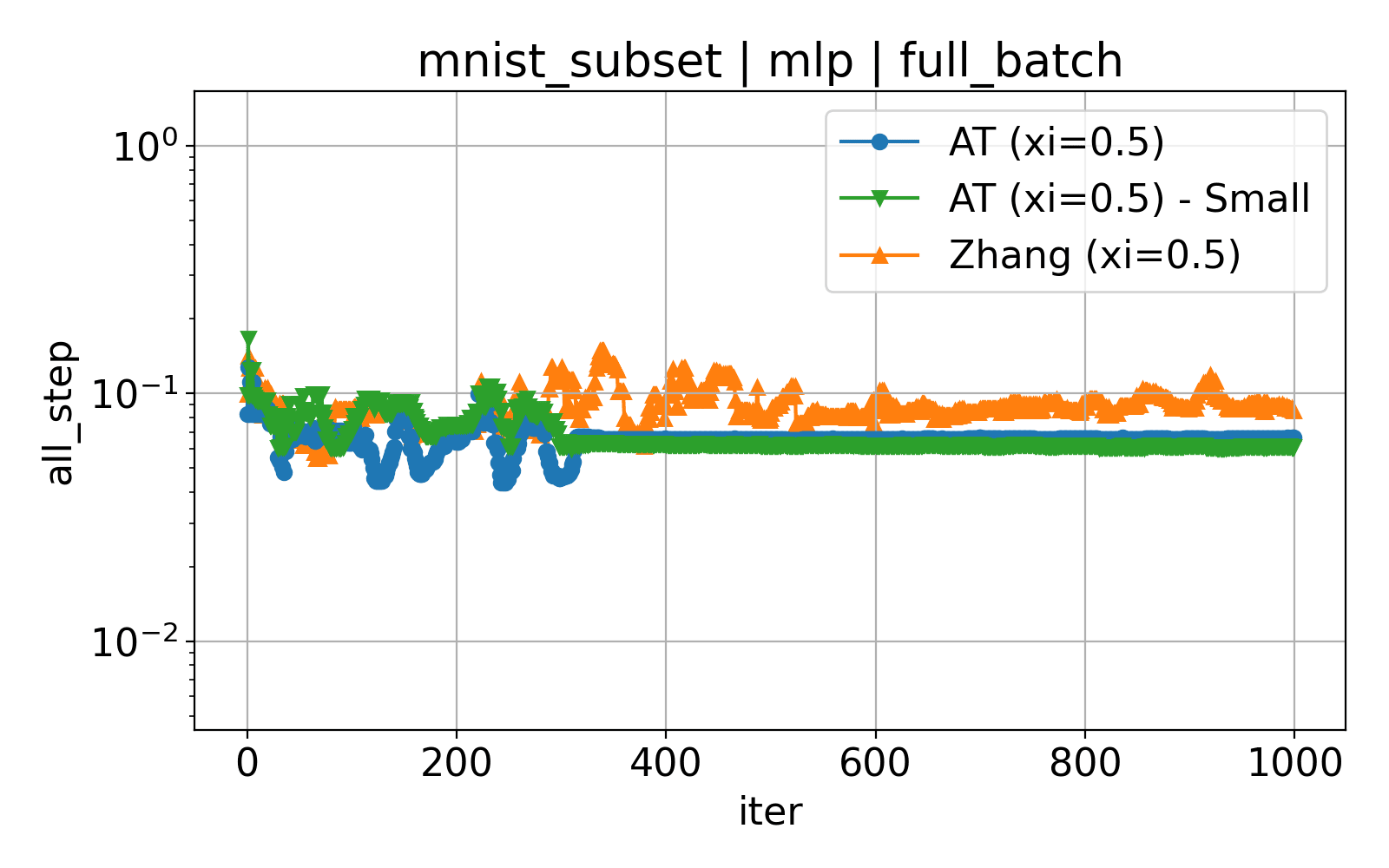}
    \includegraphics[width=0.26\linewidth]{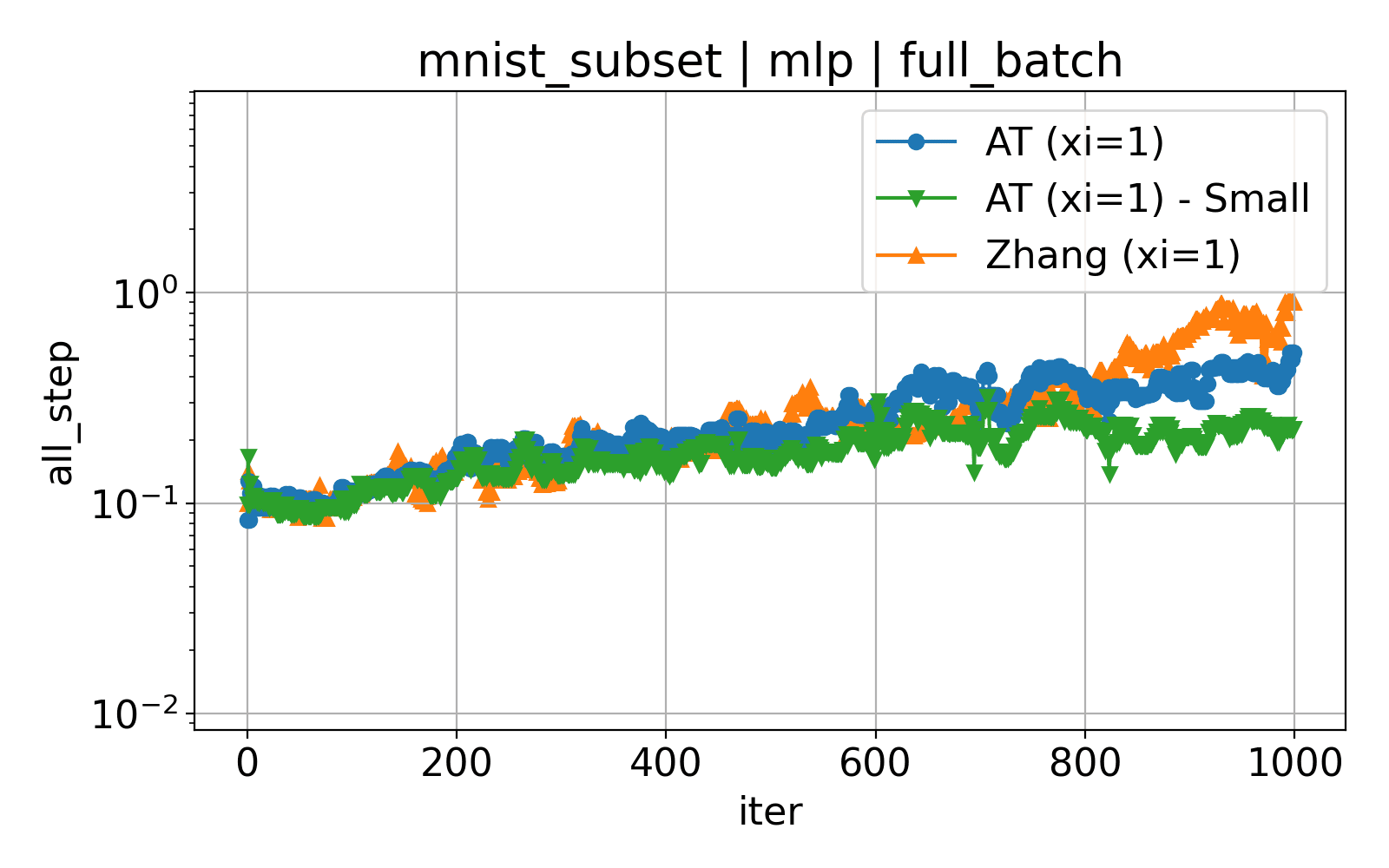}
    
    \includegraphics[width=0.26\linewidth]{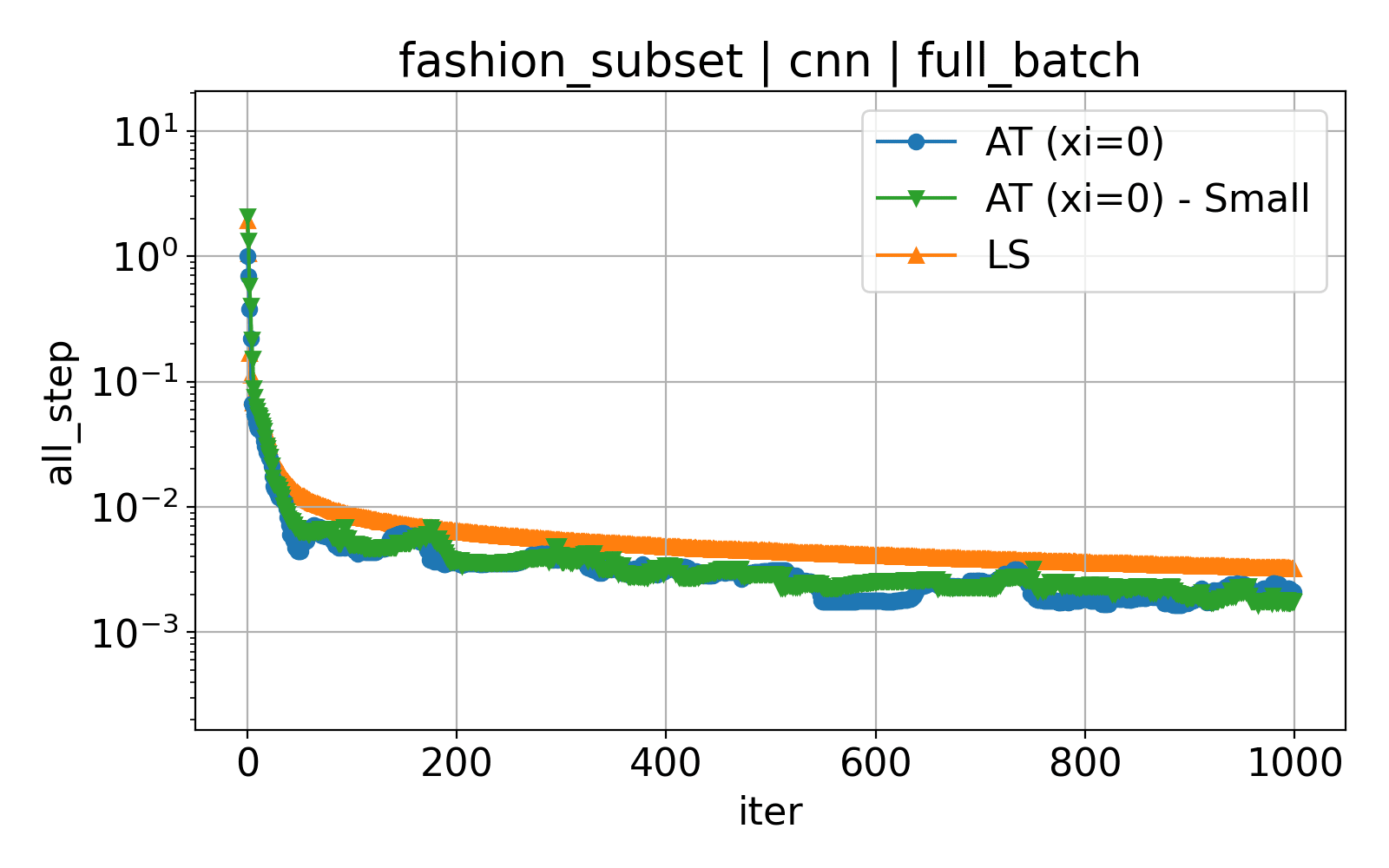}
    \includegraphics[width=0.26\linewidth]{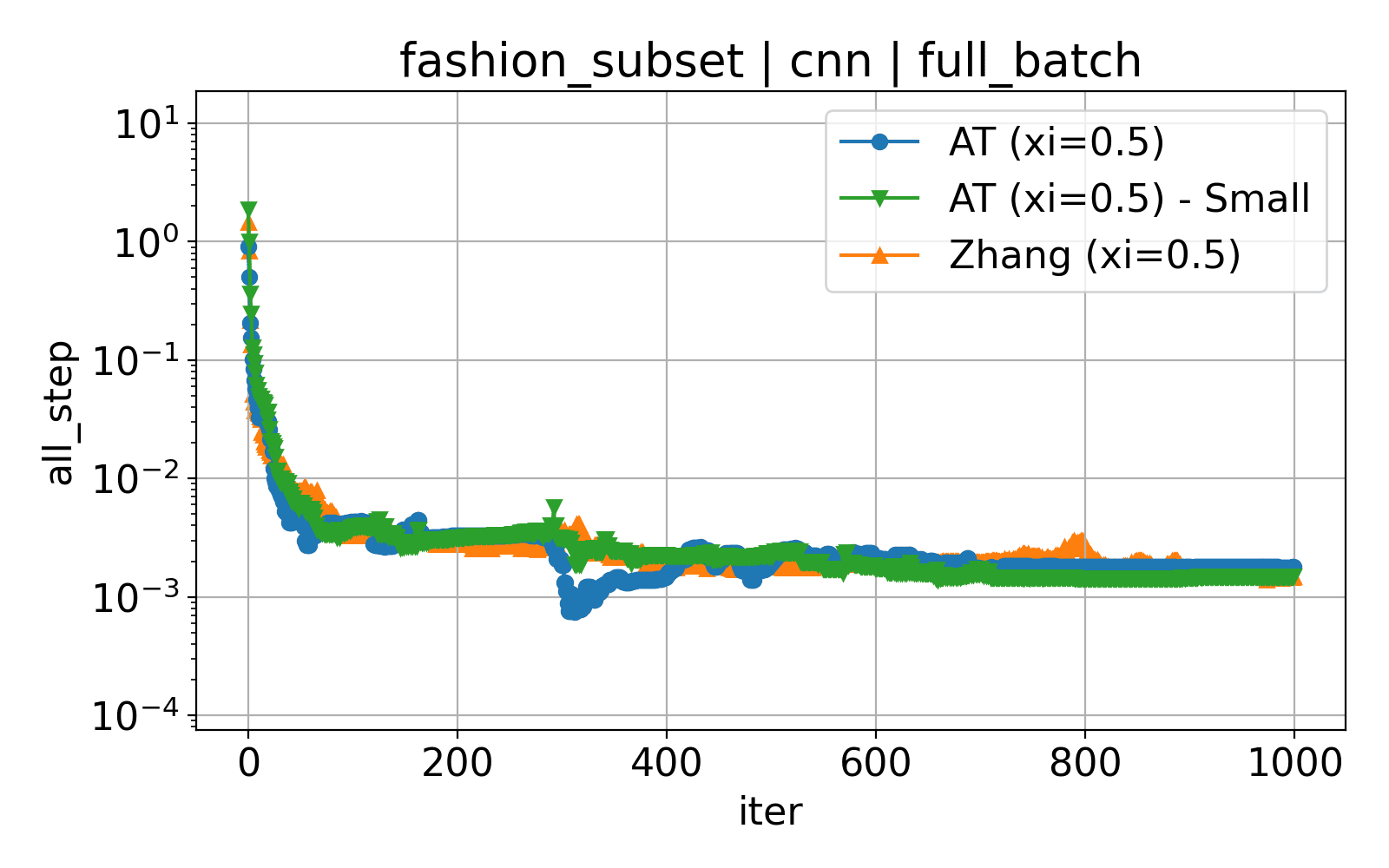}
    \includegraphics[width=0.26\linewidth]{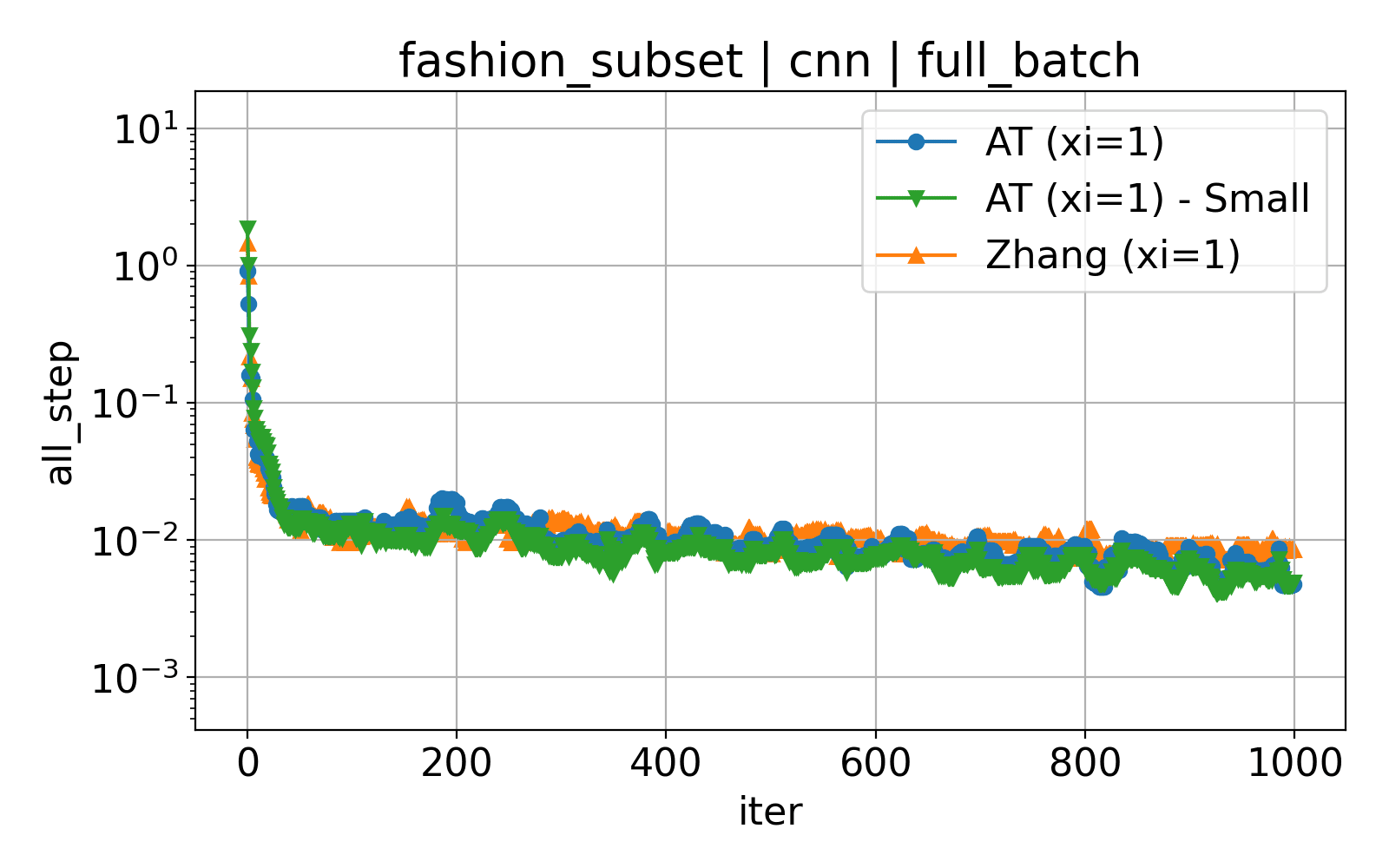}
    
    \caption{Step size employed during the training with adaptive transfer and monotone (first column) and nonmonotone (other columns) line search methods in deterministic problems.}
    \label{fig:accepted_steps_deterministc}
\end{figure}

\begin{figure}[h!]
    \centering
    \includegraphics[width=0.26\linewidth]{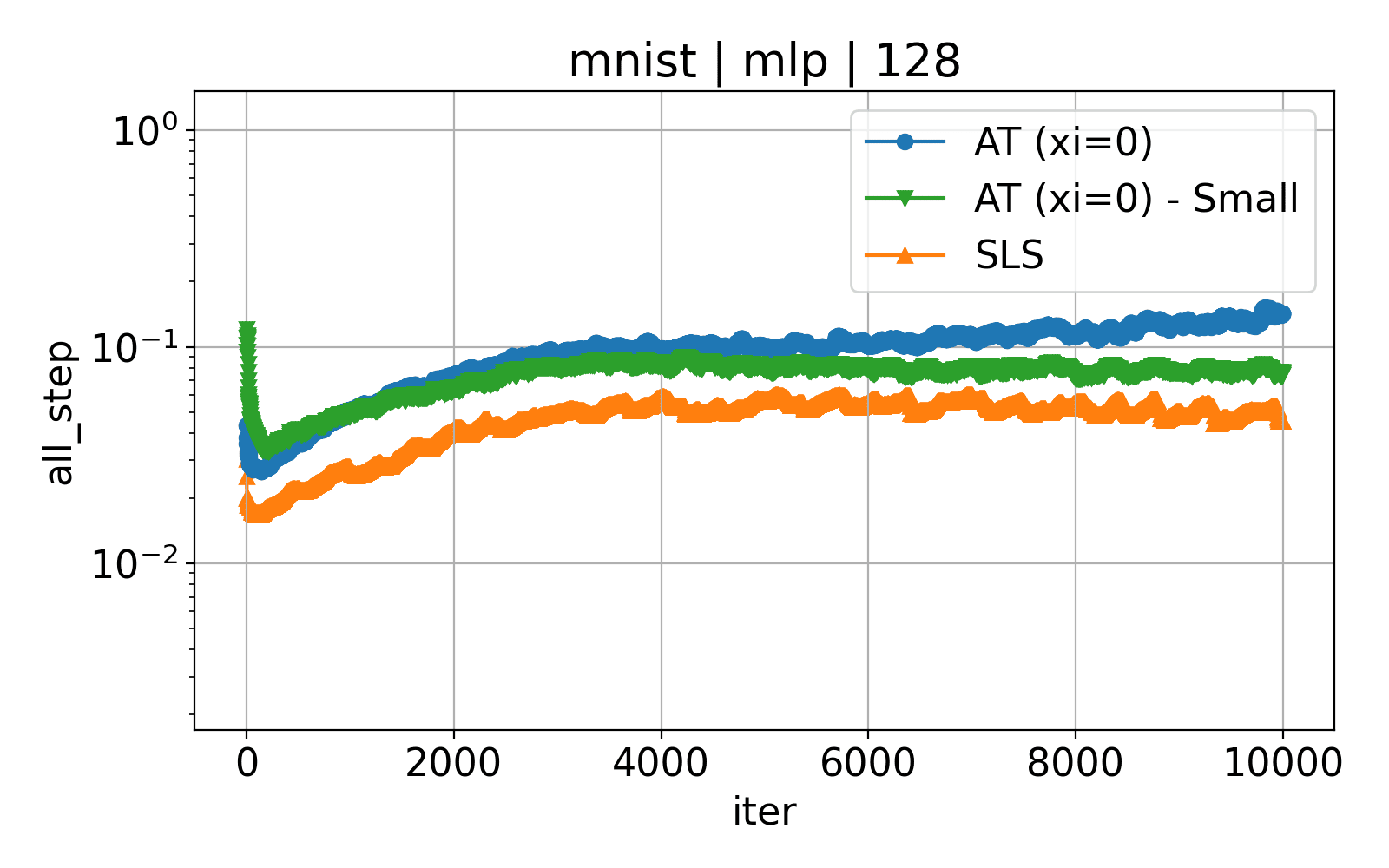}
    \includegraphics[width=0.26\linewidth]{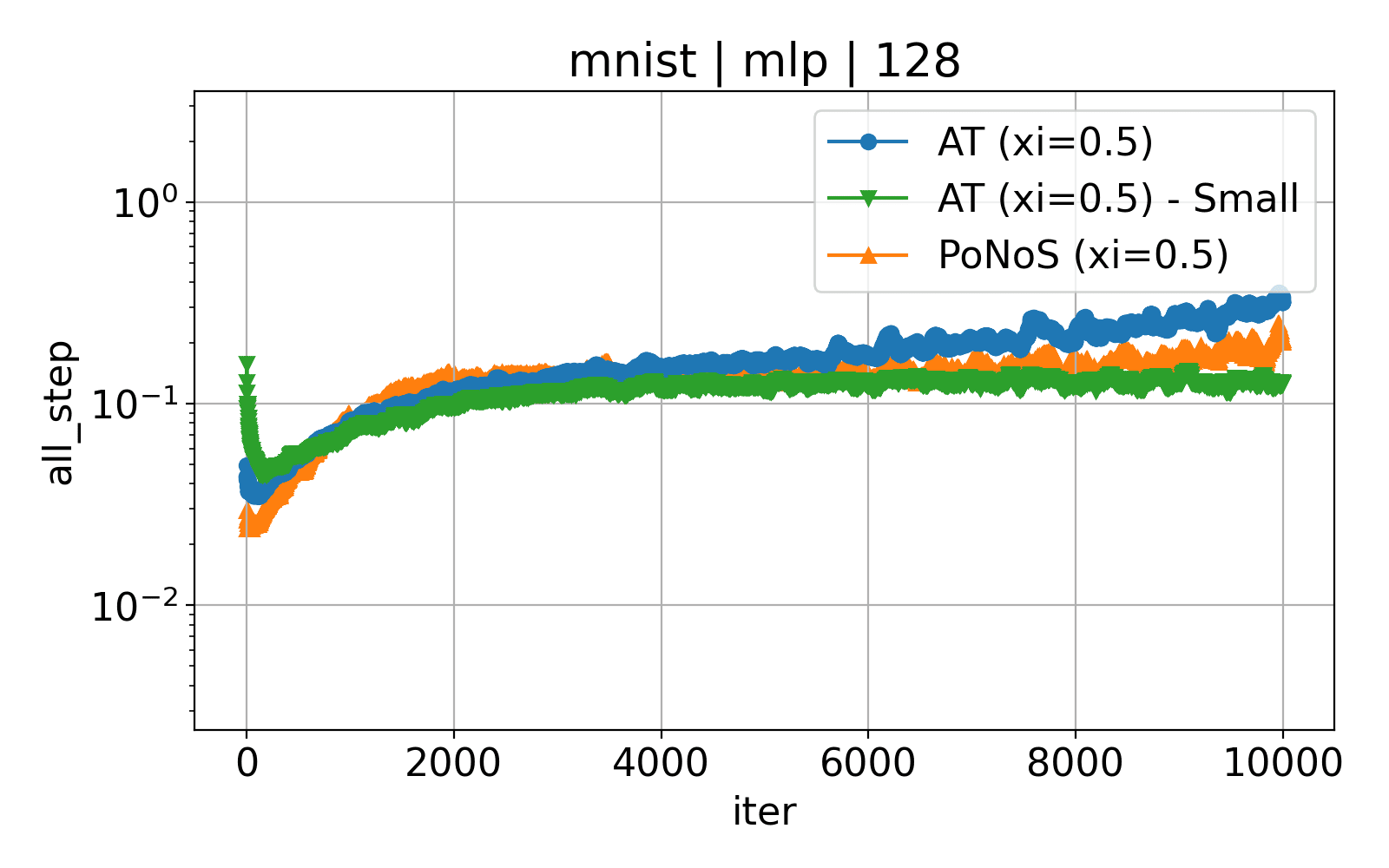}
    \includegraphics[width=0.26\linewidth]{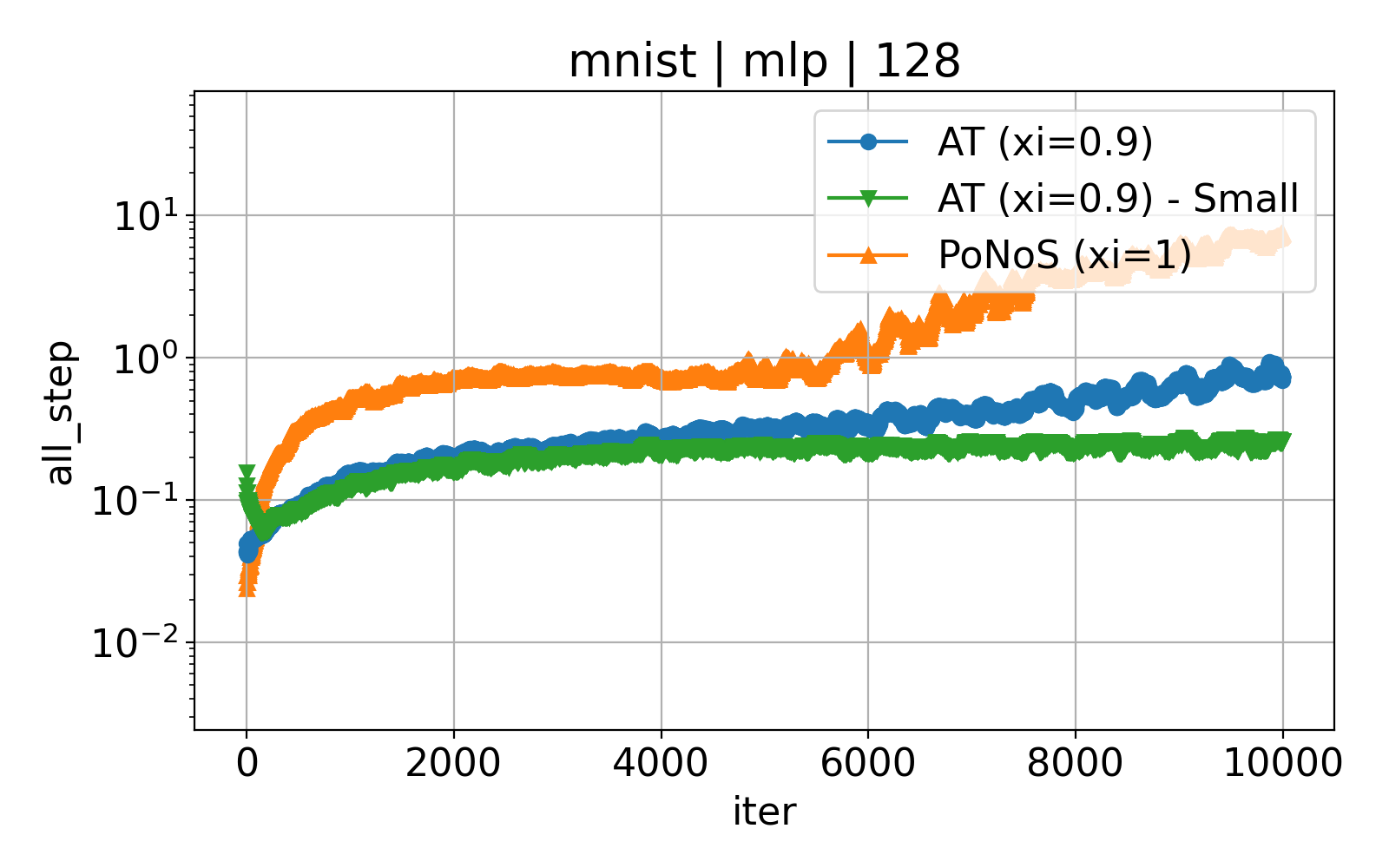}
    
    \includegraphics[width=0.26\linewidth]{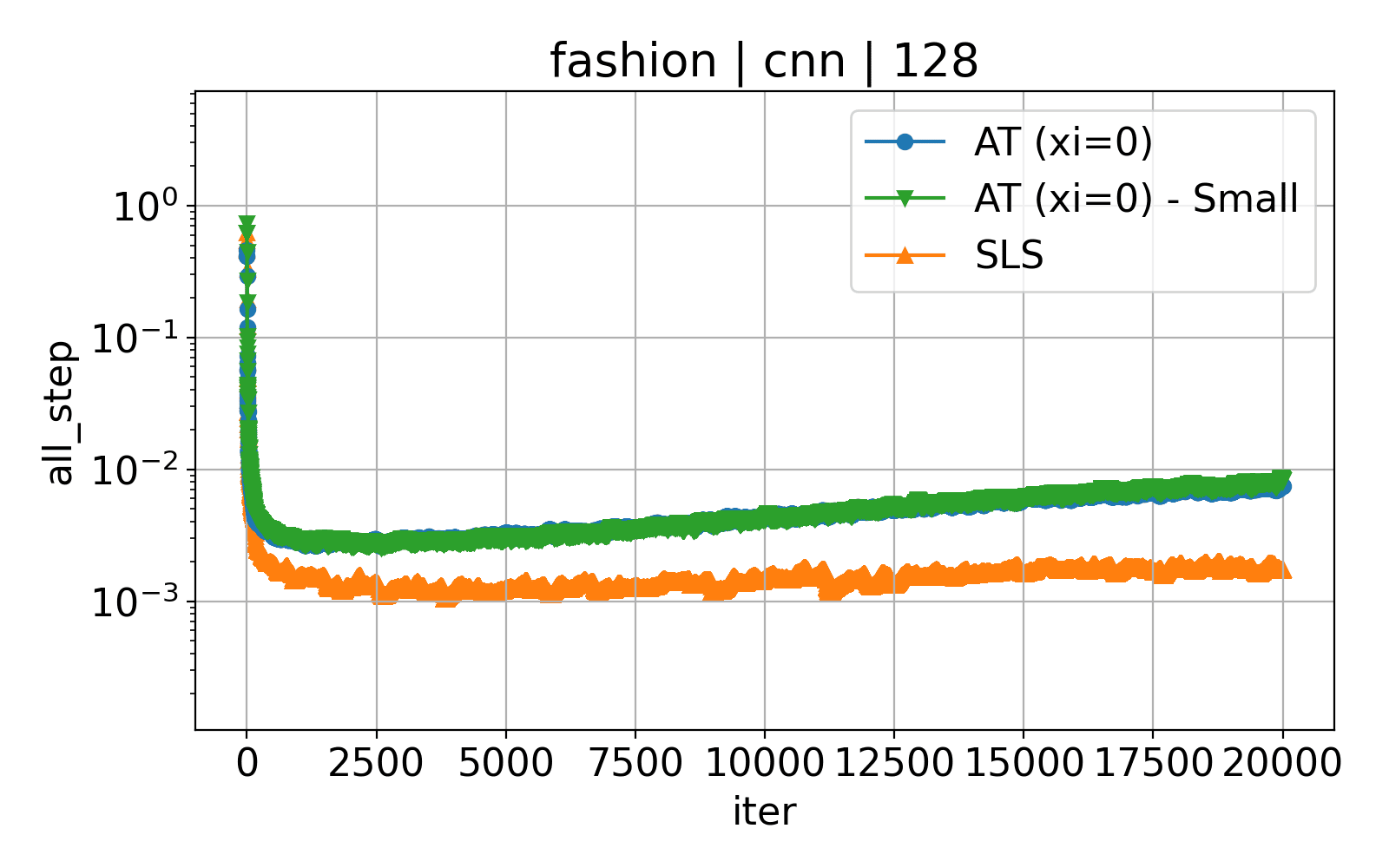}
    \includegraphics[width=0.26\linewidth]{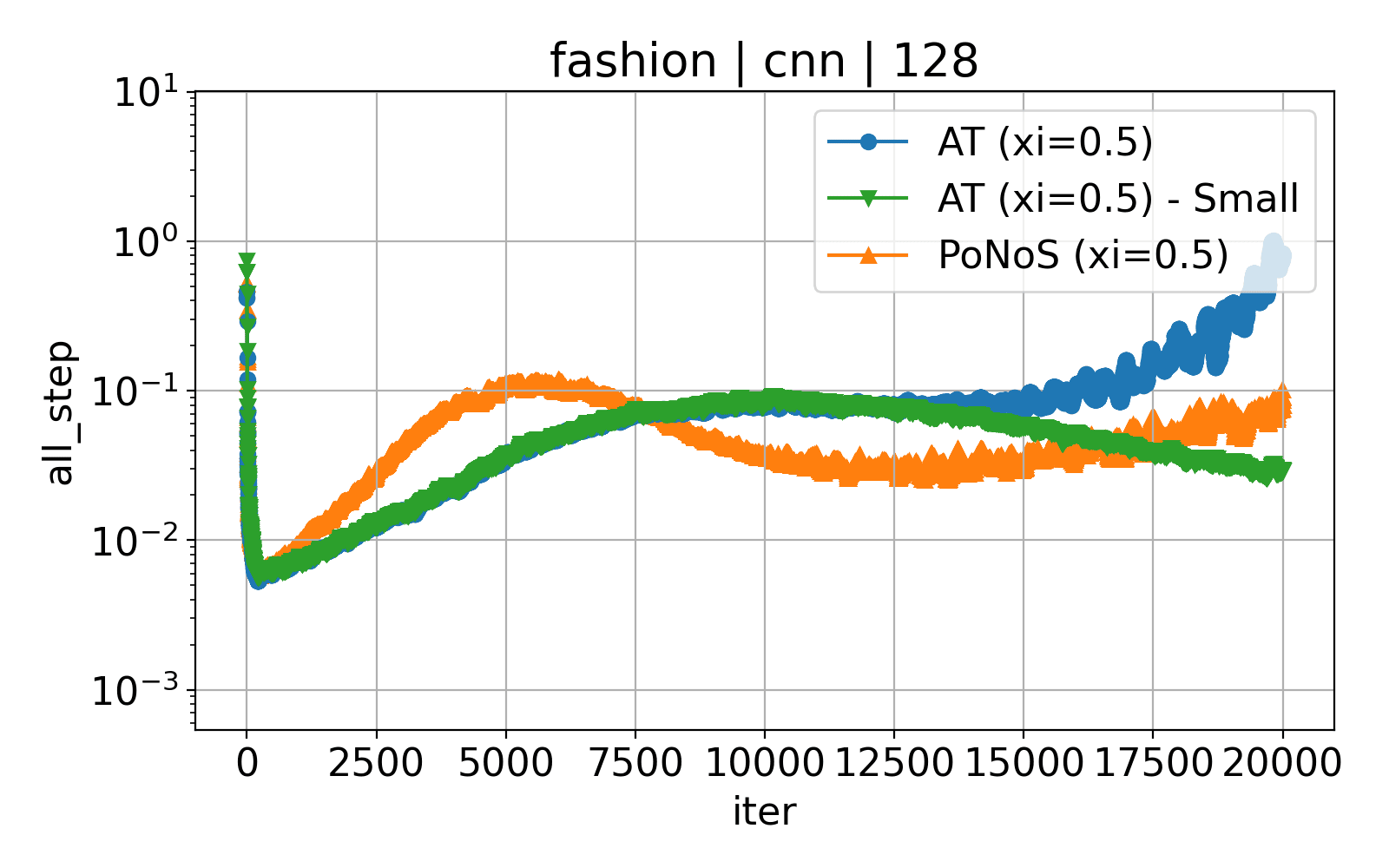}
    \includegraphics[width=0.26\linewidth]{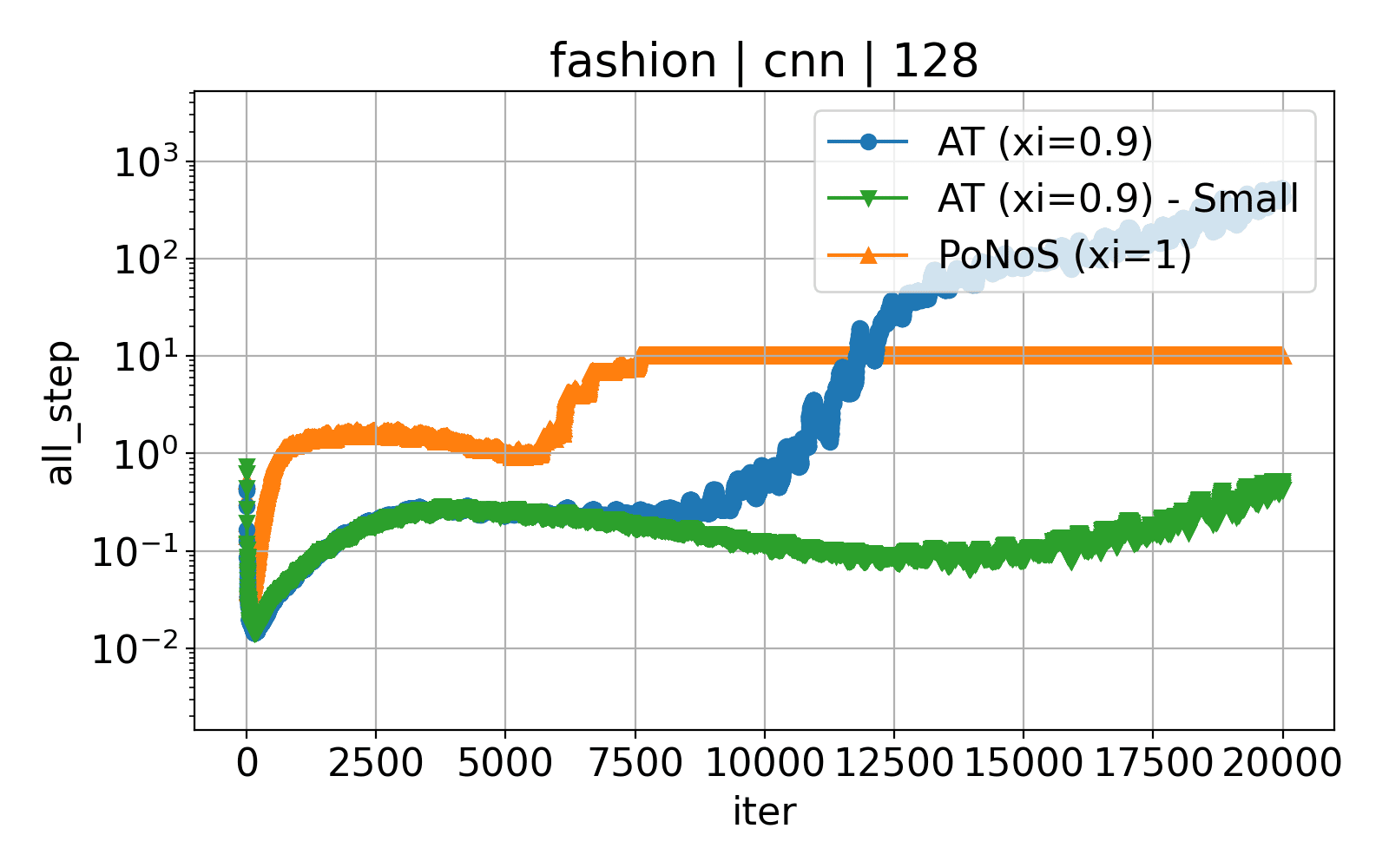}
    
    \includegraphics[width=0.26\linewidth]{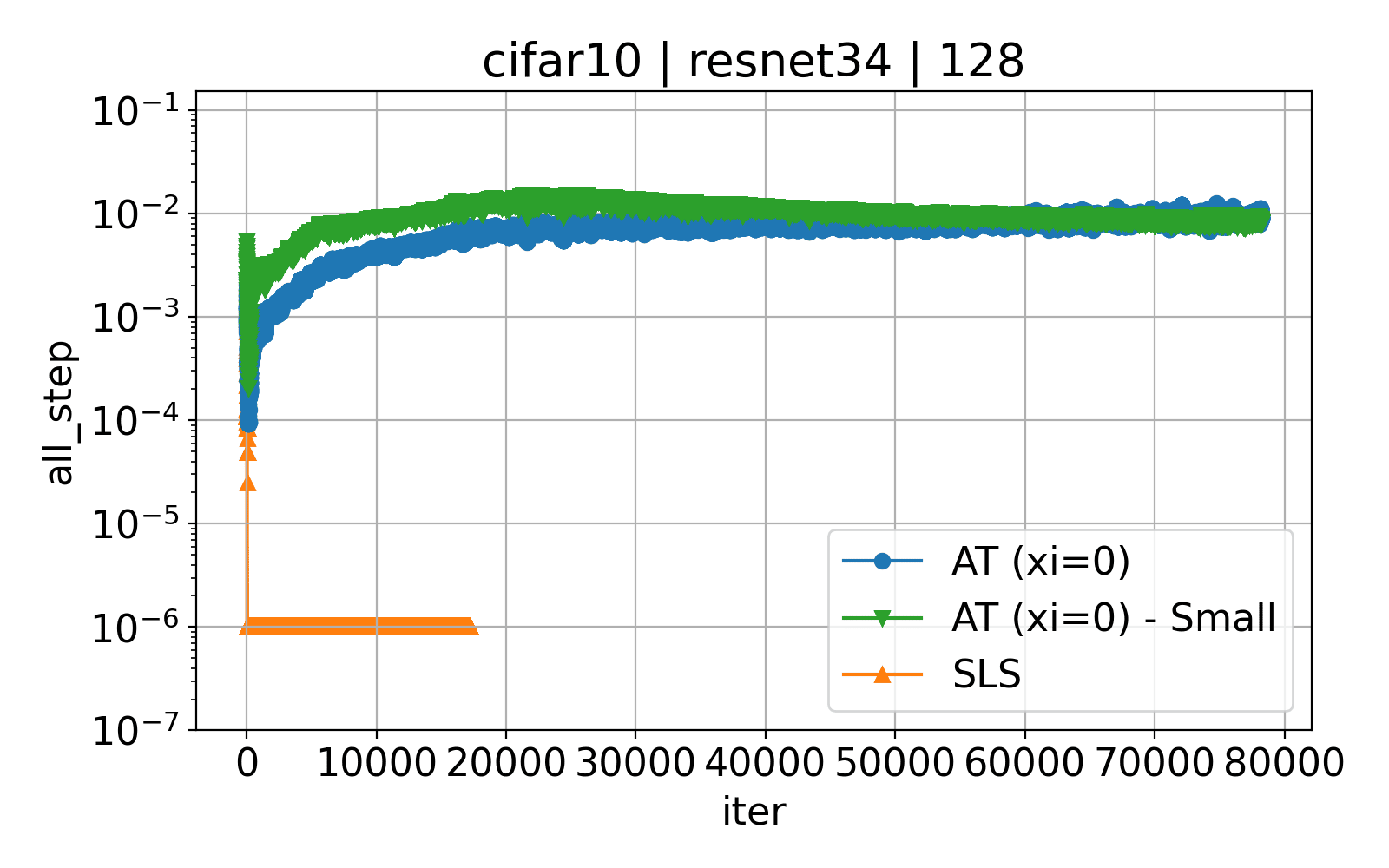}
    \includegraphics[width=0.26\linewidth]{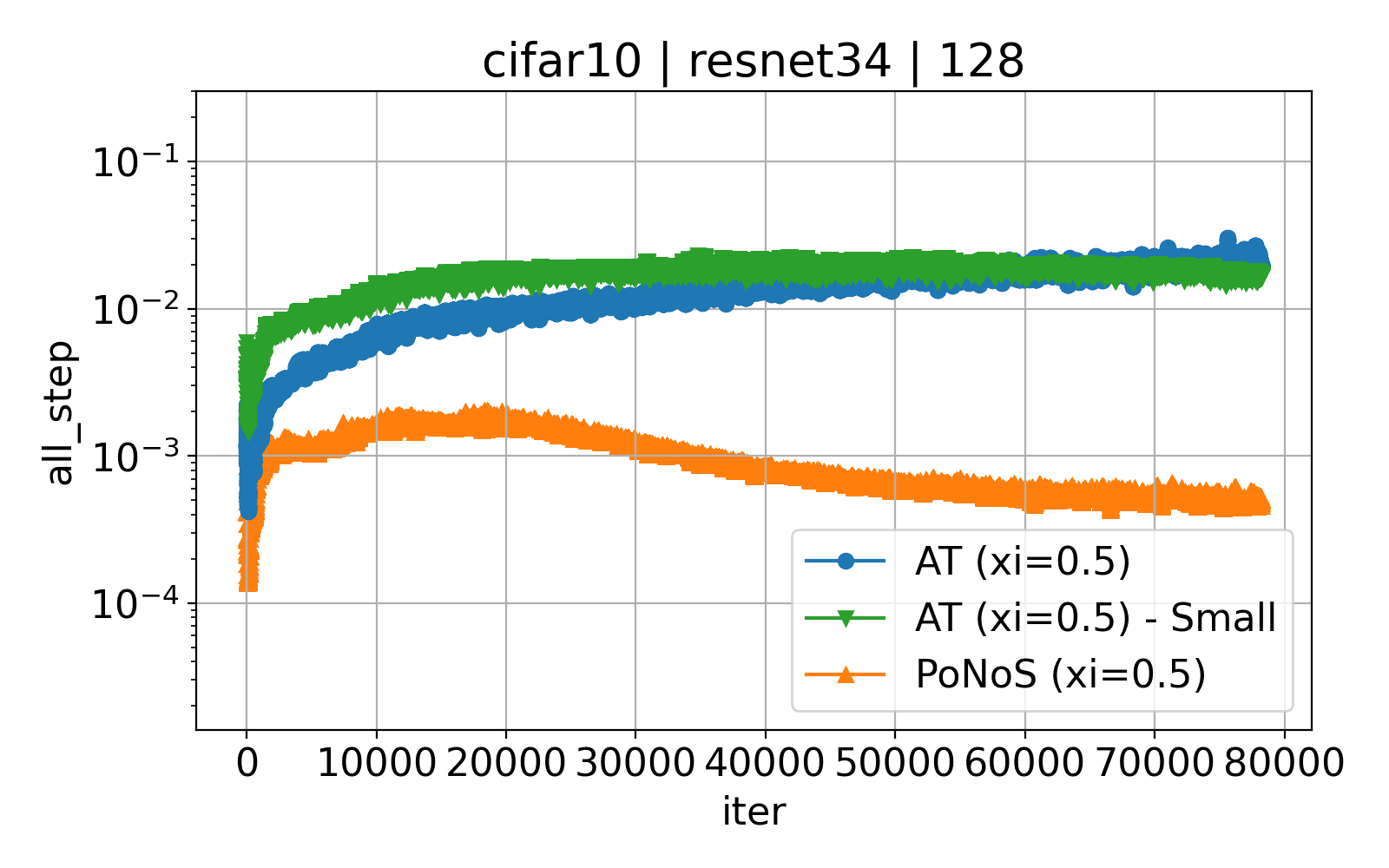}
    \includegraphics[width=0.26\linewidth]{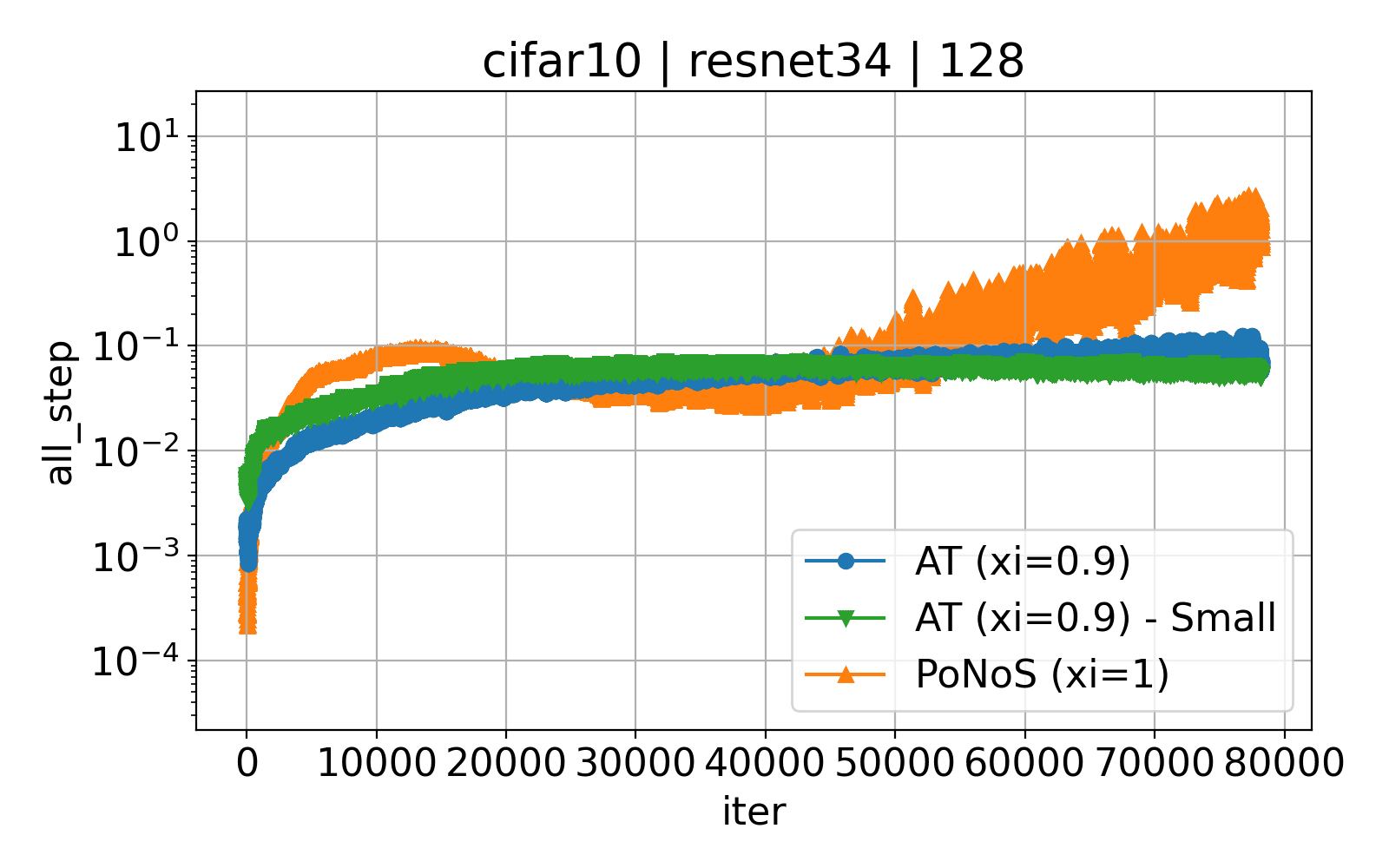}
    
    \caption{Step size employed during the training with adaptive transfer and monotone (first column) and nonmonotone (other columns) line search methods in stochastic problems.}
    \label{fig:accepted_steps_mini_batch}
\end{figure}

In Figures \ref{fig:accepted_steps_deterministc} and \ref{fig:accepted_steps_mini_batch} we report the step sizes employed by adaptive transfer and other line search methods in the problems considered. For reference, we also report the step sizes used in the small model. The plots are smoothed using a median filter with a window size of 20 for the full batch experiments, that is increased to 100 for the stochastic experiments.

\newpage

\end{document}